\documentclass[10pt,twocolumn,letterpaper]{article}
\usepackage[pagenumbers]{cvpr} 

\usepackage{multirow}
\usepackage{array}
\usepackage{algorithm}
\usepackage{algorithmic}
\usepackage{tikz}
\usepackage{ragged2e}
\usepackage{float}
\usepackage{placeins}
\usetikzlibrary{arrows.meta,positioning}

\usepackage{svg}

\newcommand{\incomplete}[1]{\textcolor{red}{\textbf{[TBD]}}}
\newcommand{\todocell}{\textcolor{red}{\textbf{[TBD]}}}
\newcommand{\Tcheb}{\mathcal{T}}
\newcommand{\Dmax}{D_{\max}}

\newcommand{\ncls}{n_{c}}

\usepackage{microtype}
\usepackage{booktabs,multirow,graphicx,xcolor}
\newcommand{\improve}[1]{\textcolor{green!50!black}{#1}}
\newcommand{\decline}[1]{\textcolor{red!75!black}{#1}}

\usepackage{iftex}
\ifXeTeX
  \DeclareFontFamily{TU}{ptm}{}
  \DeclareFontShape{TU}{ptm}{m}{n}{<->ssub*lmr/m/n}{}
  \DeclareFontShape{TU}{ptm}{b}{n}{<->ssub*lmr/b/n}{}
  \DeclareFontShape{TU}{ptm}{bx}{n}{<->ssub*lmr/bx/n}{}
  \DeclareFontShape{TU}{ptm}{m}{it}{<->ssub*lmr/m/it}{}
  \DeclareFontShape{TU}{ptm}{b}{it}{<->ssub*lmr/bx/it}{}
  \DeclareFontShape{TU}{ptm}{bx}{it}{<->ssub*lmr/bx/it}{}
  \DeclareFontFamily{TU}{phv}{}
  \DeclareFontShape{TU}{phv}{m}{n}{<->ssub*lmss/m/n}{}
  \DeclareFontShape{TU}{phv}{b}{n}{<->ssub*lmss/b/n}{}
  \DeclareFontShape{TU}{phv}{bx}{n}{<->ssub*lmss/bx/n}{}
  
\fi
\definecolor{cvprblue}{rgb}{0.21,0.49,0.74}
\usepackage[pagebackref,breaklinks,colorlinks,allcolors=cvprblue]{hyperref}
\def\paperID{33962}
\def\confName{CVPR}
\def\confYear{2027}
\newcommand{\zr}{z_{\mathrm{r}}}
\newcommand{\dhat}{\hat{d}}

\title{
Learning Without Looking Back: Spherical Prototype Routing and Chebyshev Adaptation for Domain-Incremental Learning}

\author{Soham Lahiri\\
Brown University, Providence, Rhode Island, USA\\
{\tt\small lahirisoham2004@gmail.com }
\and
Bikash Santra\\
Indian Institute of Technology Jodhpur, Jodhpur, India\\
{\tt\small bikash@iitj.ac.in}
}

\begin{document}
\maketitle

\begin{abstract}
Domain-incremental learning (DIL) requires adapting to sequential domains without catastrophic forgetting or access to domain identities at inference. We propose \textbf{ScePA}, a rehearsal-free framework that integrates spherical prototype-based domain routing with parameter-efficient continual adaptation. First, our k-nearest-neighbor Domain Spherical Codebooks (kNN-DSC) identify domains by aggregating top-$k$ cosine similarities over spherical prototypes constructed from frozen DINOv3 features. Second, we introduce domain-specific low-rank adaptation of higher-order Chebyshev coefficients in a pretrained Kolmogorov--Arnold Network (ChebyKAN), with GPM-inspired null-space initialization to mitigate cross-domain interference. Third, a regularized shared classifier reduces parameter overhead while limiting forgetting through weight anchoring and cosine constraints. Experiments across six DIL benchmarks demonstrate strong routing and classification performance with limited forgetting. On DomainNet, kNN-DSC achieves $91.01\%$ routing accuracy and $88.28\%$ macro-F1, exceeding the strongest baselines by $6.72$ and $8.06$ percentage points, respectively. ScePA achieves oracle/routed average accuracies of $75.45/74.29\%$, $91.30/91.56\%$, and $99.54/99.54\%$ on DomainNet, Office-Home, and PACS, respectively, with oracle accuracy gains of $6.34$, $2.70$, and $0.70$ points over the strongest reported baselines. These results demonstrate the effectiveness of combining explicit domain routing with interference-aware coefficient-space adaptation for rehearsal-free DIL. 
\end{abstract}


\section{Introduction}
\label{sec:intro}
Continual learning (CL)~\cite{parisi2019continual,kirkpatrick2017overcoming} enables models to learn sequentially arriving data while mitigating catastrophic forgetting. Domain-incremental learning (DIL)~\cite{van2022three} considers successive domains sharing a common label space but exhibiting different input distributions. Since domain identities are unavailable at inference, rehearsal-free DIL requires both knowledge retention and reliable domain identification without revisiting previous training images.

Existing approaches mitigate forgetting through replay, regularization, and parameter-isolated adaptation~\cite{parisi2019continual,rusu2016progressive}. Domain-specific prompts, biases, and adapters~\cite{wang2022s,song2024non,yu2024boosting,wang2025boosting} reduce interference by preserving learned parameters. However, their effectiveness depends on accurate domain routing, while updates to shared components may still cause forgetting~\cite{zhou2025dual}. Existing domain selectors also face trade-offs between representation quality, memory, and computational complexity. Although prototype-based approaches such as DualCP~\cite{wang2025dualcp} support knowledge retention, reliable domain identification and interference-aware adaptation remain important challenges.

\begin{figure}[t]
\centering
\includegraphics[width=0.95\columnwidth]{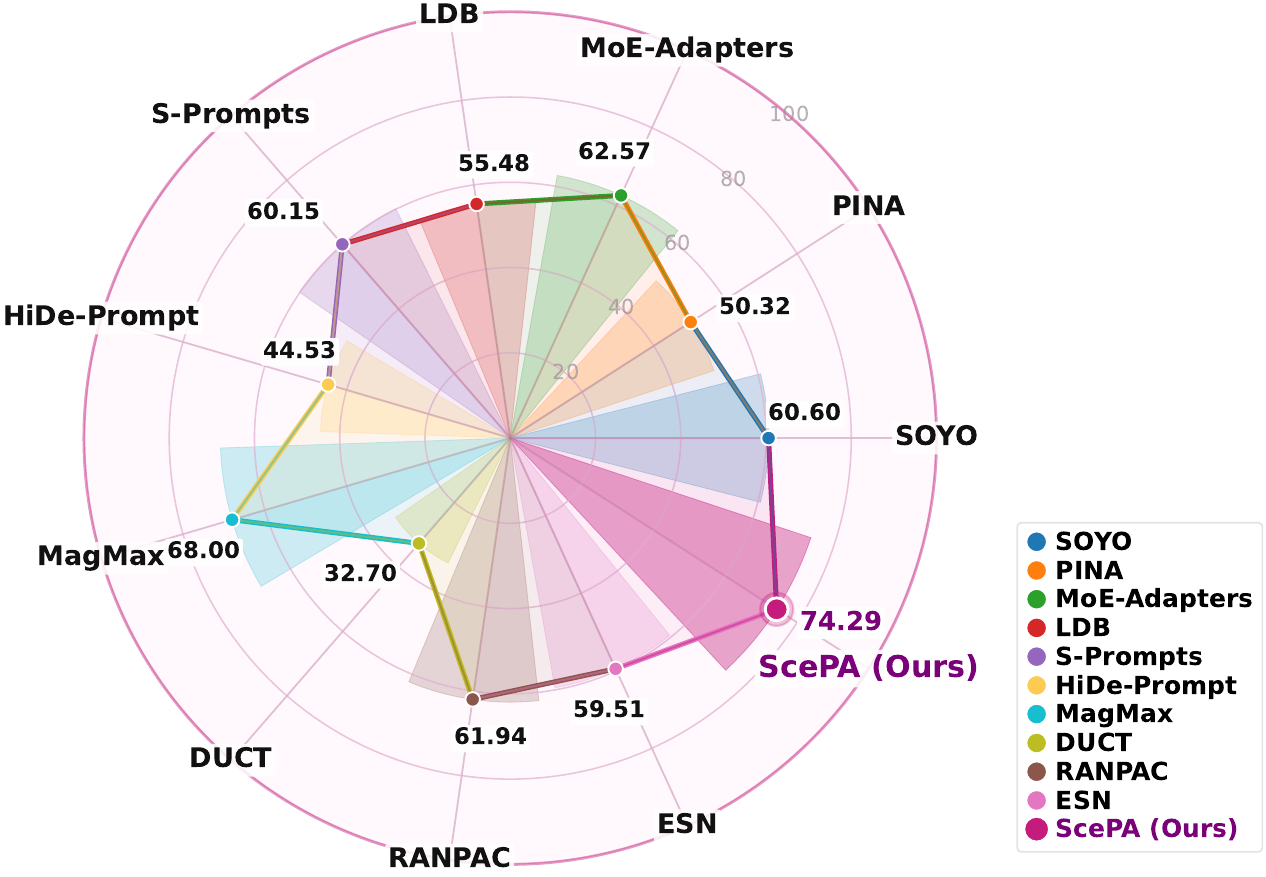}
\caption{End-to-end accuracy (\%) of ScePA versus DIL baselines on DomainNet dataset, where ScePA forms the outermost profile.}
\label{fig:scepa_radar_rat}
\end{figure}

\begin{figure*}[t]
\centering
\includegraphics[width=0.83\textwidth]{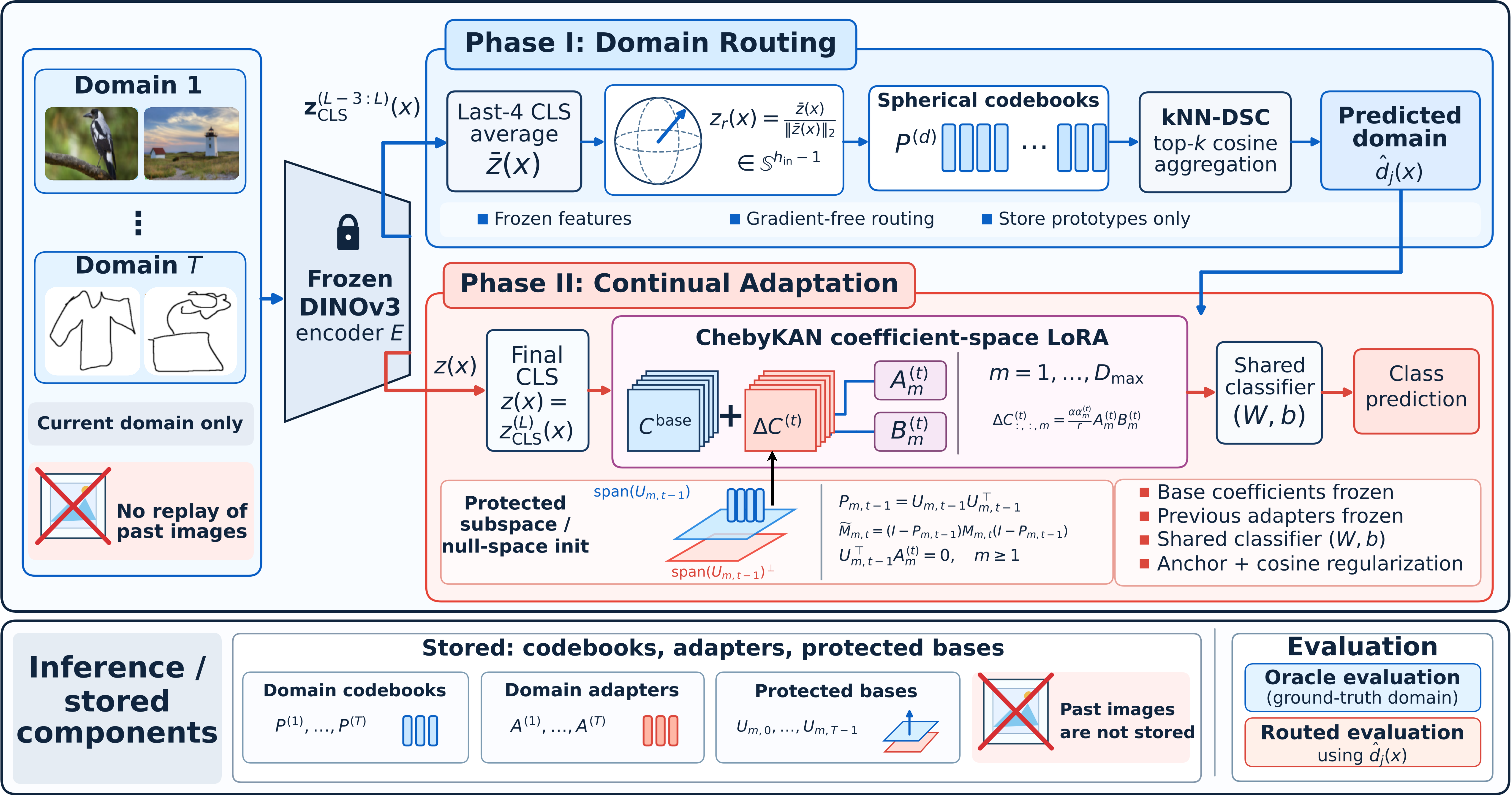}
\caption{Overview of ScePA. Phase~I performs spherical prototype-based domain routing, while Phase~II employs domain-specific ChebyKAN coefficient adaptation with protected-subspace initialization and a regularized shared classifier. Example input images for Domain $1$ and Domain $T$ are taken from the DomainNet~\cite{peng2019moment} dataset, covering the real and quickdraw domains, respectively.}
\label{fig:architecture}
\end{figure*}

We propose \textbf{ScePA}, a rehearsal-free DIL framework that decouples domain routing from continual adaptation. In Phase~I, \textbf{kNN-DSC} performs gradient-free routing using spherical domain prototypes extracted from frozen DINOv3 features~\cite{simeoni2025dinov3} and top-$k$ cosine aggregation. In Phase~II, domain-specific LoRA adapts higher-order Chebyshev coefficients of a pretrained ChebyKAN while keeping the encoder and base coefficients frozen. GPM-inspired~\cite{saha2021gradient} protected-subspace initialization mitigates interference, while a regularized shared classifier reduces forgetting and parameter overhead. Fig.~\ref{fig:scepa_radar_rat} highlights ScePA's efficiency on DomainNet, while Fig.~\ref{fig:architecture} illustrates its architecture. Our main \textbf{contributions} are:
\begin{enumerate}
\item We propose \textbf{kNN-DSC}, a gradient-free router that uses spherical multi-prototype codebooks and top-$k$ cosine aggregation to enhance domain identification.
\item We introduce \textbf{ChebyKAN coefficient-space LoRA} with GPM-inspired protected-subspace initialization and regularized classifier sharing for parameter-efficient, rehearsal-free adaptation.
\item We provide \textbf{comprehensive evaluations} on six DIL benchmarks under oracle and predicted domain identities, analyzing routing, classification, forgetting, and component-level ablations.
\end{enumerate}


\section{Related Work}
\label{sec:related}
\noindent
\textbf{Continual and domain-incremental learning.}
Continual learning mitigates catastrophic forgetting through replay, regularization, and architectural adaptation~\cite{parisi2019continual}. EWC~\cite{kirkpatrick2017overcoming} constrains updates to important parameters, while progressive networks~\cite{rusu2016progressive} expand model capacity. Domain-incremental learning (DIL)~\cite{van2022three} addresses distribution shifts across domains sharing a label space. Rehearsal-free approaches such as DualCP~\cite{wang2025dualcp} and DUCT~\cite{zhou2025dual} preserve knowledge through prototypes and representation consolidation, respectively. We address DIL with unknown domain identities at inference through explicit routing and parameter-efficient adaptation.

\noindent\textbf{Domain-specific adaptation and identification.}
Domain-specific components reduce interference but require accurate selection at inference. S-Prompts~\cite{wang2022s} employs feature-center matching, HiDe-Prompt~\cite{wang2023hierarchical} predicts task identities, and LDB~\cite{song2024non} learns domain-specific biases. MoE-Adapters~\cite{yu2024boosting}, PINA~\cite{wang2024non}, and SOYO~\cite{wang2025boosting} explore expert selection, cross-domain knowledge integration, and learned parameter selection, respectively. In contrast, our kNN-DSC performs gradient-free routing using multi-prototype spherical codebooks derived from frozen DINOv3 features.

\noindent\textbf{Efficient adaptation and interference mitigation.}
LoRA~\cite{hu2021lora} enables parameter-efficient adaptation, while L2P~\cite{wang2022learning} and CODA-Prompt~\cite{smith2023coda} employ learnable prompts. GPM~\cite{saha2021gradient} protects important feature subspaces, InfLoRA~\cite{liang2024inflora} introduces interference-aware LoRA, and O-LoRA~\cite{wang2023orthogonal} encourages orthogonality between successive LoRA factors. Recent methods, including JANUS-LoRA~\cite{chen2026janus}, LoDA~\cite{he2026taskdriven}, and E$^2$-LoRA~\cite{li2026energystructured}, further investigate orthogonality, knowledge sharing, and low-rank capacity allocation. Our approach instead applies domain-specific coefficient-space LoRA to higher-order ChebyKAN terms, with input-side factors initialized orthogonally to previously protected polynomial-basis directions.

\noindent\textbf{ChebyKAN and frozen visual representations.}
KANs~\cite{liu2025kan} learn univariate edge functions, while ChebyKAN~\cite{ss2024chebyshev} represents them using Chebyshev polynomials. Self-supervised vision transformers such as DINOv2~\cite{oquab2023dinov2} and DINOv3~\cite{simeoni2025dinov3} provide transferable visual representations. ScePA combines frozen DINOv3 features with spherical domain routing and ChebyKAN coefficient adaptation, separating domain identification from continual classifier optimization.

\section{Method}
\label{sec:method}

\noindent
\textbf{Problem formulation.}
Consider a sequence of $T$ domains $\{\mathcal{D}_t\}_{t=0}^{T-1}$, where $\mathcal{D}_t=\{(x_i^{(t)},y_i^{(t)})\}_{i=1}^{N_t}$ contains $N_t$ samples drawn from $P_t(x,y)$. All domains share the label space $\mathcal{Y}=\{1,\ldots,\ncls\}$ but differ in their data distributions. At training stage $t$, only the current domain's data $\mathcal{D}_t$ and identity are available; previous training images are not replayed. 
Domain identities are unknown at inference. 
We use $t$ for the current training domain, $d$ for a candidate domain, and $j$ for the evaluation stage.

\noindent
\textbf{Framework overview.}
As shown in Fig.~\ref{fig:architecture}, ScePA comprises two phases: Phase~I constructs spherical codebooks from frozen DINOv3 features for gradient-free domain routing, while Phase~II learns domain-specific ChebyKAN coefficient-space LoRA adapters with protected-subspace initialization. The encoder, base coefficients, and previous adapters remain frozen, while a regularized shared classifier mitigates forgetting. Training uses known domain identities, whereas inference selects adapters through routing. Only codebooks, adapters, and protected subspace bases are retained, without replaying past images.

\subsection{Spherical Prototype-Based Domain Routing}
\label{sec:stage1}

\noindent 
\textbf{Feature extraction.}
We use a frozen DINOv3 ViT-B/16 encoder~\cite{simeoni2025dinov3} with feature dimension $h_{\mathrm{in}}=768$. Let $z_{\mathrm{CLS}}^{(\ell)}(x)\in\mathbb{R}^{h_{\mathrm{in}}}$ denote the CLS token of image $x$ from transformer block $\ell$, where $L$ denotes final block. We average and normalize the last four CLS tokens:
\begin{equation}
\bar z(x)=\frac{1}{4}\sum_{\ell=L-3}^{L}z_{\mathrm{CLS}}^{(\ell)}(x),\qquad
\zr(x)=\frac{\bar z(x)}{\|\bar z(x)\|_2}\in\mathbb{S}^{h_{\mathrm{in}}-1},
\end{equation}
where $\mathbb{S}^{h_{\mathrm{in}}-1}$ denotes the unit hypersphere in $\mathbb{R}^{h_{\mathrm{in}}}$, enabling spherical clustering and cosine-similarity-based routing.

\noindent 
\textbf{Spherical codebook construction.}
For each domain $d$, let $\mathcal{Z}_d=\{\zr(x_i^{(d)})\}_{i=1}^{N_d}$ denote its normalized training features. We apply spherical $k$-means~\cite{dhillon2001concept} to construct a codebook $\mathbf{P}^{(d)}=[(\mu_1^{(d)})^\top;\ldots;(\mu_{K_d}^{(d)})^\top]\in\mathbb{R}^{K_d\times h_{\mathrm{in}}}$, where $\mu_k^{(d)}\in\mathbb{R}^{h_{\mathrm{in}}}$ is the $k$-th prototype, $K_d=\min(K,N_d)$ is the number of clusters representing the resulting codebook size, $K$ denotes the target number of prototypes per domain, and $N_d$ is the number of training samples in domain $d$.
 The objective maximizes the cosine similarity between features and assigned prototypes:
\begin{equation}
\max_{\pi,\{\mu_k^{(d)}\}}\sum_{i=1}^{N_d}\zr(x_i^{(d)})^\top\mu_{\pi(i)}^{(d)}
\quad\mathrm{s.t.}\quad
\|\mu_k^{(d)}\|_2=1,\;\forall k,
\label{eq:spherical-obj}
\end{equation}
where $\pi(i)\in\{1,\ldots,K_d\}$ denotes the prototype assignment. Following seeded $k$-means++ initialization~\cite{arthur2007k} with cosine distance, clustering alternates between assigning each feature to its most similar prototype, $\pi(i)=\arg\max_k\zr(x_i^{(d)})^\top\mu_k^{(d)}$, and updating each prototype as the normalized sum of its assigned features:
\begin{equation}
\mu_k^{(d)}\leftarrow
\frac{\sum_{i:\pi(i)=k}\zr(x_i^{(d)})}
{\left\|\sum_{i:\pi(i)=k}\zr(x_i^{(d)})\right\|_2}.
\end{equation}
Iterations continue until convergence or a predefined limit, with empty or zero-sum clusters reinitialized. When $K_d=N_d$, the normalized training features are retained directly as prototypes. The resulting codebooks are frozen without storing training images.

\noindent 
\textbf{kNN-DSC routing.}
For a test image $x$, domain-$d$ similarities are $\mathbf{c}^{(d)}(x)=\mathbf{P}^{(d)}\zr(x)\in\mathbb{R}^{K_d}$. Let $\gamma_1^{(d)}(x)\ge\cdots\ge\gamma_{K_d}^{(d)}(x)$ denote these similarities in descending order. The kNN-DSC score is
\begin{equation}
s_d(x)=\frac{1}{\kappa_d}\sum_{k=1}^{\kappa_d}\gamma_k^{(d)}(x),
\qquad \kappa_d=\min(\kappa,K_d),
\end{equation}
where $\kappa$ denotes the number of nearest prototypes used for domain scoring. 
At evaluation stage $j$, predicted domain is
\begin{equation}
\dhat_j(x)=\arg\max_{0\le d\le j}s_d(x).
\label{eq:dhat}
\end{equation}
Routing requires no learned selection network and operates independently of classifier optimization.

\subsection{Coefficient-Space ChebyKAN Adaptation}
\label{sec:stage2}

\noindent 
\textbf{ChebyKAN parameterization.}
\label{sec:chebykan}
A Kolmogorov--Arnold Network (KAN)~\cite{liu2025kan} layer computes $a_q=\sum_i\phi_{iq}(u_i)$, where $u_i$ and $a_q$ denote input and output features, respectively, and $\phi_{iq}$ is a learnable univariate function. ChebyKAN~\cite{ss2024chebyshev} parameterizes these functions using first-kind Chebyshev ($m$-degree) polynomials $\Tcheb_m(v)$, satisfying $\Tcheb_0(v)=1$, $\Tcheb_1(v)=v$, and $\Tcheb_{m+1}(v)=2v\Tcheb_m(v)-\Tcheb_{m-1}(v)$ for $v\in[-1,1]$ and $m\ge1$.

For image $x$, let $z(x)=z_{\mathrm{CLS}}^{(L)}(x)\in\mathbb{R}^{h_{\mathrm{in}}}$ denote the final-block CLS feature of frozen DINOv3, with $h_{\mathrm{in}}=768$. Unlike routing, which averages the last four CLS features, adaptation uses the final-block representation to match the input used for pretraining the ChebyKAN head, as shown in Supplementary (Suppl.) Section (Sec.) S4. We obtain $u=\mathrm{LN}_{\mathrm{pre}}(z(x))$ using frozen LayerNorm and transform each component as $\tilde u_i=\mathrm{clamp}(\tanh(u_i),-0.999,0.999)$ for numerical stability. The order-$m$ Chebyshev basis is $\Phi_{i,m}(u)=\Tcheb_m(\tilde u_i)=\cos(m\arccos(\tilde u_i))$, where $i=1,\ldots,h_{\mathrm{in}}$ and $m=0,\ldots,\Dmax$, with maximum polynomial degree $\Dmax=2$ in our experiments.

Let $C\in\mathbb{R}^{h_{\mathrm{in}}\times h_{\mathrm{out}}\times(\Dmax+1)}$ denote the coefficient tensor, where $h_{\mathrm{out}}=1024$ and $C_{i,q,m}$ is the order-$m$ coefficient connecting input $i$ to output $q$. The ChebyKAN output $a(u;C)\in\mathbb{R}^{h_{\mathrm{out}}}$ is
\begin{equation}
a_q(u;C)=\sum_{i=1}^{h_{\mathrm{in}}}\sum_{m=0}^{\Dmax}\Phi_{i,m}(u)C_{i,q,m},
\label{eq:chebykan-forward}
\end{equation}
where $q=1,\ldots,h_{\mathrm{out}}$. The basis functions are fixed, while their coefficients parameterize the edge functions. We initialize $C^{\mathrm{base}}$ from a ChebyKAN head pretrained on ImageNet-1K using frozen DINOv3 features. The base coefficients, normalization layers, and residual projection remain frozen throughout continual adaptation.

\noindent 
\textbf{Domain-specific coefficient LoRA.}
For each domain $t$, we adapt the frozen pretrained ChebyKAN coefficient tensor $C^{\mathrm{base}}$ through domain-specific low-rank updates:
\begin{equation}
C^{(t)}=C^{\mathrm{base}}+\Delta C^{(t)}.
\label{eq:coeff-decomp}
\end{equation}
The zeroth-order coefficients remain unchanged, while higher-order coefficient matrices are adapted as
\begin{equation}
\Delta C^{(t)}_{:,:,m}=
\begin{cases}
0, & m=0,\\[2pt]
\displaystyle\frac{\alpha\alpha_m^{(t)}}{r}A_m^{(t)}B_m^{(t)}, & m=1,\ldots,\Dmax.
\end{cases}
\label{eq:coeff_lora}
\end{equation}
Here, $A_m^{(t)}\in\mathbb{R}^{h_{\mathrm{in}}\times r}$ and $B_m^{(t)}\in\mathbb{R}^{r\times h_{\mathrm{out}}}$ are low-rank factors, $r$ is the LoRA rank, $\alpha$ is the fixed scaling factor, and $\alpha_m^{(t)}$ is a domain-specific trainable multiplier initialized to one. The factors $A_m^{(t)}$ are initialized using protected subspaces (Sec.~\ref{sec:gpm}) and remain frozen, while $B_m^{(t)}$ are zero-initialized and optimized jointly with $\alpha_m^{(t)}$. Previously learned domain adapters remain frozen.

\noindent 
\textbf{Forward pass and shared classifier.}
Let $\Phi_m(u)=[\Phi_{1,m}(u),\ldots,\Phi_{h_{\mathrm{in}},m}(u)]^\top\in\mathbb{R}^{h_{\mathrm{in}}}$ denote the order-$m$ Chebyshev basis vector, and $\widetilde{\Phi}_m(u)$ its dropout-regularized counterpart during training. For domain $t$, the adapted output and classification logits are
\begin{equation}
\begin{aligned}
&a_t = a(u;C^{\mathrm{base}}) +\sum_{m=1}^{\Dmax}
\frac{\alpha\alpha_m^{(t)}}{r}
(B_m^{(t)})^\top
(A_m^{(t)})^\top\widetilde{\Phi}_m(u),\\
&h_t = \mathrm{LN}_{\mathrm{post}}
\!\left(a_t+W_{\mathrm{res}}z(x)\right), \;\;
v_t = \mathrm{LN}_{\mathrm{stab}}(h_t),\\ \nonumber
&g_t(x;W,b) = Wv_t+b.
\end{aligned}
\label{eq:chebykan}
\end{equation}
Here, $a_t,h_t,v_t\in\mathbb{R}^{h_{\mathrm{out}}}$ denote the adapted output, residual-normalized representation, and stabilized features, respectively. The residual projection $W_{\mathrm{res}}\in\mathbb{R}^{h_{\mathrm{out}}\times h_{\mathrm{in}}}$ and normalization layers are frozen. The shared classifier comprises $W\in\mathbb{R}^{\ncls\times h_{\mathrm{out}}}$ and $b\in\mathbb{R}^{\ncls}$, producing logits $g_t(x;W,b)\in\mathbb{R}^{\ncls}$. Only $B_m^{(t)}$, $\alpha_m^{(t)}$, and the shared classifier are optimized; the pretrained components, factors $A_m^{(t)}$, and previous adapters remain frozen. Dropout is disabled at inference, giving $\widetilde{\Phi}_m(u)=\Phi_m(u)$.

Sharing $(W,b)$ across domains reduces classifier-head parameters, while our anchor and cosine regularization constrain sequential updates to mitigate forgetting. Compared with $T$ independent classifiers, the parameter reduction is
\begin{equation}
\Delta P_{\mathrm{cls}}
=(T-1)\ncls(h_{\mathrm{out}}+1).
\label{eq:classifier-params}
\end{equation}
With $h_{\mathrm{out}}=1024$, this saves $1025(T-1)\ncls$ classifier-head parameters without changing the domain-specific adapters.

\noindent 
\textbf{GPM-inspired null-space initialization.}
\label{sec:gpm}
To mitigate cross-domain interference, we initialize the input-side LoRA factors for polynomial orders $m=1,\ldots,\Dmax$ in the orthogonal complement of previously protected feature directions, inspired by GPM~\cite{saha2021gradient} and InfLoRA~\cite{liang2024inflora}. For each order $m$, let $H_{m,t}\in\mathbb{R}^{N_t\times h_{\mathrm{in}}}$ contain the current-domain Chebyshev-basis vectors $\Phi_m(u(x_i^{(t)}))^\top$ as rows, and define the Gram matrix $M_{m,t}=H_{m,t}^\top H_{m,t}$. Let $U_{m,t-1}\in\mathbb{R}^{h_{\mathrm{in}}\times p_{m,t-1}}$ contain $p_{m,t-1}$ orthonormal directions protected from previous domains, with projector $P_{m,t-1}=U_{m,t-1}U_{m,t-1}^\top$. The projected Gram matrix is
\begin{equation}
\widetilde M_{m,t}
=(I-P_{m,t-1})M_{m,t}(I-P_{m,t-1}),
\label{eq:nullspace}
\end{equation}
where $I$ is the identity matrix and $P_{m,-1}=0$. This Gram-matrix formulation identifies the right singular directions of the projected feature matrix.

Let $Q_{m,t}\in\mathbb{R}^{h_{\mathrm{in}}\times r}$ contain the leading eigenvectors of $\widetilde M_{m,t}$ associated with positive eigenvalues, zero-padded if fewer than $r$ exist. We initialize $A_m^{(t)}=Q_{m,t}$ and $B_m^{(t)}=0$, keeping $A_m^{(t)}$ frozen while optimizing $B_m^{(t)}$ and $\alpha_m^{(t)}$. By construction, $U_{m,t-1}^\top A_m^{(t)}=0$, preserving orthogonality to previously protected directions. Consequently, for any input $u$ and $m\geq1$, the unscaled adapter response satisfies
\begin{equation}
\begin{aligned}
\|\Phi_m(u)^\top A_m^{(t)}B_m^{(t)}\|_2
&\leq \|(I-P_{m,t-1})\Phi_m(u)\|_2\\
&\quad\cdot\|A_m^{(t)}\|_2\|B_m^{(t)}\|_2,
\end{aligned}
\label{eq:interference-bound}
\end{equation}
where $\|\cdot\|_2$ denotes the Euclidean norm for vectors and spectral norm for matrices. Thus, the unscaled adapter response is bounded by the residual feature magnitude outside the protected subspace. This constraint does not prevent shared-classifier drift, which is separately addressed through regularization (Sec.~\ref{sec::adapt}).

\noindent 
\textbf{Protected-subspace update.}
After learning domain $t$, we expand the protected subspaces to retain important feature directions for subsequent domains without replaying past samples. For each polynomial order $m=1,\ldots,\Dmax$, we augment $U_{m,t-1}$ using the leading eigenvectors of the projected Gram matrix $\widetilde M_{m,t}$ in \eqref{eq:nullspace}. Let $\lambda_1\ge\lambda_2\ge\cdots\ge0$ denote its eigenvalues. The fraction of current-domain feature energy retained by the existing subspace and $q$ additional directions is
\begin{equation}
\begin{aligned}
E_{m,t}(q)
=\frac{\operatorname{tr}(P_{m,t-1}M_{m,t})}
{\operatorname{tr}(M_{m,t})}
+\frac{\sum_{k=1}^{q}\lambda_k}
{\operatorname{tr}(M_{m,t})},
\end{aligned}
\label{eq:energy-stop}
\end{equation}
where $\operatorname{tr}(\cdot)$ denotes the matrix trace and $q\ge0$ is the number of new protected directions. We select the smallest $q$ satisfying $E_{m,t}(q)\ge\tau_{\mathrm{e},t}$, subject to $p_{m,t-1}+q\le h_{\mathrm{in}}-r$ and the availability of positive eigenvalues. If the threshold is unattainable, we select the largest admissible $q$ with positive eigenvalues. The selected eigenvectors are appended to $U_{m,t-1}$ to obtain $U_{m,t}$. If $\operatorname{tr}(M_{m,t})=0$, indicating zero feature energy, we skip the subspace update and set $U_{m,t}=U_{m,t-1}$. The energy-retention threshold increases linearly across domains:
\begin{equation}
\tau_{\mathrm{e},t}
=\epsilon_{\mathrm{lo}}
+(\epsilon_{\mathrm{hi}}-\epsilon_{\mathrm{lo}})
\frac{t}{T-1},\quad T>1,
\label{eq:threshold}
\end{equation}
where $\epsilon_{\mathrm{lo}}$ and $\epsilon_{\mathrm{hi}}$ are the initial and final thresholds, respectively. The rank constraint reserves at least $r$ unprotected dimensions for subsequent adapters.

\noindent 
\textbf{Continual adaptation objective.}
\label{sec::adapt}
Although previously learned adapters remain frozen, sequential updates to the shared classifier may cause forgetting. We mitigate classifier drift through weight anchoring and cosine regularization. Let $(W^{[t-1]},b^{[t-1]})$ denote the classifier parameters obtained after training on domain $t-1$. At domain $t$, we minimize
\begin{equation}
\mathcal L_t=\mathcal L_{\mathrm{CE}}
+\mathbf{1}_{\{t>0\}}\left(
\lambda_{\mathrm{anchor}}\mathcal L_{\mathrm{anchor}}
+\lambda_{\mathrm{cos}}\mathcal L_{\mathrm{cos}}
\right),
\label{eq:loss}
\end{equation}
where $\mathcal L_{\mathrm{CE}}$ is the mean cross-entropy loss over $\mathcal D_t$ using logits $g_t(x;W,b)$, $\mathbf{1}_{\{t>0\}}$ activates regularization after the first domain, and $\lambda_{\mathrm{anchor}}$ and $\lambda_{\mathrm{cos}}$ control the respective regularization strengths. The regularizers are
\begin{equation}
\begin{aligned}
\mathcal L_{\mathrm{anchor}}
&=\|W-W^{[t-1]}\|_F^2
+\|b-b^{[t-1]}\|_2^2,\\
\mathcal L_{\mathrm{cos}}
&=\frac{1}{\ncls}\sum_{c=1}^{\ncls}
\left(1-\hat w_c^\top\hat w_c^{[t-1]}\right),
\end{aligned}
\label{eq:classifier-reg}
\end{equation}
where $w_c,w_c^{[t-1]}\in\mathbb{R}^{h_{\mathrm{out}}}$ are the $c$-th rows of $W$ and $W^{[t-1]}$, respectively, and $\hat w=w/\max(\|w\|_2,\varepsilon_{\mathrm{cos}})$ denotes their stabilized normalization, with $\varepsilon_{\mathrm{cos}}=10^{-12}$. Here, $\|\cdot\|_F$ and $\|\cdot\|_2$ denote the Frobenius and Euclidean norms. Anchoring limits changes in classifier parameters, while cosine regularization encourages preservation of class-weight directions. The first domain uses cross-entropy alone; subsequently, we set $\lambda_{\mathrm{anchor}}=\lambda_{\mathrm{cos}}=1$ (Suppl. Sec. S4). These constraints mitigate forgetting without replaying past images but do not guarantee its elimination.

\subsection{Sequential Training and Inference}
\label{sec:e2e}

\noindent 
\textbf{Sequential training.}
For each domain $t$, we construct and freeze its spherical codebook, compute Chebyshev-basis Gram matrices for orders $m=1,\ldots,\Dmax$, and initialize the corresponding LoRA factors using protected subspaces. We optimize the current adapter and shared classifier via \eqref{eq:loss}, keeping pretrained components, input-side LoRA factors, and previous adapters frozen. After training, we freeze the current adapter, save the classifier parameters $(W^{[t]},b^{[t]})$, and update the protected subspaces for subsequent domains. No previous training images are replayed. Algorithm~S1 in the Supplementary details the procedure.

\noindent 
\textbf{Inference and evaluation.}
At evaluation stage $j$, the router predicts domain $\dhat_j(x)$ via \eqref{eq:dhat}. Let $g_d^{[j]}(x)=g_d(x;W^{[j]},b^{[j]})\in\mathbb{R}^{\ncls}$ denote the class logits obtained using domain adapter $d$ and the shared classifier after training through domain $j$. The predicted class is
\begin{equation}
\hat y_j(x)=\arg\max_{c\in\mathcal Y}
\left[g_{\dhat_j(x)}^{[j]}(x)\right]_c,
\label{eq:inference}
\end{equation}
where $[\cdot]_c$ denotes the logit for class $c$. Oracle evaluation replaces $\dhat_j(x)$ with the true domain index. Let $R_{d,j}^{\mathrm O}$ and $R_{d,j}^{\mathrm R}$ denote classification accuracies on domain $d\le j$ under oracle and routed inference, respectively. Since the encoder and previously learned adapters remain frozen, oracle-domain forgetting arises from shared-classifier updates, whereas routed performance additionally depends on domain identification. Reporting both settings distinguishes these effects.

\begin{table}[t]
\centering
\caption{DIL benchmarks used in this work. Domain sequences are fixed and listed left to right in learning order.}
\label{tab:datasets}
\setlength{\tabcolsep}{3.5pt}
\resizebox{\linewidth}{!}{%
\begin{tabular}{@{}lccp{6.2cm}@{}}
\toprule
Dataset & Domains & Classes & Domain order \\
\midrule
DomainNet~\cite{peng2019moment}
  & 6 & 345
  & real (R) $\to$ painting (P) $\to$ sketch (S) $\to$ infograph (I) $\to$ clipart (C) $\to$ quickdraw (Q) \\
Office-Home~\cite{venkateswara2017deep}
  & 4 & 65
  & Art $\to$ Clipart $\to$ Product $\to$ Real\_World \\
PACS~\cite{li2017deeper}
  & 4 & 7
  & photo $\to$ art\_painting $\to$ cartoon $\to$ sketch \\
VLCS~\cite{fang2013unbiased,torralba2011unbiased}
  & 4 & 5
  & VOC2007 $\to$ LabelMe $\to$ Caltech101 $\to$ SUN09 \\
TerraIncognita~\cite{beery2018recognition}
  & 4 & 10
  & L38 $\to$ L43 $\to$ L46 $\to$ L100 \\
CDDB-Hard~\cite{li2023continual}
  & 5 & 2
  & gaugan $\to$ biggan $\to$ wild $\to$ whichfaceisreal $\to$ san \\
\bottomrule
\end{tabular}%
}
\end{table}
\begin{table*}[t]
\centering
\normalsize
\setlength{\tabcolsep}{3pt}
\renewcommand{\arraystretch}{1.1}
\caption{Domain identification performance on six DIL benchmarks (accuracy (Acc) and macro-F1 (F1) in \%). Best and second-best results are shown in \textbf{bold} and \underline{underlined}, respectively. $\Delta$ denotes Ours $-$ Best Baseline, with \improve{positive} and \decline{negative} differences. 
}
\label{tab:router_comparison_compact}
\resizebox{0.65\textwidth}{!}{%
\begin{tabular}{@{}l*{6}{cc}@{}}
\toprule
\multirow{2}{*}{\textbf{Method}}
& \multicolumn{2}{c}{\textbf{DomainNet}}
& \multicolumn{2}{c}{\textbf{Office-Home}}
& \multicolumn{2}{c}{\textbf{PACS}}
& \multicolumn{2}{c}{\textbf{VLCS}}
& \multicolumn{2}{c}{\textbf{TerraIncognita}}
& \multicolumn{2}{c}{\textbf{CDDB-Hard}} \\
\cmidrule(lr){2-3}
\cmidrule(lr){4-5}
\cmidrule(lr){6-7}
\cmidrule(lr){8-9}
\cmidrule(lr){10-11}
\cmidrule(lr){12-13}
& Acc & F1 & Acc & F1 & Acc & F1
& Acc & F1 & Acc & F1 & Acc & F1 \\
\midrule

S-Prompts~\cite{wang2022s}
& 80.28 & 75.74 & 66.12 & 64.20
& 96.75 & 95.83 & \underline{86.35} & \underline{88.00}
& 96.75 & 96.54 & \underline{89.66} & \underline{82.21} \\

HiDe-Prompt~\cite{wang2023hierarchical}
& 29.48 & 7.88 & 48.48 & 42.89
& 49.80 & 46.36 & 49.58 & 50.19
& 42.22 & 35.59 & 16.59 & 14.33 \\

LDB~\cite{song2024non}
& 80.15 & 74.86 & 59.53 & 59.22
& 92.80 & 91.10 & 71.58 & 71.52
& 77.51 & 75.11 & 85.17 & 75.17 \\

MoE-Adapters~\cite{yu2024boosting}
& 73.34 & 68.88 & 65.93 & 63.67
& 94.58 & 93.23 & 75.96 & 78.09
& \underline{99.39} & \underline{99.30} & 86.94 & 73.64 \\

PINA~\cite{wang2024non}
& 80.52 & 76.04 & 67.76 & 66.31
& 95.27 & 94.00 & 85.41 & 87.09
& 97.44 & 97.17 & 89.60 & 81.83 \\

SOYO~\cite{wang2025boosting}
& \underline{84.29} & \underline{80.22}
& \underline{73.17} & \underline{71.88}
& \underline{97.73} & \underline{97.16}
& 83.36 & 84.87
& 97.88 & 97.58
& 88.25 & 72.24 \\

\midrule
\textbf{Ours (kNN-DSC)}
& \textbf{91.01} & \textbf{88.28}
& \textbf{86.36} & \textbf{85.15}
& \textbf{99.41} & \textbf{99.21}
& \textbf{94.59} & \textbf{95.40}
& \textbf{99.96} & \textbf{99.96}
& \textbf{94.22} & \textbf{86.54} \\

$\Delta$ 
& \improve{+6.72} & \improve{+8.06}
& \improve{+13.19} & \improve{+13.27}
& \improve{+1.68} & \improve{+2.05}
& \improve{+8.24} & \improve{+7.40}
& \improve{+0.57} & \improve{+0.66}
& \improve{+4.56} & \improve{+4.33} \\

\bottomrule
\end{tabular}%
}
\end{table*}

\begin{table}[t]
\centering
\small
\setlength{\tabcolsep}{3pt}
\renewcommand{\arraystretch}{1.05}
\caption{Matched-feature routing ablations with frozen DINOv3 embeddings. DN/OH: DomainNet/Office-Home; Acc/F1: \%. Storage and latency are measured on DN. Multi-prototype methods use $K=8192$. See Suppl. Sec. S4 for complete results. 
}
\label{tab:router_control}
\resizebox{0.95\columnwidth}{!}{%
\begin{tabular}{@{}lcccc@{}}
\toprule
\textbf{Router}
& \textbf{DN Acc/F1}
& \textbf{OH Acc/F1}
& \textbf{MiB}
& \textbf{ms/img} \\
\midrule
Single domain centroid
& 85.70/81.28 & 76.96/75.21 & \textbf{0.02} & \textbf{0.010} \\
Random prototype ($K=1$)
& 47.31/36.35 & 68.23/64.71 & \textbf{0.02} & 0.011 \\
Euclidean $k$-means + top-$\kappa$
& 89.98/87.23 & 85.26/84.10 & 144.00 & 0.075 \\
Spherical $k$-means + top-1
& 89.37/86.14 & 85.11/83.56 & 144.00 & 0.043 \\
\midrule
\textbf{kNN-DSC (ours)}
& \textbf{91.01/88.28}
& \textbf{86.36/85.15}
& 144.00 & 0.044 \\
\bottomrule

\end{tabular}%
}
\end{table}

\section{Experiments}
\label{sec:experiments}

\noindent
\textbf{Benchmarks and learning protocol.}
We evaluate ScePA on six domain-incremental learning (DIL) benchmarks: DomainNet, Office-Home, PACS, and VLCS for visual-style shifts; TerraIncognita for camera-trap location shifts; and CDDB-Hard for generative-model shifts in deepfake detection. Table~\ref{tab:datasets} summarizes their shared label spaces and fixed domain sequences. At each training stage, only the current domain's data and identity are available; previous images are never replayed, and the domain identity is unknown at inference time. All methods are evaluated using the same dataset partitions and domain orders.

\noindent
\textbf{Competing methods.} We compare two families under matched domain orders and splits: (i)~two-stage native DIL methods with explicit domain routing (S-Prompts~\cite{wang2022s}, HiDe-Prompt~\cite{wang2023hierarchical}, LDB~\cite{song2024non}, MoE-Adapters~\cite{yu2024boosting}, PINA~\cite{wang2024non}, and SOYO~\cite{wang2025boosting}), and (ii)~single-stream end-to-end continual learners (MagMax \cite{marczak2024magmax}, DUCT~\cite{zhou2025dual}, RANPAC \cite{mcdonnell2023ranpac}, and ESN \cite{wang2023isolation}). Table~\ref{tab:stage2_atft_combined} reports O-AT/O-FT for all methods and R-AT/R-FT only when a domain router exists (ESN and two-stage methods). Phase-I Acc/F1 remains a native-router comparison.

\noindent 
\textbf{Implementation and comparison protocol.}
Our default model uses a frozen DINOv3-B encoder, domain-specific spherical codebooks, coefficient-space ChebyKAN adapters, and a single sequentially updated shared classifier. Dataset-specific optimal hyperparameter values for our ScePA, including learning hyperparameters, are provided in Suppl. Sec. S1 along with the experimental results. Native DIL baselines are rerun using their publicly available code, with matching domain orders and splits, and their respective architectures.

\noindent
\textbf{Evaluation metrics.}
We follow the CL accuracy-matrix protocol~\cite{lopez2017gradient,li2023continual}. Routing accuracy (acc) and macro-F1 (F1) assess domain identification. We report final average accuracy (AT) and signed backward transfer (FT, equivalent to BWT~\cite{lopez2017gradient}) under oracle (O-AT/O-FT) and predicted-domain (R-AT/R-FT) selection. End-to-end accuracy is R-AT for two-stage methods and AT for single-stream methods. Higher AT/FT is better; FT (pp) indicates forgetting ($<0$), no net change ($=0$), or positive transfer ($>0$). Definitions appear in Suppl. Sec. S1.

\subsection{Domain Identification}
\label{sec:stage1_results}

\noindent
\textbf{Comparison with native domain routers.}
Table~\ref{tab:router_comparison_compact} compares kNN-DSC against domain selectors from six DIL baselines using their native feature extractors. Our method achieves the highest acc and macro-F1 across all six benchmarks. Improvements over the strongest baseline range from $0.57$ to $13.19$ pp in accuracy and $0.66$ to $13.27$ points in macro-F1. The largest gains occur on Office-Home ($86.36\%$ acc and $85.15\%$ macro-F1), exceeding SOYO by $13.19$ and $13.27$ points, respectively. On DomainNet, kNN-DSC achieves $91.01\%$ acc and $88.28\%$ macro-F1, outperforming SOYO by $6.72$ and $8.06$ points. Performance approaches saturation on TerraIncognita ($99.96\%$ for both metrics). 

\begin{figure}[t]
\centering
\begin{subfigure}[b]{0.49\columnwidth}
    \centering
    \includegraphics[width=0.825\linewidth]{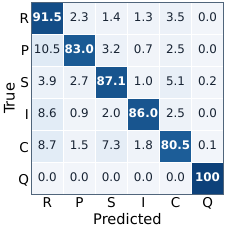}
    \caption{}
    \label{fig:routing_confusions_a}
\end{subfigure}%
\hfill
\begin{subfigure}[b]{0.49\columnwidth}
    \centering
    \includegraphics[width=1\linewidth]{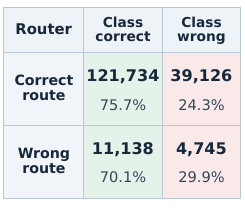}
    \caption{}
    \label{fig:routing_confusions_b}
\end{subfigure}
\caption{DomainNet routing errors and their impact on end-to-end classification (Table~\ref{tab:datasets}; held-out test set, $N{=}176{,}743$). (a) Domain-routing confusion matrix (rows: true; columns: predicted; diagonal: per-domain accuracy). (b) Contingency between routing and final-stage classification correctness.
}
\label{fig:routing_confusions}
\end{figure}

\begin{table*}[!t]
\centering
\footnotesize
\setlength{\tabcolsep}{2.2pt}
\renewcommand{\arraystretch}{1.05}

\caption{Oracle/routed average accuracy (O-AT/R-AT, \%) and forgetting (O-FT/R-FT, pp) across two-stage DIL methods (higher is better). Best and second-best results are \textbf{bold} and \underline{underlined}. $\Delta$ = Ours $-$ Best Baseline (\improve{positive}, \decline{negative}). \textbf{R-AT} measures end-to-end accuracy.
}

\label{tab:stage2_atft_combined}

\resizebox{\textwidth}{!}{%
\begin{tabular}{@{}lcccc!{\vrule width 0.8pt}cccc!{\vrule width 0.8pt}cccc!{\vrule width 0.8pt}cccc!{\vrule width 0.8pt}cccc!{\vrule width 0.8pt}cccc@{}}
\toprule
\multirow{2}{*}{\textbf{Method}}
& \multicolumn{4}{c!{\vrule width 0.8pt}}{\textbf{DomainNet}}
& \multicolumn{4}{c!{\vrule width 0.8pt}}{\textbf{Office-Home}}
& \multicolumn{4}{c!{\vrule width 0.8pt}}{\textbf{PACS}}
& \multicolumn{4}{c!{\vrule width 0.8pt}}{\textbf{VLCS}}
& \multicolumn{4}{c!{\vrule width 0.8pt}}{\textbf{TerraIncognita}}
& \multicolumn{4}{c}{\textbf{CDDB-Hard}} \\
\cmidrule(lr){2-5}
\cmidrule(lr){6-9}
\cmidrule(lr){10-13}
\cmidrule(lr){14-17}
\cmidrule(lr){18-21}
\cmidrule(lr){22-25}
& O-AT & O-FT & \textbf{R-AT} & R-FT
& O-AT & O-FT & \textbf{R-AT} & R-FT
& O-AT & O-FT & \textbf{R-AT} & R-FT
& O-AT & O-FT & \textbf{R-AT} & R-FT
& O-AT & O-FT & \textbf{R-AT} & R-FT
& O-AT & O-FT & \textbf{R-AT} & R-FT \\
\midrule
SOYO~\cite{wang2025boosting}
& 63.95 & \textbf{0.00} & 60.60 & -2.03
& 2.47 & \textbf{0.00} & 2.63 & \textbf{0.11}
& 22.02 & \textbf{0.00} & 21.92 & \textbf{0.03}
& 47.97 & \textbf{0.00} & 47.97 & \textbf{0.00}
& 37.29 & \underline{0.00} & 37.20 & -0.05
& \textbf{87.84} & \textbf{0.00} & 81.93 & -1.32 \\
PINA~\cite{wang2024non}
& 51.87 & \textbf{0.00} & 50.32 & -2.35
& 21.21 & \textbf{0.00} & 19.89 & -4.69
& 40.73 & \textbf{0.00} & 42.86 & -0.62
& 58.71 & \textbf{0.00} & 58.31 & -1.73
& 39.21 & \underline{0.00} & 38.99 & -0.20
& \underline{86.21} & \textbf{0.00} & \underline{82.10} & \underline{-0.54} \\
MoE-Adapters~\cite{yu2024boosting}
& \underline{69.11} & \textbf{0.00} & \underline{62.57} & -2.91
& 82.97 & \textbf{0.00} & 79.68 & -1.45
& \underline{94.13} & \textbf{0.00} & \underline{93.54} & -0.08
& 85.66 & \textbf{0.00} & \underline{83.40} & -1.97
& 76.11 & \underline{0.00} & \underline{76.03} & \underline{0.00}
& 72.82 & \textbf{0.00} & 70.61 & -1.14 \\
LDB~\cite{song2024non}
& 60.20 & \textbf{0.00} & 55.48 & -1.56
& 83.19 & \textbf{0.00} & 78.79 & -1.16
& 93.36 & \textbf{0.00} & 92.91 & -0.05
& \underline{85.80} & \textbf{0.00} & 80.99 & -1.19
& \underline{77.73} & \underline{0.00} & 66.22 & -2.49
& 68.98 & \textbf{0.00} & 65.88 & -1.09 \\
S-Prompts~\cite{wang2022s}
& 64.65 & \textbf{0.00} & 60.15 & -2.08
& \underline{84.64} & \textbf{0.00} & \underline{81.54} & \underline{0.00}
& 90.74 & \textbf{0.00} & 90.75 & \underline{0.00}
& 83.12 & \textbf{0.00} & 81.76 & -0.79
& 62.09 & \underline{0.00} & 60.45 & -0.24
& 73.54 & \textbf{0.00} & 70.61 & -0.62 \\
HiDe-Prompt~\cite{wang2023hierarchical}
& 48.59 & \underline{-2.31} & 44.53 & \underline{-0.94}
& 78.18 & \underline{-3.51} & 78.44 & -2.59
& 89.96 & \underline{-0.38} & 75.15 & -0.70
& 83.21 & \underline{-2.09} & 75.49 & -3.32
& 47.68 & -8.89 & 37.09 & -7.58
& 57.55 & \textbf{0.00} & 54.09 & -5.59 \\
\midrule
\textbf{ScePA (Ours)}
& \textbf{75.45} & \textbf{0.00} & \textbf{74.29} & \textbf{-0.28}
& \textbf{91.30} & \textbf{0.00} & \textbf{91.56} & -0.30
& \textbf{99.54} & \textbf{0.00} & \textbf{99.54} & \underline{0.00}
& \textbf{89.60} & \textbf{0.00} & \textbf{89.30} & \underline{-0.42}
& \textbf{82.17} & \textbf{0.04} & \textbf{82.17} & \textbf{0.04}
& 85.98 & \underline{-0.01} & \textbf{83.63} & \textbf{-0.02} \\
\midrule
$\Delta$
& \improve{+6.34} & 0.00 & \improve{+11.72} & \improve{+0.66}
& \improve{+6.66} & 0.00 & \improve{+10.02} & \decline{-0.41}
& \improve{+5.41} & 0.00 & \improve{+6.00} & \decline{-0.03}
& \improve{+3.80} & 0.00 & \improve{+5.90} & \decline{-0.42}
& \improve{+4.44} & \improve{+0.04} & \improve{+6.14} & \improve{+0.04}
& \decline{-1.86} & \decline{-0.01} & \improve{+1.53} & \improve{+0.52} \\
\bottomrule
\end{tabular}%
}
\end{table*}
\begin{table}[t]
\centering
\footnotesize
\setlength{\tabcolsep}{2.2pt}
\renewcommand{\arraystretch}{1.05}

\caption{Average accuracy (AT, \%) and forgetting (FT, pp) of end-to-end DIL methods across six benchmarks (higher is better). Best and second-best results are \textbf{bold} and \underline{underlined}, respectively. $\Delta$ = Ours $-$ Best Baseline (\improve{positive}, \decline{negative}).
}
\label{tab:end_to_end_atft}

\resizebox{\columnwidth}{!}{%
\begin{tabular}{@{}lcc!{\vrule width 0.8pt}cc!{\vrule width 0.8pt}cc!{\vrule width 0.8pt}cc!{\vrule width 0.8pt}cc!{\vrule width 0.8pt}cc@{}}
\toprule
\multirow{2}{*}{\textbf{Method}}
& \multicolumn{2}{c!{\vrule width 0.8pt}}{\textbf{DomainNet}}
& \multicolumn{2}{c!{\vrule width 0.8pt}}{\textbf{Office-Home}}
& \multicolumn{2}{c!{\vrule width 0.8pt}}{\textbf{PACS}}
& \multicolumn{2}{c!{\vrule width 0.8pt}}{\textbf{VLCS}}
& \multicolumn{2}{c!{\vrule width 0.8pt}}{\textbf{TerraIncognita}}
& \multicolumn{2}{c}{\textbf{CDDB-Hard}} \\
\cmidrule(lr){2-3}
\cmidrule(lr){4-5}
\cmidrule(lr){6-7}
\cmidrule(lr){8-9}
\cmidrule(lr){10-11}
\cmidrule(lr){12-13}
& AT & FT & AT & FT & AT & FT & AT & FT & AT & FT & AT & FT \\
\midrule

MagMax \cite{marczak2024magmax}
& \underline{68.00} & \underline{-0.23}
& \underline{88.60} & \underline{0.26}
& \underline{98.84} & \underline{0.00}
& \underline{87.94} & \textbf{-0.07}
& 81.35 & \underline{-0.30}
& 74.83 & -0.90 \\

DUCT~\cite{zhou2025dual}
& 32.70 & -3.45
& 88.44 & \textbf{0.41}
& 95.27 & \textbf{0.08}
& 85.31 & -0.80
& 72.19 & -0.78
& 67.35 & -0.85 \\

RANPAC \cite{mcdonnell2023ranpac}
& 61.94 & \textbf{-0.15}
& 85.94 & 0.10
& 91.99 & -0.03
& 87.93 & -1.19
& \textbf{89.34} & -0.47
& \underline{77.92} & \underline{-0.47} \\

ESN \cite{wang2023isolation}
& 59.51 & -1.50
& 85.98 & -0.10
& 90.66 & -0.38
& 84.40 & \underline{-0.14}
& 69.84 & -1.19
& 68.23 & -1.87 \\

\midrule
\textbf{ScePA (Ours)}
& \textbf{74.29} & -0.28
& \textbf{91.56} & -0.30
& \textbf{99.54} & \underline{0.00}
& \textbf{89.30} & -0.42
& \underline{82.17} & \textbf{0.04}
& \textbf{83.63} & \textbf{-0.02} \\

$\Delta$ 
& \improve{+6.29} & \decline{-0.13}
& \improve{+2.96} & \decline{-0.71} & \improve{+0.70} &\decline{-0.08} &\improve{+1.36} &\decline{-0.35} &\decline{-7.17} &\improve{+0.34} &\improve{+5.71} &\improve{+0.45} \\
\bottomrule
\end{tabular}%
}
\end{table}
\noindent
\textbf{Matched-feature routing controls.}
To isolate the effects of prototype construction and top-$\kappa$ aggregation, we compare routing strategies using identical frozen DINOv3 features and domain partitions (Table~\ref{tab:router_control}). A single-domain centroid achieves $85.70/81.28\%$ acc/macro-F1 on DomainNet and $76.96/75.21\%$ on Office-Home, whereas a randomly selected prototype per domain performs substantially worse. Under the same $K=8192$ prototype budget, spherical $k$-means with top-1 scoring achieves $89.37/86.14\%$ on DomainNet, whereas Euclidean $k$-means with top-$\kappa$ scoring reaches $89.98/87.23\%$. Our spherical top-$\kappa$ approach improves these results to $91.01/88.28\%$, with corresponding Office-Home performance of $86.36/85.15\%$. On DomainNet, kNN-DSC matches the $144$\,MiB multi-prototype storage budget while reducing routing latency relative to Euclidean $k$-means ($0.044$ versus $0.075$\,ms/image). These results support the combined benefits of spherical prototype construction and multi-neighbor aggregation.

\noindent
\textbf{Domain-routing errors and downstream classification.}
Fig.~\ref{fig:routing_confusions} shows the relationship between domain routing and final-stage classification on DomainNet. Fig.~\ref{fig:routing_confusions_a} shows strong diagonal routing accuracy ($80.5$--$100\%$), with prominent confusions from painting, clipart, and infograph to real ($10.5\%$, $8.7\%$, and $8.6\%$, respectively). As in Fig.~\ref{fig:routing_confusions_b}, among $176{,}743$ test images, $160{,}860$ ($91.0\%$) are correctly routed, of which $121{,}734$ ($75.7\%$) are correctly classified. Notably, $11{,}138$ of the $15{,}883$ misrouted images ($70.1\%$) are still classified correctly, while only $4{,}745$ ($2.7\%$ of all images) exhibit both routing and classification errors. Thus, classification errors under correct routing dominate, and routing mistakes do not necessarily cause classification failures, explaining the modest oracle--routed accuracy gap. Suppl. Sec. S2 presents more routing diagnostics (ARI and NMI).

\subsection{Continual Evaluation: Oracle vs. Routed}
\label{sec:stage2_results}

\noindent
\textbf{End-to-end classification accuracy.}
Table~\ref{tab:stage2_atft_combined} compares oracle and routed classification performance against two-stage DIL baselines, and Table~\ref{tab:end_to_end_atft} compares performance against single-stream DIL baselines. ScePA achieves O-AT/R-AT of $75.45/74.29\%$ on DomainNet, $91.30/91.56\%$ on Office-Home, and $99.54/99.54\%$ on PACS. ScePA gains 1.53--11.72 pp in R-AT/AT on five benchmarks but trails on TerraIncognita by 7.77 pp. Thus, ScePA outperforms all baselines in end-to-end accuracy, except TerraIncognita, where it is second-best. In oracle evaluation, ScePA leads on DomainNet ($+6.34$), Office-Home ($+6.66$), PACS ($+5.41$), VLCS ($+3.94$), and TerraIncognita ($+4.44$), but trails the strongest baseline on CDDB-Hard ($-1.86$). These experiments were conducted under fixed domain orders, as in Table~\ref{tab:datasets}. Experiments across domain orders (Suppl. Sec.~S4) demonstrate ScePA's robustness to order variations and superiority over competing methods. 
The results remain largely consistent when comparison methods are evaluated using backbone-matched features as in Suppl. Sec. S3.

\begin{figure}[t]
\centering
\begin{subfigure}[c]{0.495\columnwidth}
\centering
\includegraphics[width=\columnwidth]{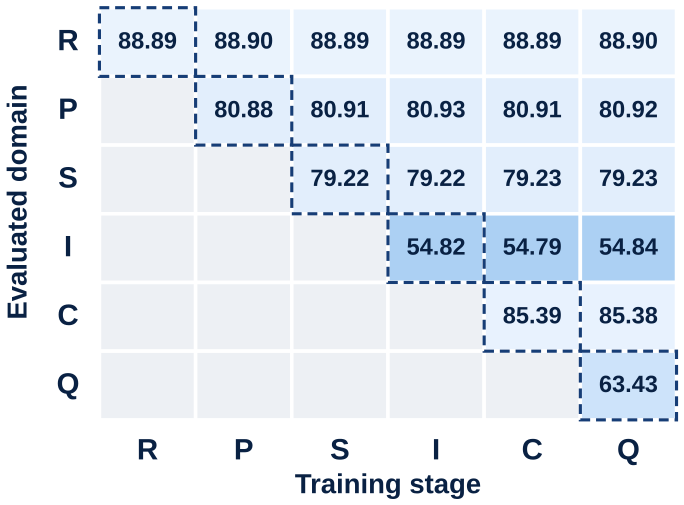}
\caption{Oracle}
\label{fig:stagewise_dil_a}
\end{subfigure}
\hfill
\begin{subfigure}[c]{0.495\columnwidth}
\centering
\includegraphics[width=\columnwidth]{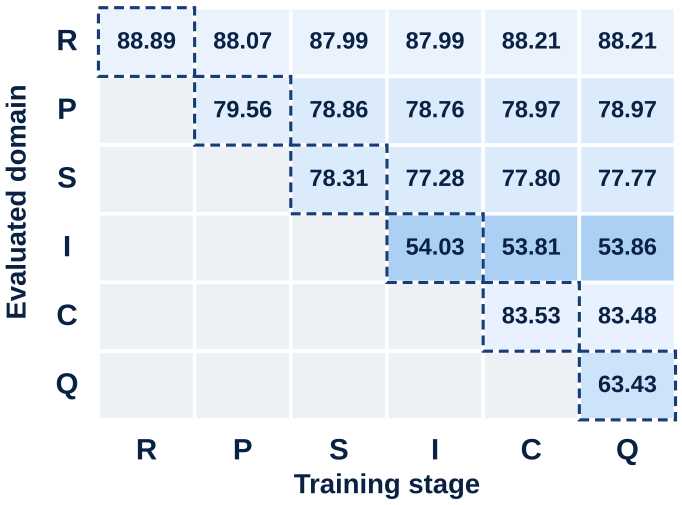}
\caption{Routed}
\label{fig:stagewise_dil_b}
\end{subfigure}
\caption{DomainNet (Table \ref{tab:datasets}) sequential classification accuracies (\%) under (a) oracle and (b) routed adapter selection. Rows denote evaluation domains, columns denote training stages, and diagonal entries indicate newly learned domains.}
\label{fig:stagewise_dil}
\end{figure}

\noindent
\textbf{Forgetting and shared-classifier drift.}
Table~\ref{tab:stage2_atft_combined} shows near-zero O-FT across all benchmarks and small R-FT ($-0.42$ to $+0.04$\,pp), indicating limited forgetting with frozen domain adapters and regularized shared-classifier updates. Fig.~\ref{fig:stagewise_dil} presents the DomainNet oracle and routed accuracy matrices $R_{d,j}^{\mathrm O}$ and $R_{d,j}^{\mathrm R}$. Oracle accuracies remain nearly unchanged across subsequent stages (O-FT $=0.0030$\,pp), while routed accuracies exhibit modest declines due to domain-selection errors (R-FT $=-0.2841$\,pp; R-AT $=74.29\%$ versus O-AT $=75.45\%$). Suppl. Sec. S3 analyzes for all benchmarks.

\noindent
\textbf{Oracle--routed discrepancy.}
Table~\ref{tab:stage2_atft_combined} shows that ScePA's routed accuracy differs modestly from oracle accuracy (R-AT$-$O-AT), ranging from $-2.35$ pp on CDDB-Hard to $+0.26$ on Office-Home, with no difference on PACS and TerraIncognita. The positive Office-Home gap indicates that non-oracle adapters can occasionally outperform the correct-domain adapter. Thus, routing errors do not necessarily translate into classification errors: Fig.~\ref{fig:routing_confusions_b} shows that $70.1\%$ of misrouted DomainNet images are still classified correctly. Consequently, routing accuracy alone does not fully determine end-to-end performance.

\subsection{Component Ablations}
\label{sec:ablation_summary}
\noindent
\textbf{Shared classifier and continual regularization.}
Table~\ref{tab:ablation_classifier} evaluates classifier sharing and regularization on DomainNet, keeping the encoder, adapters, and router fixed. Removing both regularizers reduces O-AT from $75.45\%$ to $68.32\%$ and worsens O-FT from $0.0030$ to $-1.1057$\,pp. Anchoring alone nearly matches the proposed combination ($75.40/74.23\%$ vs.\ $75.45/74.29\%$ O/R-AT), whereas cosine regularization alone performs worse ($71.51/70.92\%$). Independent classifiers achieve slightly higher O/R-AT ($75.60/74.30\%$) but require $6\times$ classifier-head parameters. Suppl. Sec. S4 provides complete results.

\begin{table}[t]
\centering
\footnotesize
\setlength{\tabcolsep}{3pt}
\renewcommand{\arraystretch}{1.05}
\caption{Shared-classifier and regularization ablations on DomainNet. AT: acc. (\%); FT: forgetting (pp; higher is better); regularization: $(\lambda_{\mathrm{anchor}},\lambda_{\mathrm{cos}})$. Parameter counts cover classifier heads only.
}
\label{tab:ablation_classifier}
\resizebox{0.85\columnwidth}{!}{%
\begin{tabular}{@{}lccccc@{}}
\toprule
\textbf{Classifier / Reg.} & \textbf{O-AT} & \textbf{R-AT} & \textbf{O-FT} & \textbf{R-FT} & \textbf{Params.} \\
\midrule
Shared, none $(0,0)$
& 68.32 & 67.91 & -1.1057 & -1.3079 & \textbf{353,625} \\
Shared, anchor $(1,0)$
& 75.40 & 74.23 & 0.0001 & \textbf{-0.2773} & \textbf{353,625} \\
Shared, cosine $(0,1)$
& 71.51 & 70.92 & -0.8609 & -1.0932 & \textbf{353,625} \\
\textbf{Shared, both $(1,1)$}
& 75.45 & 74.29 & \textbf{0.0030} & -0.2841 & \textbf{353,625} \\
\midrule
Independent heads
& \textbf{75.60} & \textbf{74.30} & 0.0000 & -0.3241 & 2,121,750 \\
\bottomrule
\end{tabular}%
}
\end{table}

\begin{table}[t]
\centering
\footnotesize
\setlength{\tabcolsep}{3pt}
\renewcommand{\arraystretch}{1.12}
\caption{Coefficient-space LoRA and GPM initialization ablations. DN/OH: DomainNet/Office-Home; O/R: oracle/routed; AT/FT: avg. acc. (\%)/forgetting (pp). Trainable parameters per DN stage include the classifier. Without domain adapters, oracle and routed results coincide. See Suppl. Sec. S4 for additional controls.
}
\label{tab:ablation_adapter}
\resizebox{\columnwidth}{!}{%
\begin{tabular}{@{}lccccc@{}}
\toprule
\textbf{Adaptation}
& \textbf{DN AT}
& \textbf{DN FT}
& \textbf{OH AT}
& \textbf{OH FT}
& \textbf{Trainable} \\
& \textbf{(O/R)}
& \textbf{(O/R)}
& \textbf{(O/R)}
& \textbf{(O/R)}
& \textbf{(DN)} \\
\midrule
ChebyKAN FT (no adapter)
& 53.10
& -4.1348
& 89.67
& -0.7267
& 8,613,227 \\
Coeff-LoRA (random $A$)
& 74.28/73.09
& -0.0019/-0.2944
& 90.74/89.79
& -0.0172/-0.3077
& 877,915 \\
\textbf{Coeff-LoRA (GPM)}
& \textbf{75.45/74.29}
& \textbf{0.0030/-0.2841}
& \textbf{91.30/91.56}
& \textbf{0.0000/-0.2966}
& \textbf{877,915} \\
\bottomrule
\end{tabular}%
}
\end{table}

\noindent
\textbf{Coefficient-space adaptation and GPM initialization.}
Table~\ref{tab:ablation_adapter} evaluates coefficient-space LoRA and GPM initialization with a frozen DINOv3 backbone. Sequential ChebyKAN fine-tuning without domain adapters achieves only $53.10\%$ acc on DomainNet and $89.67\%$ on Office-Home. Coefficient LoRA with randomly initialized, frozen $A$ improves O/R-AT to $74.28/73.09\%$ and $90.74/89.79\%$, respectively. Replacing random initialization with GPM-based null-space, while keeping $A$ frozen, further improves performance to $75.45/74.29\%$ and $91.30/91.56\%$. Additional comparisons are provided in Suppl. Sec. S4. On DomainNet, making GPM-initialized $A$ trainable reduces O/R-AT to $74.53/73.51\%$, while O-LoRA~\cite{wang2023orthogonal} with soft orthogonality regularization achieves $74.33/73.21\%$.

\noindent
\textbf{Phase-II feature readout.}
ScePA uses the last-four-block CLS average for routing and the final-block CLS feature for adaptation, consistent with ChebyKAN's ImageNet pretraining. Replacing the final CLS feature with the last-four average reduces O/R-AT across all six benchmarks, including DomainNet ($74.61/73.26\%$ vs \ $75.45/74.29\%$) and PACS ($98.37/98.16\%$ vs \ $99.54/99.54\%$). Complete results are provided in Suppl. Sec. S4.

\subsection{Parameter and Memory Efficiency}
\label{sec:efficiency}

Each domain stores $\Dmax[r(h_{\mathrm{in}}+h_{\mathrm{out}})+1]$ adapter parameters, including frozen $A_m^{(t)}$, trainable $B_m^{(t)}$, and multipliers $\alpha_m^{(t)}$ for $m=1,\ldots,\Dmax$. With $\Dmax=2$ and $r=256$, this amounts to $917{,}506$ stored and $524{,}290$ optimized parameters per domain. Codebooks additionally store $\sum_{d=0}^{T-1}K_dh_{\mathrm{in}}$ scalars; at $K_d=8192$, they require $24$\,MiB per domain ($144$\,MiB on DomainNet). Table~\ref{tab:efficiency_memory} reports cumulative parameters, GPM storage, and inference latency. The shared configuration optimizes $3.50$\,M parameters across six domains, with only $0.69$\,MiB of GPM storage and $10.29$\,ms/image latency. Independent classifiers require $6\times$ classifier-head storage with comparable latency. Sharing the classifier saves $(T-1)\ncls(h_{\mathrm{out}}+1)$ parameters \eqref{eq:classifier-params}, corresponding to $1{,}768{,}125$ only classifier-head parameters on DomainNet.
A single-prototype router reduces codebook storage to $0.02$\,MiB but lowers R-AT from $74.29\%$ to $72.13\%$. Extended resource comparisons with native DIL baselines are reported in Suppl. Sec. S5.

\begin{table}[t]
\centering
\footnotesize
\setlength{\tabcolsep}{3pt}
\renewcommand{\arraystretch}{1.05}
\caption{Parameter and memory efficiency on DomainNet. Stored/optimized parameters are in millions (M), with optimized counts accumulated across domains; codebook/GPM storage in MiB; latency in ms/image; R-AT in \%; and R-FT in pp.
}
\label{tab:efficiency_memory}
\resizebox{\columnwidth}{!}{%
\begin{tabular}{@{}lccccccc@{}}
\toprule
\textbf{Variant}
& \textbf{Stored}
& \textbf{Optim.}
& \textbf{Codebook}
& \textbf{GPM}
& \textbf{Latency}
& \textbf{R-AT}
& \textbf{R-FT} \\
& \textbf{(M)}
& \textbf{(M)}
& \textbf{(MiB)}
& \textbf{(MiB)}
& \textbf{(ms/img)}
& \textbf{(\%)}
& \textbf{(pp)} \\
\midrule
\textbf{Shared classifier (ours)}
& \textbf{94.67} & \textbf{3.50} & 144 & 0.69
& \textbf{10.29} & 74.29 & \textbf{-0.2841} \\
Independent domain heads
& 96.44 & 5.27 & 144 & 0.69
& 10.35 & \textbf{74.30} & -0.3241 \\
Without GPM projection
& \textbf{94.67} &\textbf{3.50} & 144 & \textbf{0}
& \textbf{10.29} & 73.09 & -0.2944 \\
Single-prototype router
& \textbf{94.67} & \textbf{3.50} & \textbf{0.02} & 0.69
& 12.14 & 72.13 & -0.6966 \\
\bottomrule
\end{tabular}%
}
\end{table}

\section{Conclusion}
\label{sec:conclusion}
We presented \textbf{ScePA}, a rehearsal-free DIL framework combining spherical prototype routing with domain-specific ChebyKAN coefficient adaptation. GPM-inspired initialization mitigates interference, while a regularized shared classifier reduces forgetting and parameter overhead. Experiments on six benchmarks demonstrate effective routing, competitive accuracy, and limited forgetting, supported by extensive ablations. Source code will be released.

\noindent\textbf{Limitations and Future Work.} ScePA requires known training-domain identities and supports only previously observed domains at inference. Codebook, adapter, and subspace storage grows with the number of domains, while routing errors and imperfect subspace protection may cause forgetting. Future work will explore memory-efficient routing and adaptation to unseen domains.


\justify
\textbf{LLM Usage Statement.}
We used large language models to assist with manuscript editing and initial figure layouts. The authors reviewed all outputs and take full responsibility for the paper's content and correctness.

{\small
\bibliographystyle{ieeenat_nonumber}
\bibliography{main}
}

\clearpage
\makeatletter
\newif\ifScePAsuppressBibTeXCites
\ScePAsuppressBibTeXCitestrue
\@ifundefined{NAT@sort@cites}{}{%
  \let\ScePA@NAT@sort@cites@orig\NAT@sort@cites
  \renewcommand{\NAT@sort@cites}[1]{%
    \ifScePAsuppressBibTeXCites
      \if@filesw
        \@fileswfalse
        \ScePA@NAT@sort@cites@orig{#1}%
        \@fileswtrue
      \else
        \ScePA@NAT@sort@cites@orig{#1}%
      \fi
    \else
      \ScePA@NAT@sort@cites@orig{#1}%
    \fi
  }%
}
\makeatother
\providecommand{\Dmax}{M}
\providecommand{\ncls}{C}
\providecommand{\zr}{z_{\mathrm{r}}}
\providecommand{\dhat}{\hat{d}}
\providecommand{\todocell}{\textcolor{red}{\textbf{[TBD]}}}
\providecommand{\incomplete}[1]{\textcolor{red}{\textbf{[TBD]}}}
\renewcommand{\todocell}{\textcolor{red}{\textbf{[TBD]}}}
\renewcommand{\incomplete}[1]{\textcolor{red}{\textbf{[TBD]}}}
\providecommand{\mainmat}{the main paper}
\providecommand{\mainS}[1]{Sec.~#1 of \mainmat}
\providecommand{\mainEq}[1]{Eq.~(#1) of \mainmat}
\providecommand{\mainEqs}[2]{Eqs.~(#1)--(#2) of \mainmat}
\providecommand{\mainTab}[1]{Table~#1 of \mainmat}

\clearpage
\appendix
\setcounter{table}{0}
\setcounter{figure}{0}
\setcounter{equation}{0}
\setcounter{algorithm}{0}
\renewcommand{\thetable}{S\arabic{table}}
\renewcommand{\thefigure}{S\arabic{figure}}
\renewcommand{\theequation}{S\arabic{equation}}
\renewcommand{\thealgorithm}{\arabic{algorithm}}
\renewcommand{\thesection}{S\arabic{section}}
\renewcommand{\thesubsection}{S\arabic{section}.\arabic{subsection}}
\renewcommand{\thesubsubsection}{S\arabic{section}.\arabic{subsection}.\arabic{subsubsection}}
\maketitlesupplementary

\section{Evaluation Protocol and Implementation Details}
\label{sec:supp_protocol}

This supplement accompanies \mainmat{}.
Core routing and oracle/routed accuracy and forgetting appear in the Experiments section of \mainmat{} (Tables~\ref{tab:router_comparison_compact}, \ref{tab:stage2_atft_combined}, and~\ref{tab:end_to_end_atft}).
Training and inference are defined in the Method section of \mainmat{} and outlined in Algorithm \ref{alg:e2e_detailed}.
The remaining sections are organized to match the citations in \mainmat{}:
Sec.~\ref{sec:supp_protocol} (Suppl.\ Sec.~S1) gives protocol metrics and hyperparameters;
Sec.~\ref{sec:supp_stage1} (Suppl.\ Sec.~S2) gives routing diagnostics;
Sec.~\ref{sec:supp_stage2} (Suppl.\ Sec.~S3) gives continual evaluation extras;
Sec.~\ref{sec:supp_ablation} (Suppl.\ Sec.~S4) gives ablations and sensitivity;
Sec.~\ref{sec:supp_resources} (Suppl.\ Sec.~S5) gives resource analysis.

\paragraph{Evaluation and stability metrics.} Following the continual-learning accuracy-matrix protocol~\cite{lopez2017gradient,li2023continual}, let $R^{\star}_{d,j}$ denote test accuracy (\%) on domain $d$ after training stage $j$, where $0\le d\le j\le T-1$ and $\star\in\{\mathrm O,\mathrm R\}$ indicates oracle or routed adapter selection. Both settings use the stage-$j$ shared classifier $(W^{[j]},b^{[j]})$, while routed selection considers only domains $0,\ldots,j$. Final average accuracy (AT) and signed backward transfer (FT) are defined as
\begin{equation}
\begin{aligned}
\mathrm{AT}^{\star}&=\frac{1}{T}\sum_{d=0}^{T-1}R^{\star}_{d,T-1},\\
\mathrm{FT}^{\star}&=\frac{1}{T-1}\sum_{d=0}^{T-2}\left(R^{\star}_{d,T-1}-R^{\star}_{d,d}\right).
\end{aligned}
\label{eq:at-ft}
\end{equation}
Here, FT equals backward transfer (BWT)~\cite{lopez2017gradient}, not its negation. Higher AT and FT are better; negative FT indicates forgetting, whereas positive FT indicates positive backward transfer. We report O-AT/O-FT and R-AT/R-FT for oracle and routed selection, respectively. FT is measured in percentage points (pp), and its definition assumes $T>1$.

Additional stability metrics are computed from the corresponding accuracy matrix:
\begin{align}
\mathrm{LastDom}^{\star}&=R^{\star}_{T-1,T-1},\label{eq:supp_lastdom}\\
\mathrm{WorstDom}^{\star}&=\min_{d=0,\ldots,T-1}R^{\star}_{d,T-1},\label{eq:supp_worstdom}\\
\mathrm{AIA}^{\star}&=\frac{1}{T}\sum_{j=0}^{T-1}\mathrm{AT}^{\star}_j,\qquad \mathrm{AT}^{\star}_j=\frac{1}{j+1}\sum_{d=0}^{j}R^{\star}_{d,j}.\label{eq:supp_aia}
\end{align}
LastDom corresponds to the final domain's accuracy~\cite{yu2024boosting}, while AIA averages accuracy across training stages~\cite{rebuffi2017icarl}. DomSel measures domain-selection accuracy across stage-wise routed evaluations and differs from Phase-I Acc/F1, which evaluates all $T$ domains jointly. Earlier domains contribute to multiple stage-wise evaluations as the candidate set expands. All experiments are rehearsal-free: no past images are stored, although domain codebooks and adapters are retained. Domain identities are known during training but inferred from frozen DINOv3 features at test time.

\begin{algorithm}[htbp]
\caption{Sequential training and inference of ScePA.}
\label{alg:e2e_detailed}
\footnotesize
\setlength{\algorithmicindent}{0.8em}
\begin{algorithmic}[1]
\REQUIRE Domains $\{\mathcal D_t\}_{t=0}^{T-1}$; frozen DINOv3 and ChebyKAN base; $K,\kappa,r,\Dmax$; energy thresholds $(\epsilon_{\mathrm{lo}},\epsilon_{\mathrm{hi}})$.
\ENSURE Domain codebooks, frozen adapters, shared classifier.
\STATE Initialize $(W,b)$; set $U_{m,-1}\leftarrow\emptyset$ for $m=1,\ldots,\Dmax$.
\FOR{$t=0$ \TO $T-1$}
    \STATE Build and freeze spherical codebook $\mathbf P^{(t)}$ from normalized DINOv3 features.

\FOR{$m=1$ \TO $\Dmax$}
    \STATE Construct $H_{m,t}$ and $M_{m,t}=H_{m,t}^{\top}H_{m,t}$.
    \STATE $P_{m,t-1}\leftarrow U_{m,t-1}U_{m,t-1}^{\top}$.
    \STATE $\widetilde M_{m,t}\leftarrow(I-P_{m,t-1})M_{m,t}(I-P_{m,t-1})$.
    \STATE Initialize $A_m^{(t)}$ using the top-$r$ positive-eigenvalue eigenvectors of $\widetilde M_{m,t}$ (zero-pad if needed); freeze $A_m^{(t)}$.
    \STATE Initialize $B_m^{(t)}\leftarrow0$ and $\alpha_m^{(t)}\leftarrow1$.
\ENDFOR
\STATE Optimize $\{B_m^{(t)},\alpha_m^{(t)}\}_{m=1}^{\Dmax}$ and $(W,b)$ using cross-entropy and, for $t>0$, classifier regularization.
\STATE Freeze adapter $t$ and save $(W^{[t]},b^{[t]})$.
\IF{$t<T-1$}
    \FOR{$m=1$ \TO $\Dmax$}
        \STATE $U_{m,t}\leftarrow U_{m,t-1}$.
        \IF{$\operatorname{tr}(M_{m,t})>0$}
            \STATE Set $\tau_t=\epsilon_{\mathrm{lo}}+(\epsilon_{\mathrm{hi}}-\epsilon_{\mathrm{lo}})t/(T-1)$.
            \STATE Let $\lambda_1\ge\lambda_2\ge\cdots>0$ be the positive eigenvalues of $\widetilde M_{m,t}$.
            \STATE Choose the smallest admissible $q$ satisfying
            \STATE $\displaystyle\quad\frac{\operatorname{tr}(P_{m,t-1}M_{m,t})+\sum_{k=1}^{q}\lambda_k}{\operatorname{tr}(M_{m,t})}\ge\tau_t$.
            \STATE Restrict $q$ to available positive eigenvectors and $q\le h_{\mathrm{in}}-r-\dim(U_{m,t-1})$; if infeasible, use the largest admissible $q$.
            \STATE Append the corresponding top-$q$ eigenvectors to $U_{m,t}$.
        \ENDIF
    \ENDFOR
\ENDIF

\ENDFOR
\STATE \textbf{Inference:} Route $x$ using top-$\kappa$ prototype similarities; classify using the selected adapter and latest shared classifier.
\end{algorithmic}
\end{algorithm}

\subsection{Hyperparameters and Training Details}
\label{sec:impl}

\paragraph{Backbone and features.} Unless the feature backbone is being ablated, experiments use a frozen DINOv3 ViT-B/16 encoder~\cite{simeoni2025dinov3}. Routing reads the CLS token averaged over the last four transformer blocks and L2-normalizes the result (Spherical Prototype-Based Domain Routing of \mainmat{}). Adaptation reads only the final-layer CLS token. The two readouts are intentional: routing favors a slightly deeper multi-block summary, while the KAN head was pretrained on final CLS features. Sec.~\ref{sec:ablation_stage2_cls_readout} ablates replacing the Phase II final-CLS readout with the same last-four CLS average used for routing.

\paragraph{Router configuration.} Per-domain codebooks are fit with spherical $k$-means under $k$-means++ initialization, cosine assignment, and L2-normalized mean updates. Selected codebook size $K$ and aggregation width top-$k$ are listed in Table~\ref{tab:stage1_hparams} (selection justified in Sec.~\ref{sec:ablation_stage1}).

\begin{table}[t]
\centering
\footnotesize
\caption{Selected routing hyperparameters per dataset. All datasets use DINOv3-B with CLS+avg-last-4 features. $K$ is the nominal spherical $k$-means target per domain ($K_d{=}\min(K,N_d)$) and top-$k$ ($\kappa$) is the inference aggregation width in the routing-score equation of \mainmat{}.}
\label{tab:stage1_hparams}
\setlength{\tabcolsep}{4pt}
\begin{tabular}{@{}lcccccc@{}}
\toprule
 & DomainNet & \shortstack{Office-\\Home} & PACS & VLCS & \shortstack{Terra-\\Incognita} & \shortstack{CDDB-\\Hard} \\
\midrule
$K$ & 8192 & 8192 & 8192 & 256 & 8192 & 8192 \\
top-$k$ ($\kappa$) & 4 & 4 & 2 & 2 & 4 & 2 \\
\bottomrule
\end{tabular}
\end{table}

\paragraph{KAN head and adapters.} A degree-$\Dmax{=}2$ ChebyKAN layer maps $768{\to}1024$, with base coefficients pretrained on ImageNet-1K using frozen DINOv3 CLS features. The base coefficients, residual projection, and normalization layers remain frozen. Domain-specific coefficient-space LoRA applies only to orders $m=1,\ldots,\Dmax$; the zeroth-order coefficients remain unchanged. Each adapter uses rank $r$, scaling $\alpha/r$, and dropout (Table~\ref{tab:stage2_hparams}). GPM-initialized $A_m^{(t)}$ is frozen, while $B_m^{(t)}$ and $\alpha_m^{(t)}$ are optimized. A shared linear classifier maps the stabilized $1024$-dimensional features to $\ncls$ classes. Training $A_m^{(t)}$ is evaluated separately in the ablations.

\paragraph{Optimization.} We optimize with AdamW ($\beta{=}(0.9, 0.999)$) and cosine annealing ($\eta_{\min}{=}10^{-6}$) for at most 100 epochs per domain, batch size 128, gradient-norm clipping at 1.0, mixed precision, and seed 42. Early stopping with patience 20 retains the best validation checkpoint. All reported runs use $\lambda_{\mathrm{anchor}}{=}\lambda_{\mathrm{cos}}{=}1$. Learning rates, weight decay, and GPM energy endpoints $(\epsilon_{\mathrm{lo}},\epsilon_{\mathrm{hi}})$ appear in Table~\ref{tab:stage2_hparams}.

\begin{table}[t]
\centering
\footnotesize
\caption{Adaptation hyperparameters used in the main experiments
($\lambda_{\mathrm{anchor}}{=}\lambda_{\mathrm{cos}}{=}1$).
$r$: LoRA rank; $\alpha/r$: LoRA scaling;
$\mathrm{fc\_lr}$: classifier learning rate; wd: weight decay;
$\epsilon_{\mathrm{lo}},\epsilon_{\mathrm{hi}}$: energy-threshold
endpoints as defined in Coefficient-Space ChebyKAN Adaptation of \mainmat{}.}
\label{tab:stage2_hparams}
\setlength{\tabcolsep}{3pt}
\resizebox{\columnwidth}{!}{%
\begin{tabular}{@{}lcccccccc@{}}
\toprule
Dataset & $r$ & $\alpha/r$ & dropout & lr & $\mathrm{fc\_lr}$ & wd & $\epsilon_{\mathrm{lo}}$ & $\epsilon_{\mathrm{hi}}$ \\
\midrule
DomainNet      & 256 & 4 & 0.5 & $10^{-4}$ & $3{\times}10^{-4}$ & 0     & 0.90 & 0.99  \\
Office-Home    & 256 & 8 & 0.5 & $10^{-4}$ & $10^{-3}$          & $10^{-4}$ & 0.90 & 0.999 \\
PACS           & 256 & 2 & 0.7 & $10^{-4}$ & $3{\times}10^{-4}$ & 0     & 0.90 & 0.99  \\
VLCS           & 256 & 4 & 0.5 & $3{\times}10^{-4}$ & $10^{-3}$ & 0     & 0.90 & 0.99  \\
TerraIncognita & 256 & 2 & 0.3 & $10^{-4}$ & $3{\times}10^{-4}$ & 0     & 0.90 & 0.99  \\
CDDB-Hard      & 256 & 8 & 0.5 & $10^{-4}$ & $3{\times}10^{-4}$ & 0     & 0.90 & 0.99  \\
\bottomrule
\end{tabular}%
}
\end{table}

\paragraph{Oracle vs.\ routed operating points.} Sweep tables in Sec.~\ref{sec:ablation_stage2} show that the setting with the highest O-AT need not maximize R-AT. On DomainNet, $\alpha/r{=}4$ yields R-AT $74.29$ while $\alpha/r{=}8$ yields a marginally higher O-AT ($75.48$ vs.\ $75.45$) but lower R-AT ($74.28$). On Office-Home, $\alpha/r{=}8$ yields R-AT $91.56$ while $\alpha/r{=}2$ has higher O-AT ($91.42$ vs.\ $91.30$). Main tables report the Table~\ref{tab:stage2_hparams} configurations.

\section{Extended Domain Identification Results}
\label{sec:supp_stage1}

This section expands Domain Identification of \mainmat{} with metric definitions, ARI/NMI/purity, and routing visualizations.
\begin{figure*}[t]
\centering
\begin{minipage}{0.32\textwidth}
\centering
\includegraphics[width=\linewidth]{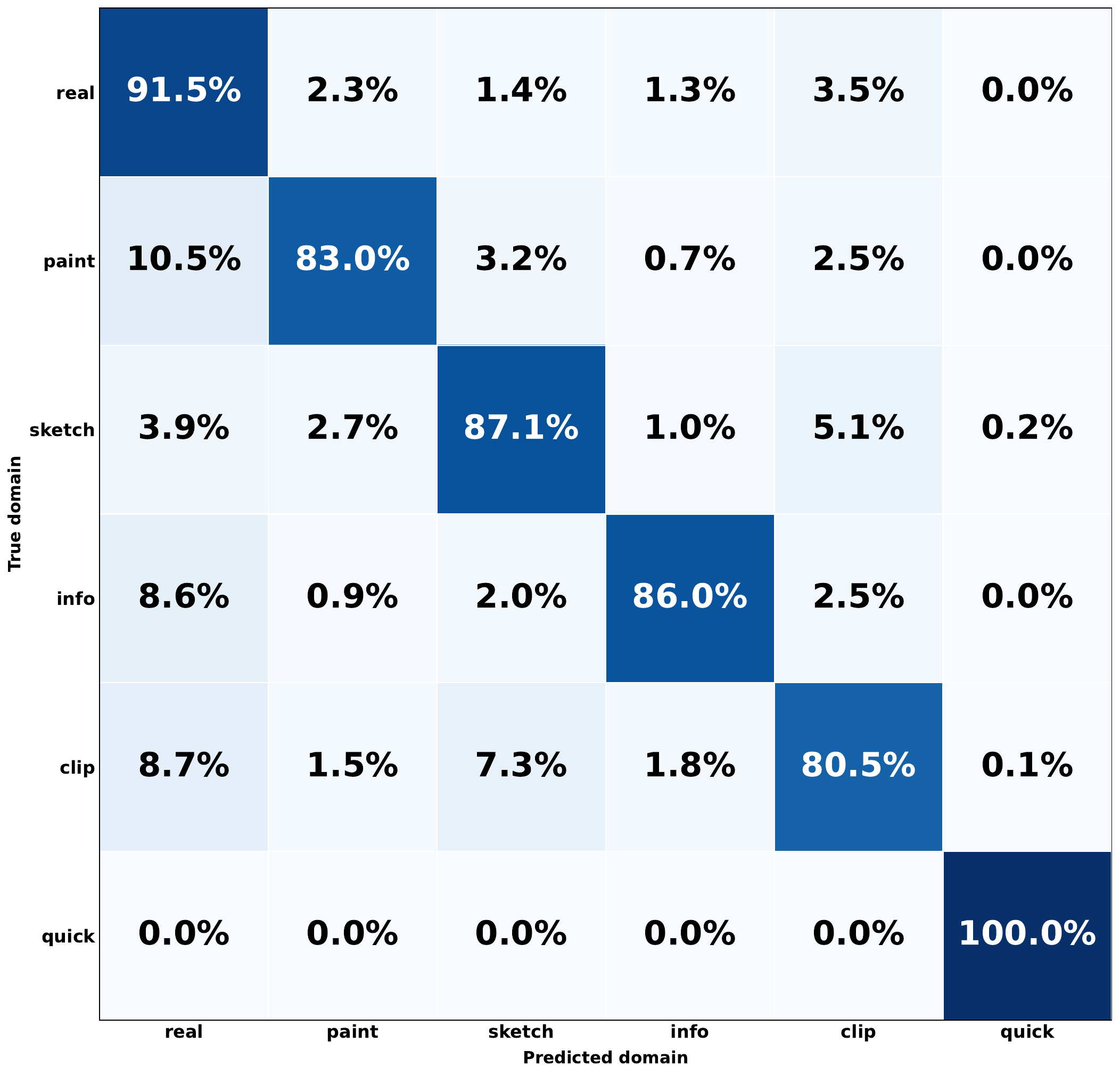}\\
{\footnotesize (a) DomainNet}
\end{minipage}\hfill
\begin{minipage}{0.32\textwidth}
\centering
\includegraphics[width=\linewidth]{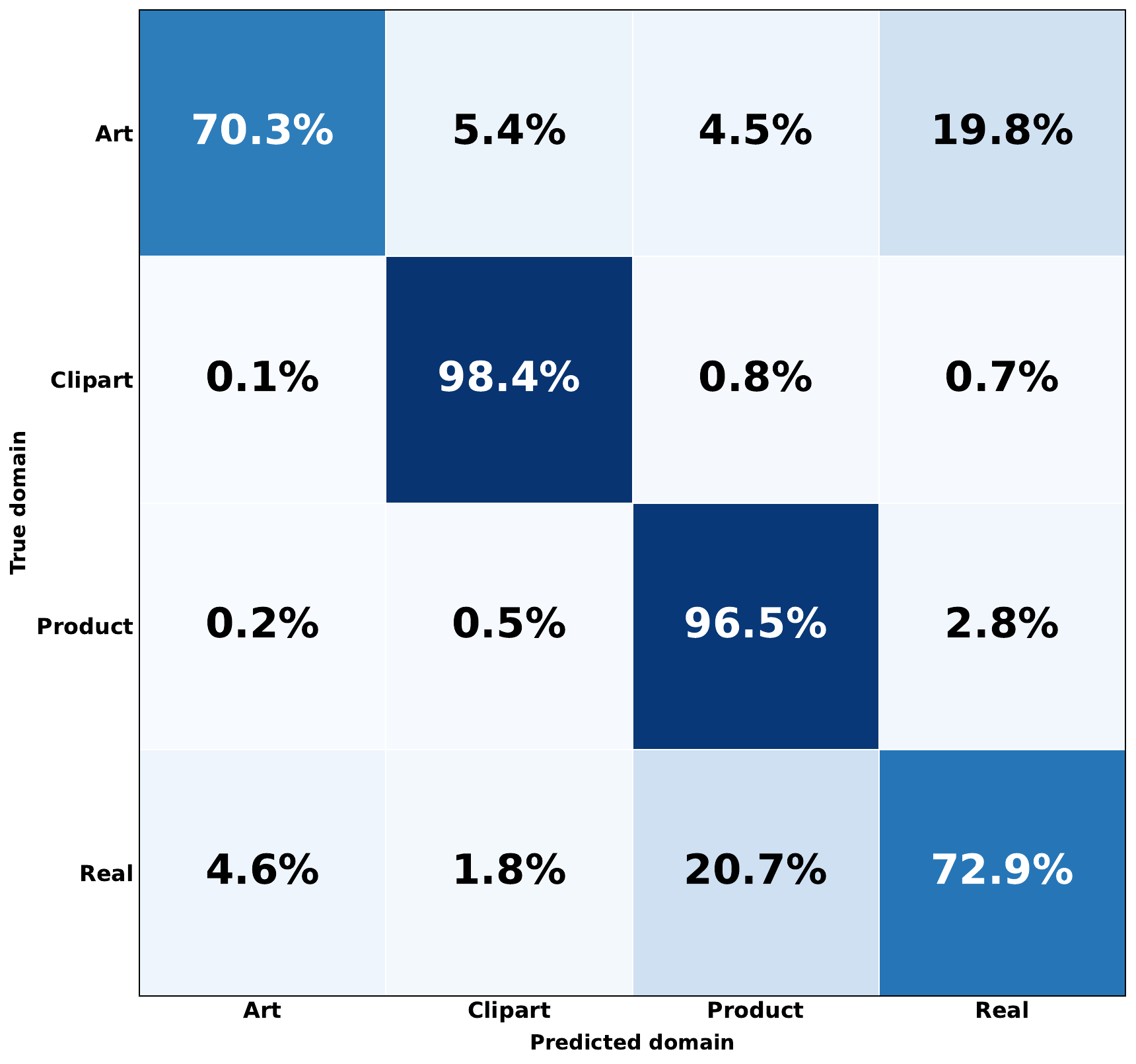}\\
{\footnotesize (b) Office-Home}
\end{minipage}\hfill
\begin{minipage}{0.32\textwidth}
\centering
\includegraphics[width=\linewidth]{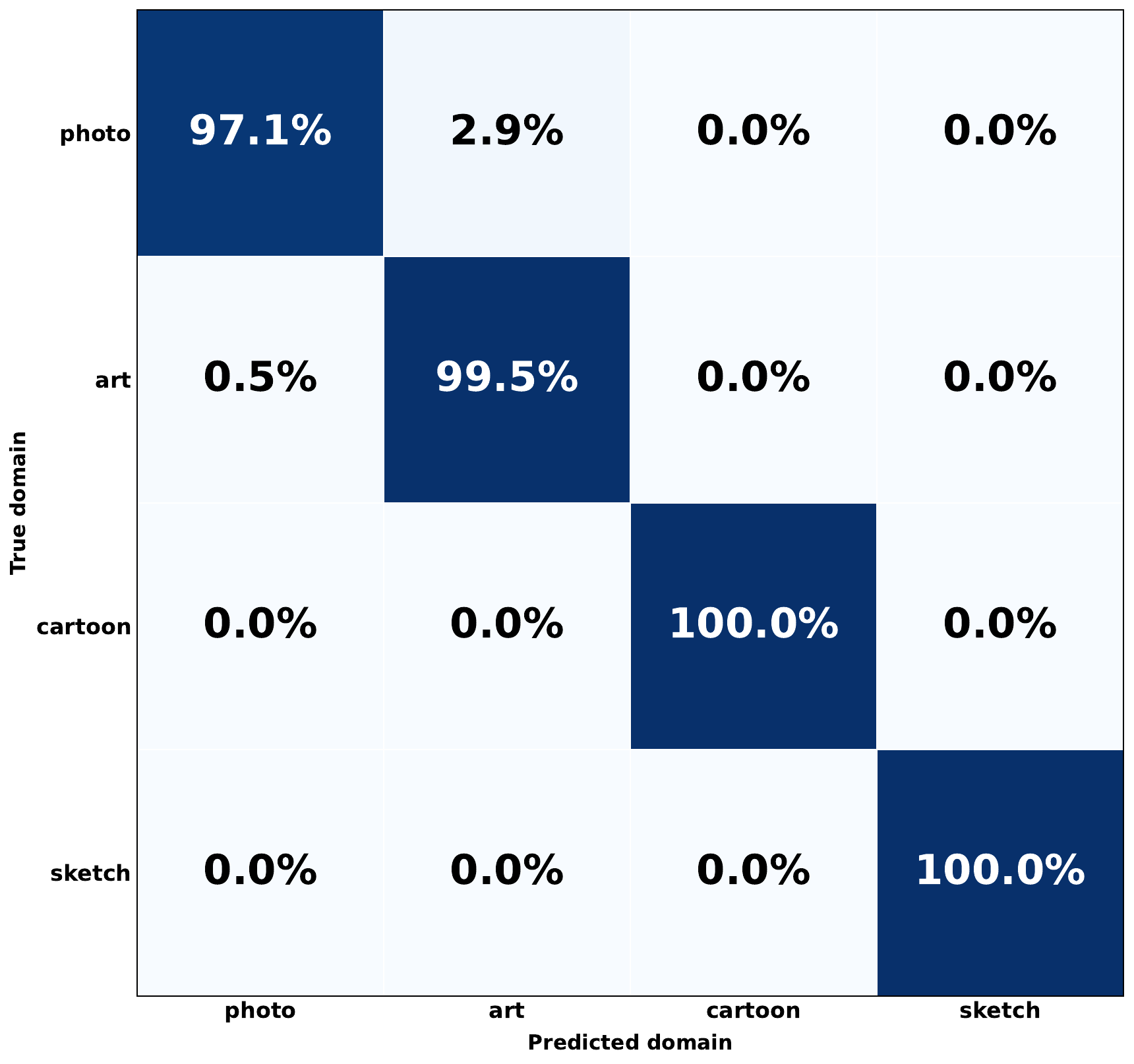}\\
{\footnotesize (c) PACS}
\end{minipage}

\vspace{4pt}
\begin{minipage}{0.32\textwidth}
\centering
\includegraphics[width=\linewidth]{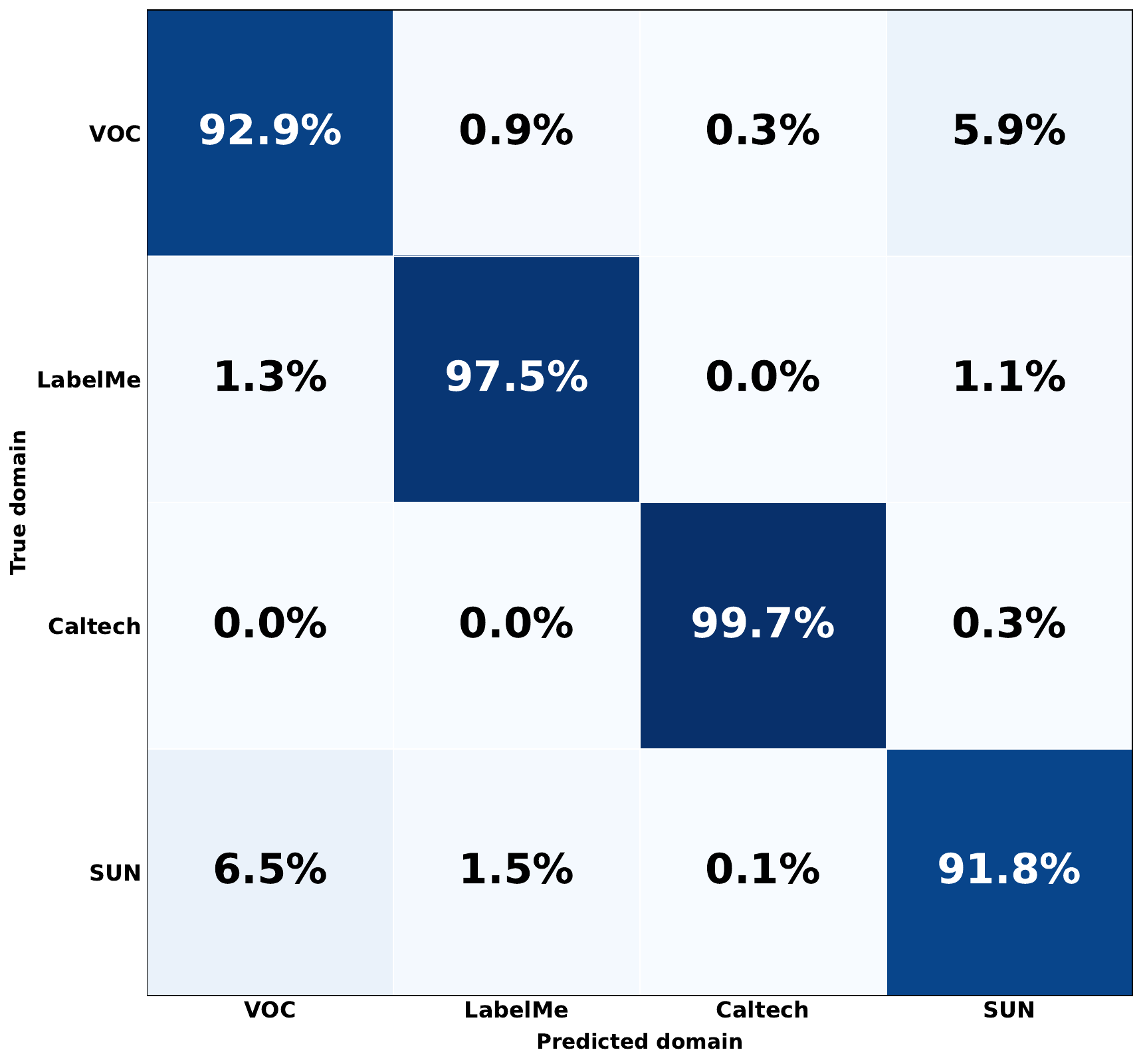}\\
{\footnotesize (d) VLCS}
\end{minipage}\hfill
\begin{minipage}{0.32\textwidth}
\centering
\includegraphics[width=\linewidth]{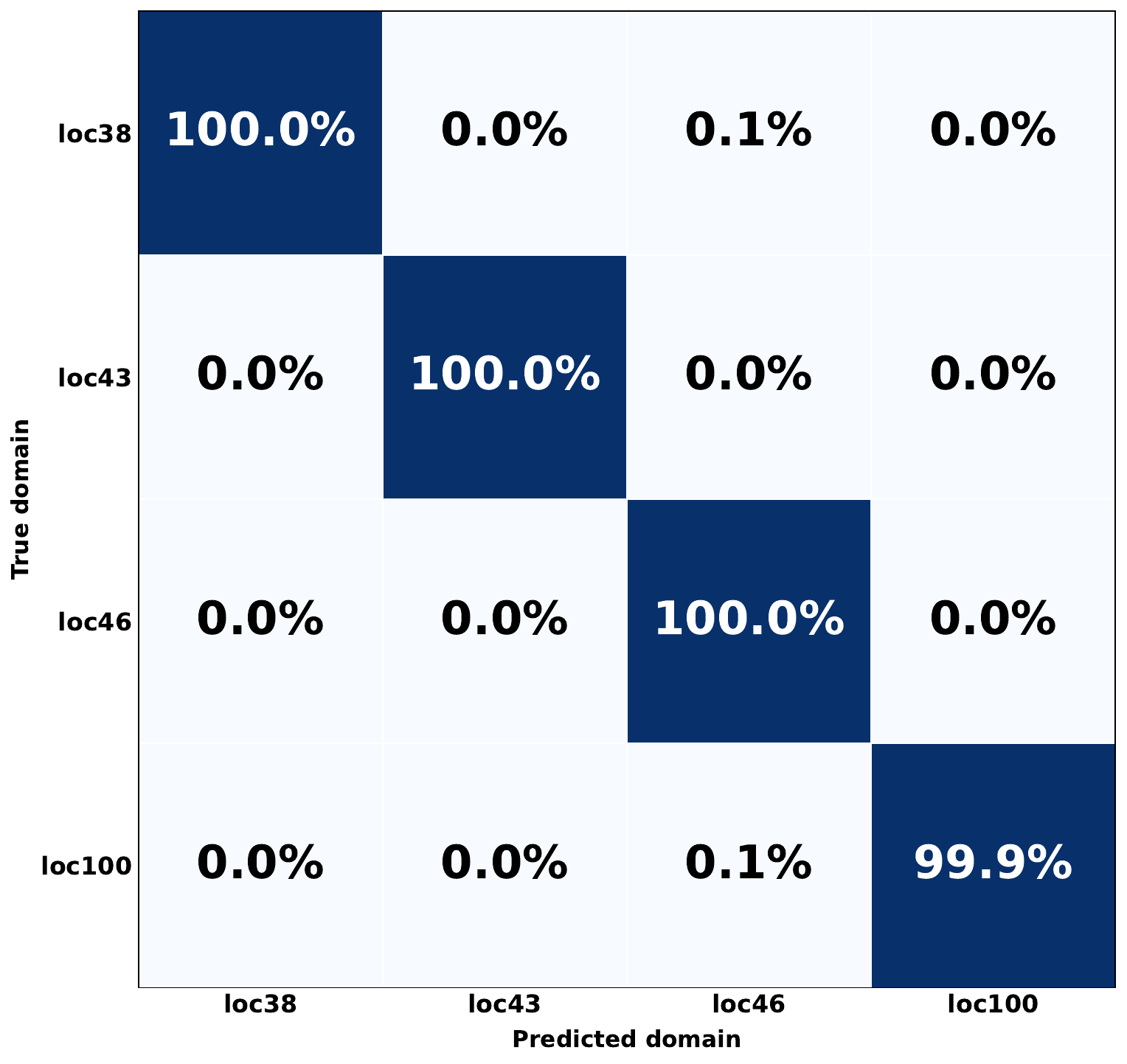}\\
{\footnotesize (e) TerraIncognita}
\end{minipage}\hfill
\begin{minipage}{0.32\textwidth}
\centering
\includegraphics[width=\linewidth]{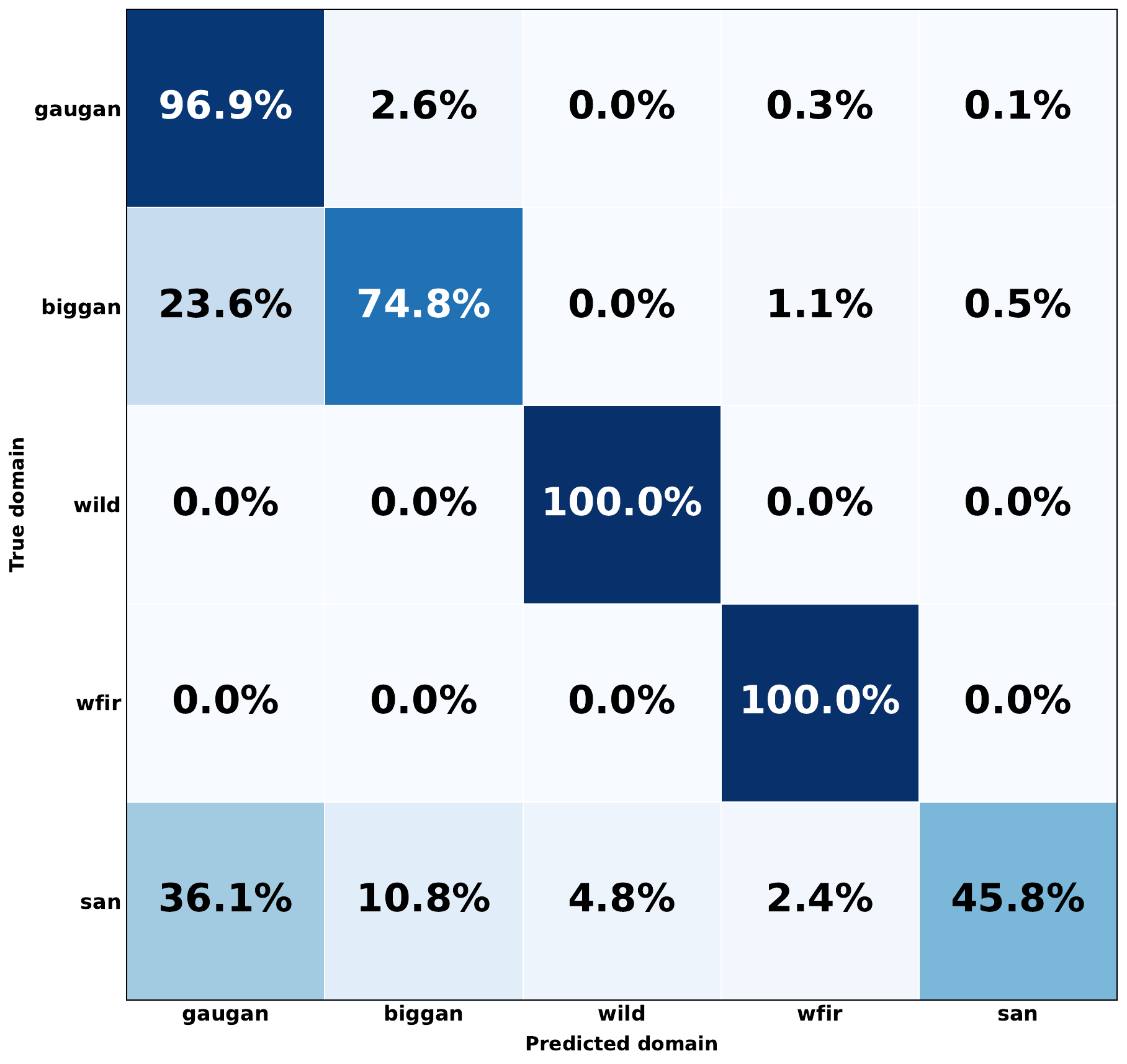}\\
{\footnotesize (f) CDDB-Hard}
\end{minipage}
\caption{Phase-I kNN-DSC routing confusion on each dataset.
Rows are ground-truth domains and columns are predicted domains;
entries are row-normalized percentages (each row sums to $100\%$).
The diagonal is the per-domain routing accuracy under the selected
configuration of Table~\ref{tab:stage1_hparams}; off-diagonal entries
show the share of a true domain's images routed to each predicted
domain (Sec.~\ref{sec:supp_stage1_metrics}).}
\label{fig:stage1_confusion}
\end{figure*}
\begin{figure*}[t]
\centering
\begin{minipage}{0.31\textwidth}
\centering
\includegraphics[width=\linewidth]{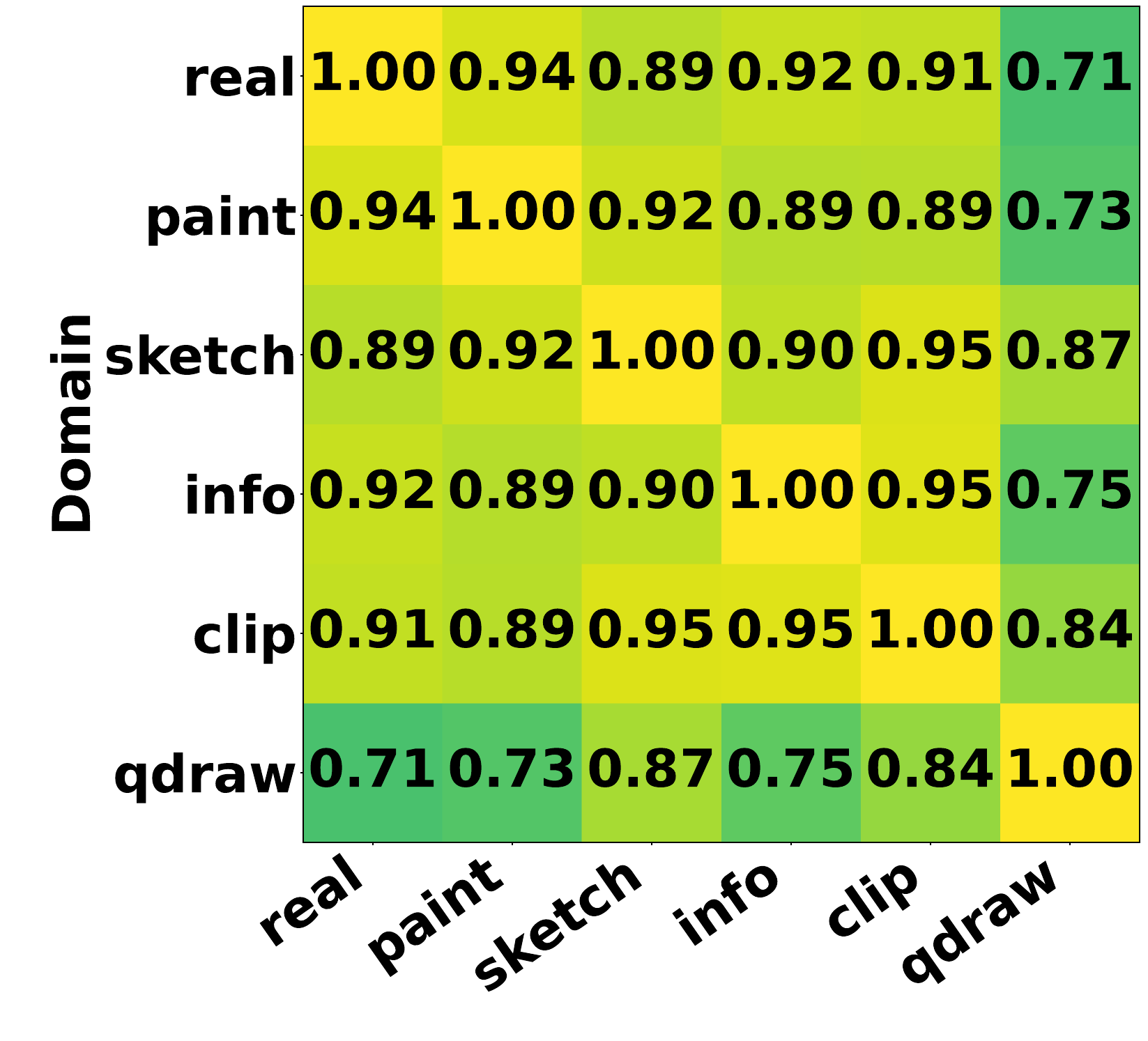}\\
{\footnotesize (a) DomainNet}
\end{minipage}\hfill
\begin{minipage}{0.31\textwidth}
\centering
\includegraphics[width=\linewidth]{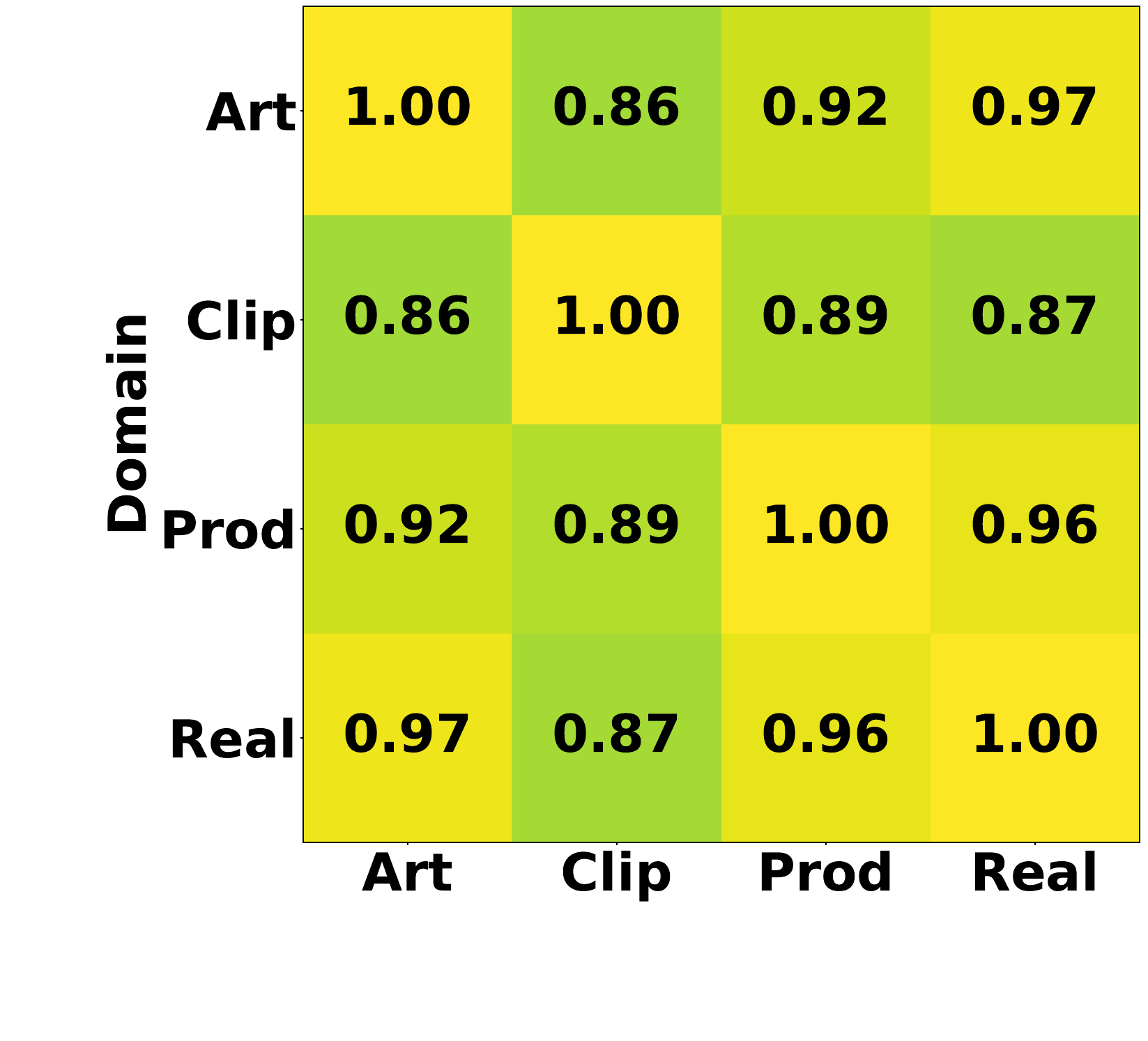}\\
{\footnotesize (b) Office-Home}
\end{minipage}\hfill
\begin{minipage}{0.31\textwidth}
\centering
\includegraphics[width=\linewidth]{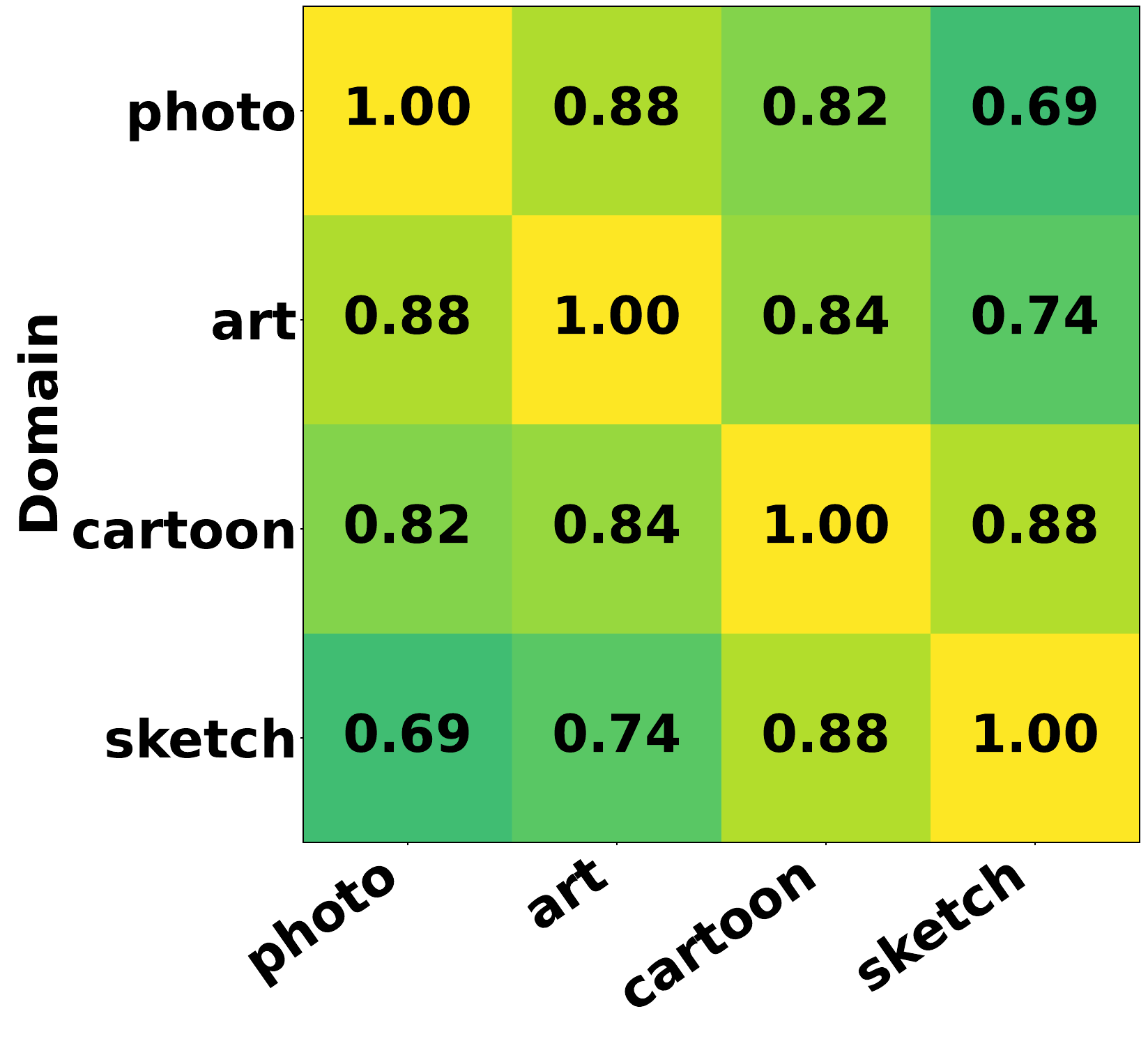}\\
{\footnotesize (c) PACS}
\end{minipage}

\vspace{4pt}
\begin{minipage}{0.31\textwidth}
\centering
\includegraphics[width=\linewidth]{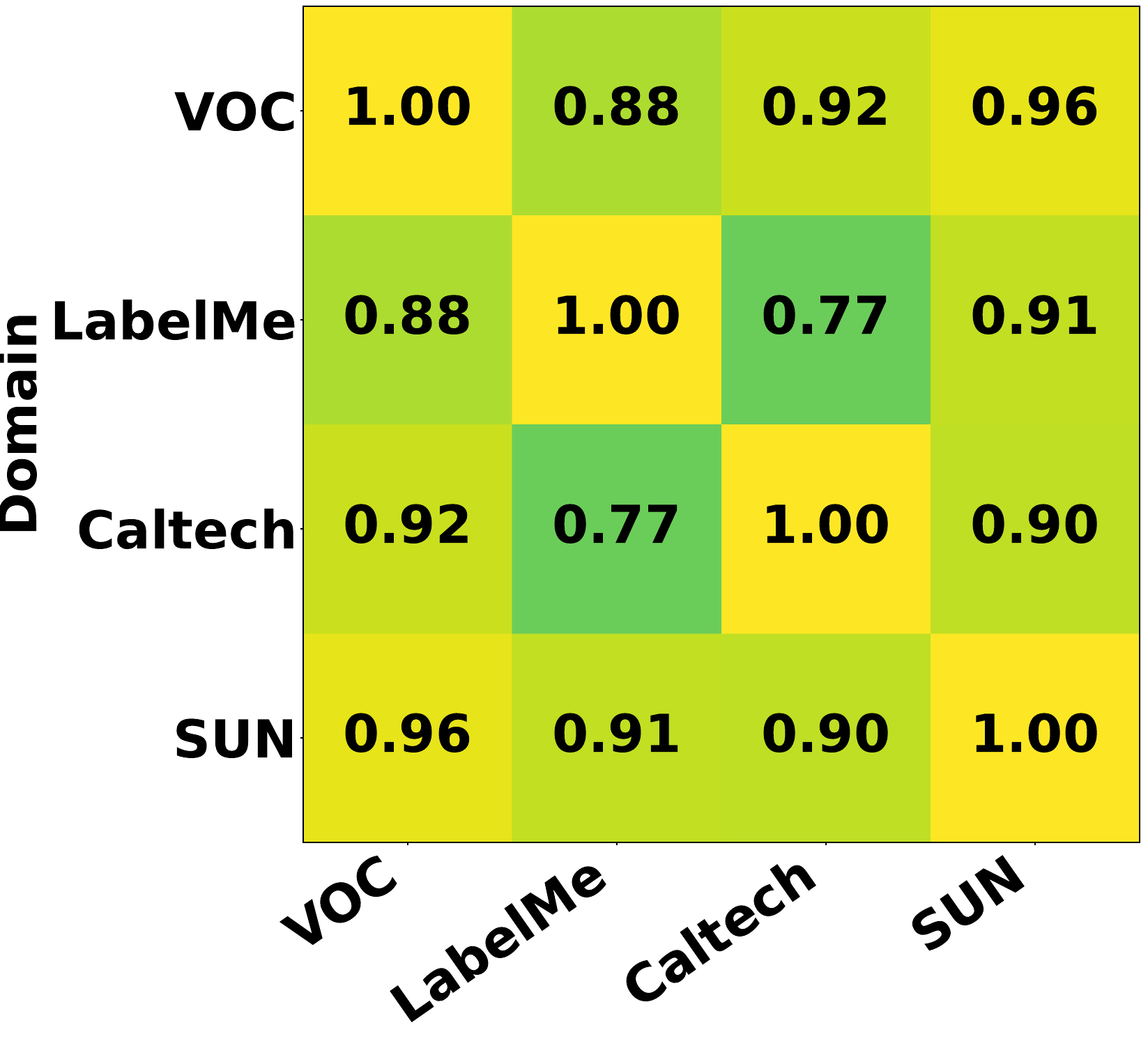}\\
{\footnotesize (d) VLCS}
\end{minipage}\hfill
\begin{minipage}{0.31\textwidth}
\centering
\includegraphics[width=\linewidth]{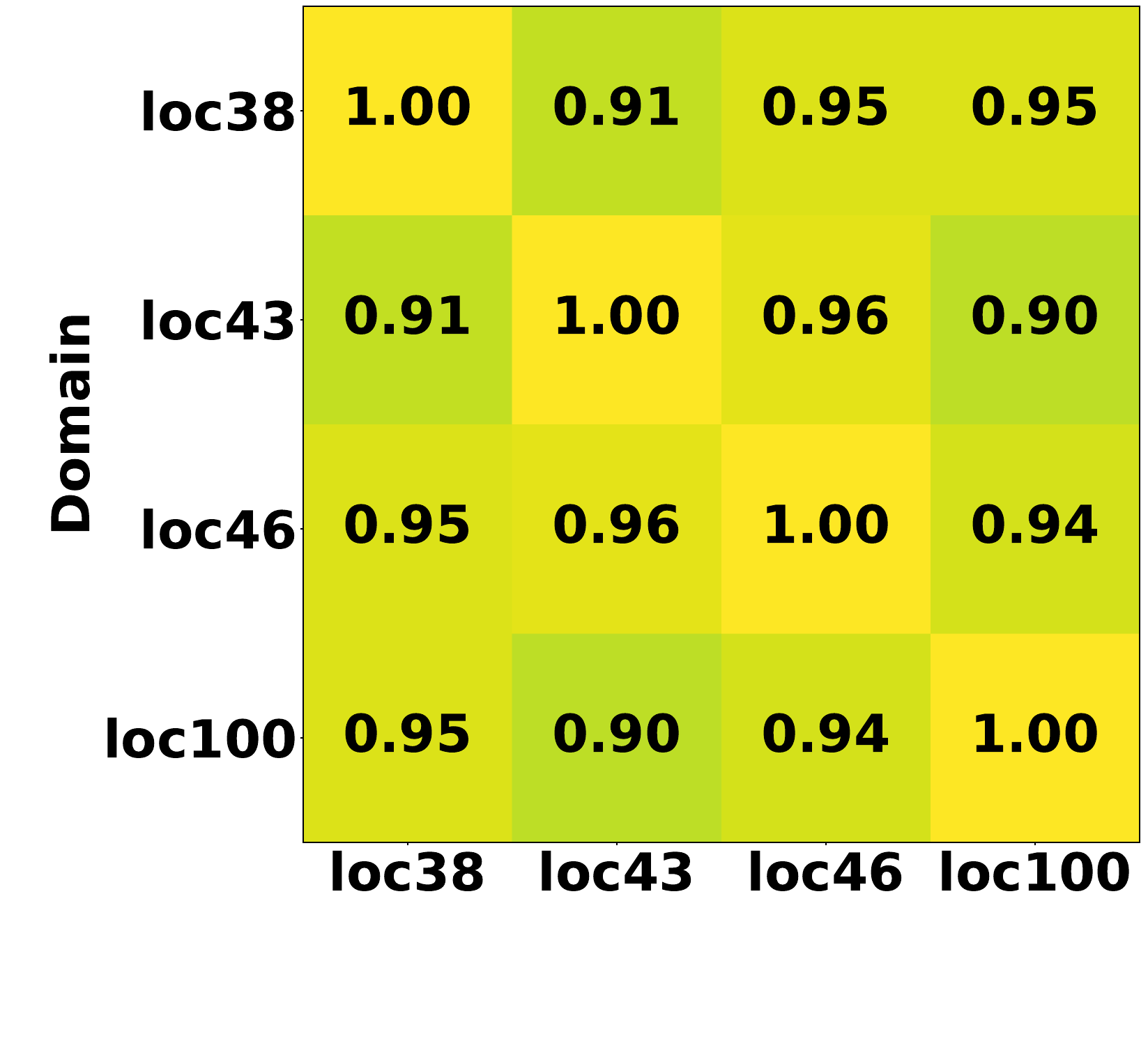}\\
{\footnotesize (e) TerraIncognita}
\end{minipage}\hfill
\begin{minipage}{0.31\textwidth}
\centering
\includegraphics[width=\linewidth]{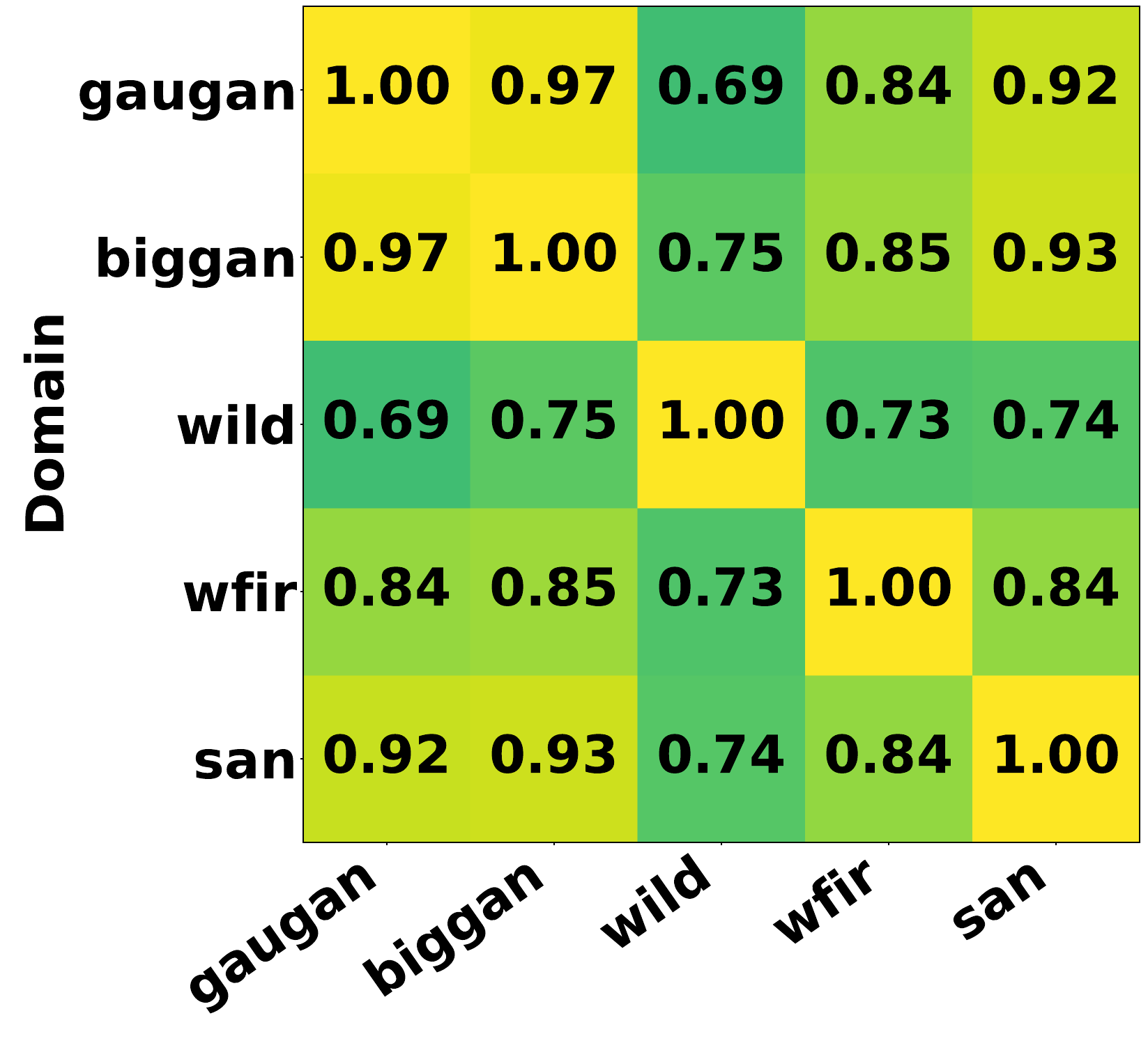}\\
{\footnotesize (f) CDDB-Hard}
\end{minipage}
\caption{Inter-domain similarity of frozen DINOv3 features on each
dataset. Each entry is the cosine similarity
$S_{ij} = \mu_i^{\top} \mu_j$ between L2-normalized domain-mean
embeddings $\mu_i, \mu_j$ of the CLS+avg-last-4 features (viridis scale
from $0$ to $1$). Diagonal entries are $1$ by construction; the
off-diagonal entries quantify how closely the domains are aligned at
the level of global feature means.}
\label{fig:stage1_interdomain}
\end{figure*}

\subsection{Routing and Clustering Metrics}
\label{sec:supp_stage1_metrics}

Table~\ref{tab:router_comparison_compact} of \mainmat{} reports routing Accuracy and macro F1~\cite{SOKOLOVA2009427}.
Table~\ref{tab:stage1_cluster_quality} adds label-space ARI~\cite{hubert1985comparing}, NMI~\cite{vinh2009information}, and cluster purity~\cite{schutze2008introduction}.
The figures below further use the silhouette coefficient~\cite{ROUSSEEUW198753}, a top-two score margin derived from the routing-score equation in Spherical Prototype-Based Domain Routing of \mainmat{}, row-normalized confusion matrices, and inter-domain cosine similarities.
Unless noted, $N$ is the evaluation-set size, $T$ the number of domains, $d_i$ the ground-truth domain of sample $i$, and $\dhat_i$ its predicted domain.

\paragraph{Routing Accuracy and macro F1.} Following standard multi-class reporting~\cite{SOKOLOVA2009427}, routing Accuracy is the fraction of evaluation samples whose predicted domain matches the ground truth,
\begin{equation}
  \mathrm{Acc}
  =
  \frac{1}{N}\sum_{i=1}^{N}\mathbb{1}[\dhat_i=d_i],
  \label{eq:supp_acc}
\end{equation}
and macro F1 is the unweighted mean of the per-domain F1-scores,
\begin{equation}
  \mathrm{MacroF1}
  =
  \frac{1}{T}\sum_{d=0}^{T-1} F1_d,
  \label{eq:supp_macrof1}
\end{equation}
So each domain contributes equally irrespective of its sample count. Both Acc and macro-F1 are defined on $[0,1]$ and multiplied by $100$ when reported as percentages.

\paragraph{ARI and NMI.} The adjusted Rand index (ARI)~\cite{hubert1985comparing} measures agreement between the predicted and ground-truth domain partitions, corrected for chance agreement. Normalized mutual information (NMI)~\cite{vinh2009information} measures the mutual information between the two assignments, normalized to $[0,1]$. Both are computed in label space from the saved $(d_i,\dhat_i)$ pairs and do not depend on a feature embedding.

\paragraph{Cluster purity.} We use the standard external clustering criterion of Manning~et~al.~\cite{schutze2008introduction}. With $C_k=\{i:\dhat_i=k\}$ the samples assigned to predicted domain~$k$ and $L_j=\{i:d_i=j\}$ the ground-truth domain~$j$,
\begin{equation}
  \mathrm{Purity}
  =
  \frac{1}{N}\sum_{k=0}^{T-1}
  \max_{j}\,|C_k\cap L_j|,
  \label{eq:supp_purity}
\end{equation}
where $T$ is the number of candidate domains (Table~\ref{tab:stage1_cluster_quality}).

\paragraph{Silhouette coefficient.} Following Rousseeuw~\cite{ROUSSEEUW198753}, we compute the silhouette coefficient using cosine distances between frozen DINOv3 embeddings and ground-truth domain labels. It measures domain separability in feature space rather than the quality of predicted domain assignments. For each sample~$i$
\begin{equation}
  s(i)
  =
  \frac{b(i)-a(i)}{\max\{a(i),b(i)\}},
  \label{eq:supp_silhouette}
\end{equation}
where $a(i)$ is the mean distance from $i$ to other samples in its ground-truth domain and $b(i)$ is the minimum mean distance from $i$ to samples of any other domain. Reported silhouette values are averages of $s(i)$ over the full evaluation split, computed in the frozen DINOv3 CLS+avg-last-4 embedding with cosine distance ($1-\cos$) and ground-truth domain labels (singleton domains contribute $0$).

\paragraph{Top-two routing-score margin.} Let $s_{(1)}(\zr)$ and $s_{(2)}(\zr)$ denote the largest and second-largest aggregated domain scores from the routing-score equation in Spherical Prototype-Based Domain Routing of \mainmat{}. The margin
\begin{equation}
  \Delta(\zr)
  =
  s_{(1)}(\zr)-s_{(2)}(\zr)
  \label{eq:supp_margin}
\end{equation}
is a routing-confidence diagnostic used to select confident correct/incorrect predictions;
it is not an independent classification-performance metric.

\paragraph{Confusion matrices and inter-domain similarity.} Confusion heatmaps (Fig.~\ref{fig:stage1_confusion}) place ground-truth domains on rows and predicted domains on columns; entries are row-normalized percentages, so each row sums to $100\%$ and the diagonal is the per-domain routing accuracy. Inter-domain similarity (Fig.~\ref{fig:stage1_interdomain}) uses L2-normalized domain-mean embeddings $\mu_d=\bar{\mu}_d/\|\bar{\mu}_d\|_2$ with $\bar{\mu}_d=\sum_{i:\,d_i=d}\zr(x_i)$, and reports $S_{ij}=\mu_i^{\top}\mu_j$.

\subsection{ARI, NMI, and Cluster Purity}
\label{sec:supp_native_agreement}
We additionally compare the predicted domain partitions using adjusted Rand index (ARI), normalized mutual information (NMI), and cluster purity. These are label-assignment measures and therefore do not remove differences in the original routers' feature backbones or data splits. The comparison in Table~\ref{tab:stage1_cluster_quality} uses each method's native-router predictions.

\begin{table*}[t]
\centering
\footnotesize
\setlength{\tabcolsep}{5pt}
\renewcommand{\arraystretch}{1.08}
\caption{Native-router domain-assignment agreement (ARI/NMI/Purity; higher is better). Results use the respective native backbones and are not backbone matched.}
\label{tab:stage1_cluster_quality}
\resizebox{0.97\textwidth}{!}{%
\begin{tabular}{@{}l*{6}{ccc}@{}}
\toprule
\multirow{2}{*}{Method} & \multicolumn{3}{c}{DomainNet} & \multicolumn{3}{c}{Office-Home} & \multicolumn{3}{c}{PACS} & \multicolumn{3}{c}{VLCS} & \multicolumn{3}{c}{TerraIncognita} & \multicolumn{3}{c}{CDDB-Hard} \\
\cmidrule(lr){2-4}\cmidrule(lr){5-7}\cmidrule(lr){8-10}\cmidrule(lr){11-13}\cmidrule(lr){14-16}\cmidrule(lr){17-19}
 & ARI & NMI & Purity & ARI & NMI & Purity & ARI & NMI & Purity & ARI & NMI & Purity & ARI & NMI & Purity & ARI & NMI & Purity \\
\midrule
S-Prompts & 0.676 & 0.604 & 0.803 & 0.350 & 0.315 & 0.661 & 0.938 & 0.897 & 0.967 & 0.645 & 0.638 & 0.863 & 0.918 & 0.878 & 0.968 & 0.802 & 0.754 & 0.897 \\
HiDe-Prompt & 0.000 & 0.002 & 0.295 & 0.106 & 0.098 & 0.485 & 0.145 & 0.127 & 0.498 & 0.114 & 0.146 & 0.496 & 0.070 & 0.077 & 0.423 & 0.032 & 0.060 & 0.466 \\
LDB & 0.667 & 0.592 & 0.801 & 0.233 & 0.228 & 0.595 & 0.865 & 0.807 & 0.928 & 0.376 & 0.387 & 0.716 & 0.558 & 0.527 & 0.775 & 0.724 & 0.683 & 0.870 \\
MoE-Adapters & 0.584 & 0.532 & 0.734 & 0.327 & 0.298 & 0.659 & 0.894 & 0.834 & 0.946 & 0.443 & 0.472 & 0.760 & 0.986 & 0.973 & 0.994 & 0.736 & 0.724 & 0.855 \\
PINA & 0.679 & 0.608 & 0.805 & 0.369 & 0.333 & 0.678 & 0.911 & 0.855 & 0.953 & 0.626 & 0.629 & 0.854 & 0.938 & 0.901 & 0.974 & 0.802 & 0.750 & 0.896 \\
SOYO & 0.730 & 0.654 & 0.843 & 0.453 & 0.416 & 0.732 & 0.955 & 0.917 & 0.977 & 0.588 & 0.586 & 0.834 & 0.951 & 0.919 & 0.979 & 0.809 & 0.730 & 0.902 \\
\midrule
\textbf{Ours (kNN-DSC)} & \textbf{0.839} & \textbf{0.773} & \textbf{0.910} & \textbf{0.698} & \textbf{0.671} & \textbf{0.864} & \textbf{0.989} & \textbf{0.978} & \textbf{0.994} & \textbf{0.846} & \textbf{0.829} & \textbf{0.946} & \textbf{0.999} & \textbf{0.998} & \textbf{1.000} & \textbf{0.884} & \textbf{0.845} & \textbf{0.942} \\
\bottomrule
\end{tabular}%
}
\end{table*}

\subsection{Routing Visualizations and Failure Modes}
\label{sec:stage1_visuals}

The Acc and F1 scores in Table~\ref{tab:router_comparison_compact} of \mainmat{} summarize routing quality in two scalars per dataset (definitions in Sec.~\ref{sec:supp_stage1_metrics}).
The visualizations in Figs.~\ref{fig:stage1_confusion}--\ref{fig:stage1_decision_trace_p3} expose the structure behind those scalars: where routing errors concentrate, how close the domains lie in the frozen feature space, and how top-$k$ aggregation converts prototype cosines into a domain decision.
All visualizations use the Phase-I configuration of Table~\ref{tab:stage1_hparams} (DINOv3-B CLS+avg-last-4 features, per-domain spherical codebooks, and the dataset-wise top-$k$) on the full evaluation split of each dataset.

\paragraph{Per-domain routing errors.} Figure~\ref{fig:stage1_confusion} shows the row-normalized confusion matrix of the kNN-DSC router on each dataset, so the diagonal entries are the per-domain routing accuracies. Routing is essentially exact on TerraIncognita (every diagonal entry is at least $99.9\%$) and on PACS (at least $97.1\%$), and it remains high on VLCS, whose weakest domains are SUN09 ($91.8\%$) and VOC2007 ($92.9\%$). The remaining error mass concentrates on a small number of domain pairs. On DomainNet, clipart ($80.5\%$) and painting ($83.0\%$) carry the largest error shares while quickdraw is routed perfectly ($100\%$); the largest single confusion is painting predicted as real ($10.5\%$). On Office-Home, Art ($70.3\%$) and Real\_World ($72.9\%$) are the hardest domains, whereas Clipart ($98.4\%$) and Product ($96.5\%$) are routed almost perfectly. On CDDB-Hard, wild and whichfaceisreal are routed perfectly ($100\%$) and gaugan reaches $96.9\%$, while san ($45.8\%$) and biggan ($74.8\%$) account for nearly all of the remaining error. Adapter selection in routed mode inherits exactly this structure: the domains with the lowest diagonal entries are the ones whose images most often activate a neighbouring domain's adapter.

\paragraph{Inter-domain similarity of the frozen features.} Figure~\ref{fig:stage1_interdomain} summarizes the global geometry that the codebooks are built on. For each domain $d$ we form the L2-normalized mean embedding $\mu_d = \bar{\mu}_d / \|\bar{\mu}_d\|_2$ with $\bar{\mu}_d = \sum_{i:\,\omega_i=d} {\zr}_i$ ($\omega_i$ the domain index; class labels remain $y_i$), and report the pairwise cosines $S_{ij} = \mu_i^{\top} \mu_j$. The domain means are strongly aligned on every benchmark: off-diagonal similarities span $0.71$--$0.95$ on DomainNet, $0.86$--$0.97$ on Office-Home, $0.69$--$0.88$ on PACS, $0.77$--$0.96$ on VLCS, $0.90$--$0.96$ on TerraIncognita, and $0.69$--$0.97$ on CDDB-Hard. The closest pairs are infograph--clipart on DomainNet ($0.95$), Art--Real\_World on Office-Home ($0.97$), cartoon--sketch on PACS ($0.88$), VOC2007--SUN09 on VLCS ($0.96$), location\_43--location\_46 on TerraIncognita ($0.96$), and gaugan--biggan on CDDB-Hard ($0.97$). Together with Fig.~\ref{fig:stage1_confusion}, the high inter-domain cosine similarities indicate substantial alignment of global domain-mean directions, motivating spherical multi-prototype routing that captures local feature-space structure through top-$k$ cosine aggregation rather than relying on a single domain centroid.

\paragraph{Prototype-routing mechanism and end-to-end decision trace.}
Figs.~\ref{fig:stage1_decision_trace}--\ref{fig:stage1_decision_trace_p3} give a pictorial walkthrough of the kNN-DSC inference rule of \mainEqs{5}{6} on one correctly routed and one incorrectly routed evaluation image per dataset. Columns follow the computation in order. (i)~\emph{Input embedding}: the test image and its L2-normalized DINOv3 CLS+avg-last-4 vector $\zr\in\mathbb{R}^{768}$ with $\|\zr\|_2{=}1$. (ii)~\emph{UMAP} places that embedding (star) among the dataset's features and spherical prototypes (diamonds) in a 2-D projection. (iii)~\emph{Prototype similarities} plot, for every domain, the cosine $\zr^{\!\top}\mu$ against that domain's prototypes sorted by rank. (iv)~\emph{Top-$k$ selection} keeps only the $\kappa$ largest cosines per domain ($\kappa$ from Table~\ref{tab:stage1_hparams}: top-$k{=}4$ on DomainNet, Office-Home, and TerraIncognita; top-$k{=}2$ on PACS, VLCS, and CDDB-Hard). (v)~\emph{Domain scores} average those top-$k$ values into $s_d(\zr)$ and take $\dhat=\arg\max_d s_d(\zr)$; the dashed orange line marks the true domain.

For correctly routed samples, the true domain achieves the highest aggregated top-$k$ cosine score, while misrouted samples receive higher scores from competing domains. The UMAP projections provide qualitative visualizations of domain structure but do not necessarily preserve distances in the original feature space.
On incorrect rows the failure is already visible in the similarity curves: a competing domain's top prototypes match or exceed the true domain, and the aggregated bars flip the argmax; these are the decisions that populate the off-diagonal entries of Fig.~\ref{fig:stage1_confusion}. Concrete examples in Figs.~\ref{fig:stage1_decision_trace}--\ref{fig:stage1_decision_trace_p3} include a DomainNet sketch image scored highest as real ($s_{\mathrm{real}}{=}0.892$ vs.\ $s_{\mathrm{sketch}}{=}0.722$), an Office-Home Art image routed to Real ($0.836$ vs.\ $0.725$), a PACS photo routed to art ($0.871$ vs.\ $0.753$), and a VLCS VOC image routed to SUN ($0.852$ vs.\ $0.764$). These swaps coincide with the high-similarity domain pairs of Fig.~\ref{fig:stage1_interdomain} and the off-diagonal mass of Fig.~\ref{fig:stage1_confusion}: the router is not failing the top-$k$ arithmetic; it is faithfully reporting that the query embedding sits closer to a neighbouring domain's local tiling.

\begin{figure*}[!ht]
\centering
\includegraphics[width=0.82\textwidth,keepaspectratio,viewport=0 0 877.2 1251.2,clip]{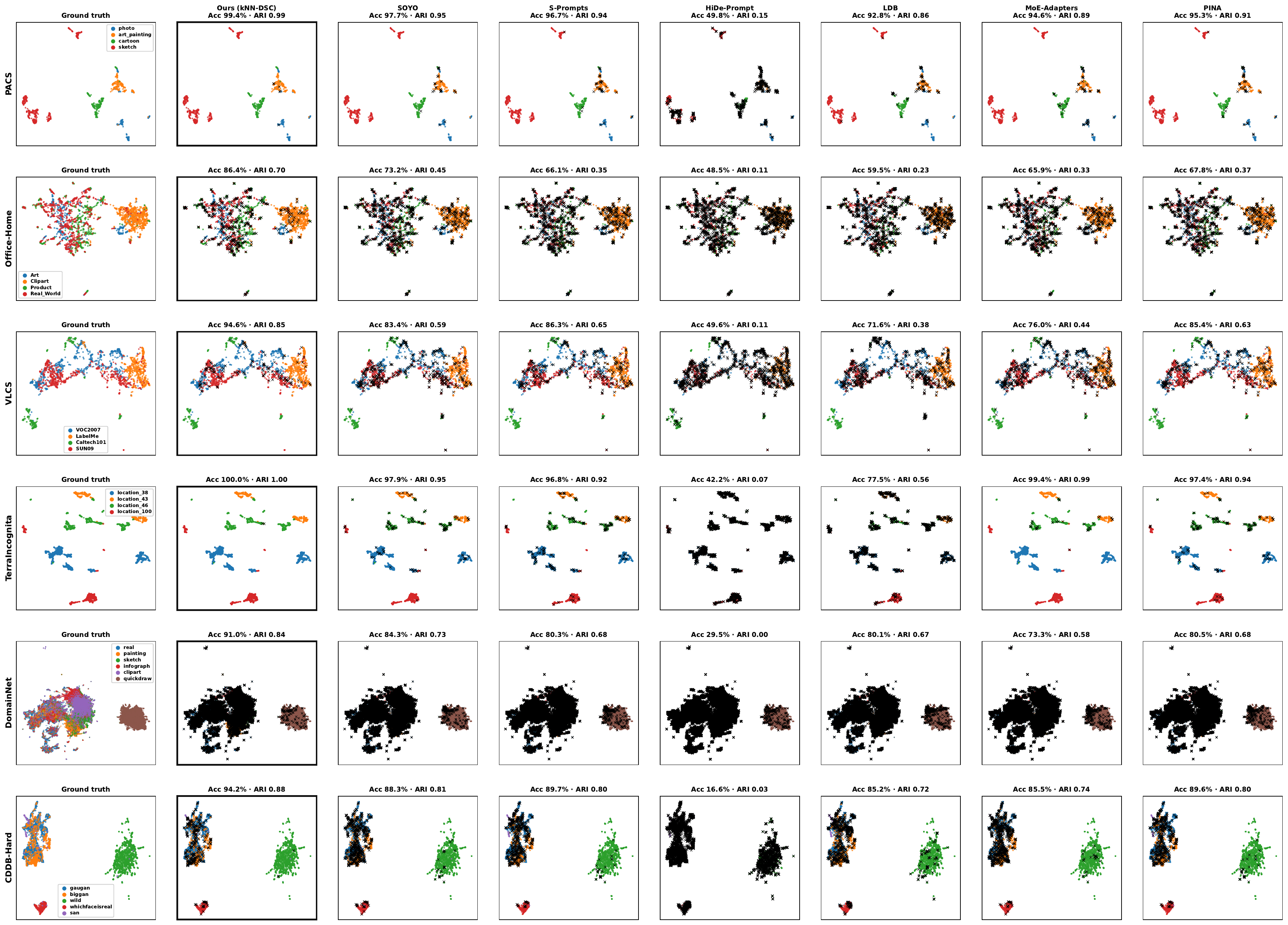}
\caption{Cluster-level comparison of Phase-I domain assignments on
shared DINOv3 UMAP coordinates (full evaluation split). Rows (top to bottom): PACS,
Office-Home, VLCS, TerraIncognita, DomainNet, CDDB-Hard. Columns:
ground truth, proposed kNN-DSC (boxed), and two representative high-performing baselines
(SOYO, S-Prompts). Each column colours the \emph{same} points by the
domain predicted by that router, with misrouted images marked by a
black cross. Per-panel Acc/ARI are label-space scores.}
\label{fig:stage1_cluster_comparison}
\end{figure*}

\begin{figure*}[!t]
\centering
\providecommand{\confcell}[4]{\includegraphics[width=0.14\textwidth,viewport=#1 #2 #3 #4,clip]{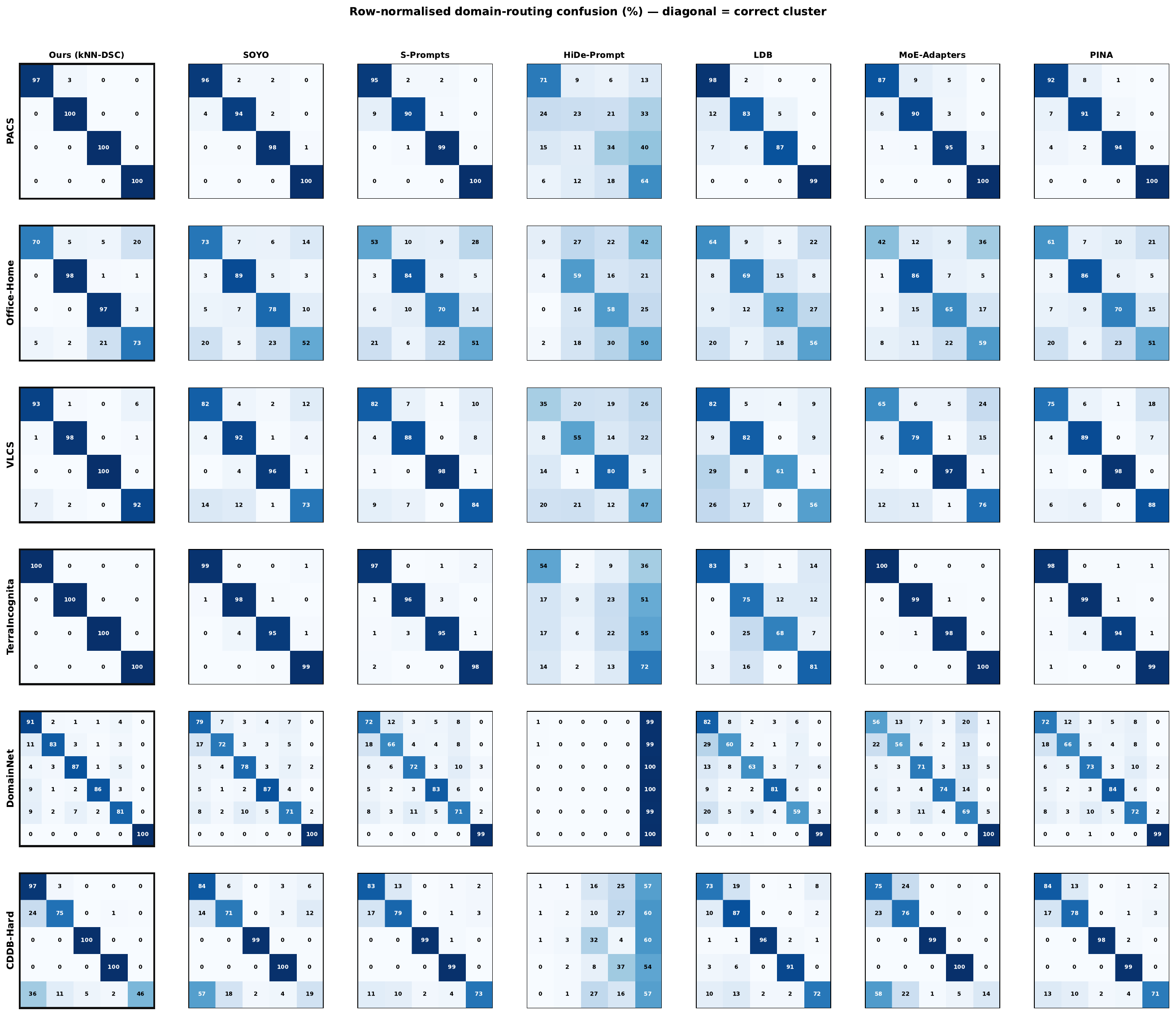}}
\setlength{\tabcolsep}{2.5pt}
\renewcommand{\arraystretch}{1.05}
\begin{tabular}{@{}rcccccc@{}}
 & {\footnotesize PACS}
 & {\footnotesize Office-Home}
 & {\footnotesize VLCS}
 & {\footnotesize TerraInc.}
 & {\footnotesize DomainNet}
 & {\footnotesize CDDB-Hard} \\
{\footnotesize\shortstack[r]{Ours\\(kNN-DSC)}}
 & \confcell{19.3}{872.3}{166.3}{1018.9}
 & \confcell{19.3}{699.1}{166.3}{845.7}
 & \confcell{19.3}{525.6}{166.3}{672.6}
 & \confcell{19.3}{352.5}{166.3}{499.1}
 & \confcell{19.3}{179.0}{166.3}{326.0}
 & \confcell{19.3}{5.9}{166.3}{152.5} \\
{\footnotesize SOYO}
 & \confcell{201.3}{872.3}{346.7}{1018.9}
 & \confcell{201.3}{699.1}{346.7}{845.7}
 & \confcell{201.3}{525.6}{346.7}{672.6}
 & \confcell{201.3}{352.5}{346.7}{499.1}
 & \confcell{201.3}{179.0}{346.7}{326.0}
 & \confcell{201.3}{5.9}{346.7}{152.5} \\
{\footnotesize S-Prompts}
 & \confcell{382.4}{872.3}{527.7}{1018.9}
 & \confcell{382.4}{699.1}{527.7}{845.7}
 & \confcell{382.4}{525.6}{527.7}{672.6}
 & \confcell{382.4}{352.5}{527.7}{499.1}
 & \confcell{382.4}{179.0}{527.7}{326.0}
 & \confcell{382.4}{5.9}{527.7}{152.5} \\
\end{tabular}
\caption{Row-normalized domain-routing confusion (\%) for the proposed
kNN-DSC router and the two representative high-performing baselines (SOYO, S-Prompts) on every
dataset (layout: 3 method rows $\times$ 6 dataset columns; kNN-DSC is the
top row). A clean diagonal is a domain partition that coincides with
the ground truth; off-diagonal mass shows which domain pairs each
router mixes up. Figure~\ref{fig:stage1_confusion} is the kNN-DSC row of
this figure at larger scale.}
\label{fig:stage1_cluster_confusion_all}
\end{figure*}

\paragraph{Cluster-level comparison against native routers.} Table~\ref{tab:stage1_cluster_quality} compares kNN-DSC with native routers using ARI, NMI, and purity. Fig.~\ref{fig:stage1_cluster_comparison} visualizes ground-truth and predicted domain assignments for kNN-DSC and two representative baselines (SOYO and S-Prompts) on shared DINOv3 UMAP coordinates. Misrouted samples are marked by black crosses. The comparison illustrates differences in domain assignments, while quantitative results are reported in Table~\ref{tab:stage1_cluster_quality}, with per-router confusion structure in Fig.~\ref{fig:stage1_cluster_confusion_all}.

\clearpage
\newcommand{\decpanel}[1]{\includegraphics[width=0.18\textwidth,keepaspectratio]{#1}}

\begin{figure*}[t]
\centering
\setlength{\tabcolsep}{2pt}
\renewcommand{\arraystretch}{1.0}
\begin{tabular}{@{}rccccc@{}}
& {\tiny Input / $\zr$} & {\tiny UMAP} & {\tiny Prototype sims.} & {\tiny Top-$k$} & {\tiny Domain scores} \\
{\tiny\shortstack[r]{DomainNet\\(corr.)}} & \decpanel{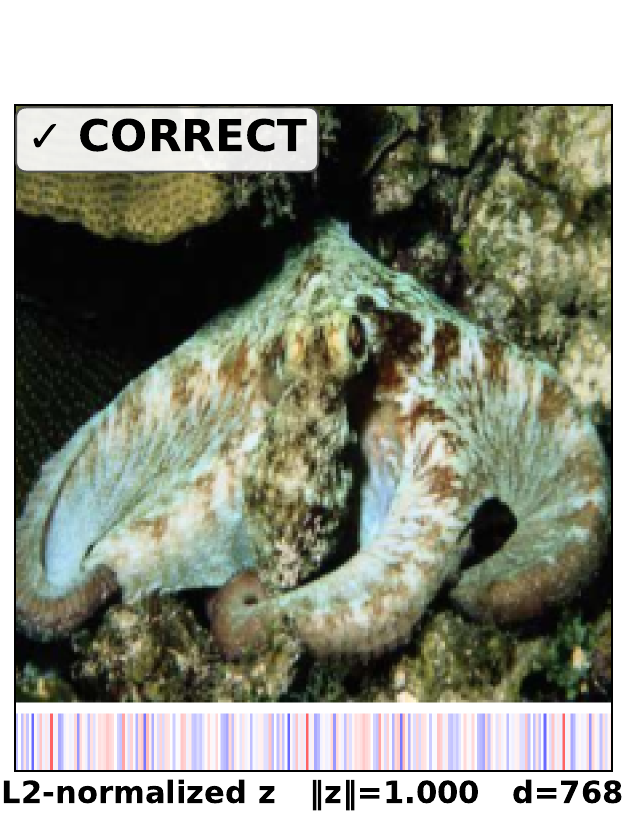} & \decpanel{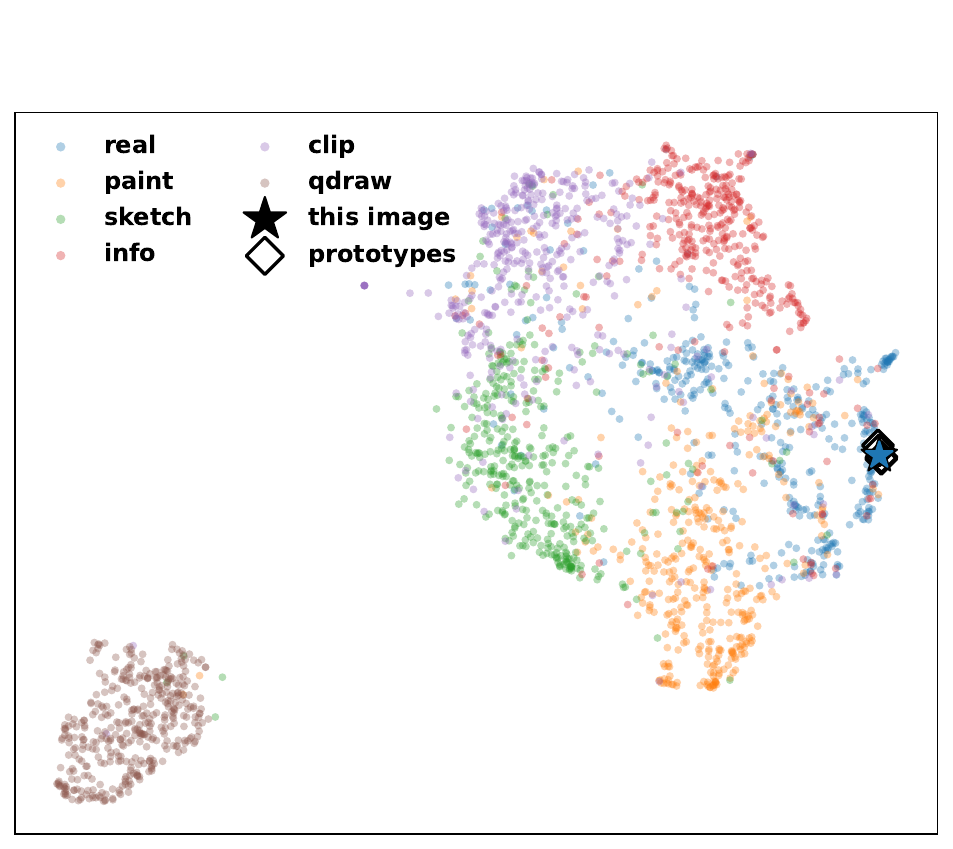} & \decpanel{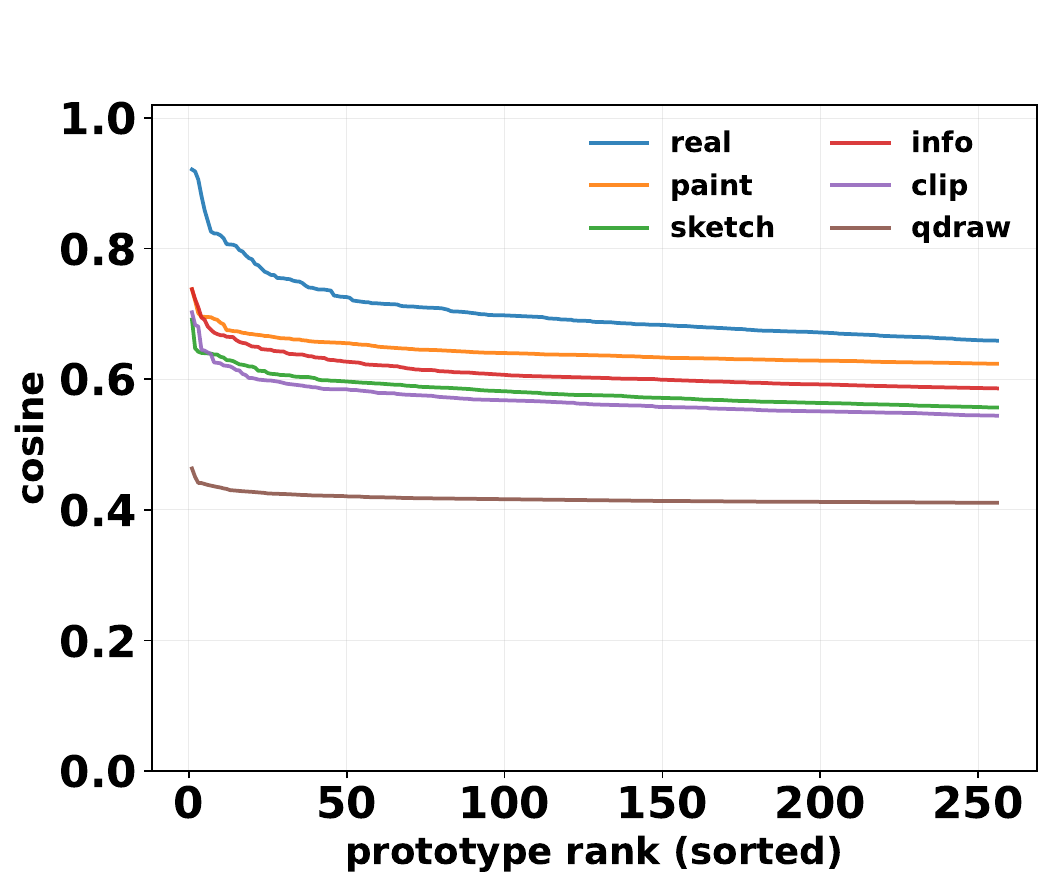} & \decpanel{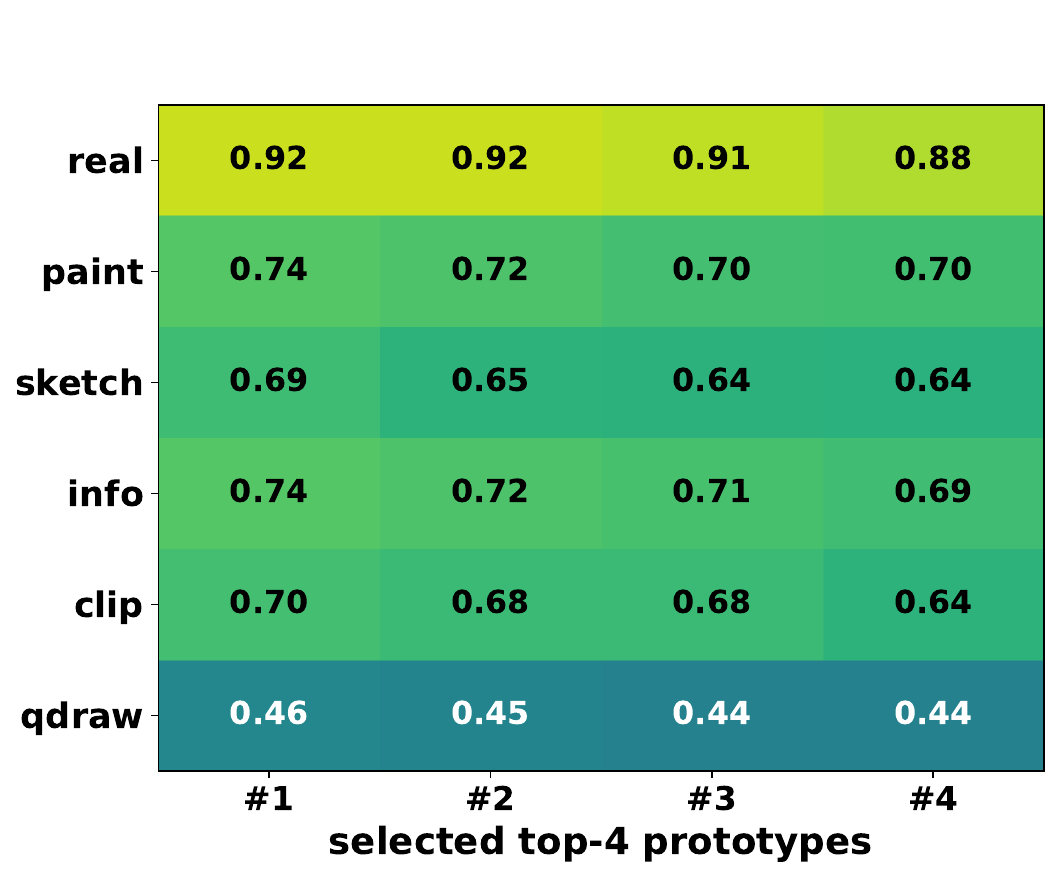} & \decpanel{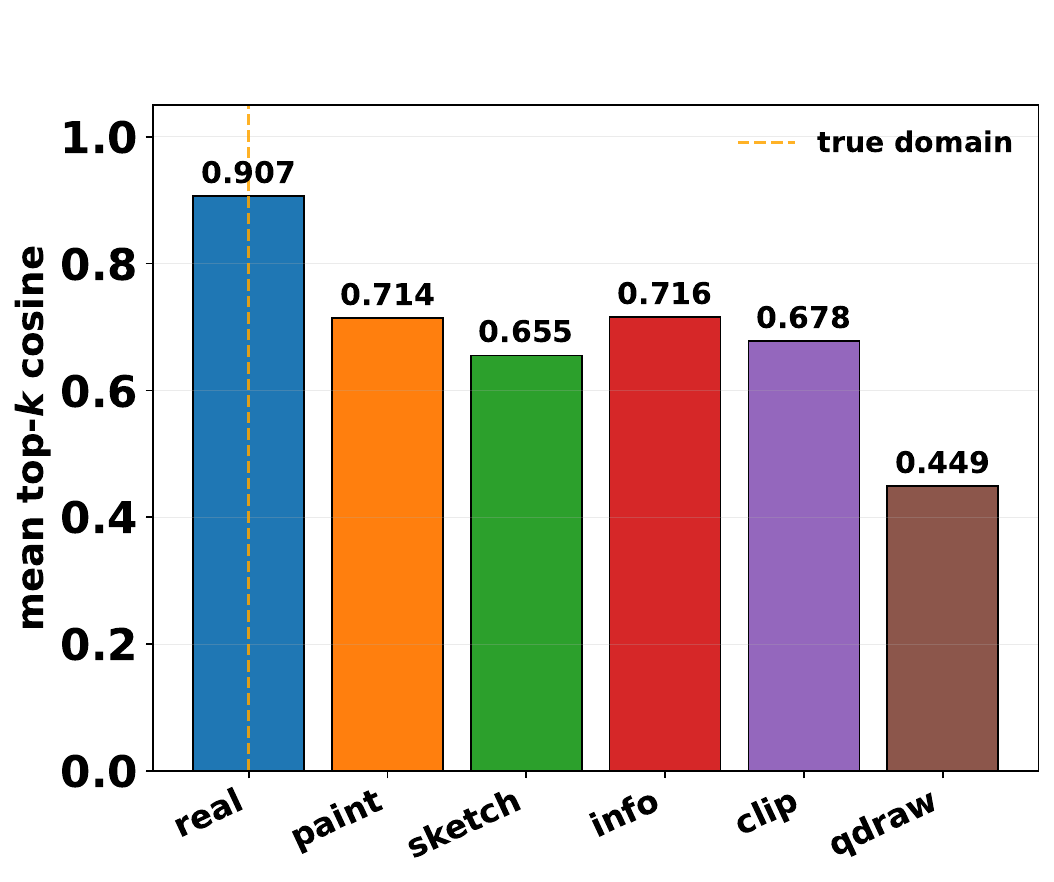} \\
{\tiny\shortstack[r]{DomainNet\\(err.)}} & \decpanel{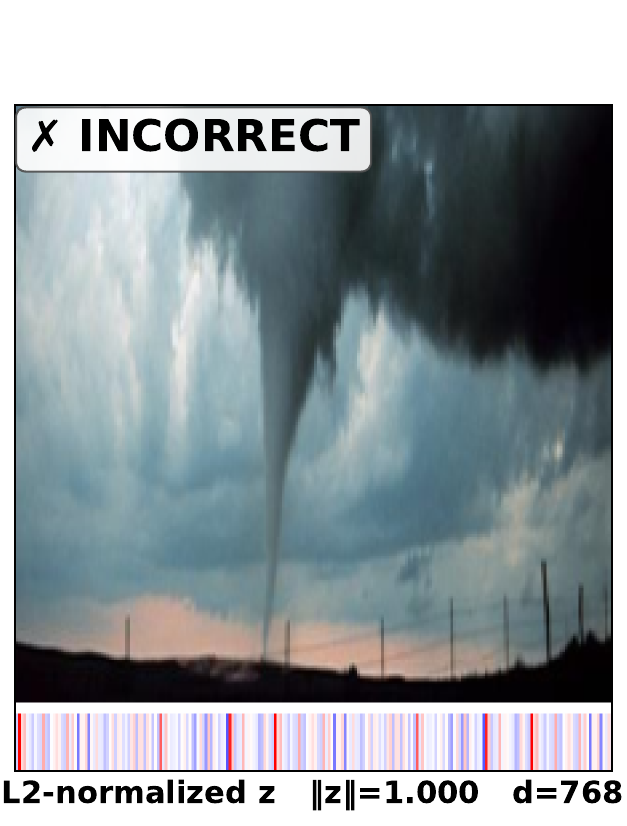} & \decpanel{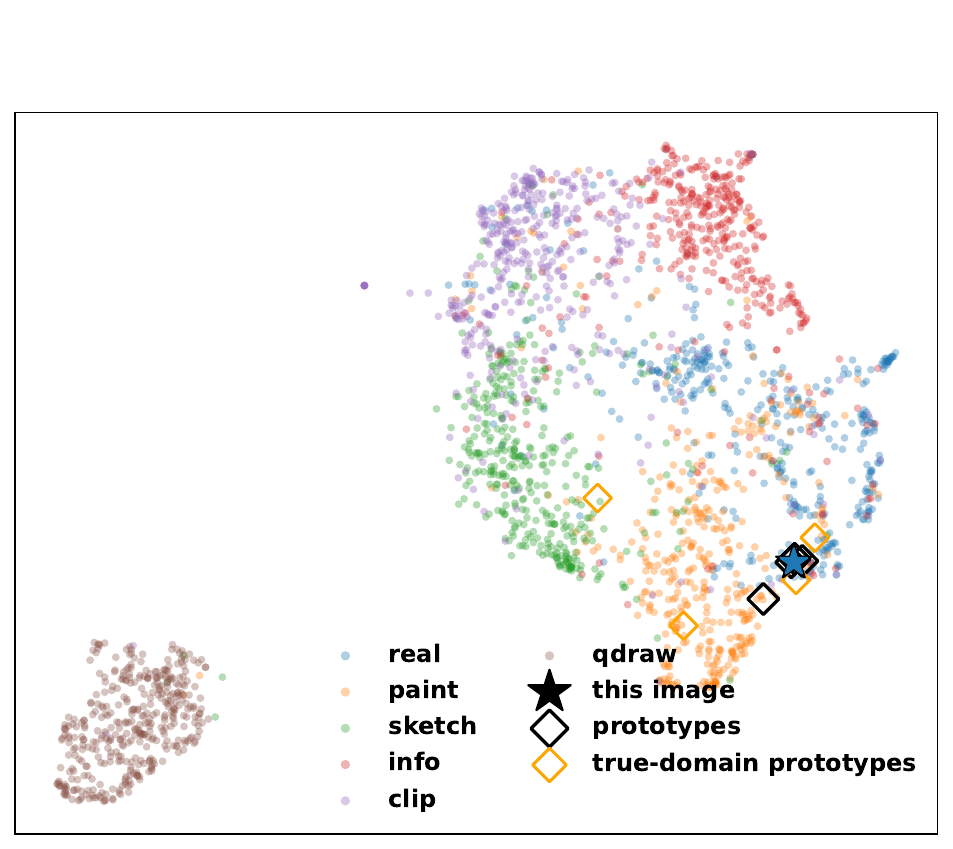} & \decpanel{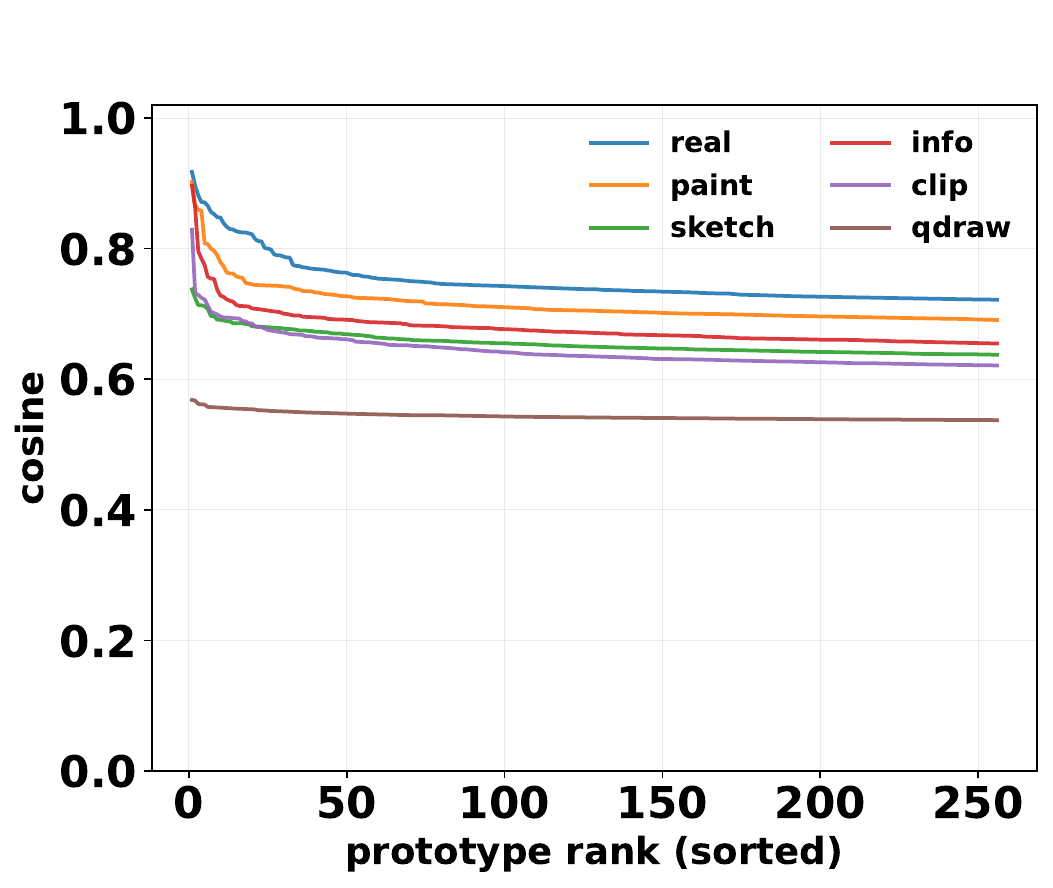} & \decpanel{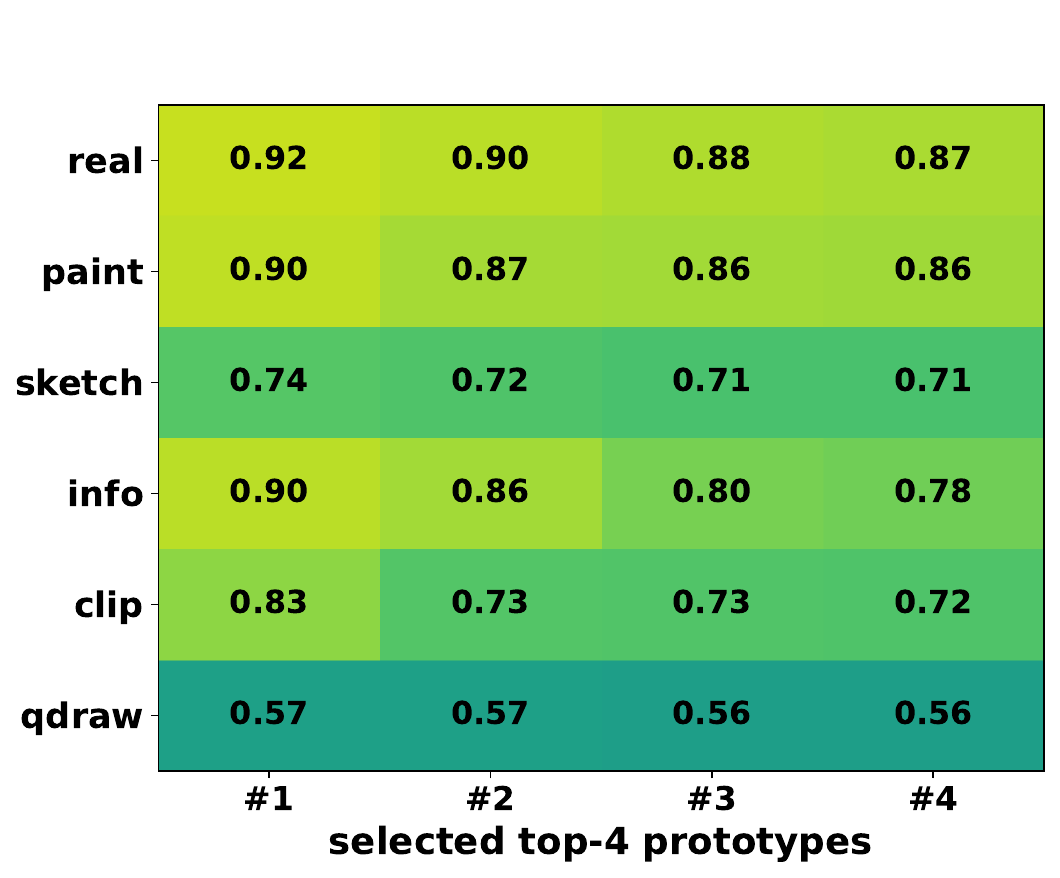} & \decpanel{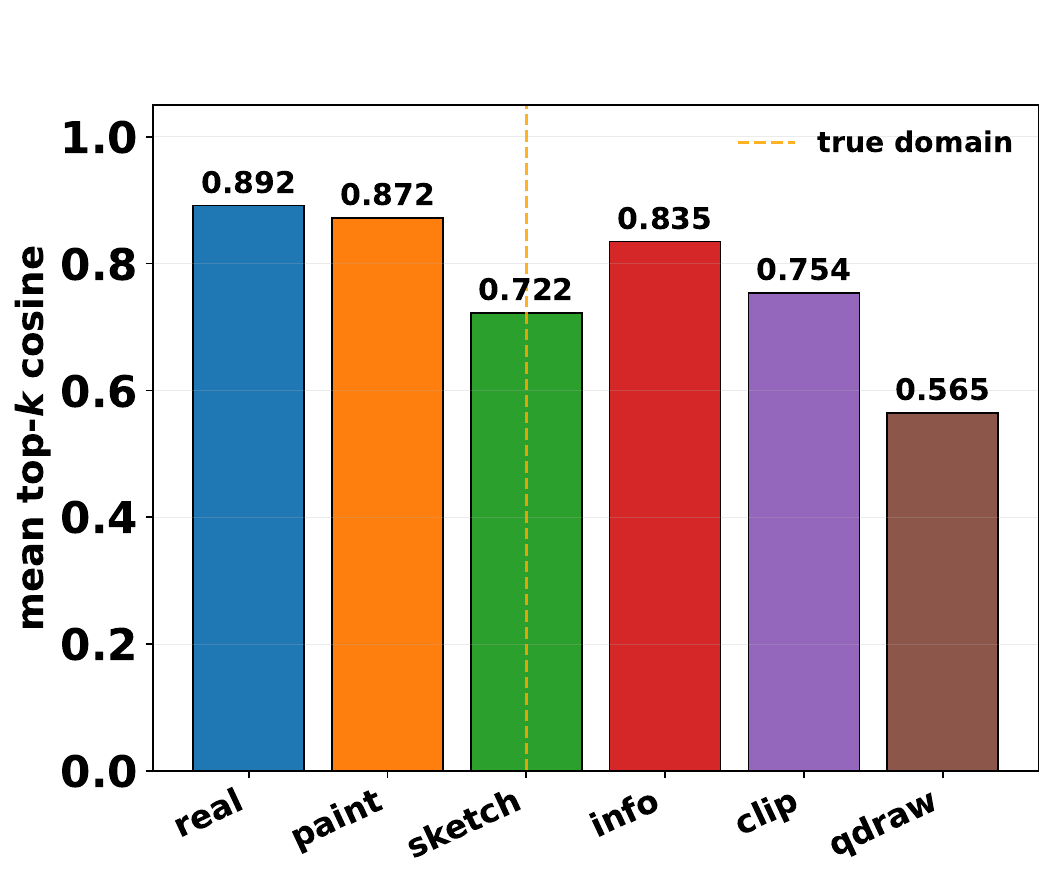} \\
{\tiny\shortstack[r]{Office-Home\\(corr.)}} & \decpanel{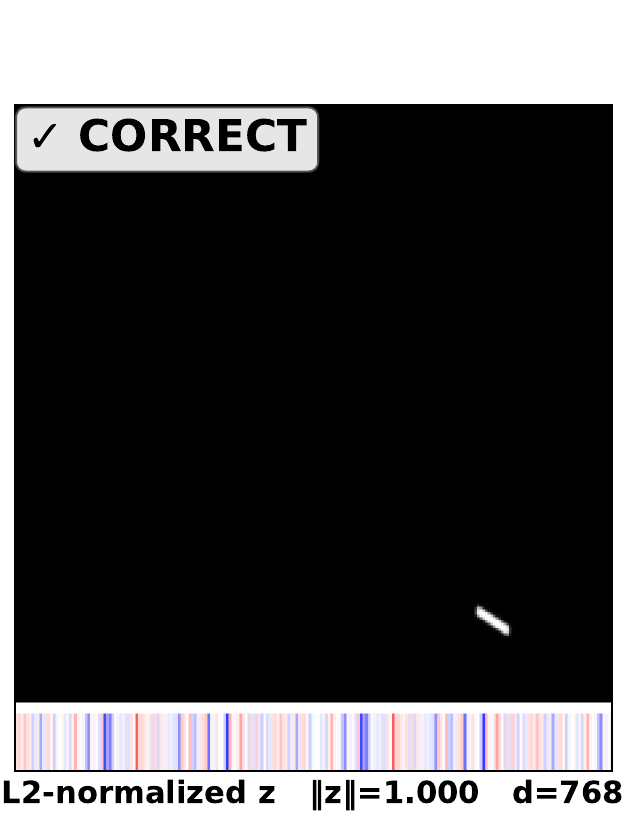} & \decpanel{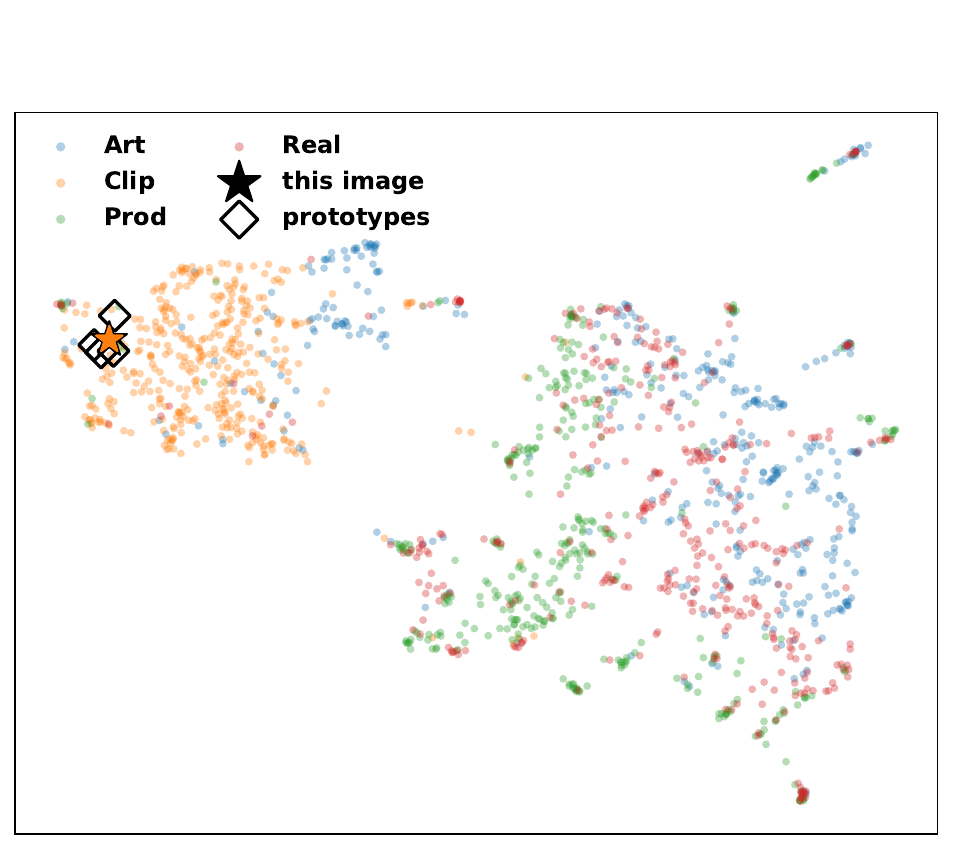} & \decpanel{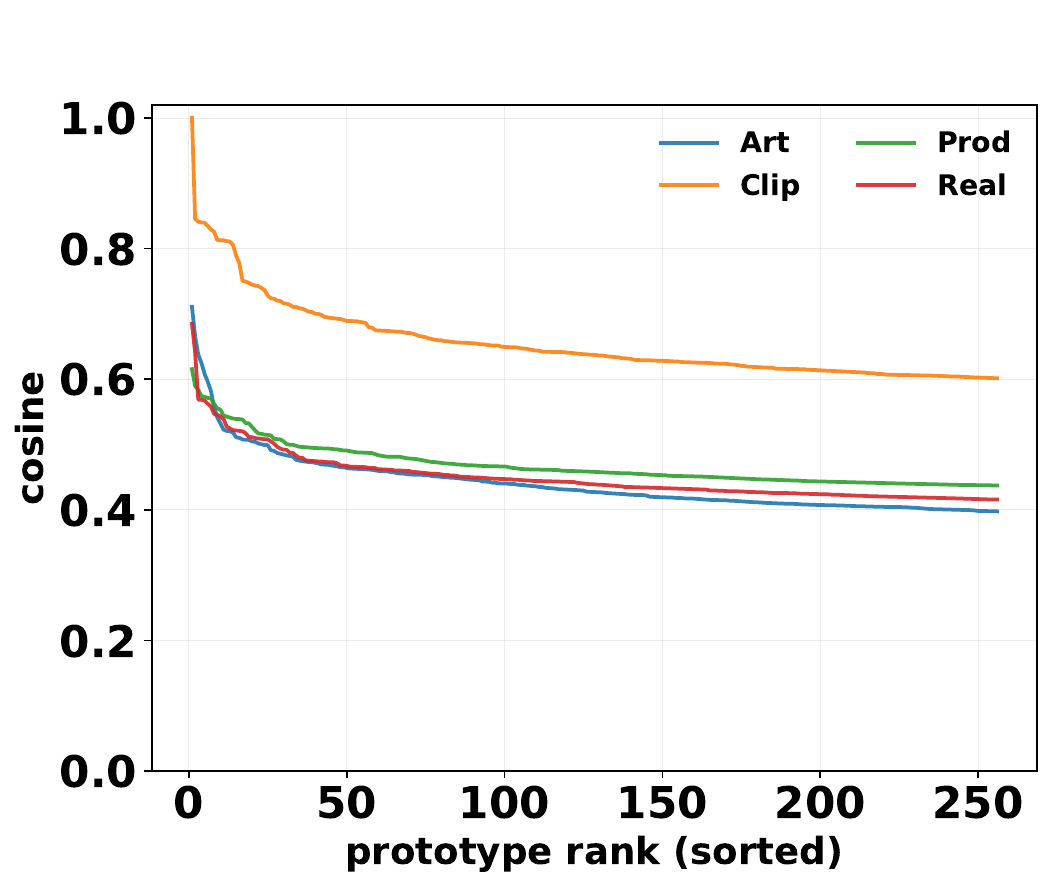} & \decpanel{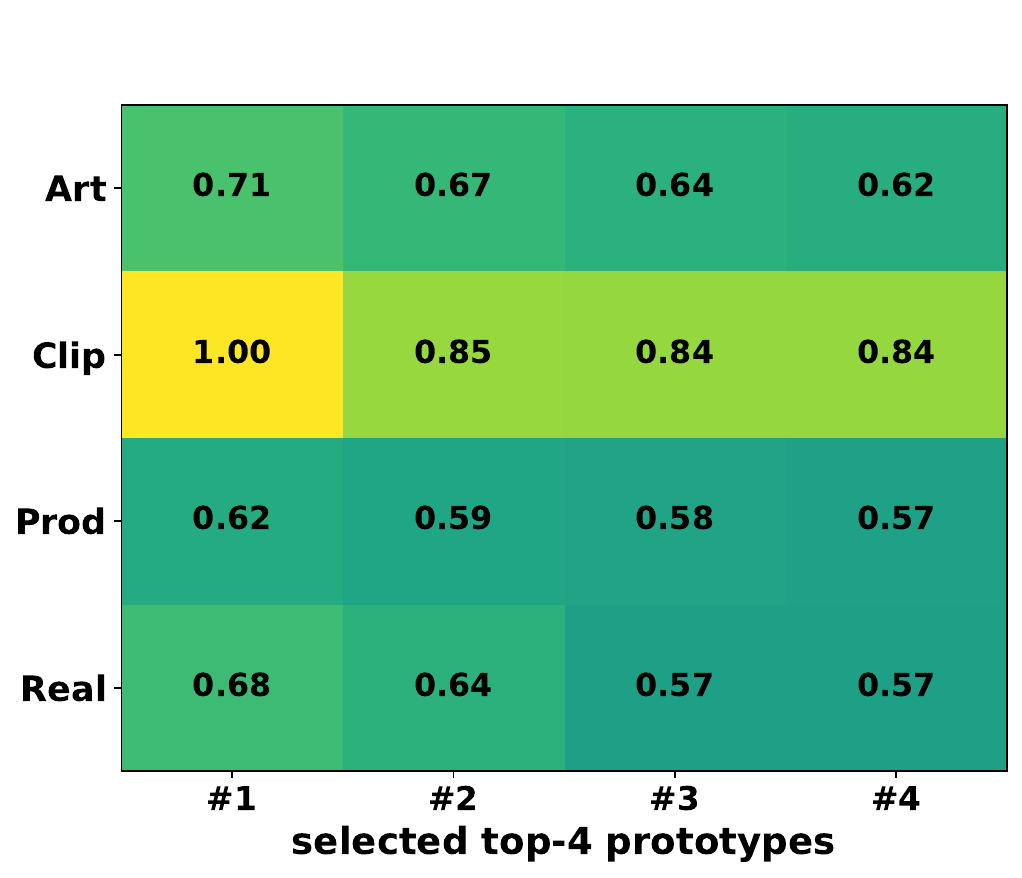} & \decpanel{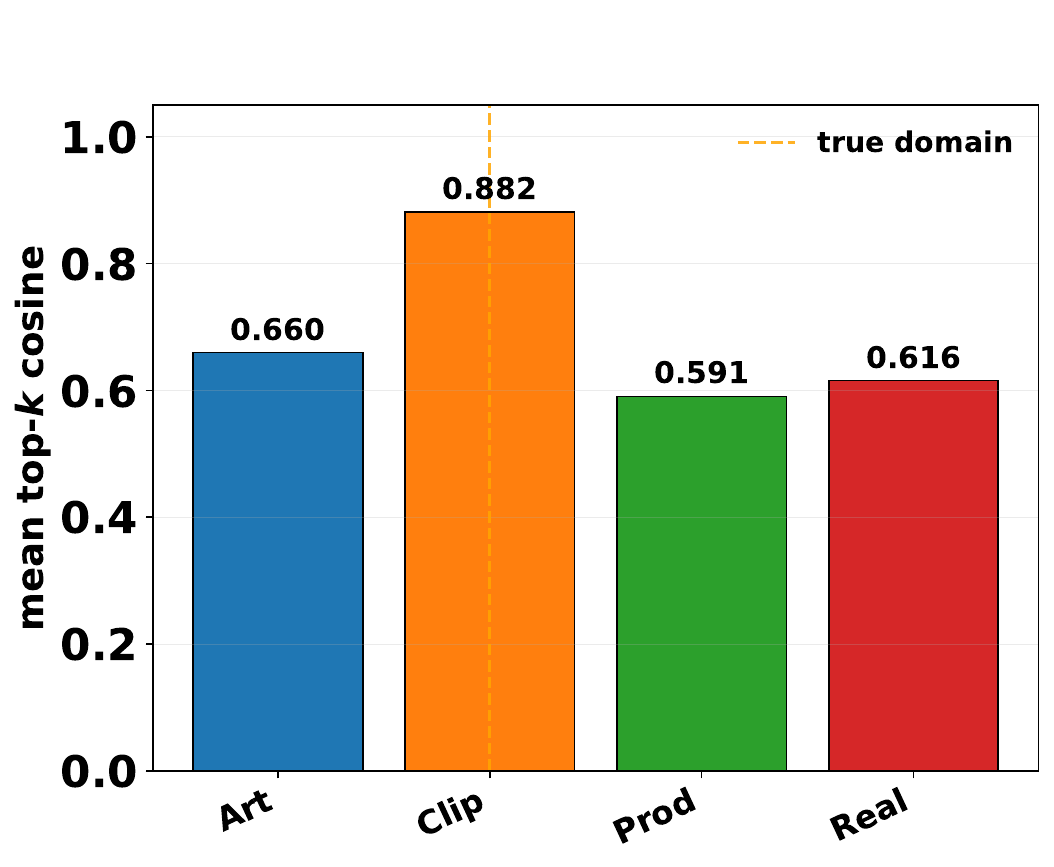} \\
{\tiny\shortstack[r]{Office-Home\\(err.)}} & \decpanel{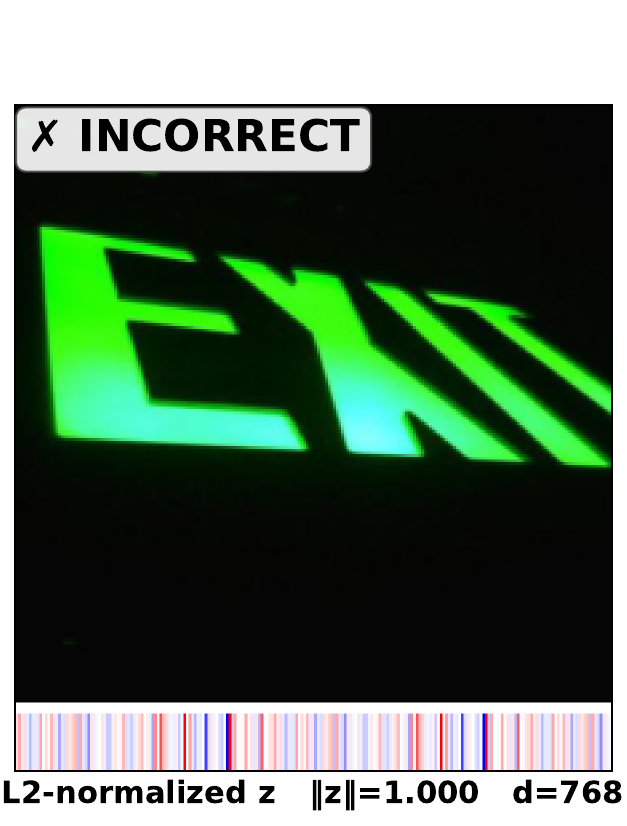} & \decpanel{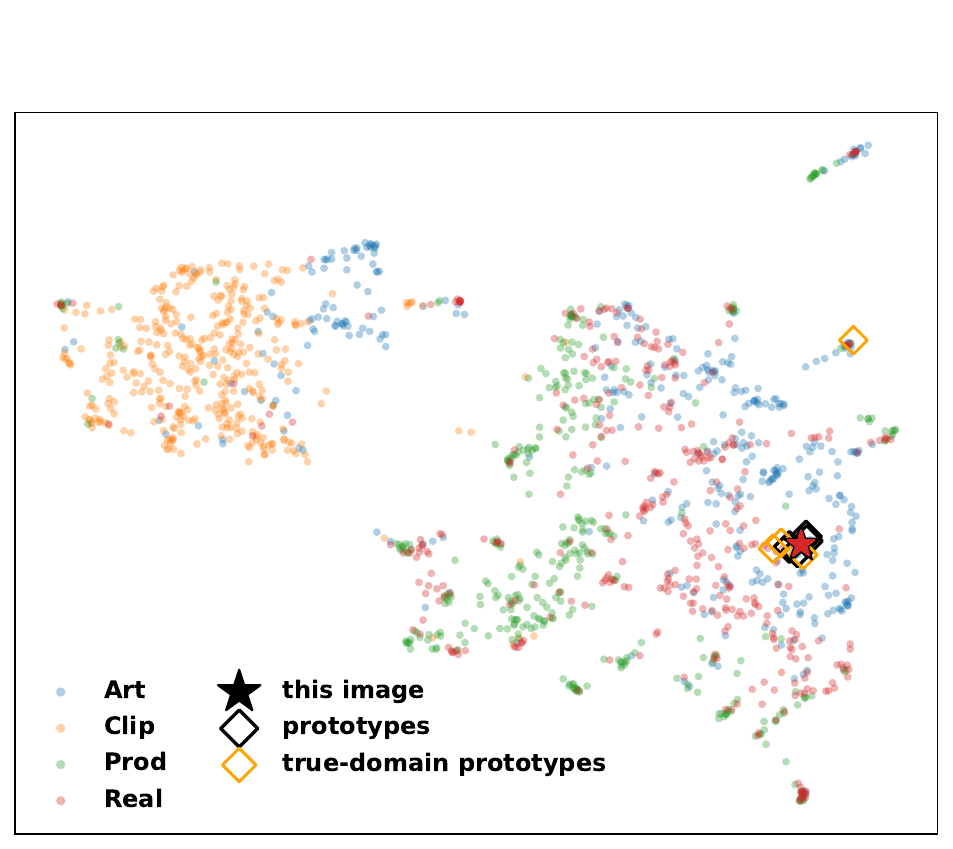} & \decpanel{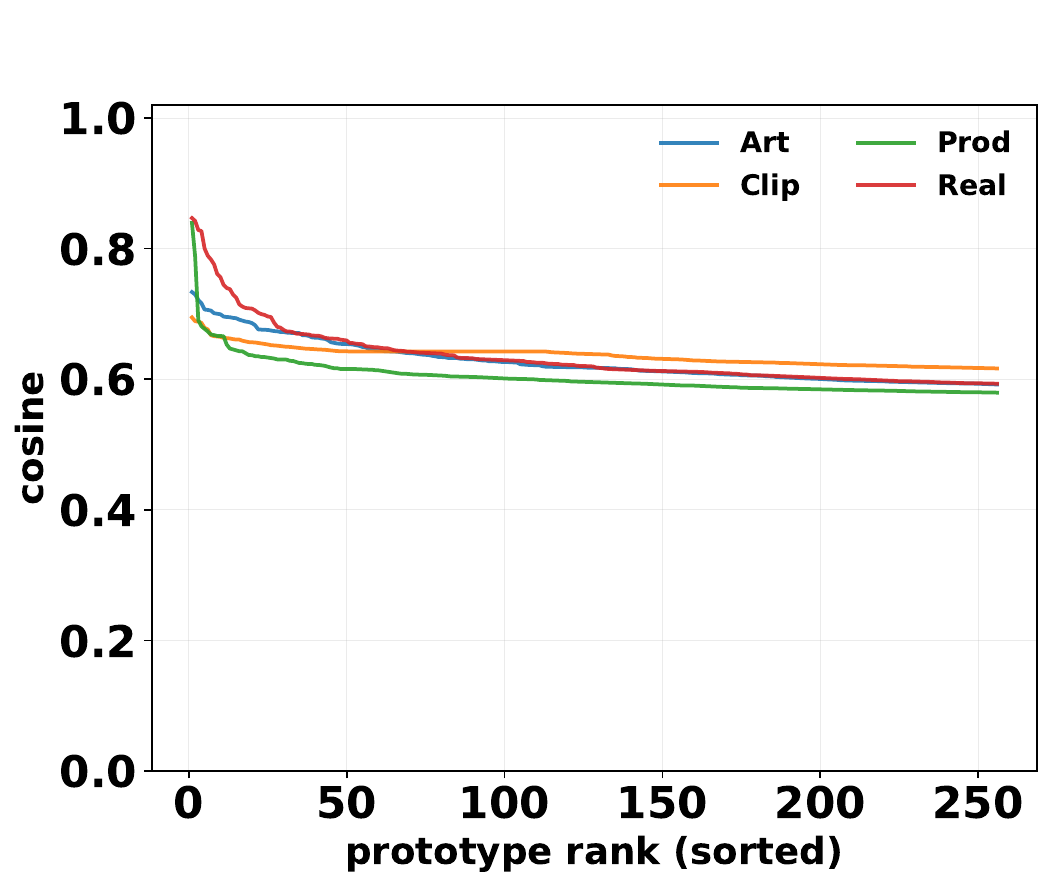} & \decpanel{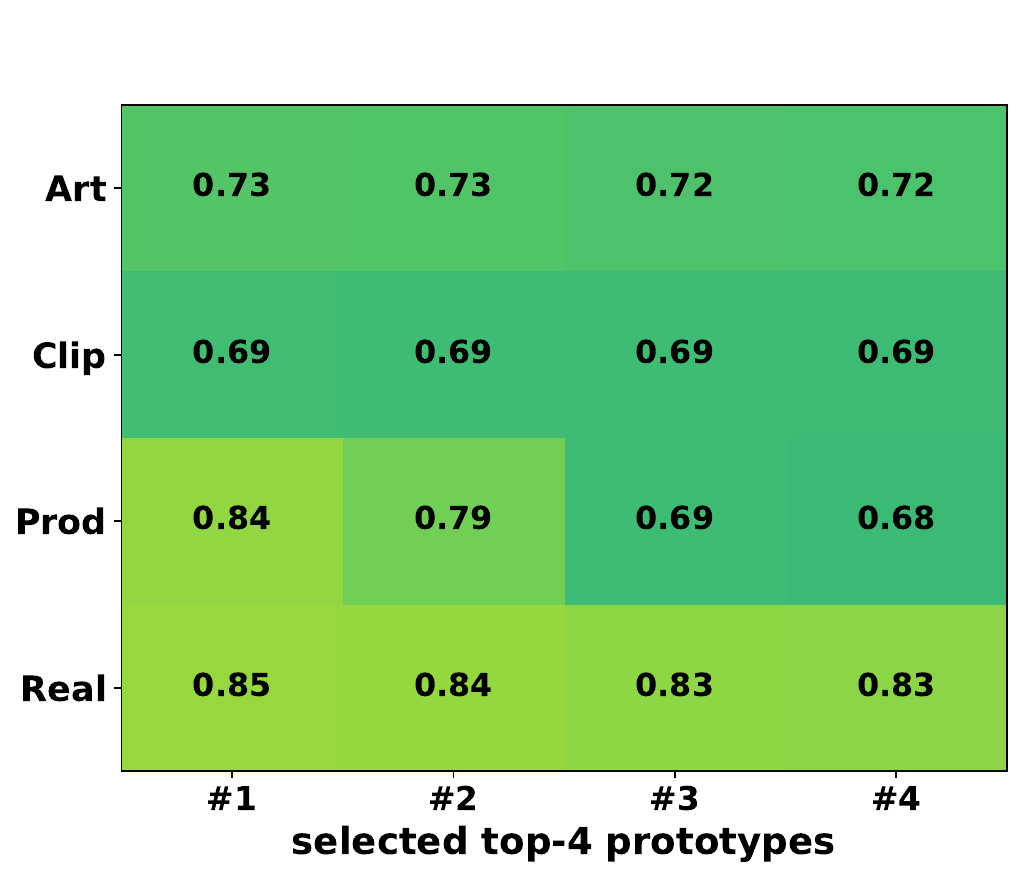} & \decpanel{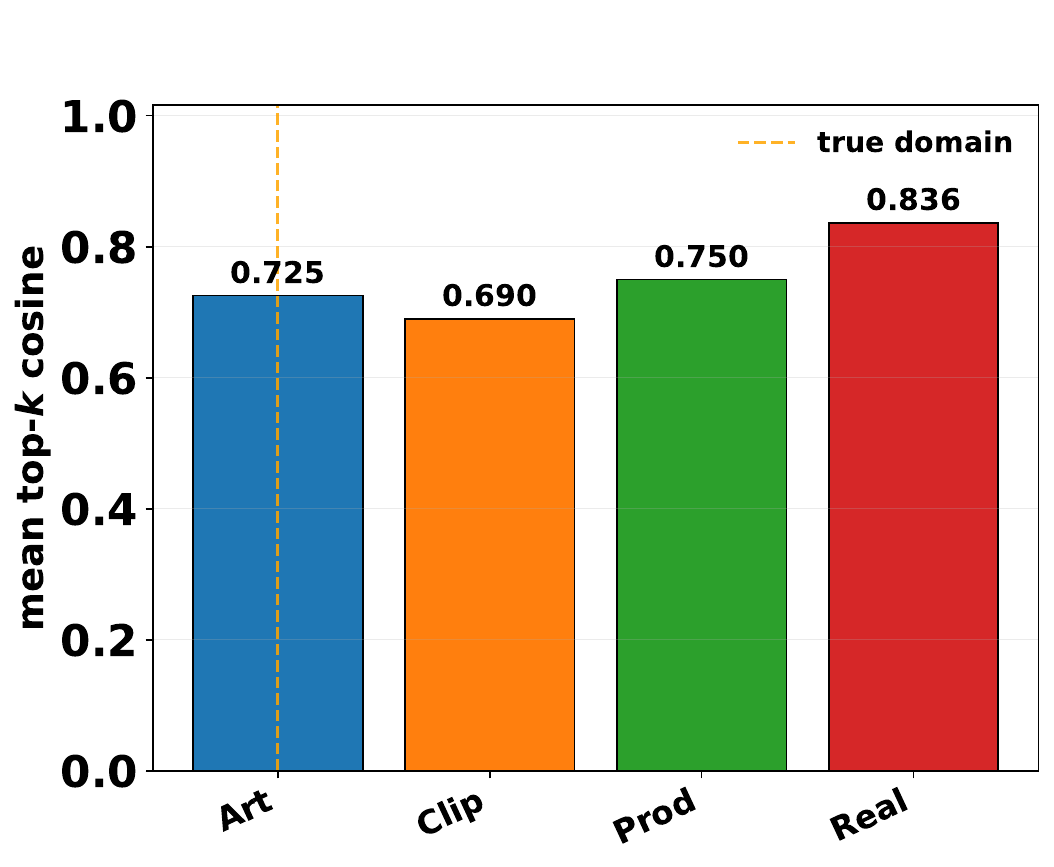} \\
\end{tabular}
\caption{End-to-end kNN-DSC router decision trace on one correct and one
incorrect evaluation image per dataset (Part~1 of~3: DomainNet,
Office-Home). Columns: (1)~input/$\zr$; (2)~UMAP with
prototypes; (3)~per-domain cosine-vs-rank; (4)~top-$k$;
(5)~scores $s_d(\zr)=\mathrm{mean}(\mathrm{top\text{-}}k)$,
$\dhat=\arg\max_d s_d$, true domain dashed. Correct: true domain
dominates; incorrect: a neighbour wins the same aggregation.
Continued on the following pages.}
\label{fig:stage1_decision_trace}
\end{figure*}

\begin{figure*}[t]
\centering
\setlength{\tabcolsep}{2pt}
\renewcommand{\arraystretch}{1.0}
\begin{tabular}{@{}rccccc@{}}
& {\tiny Input / $\zr$} & {\tiny UMAP} & {\tiny Prototype sims.} & {\tiny Top-$k$} & {\tiny Domain scores} \\
{\tiny\shortstack[r]{PACS\\(corr.)}} & \decpanel{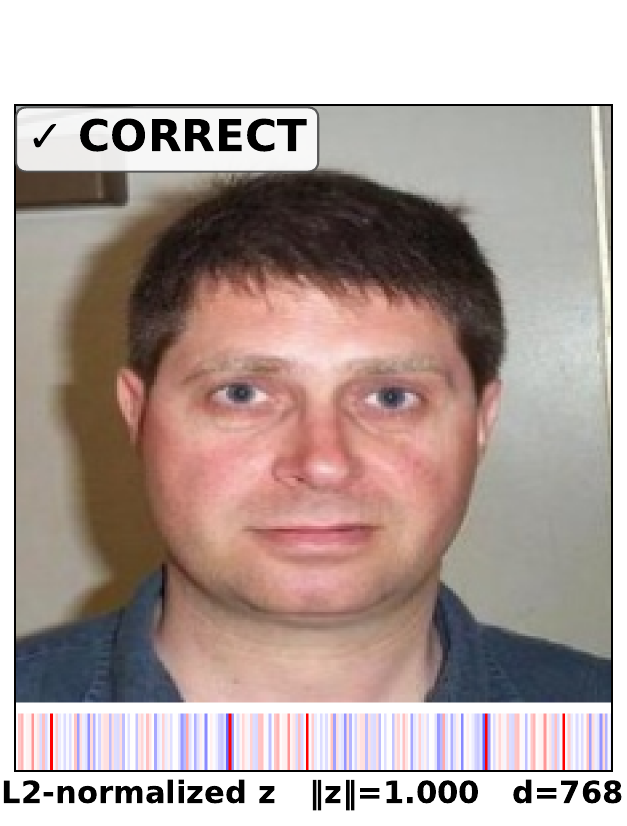} & \decpanel{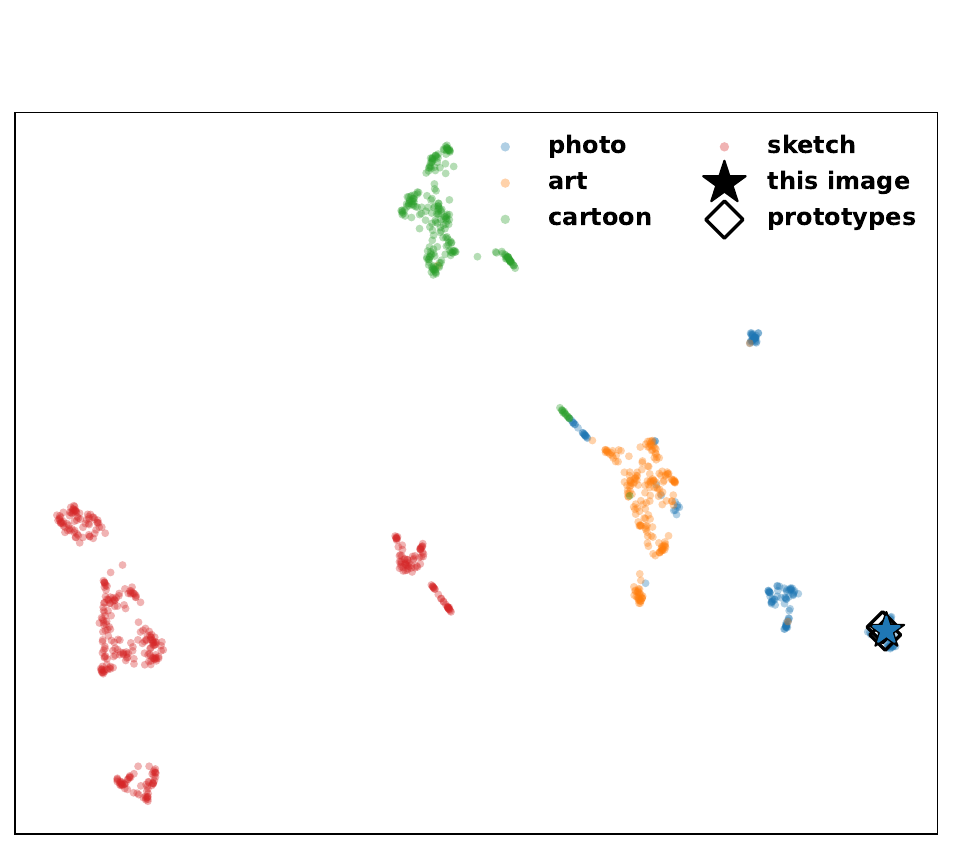} & \decpanel{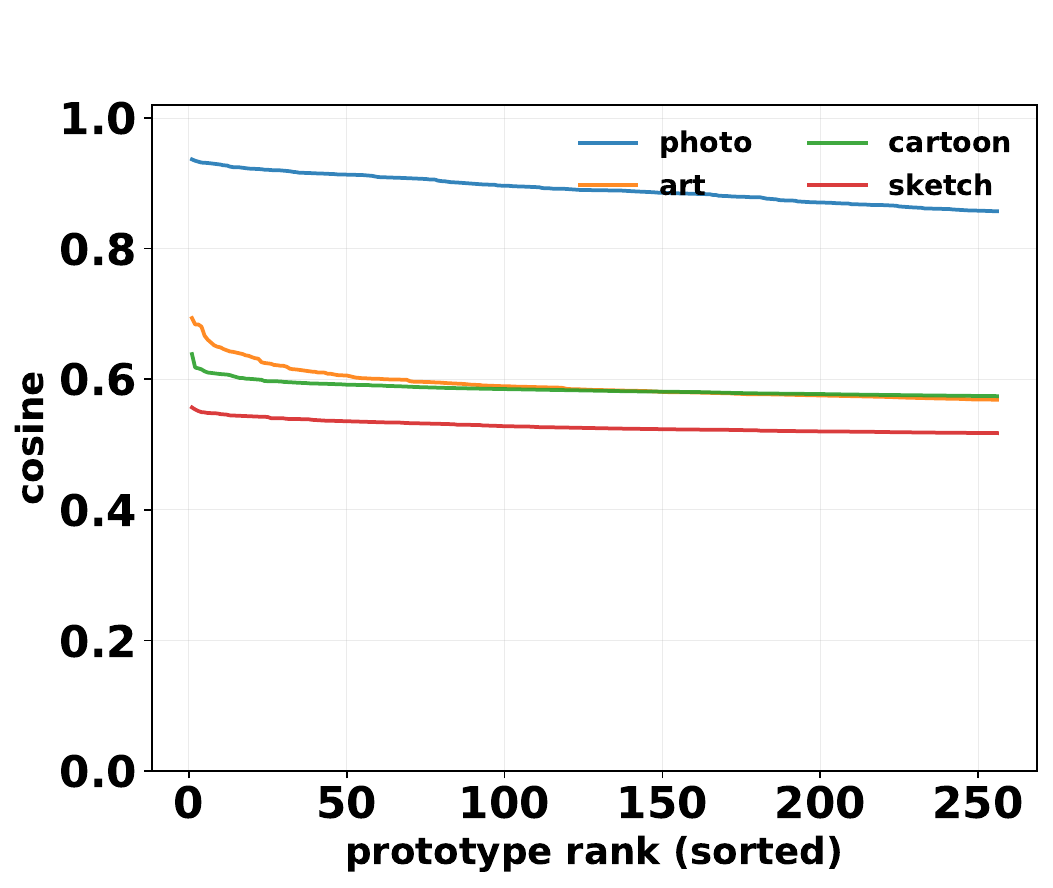} & \decpanel{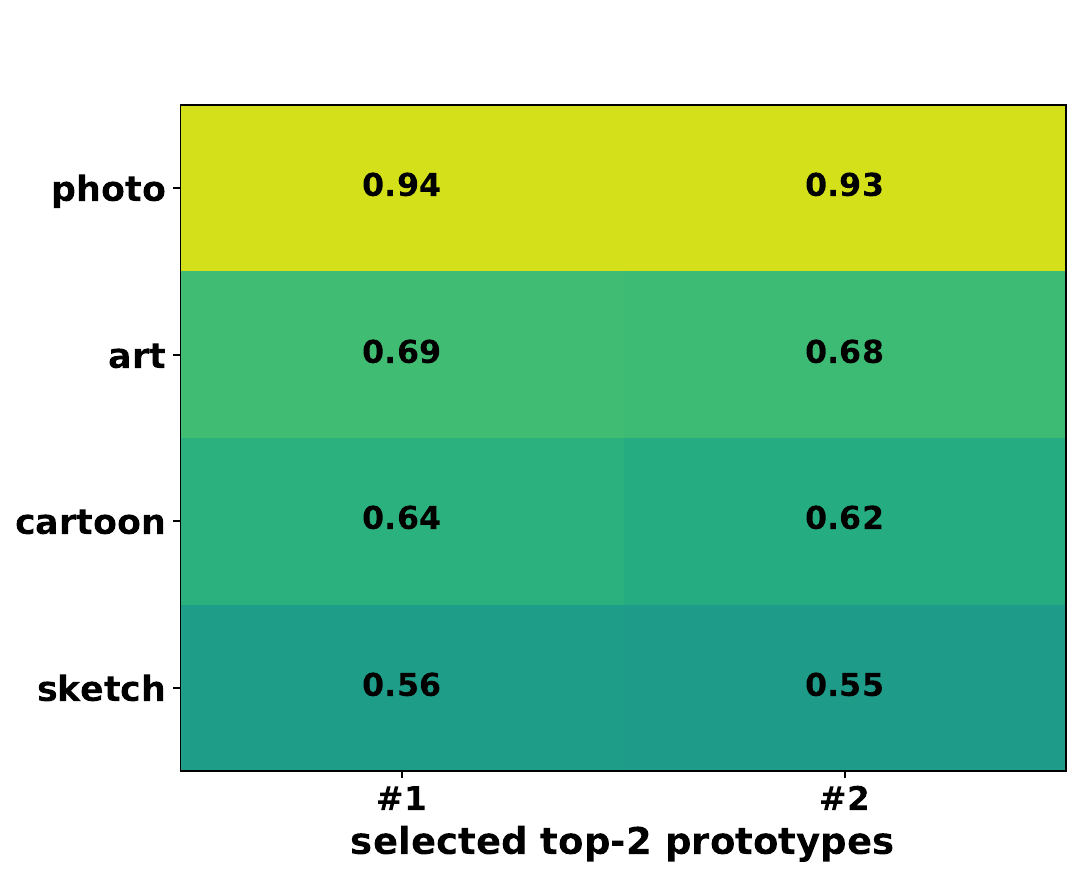} & \decpanel{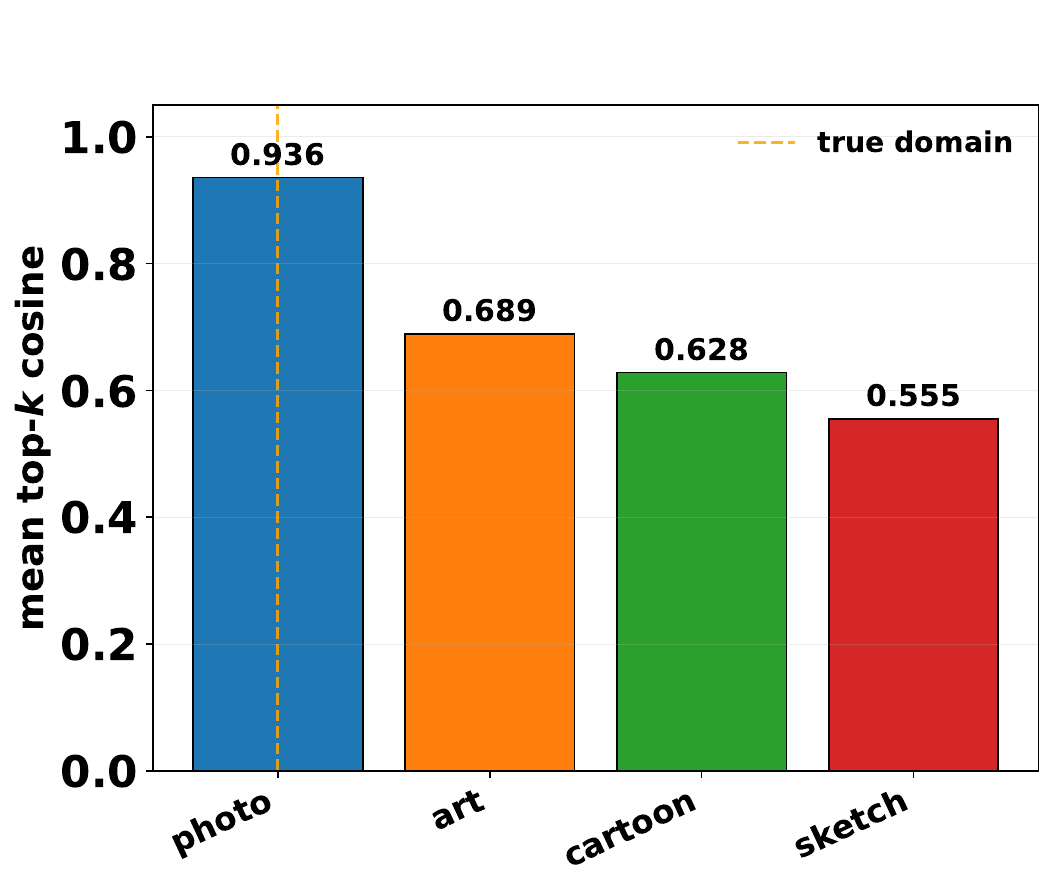} \\
{\tiny\shortstack[r]{PACS\\(err.)}} & \decpanel{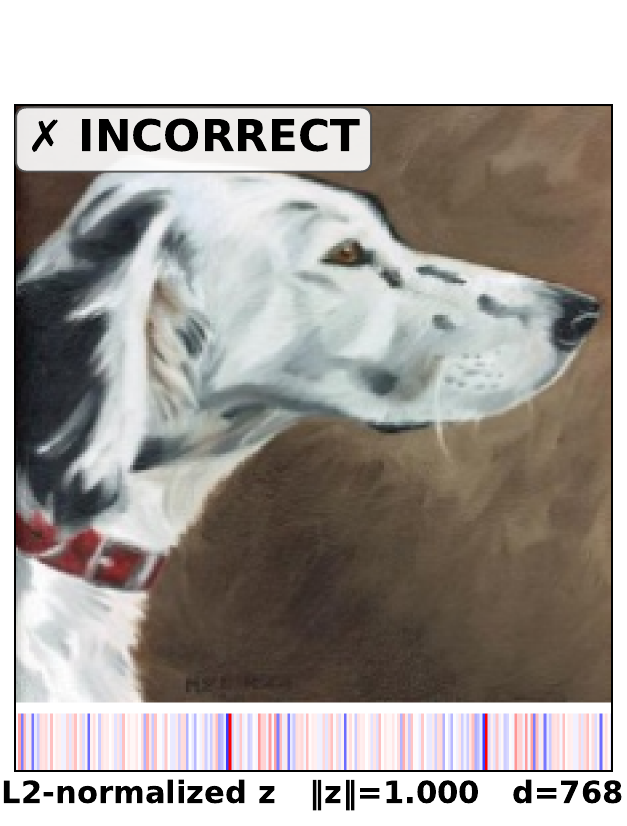} & \decpanel{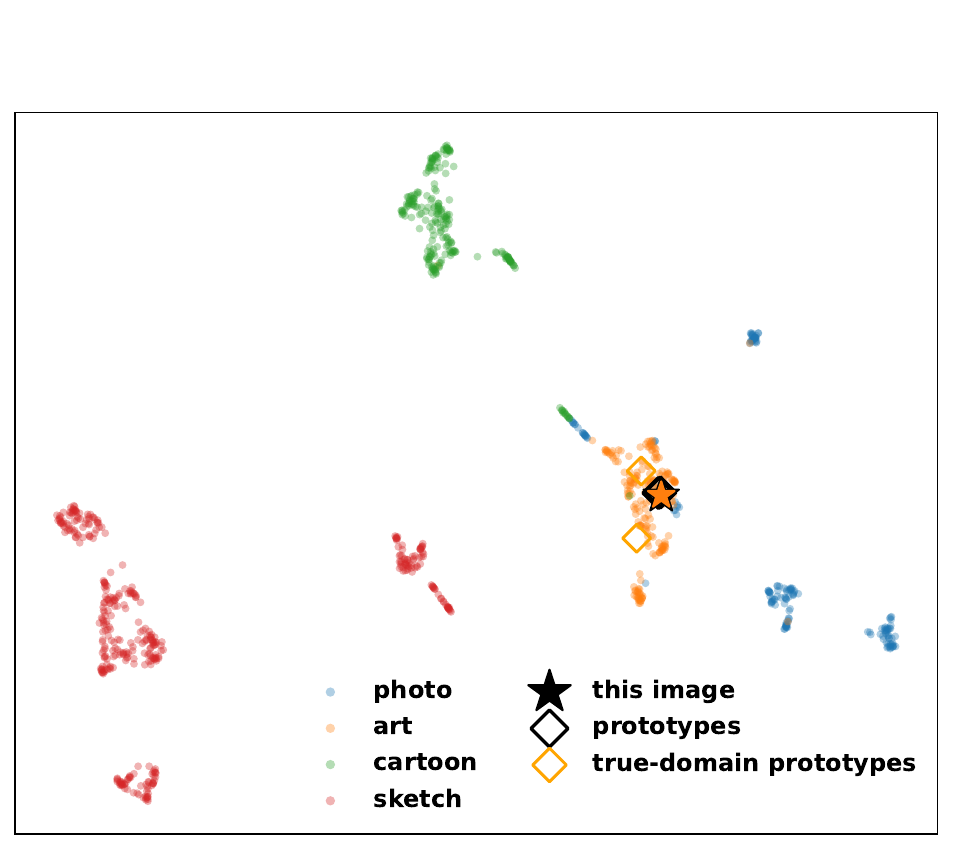} & \decpanel{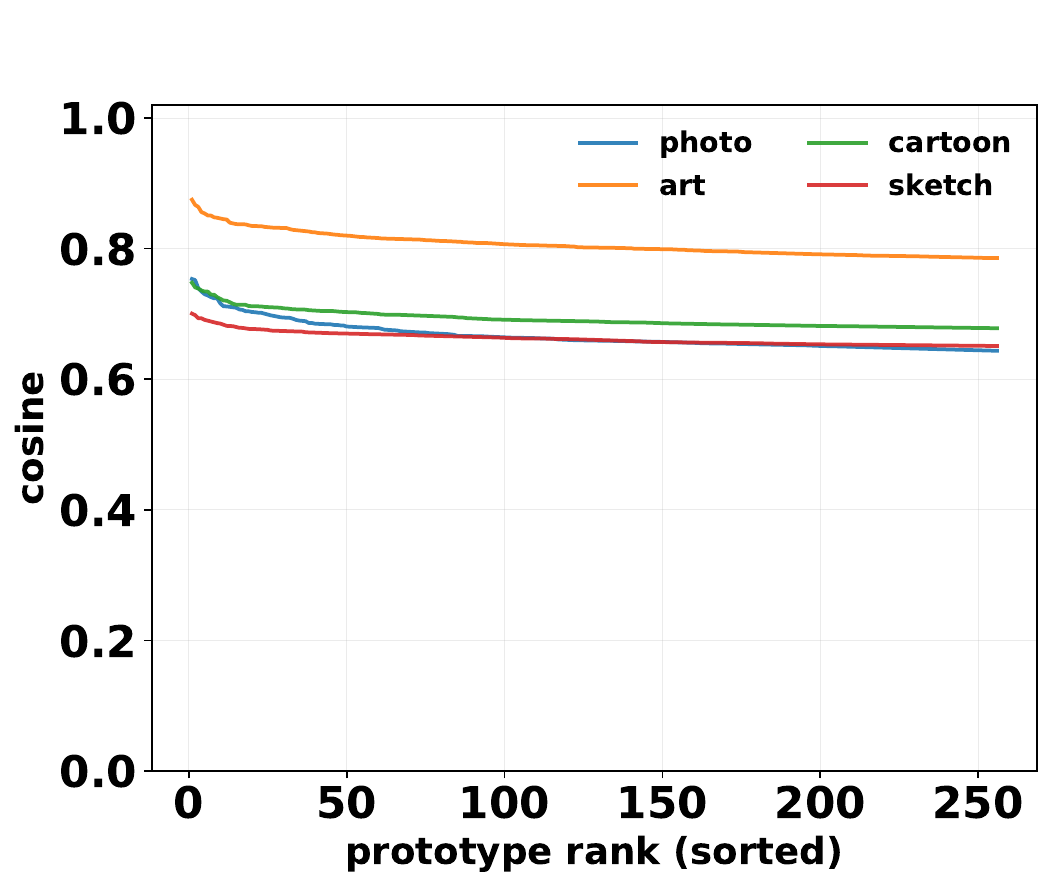} & \decpanel{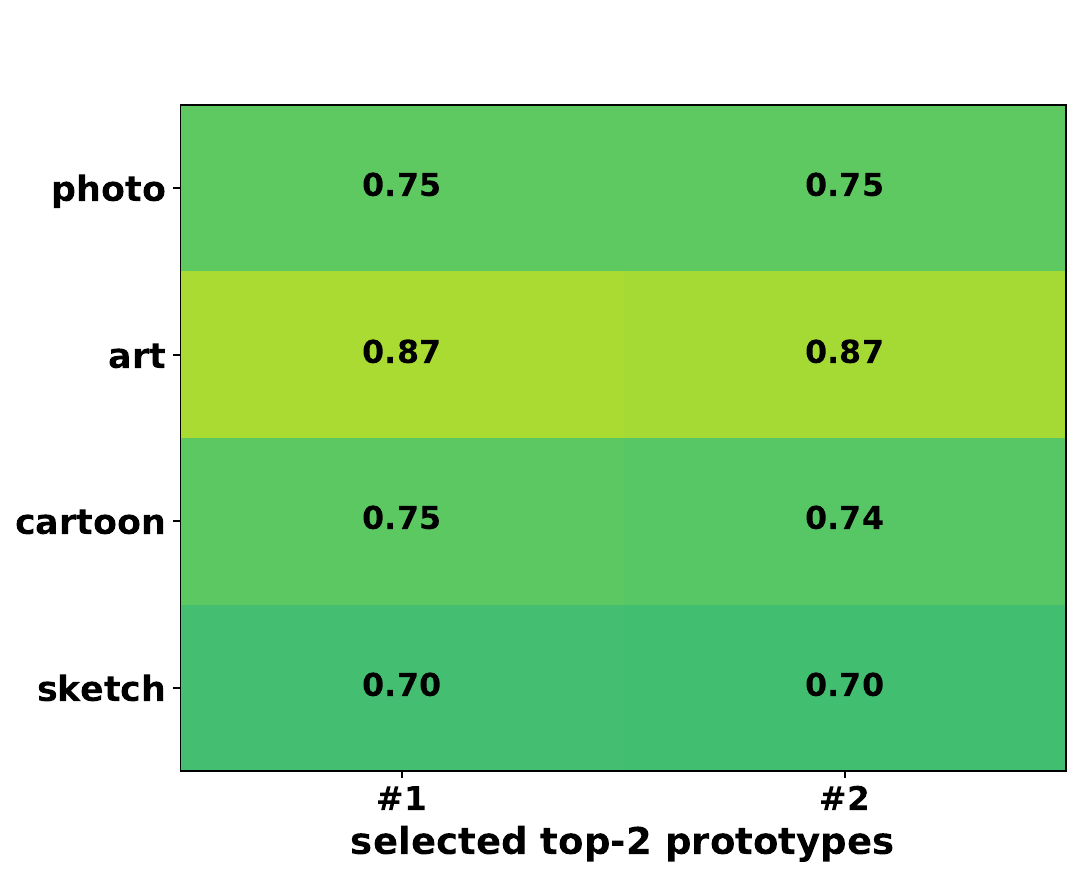} & \decpanel{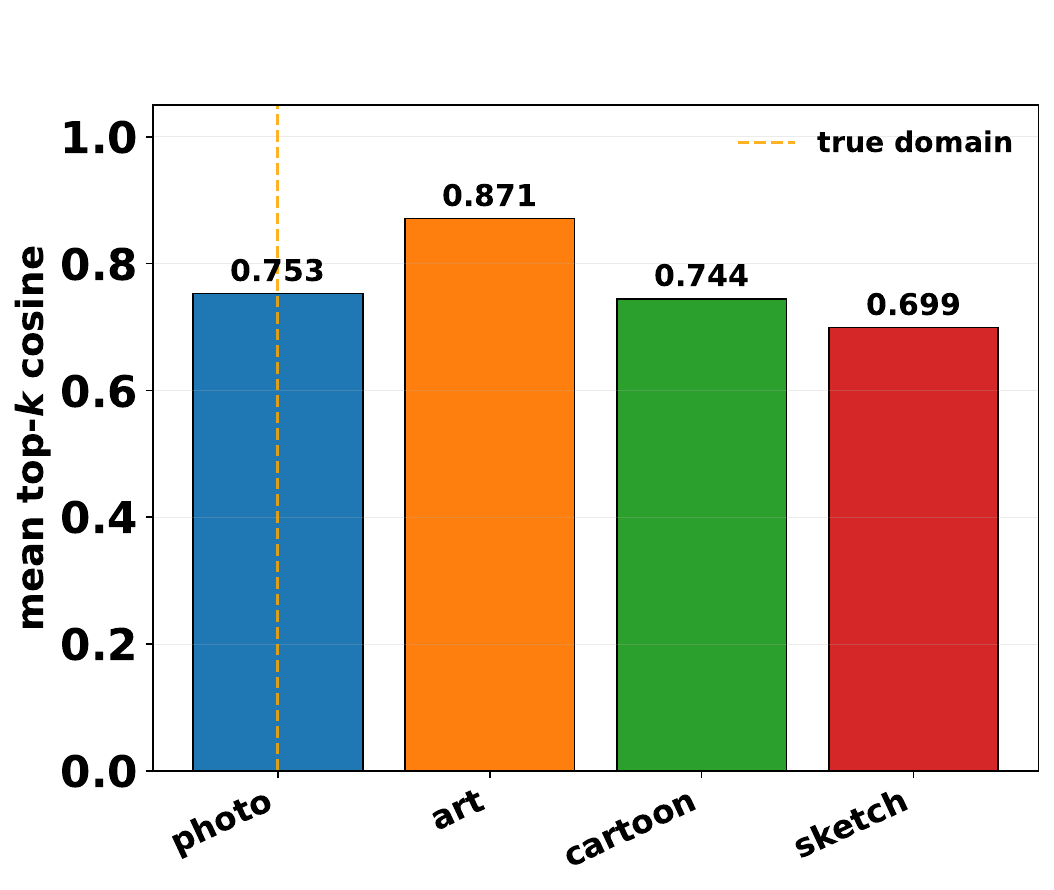} \\
{\tiny\shortstack[r]{VLCS\\(corr.)}} & \decpanel{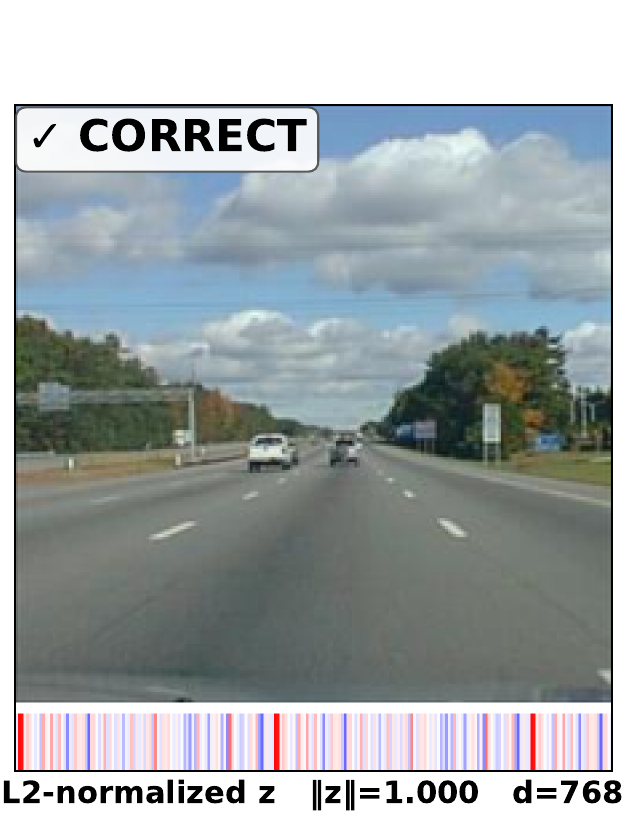} & \decpanel{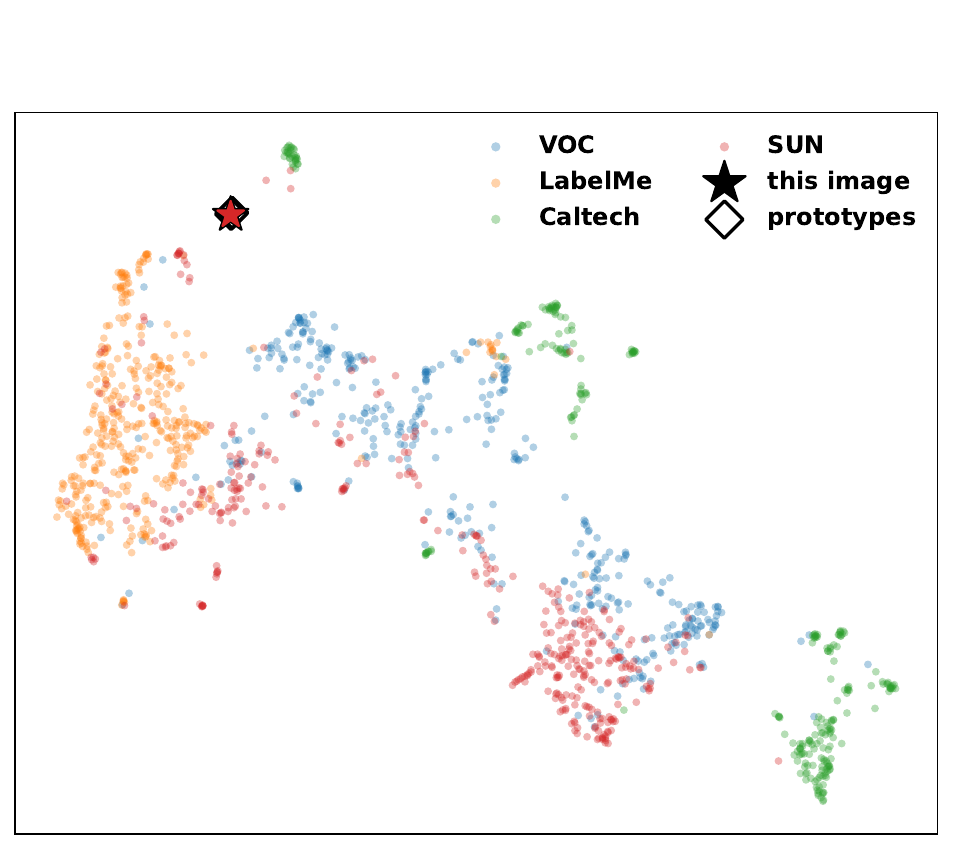} & \decpanel{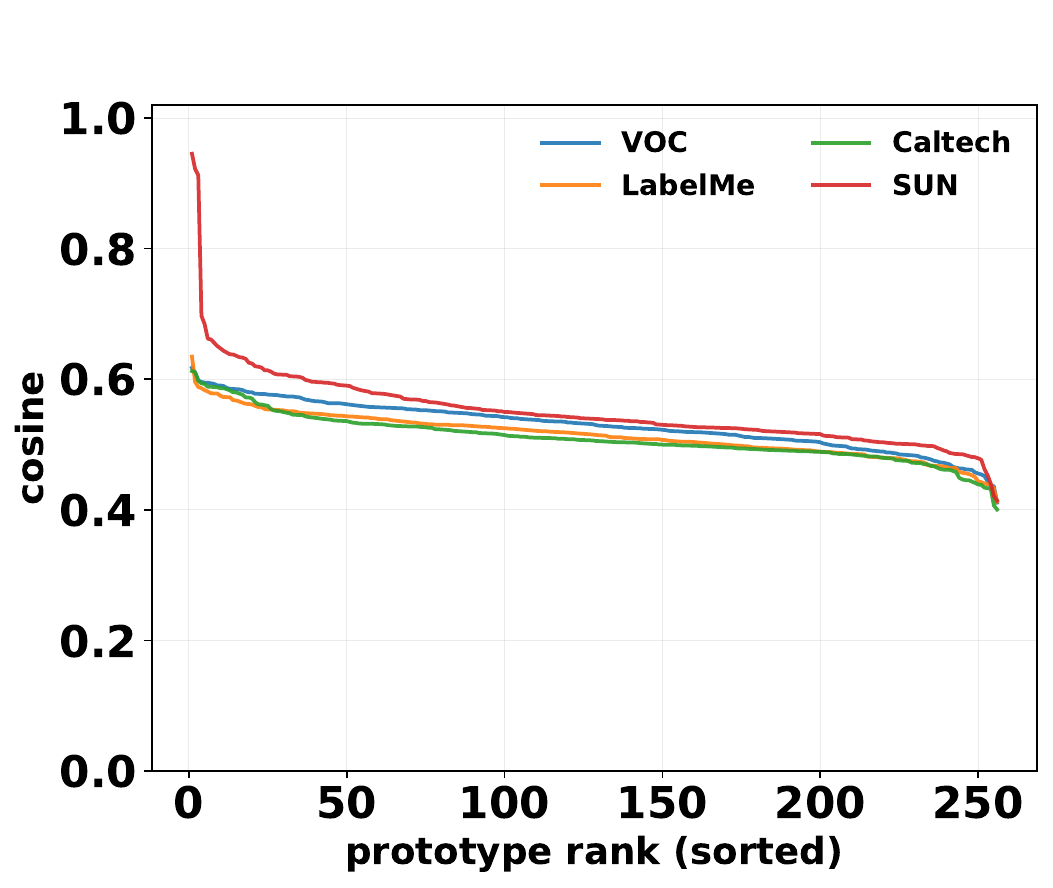} & \decpanel{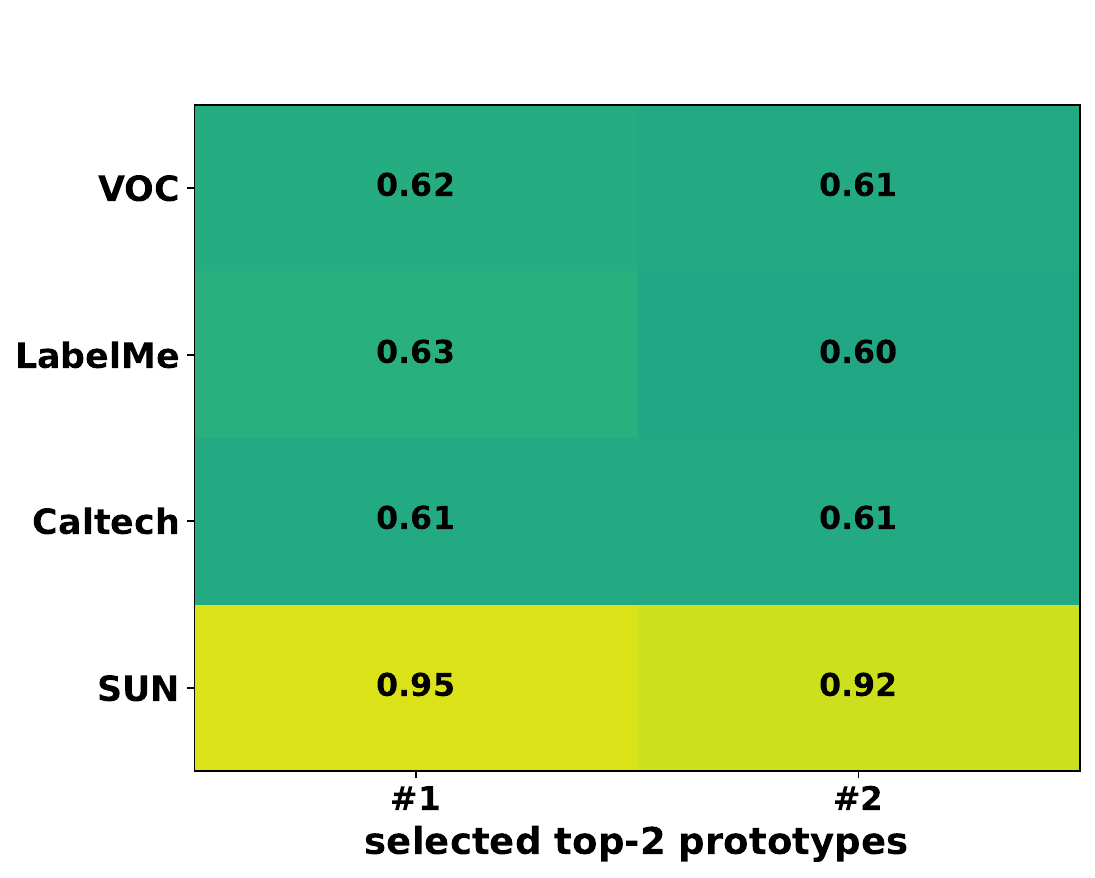} & \decpanel{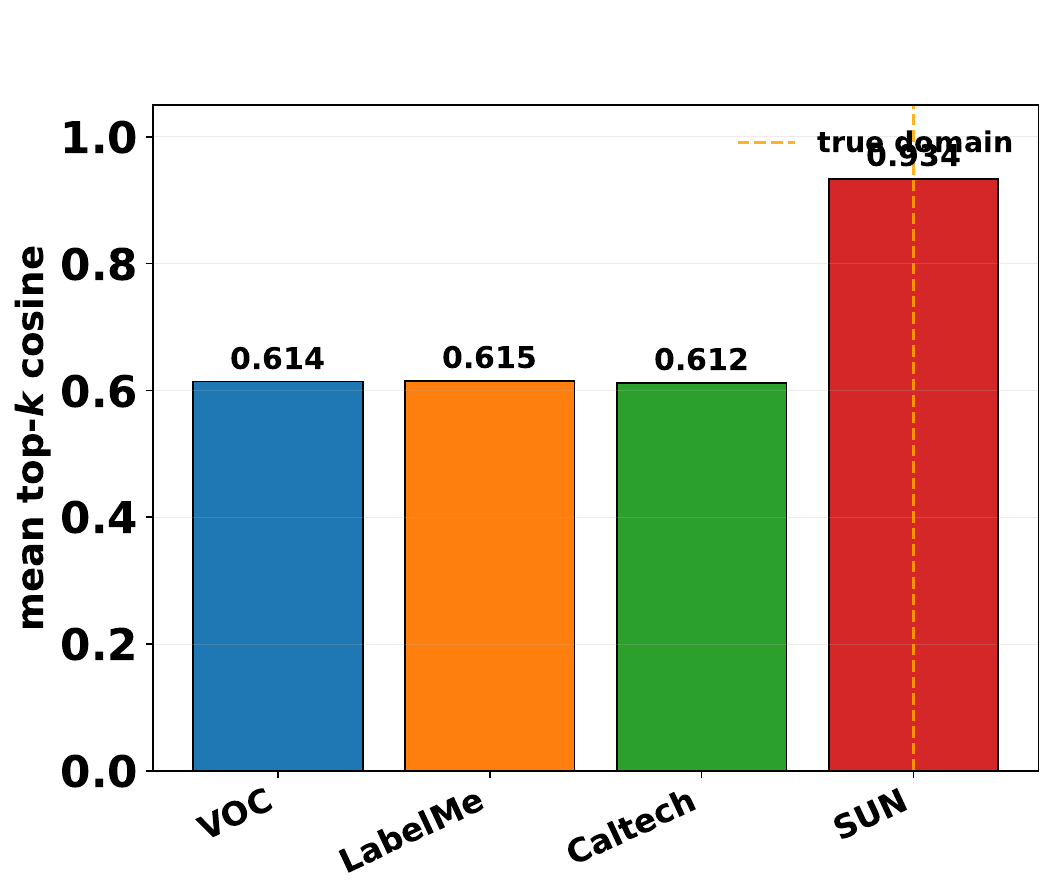} \\
{\tiny\shortstack[r]{VLCS\\(err.)}} & \decpanel{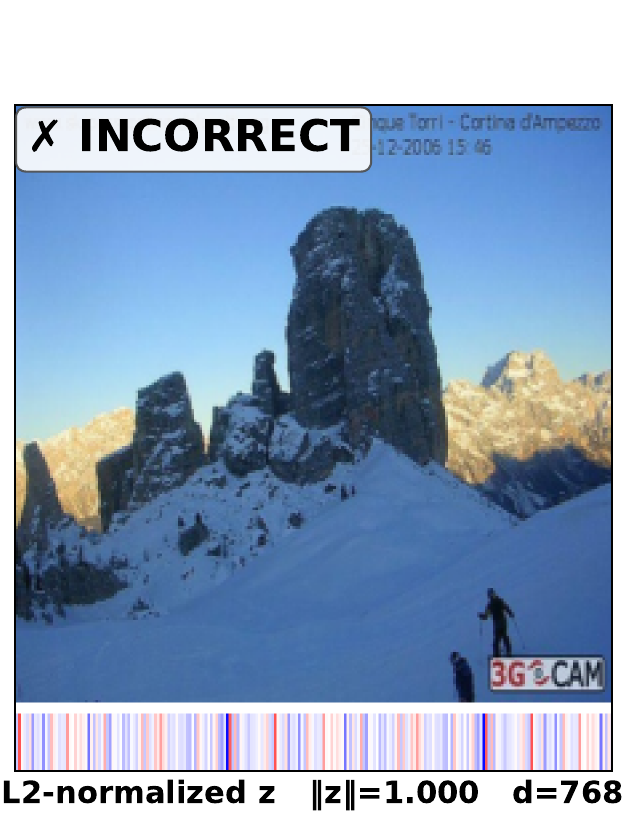} & \decpanel{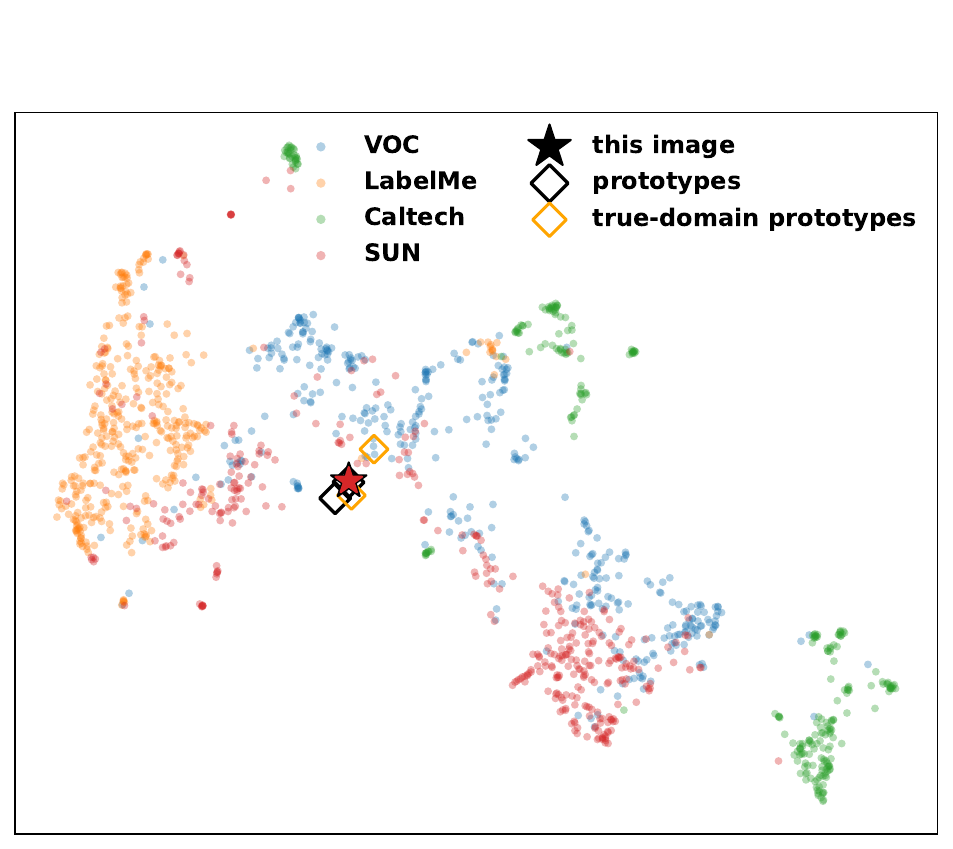} & \decpanel{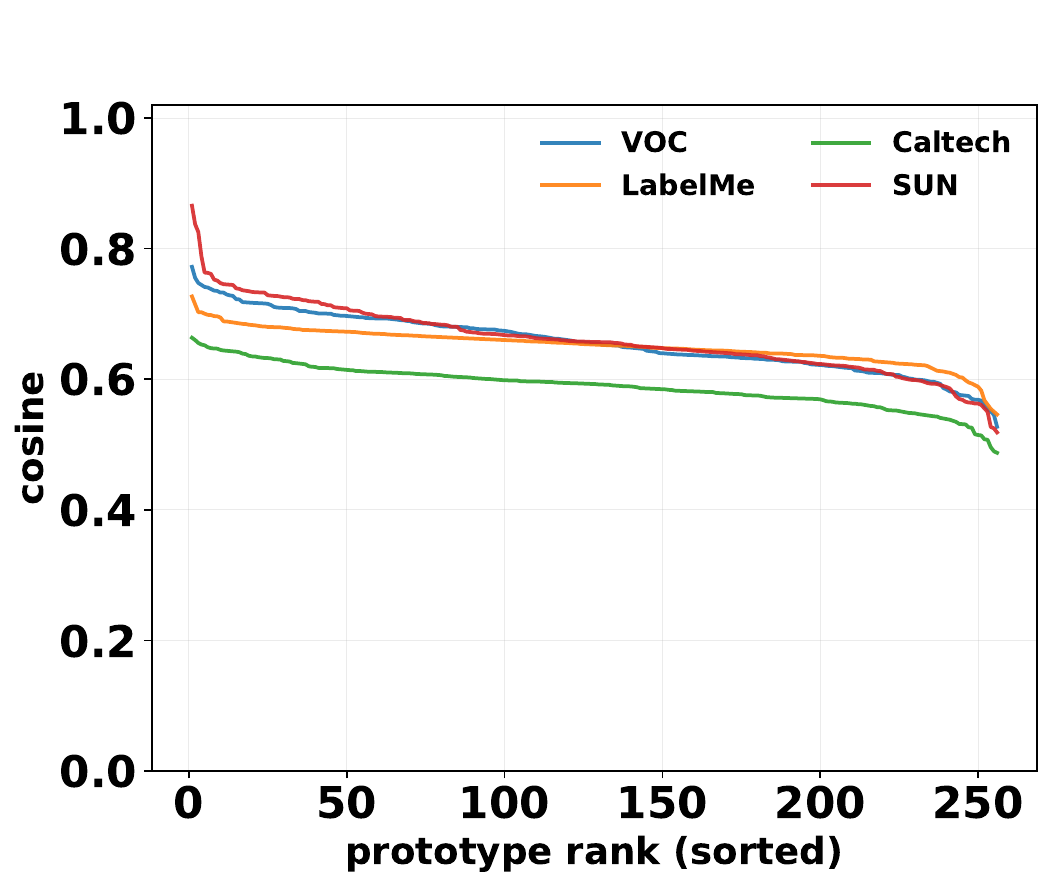} & \decpanel{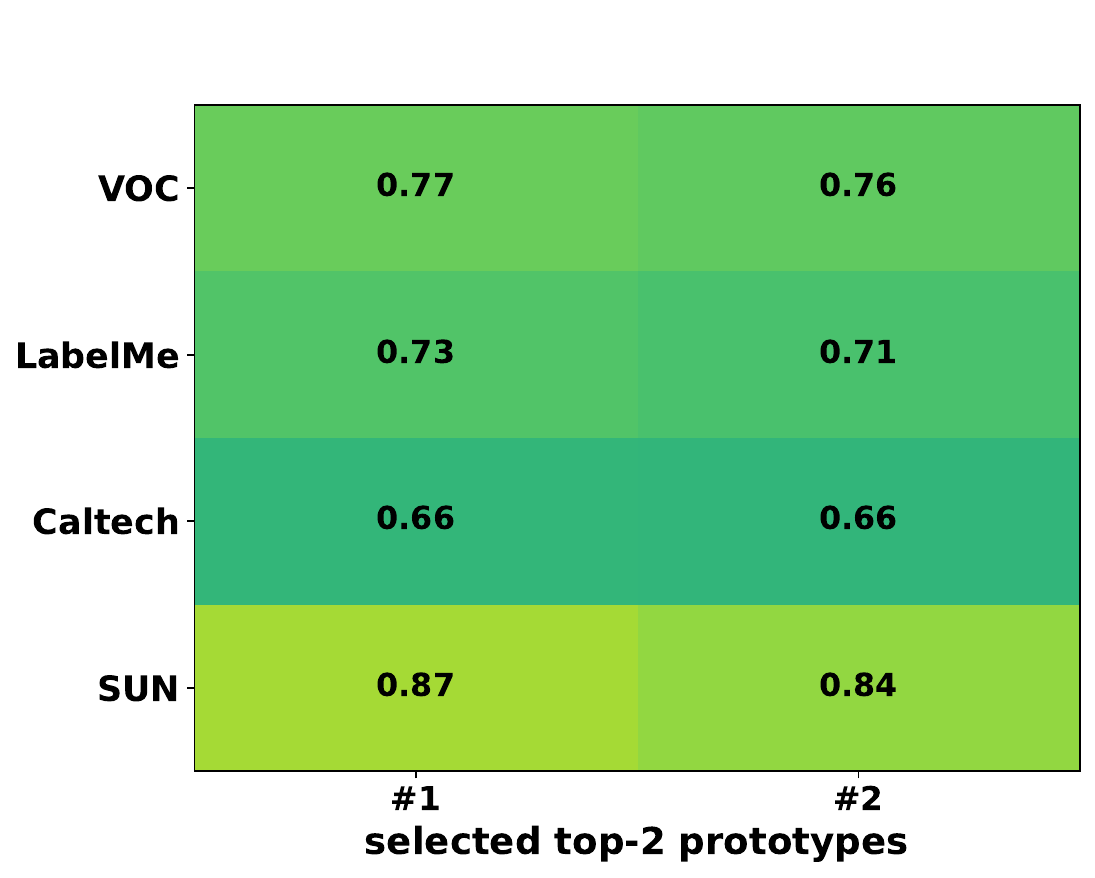} & \decpanel{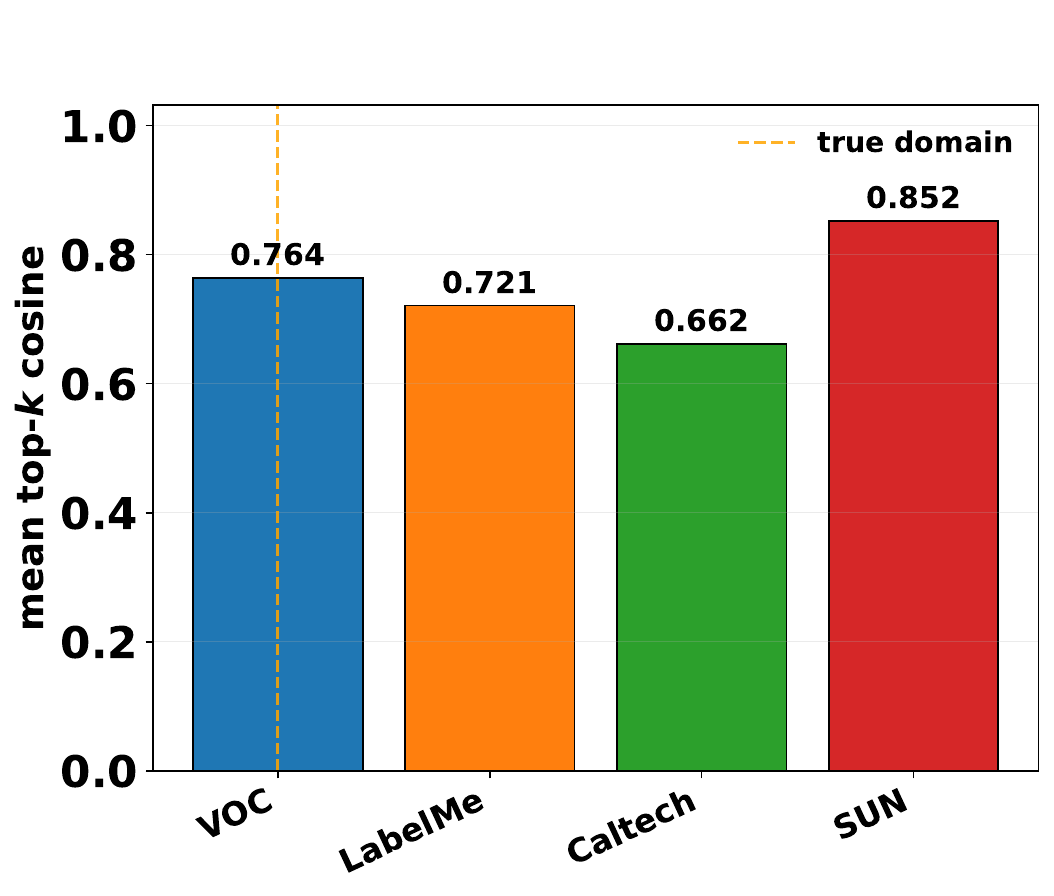} \\
\end{tabular}
\caption{Decision-trace figure continued (Part~2 of~3: PACS,
VLCS). Same column layout as Fig.~\ref{fig:stage1_decision_trace}.}
\label{fig:stage1_decision_trace_p2}
\end{figure*}

\begin{figure*}[t]
\centering
\setlength{\tabcolsep}{2pt}
\renewcommand{\arraystretch}{1.0}
\begin{tabular}{@{}rccccc@{}}
& {\tiny Input / $\zr$} & {\tiny UMAP} & {\tiny Prototype sims.} & {\tiny Top-$k$} & {\tiny Domain scores} \\
{\tiny\shortstack[r]{TerraIncog.\\(corr.)}} & \decpanel{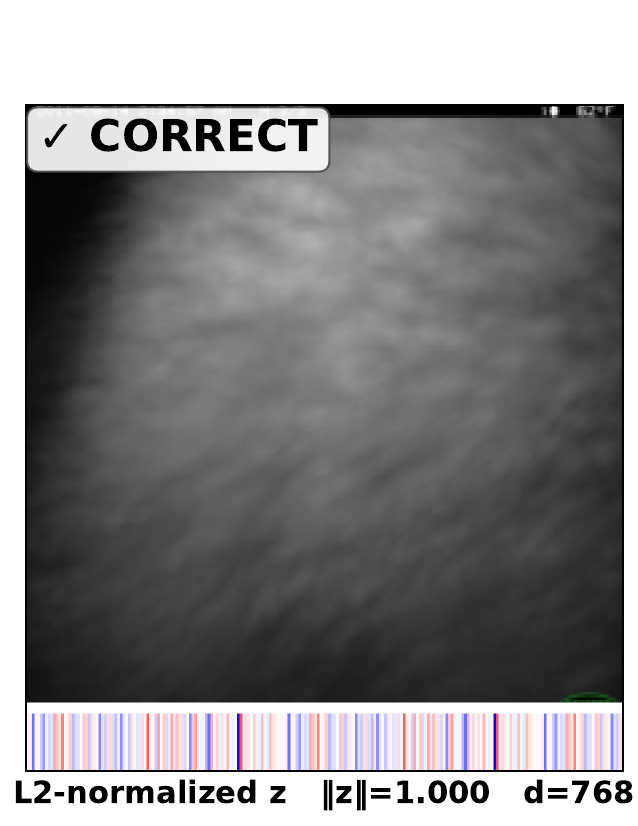} & \decpanel{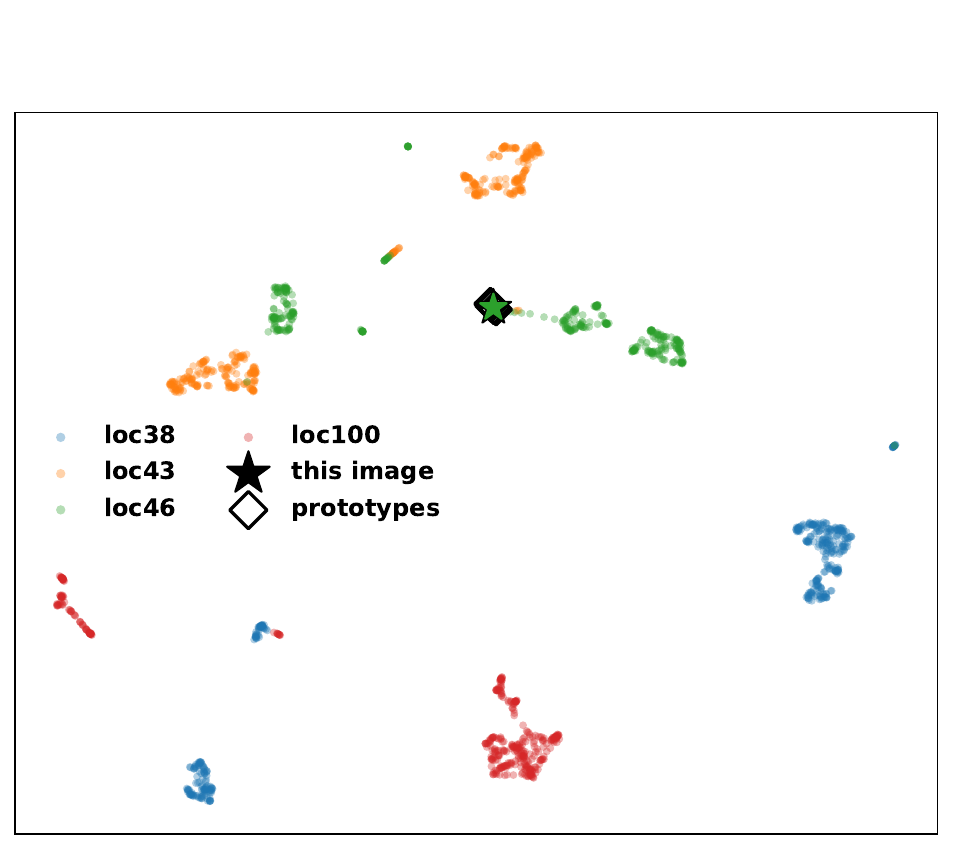} & \decpanel{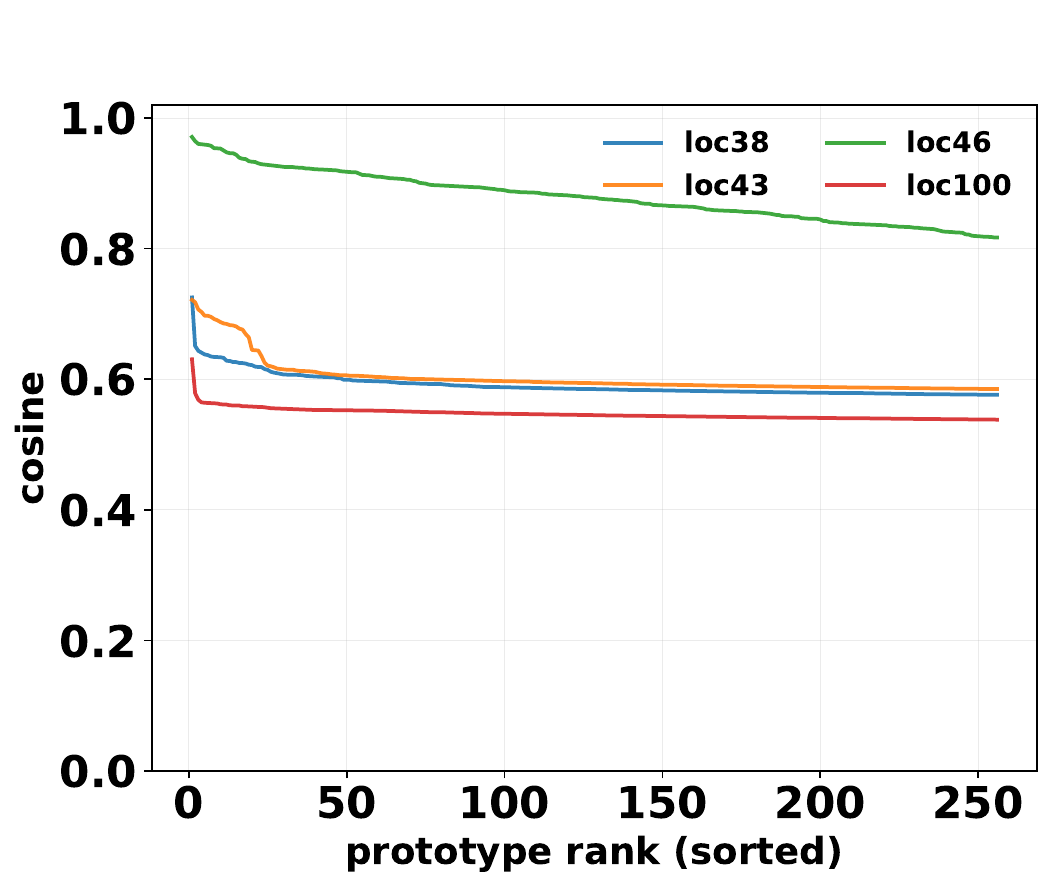} & \decpanel{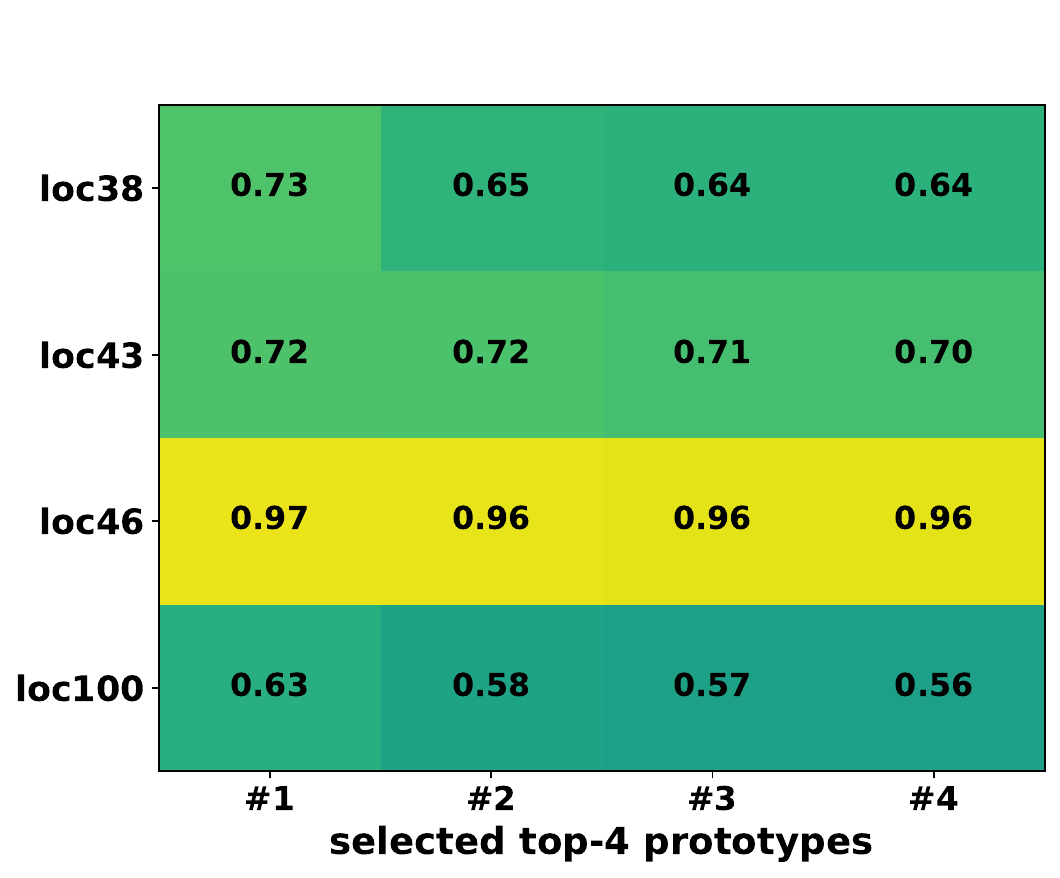} & \decpanel{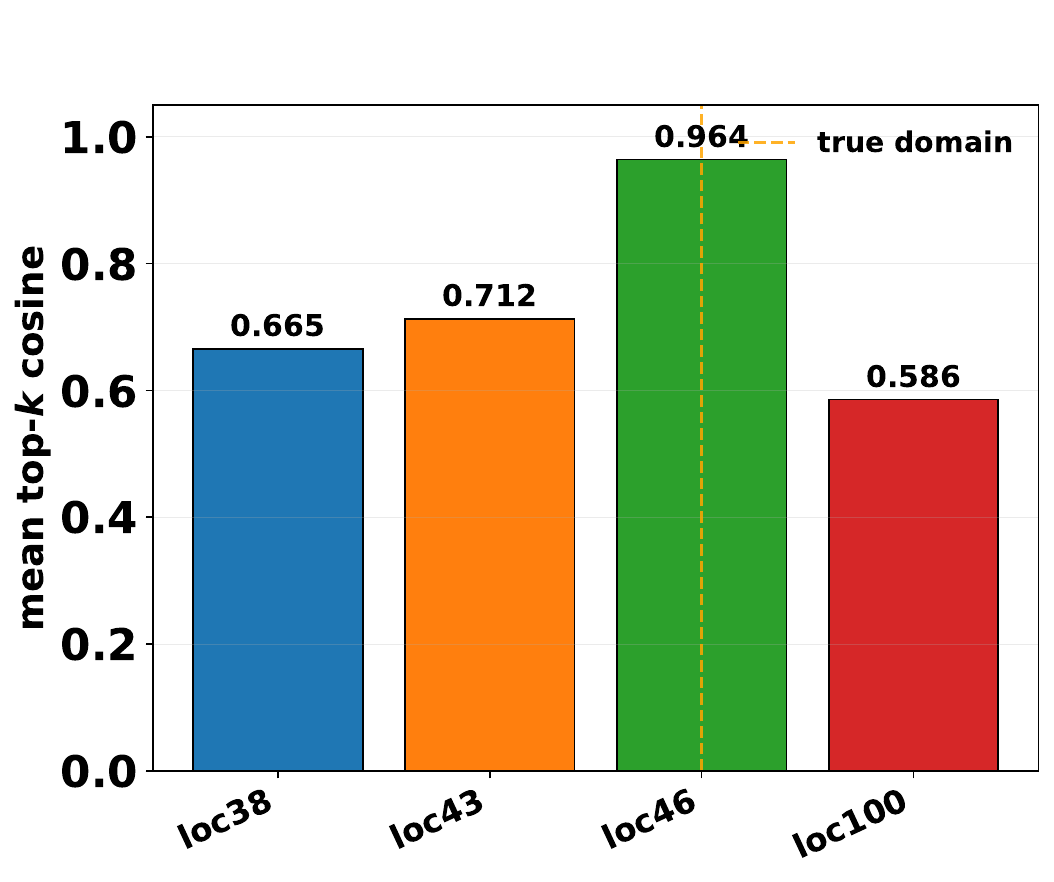} \\
{\tiny\shortstack[r]{TerraIncog.\\(err.)}} & \decpanel{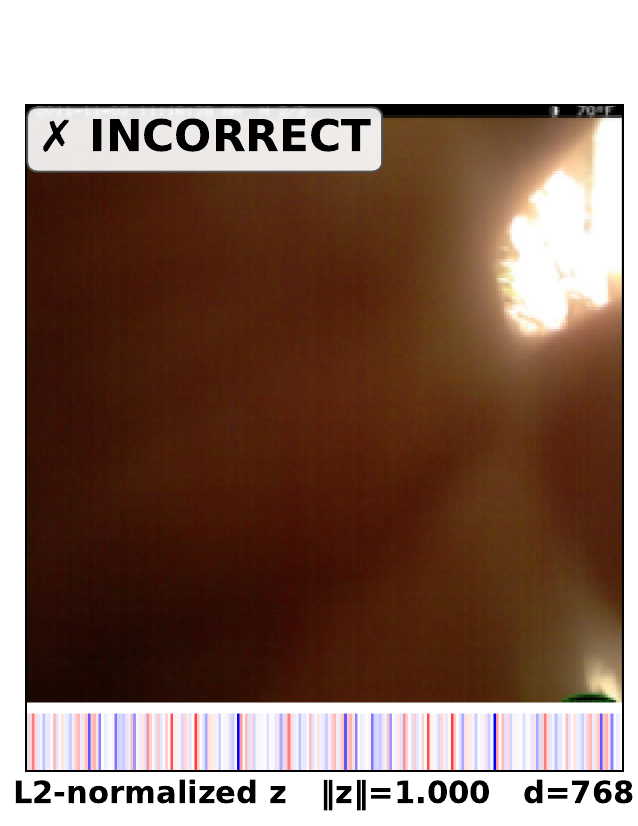} & \decpanel{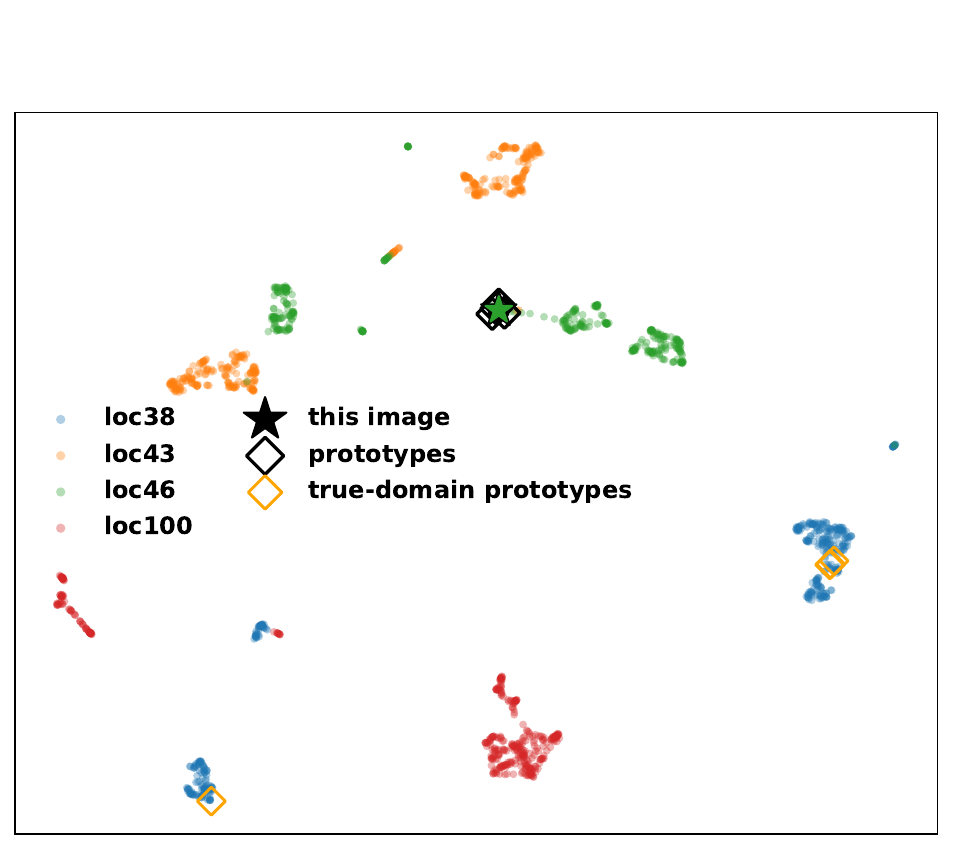} & \decpanel{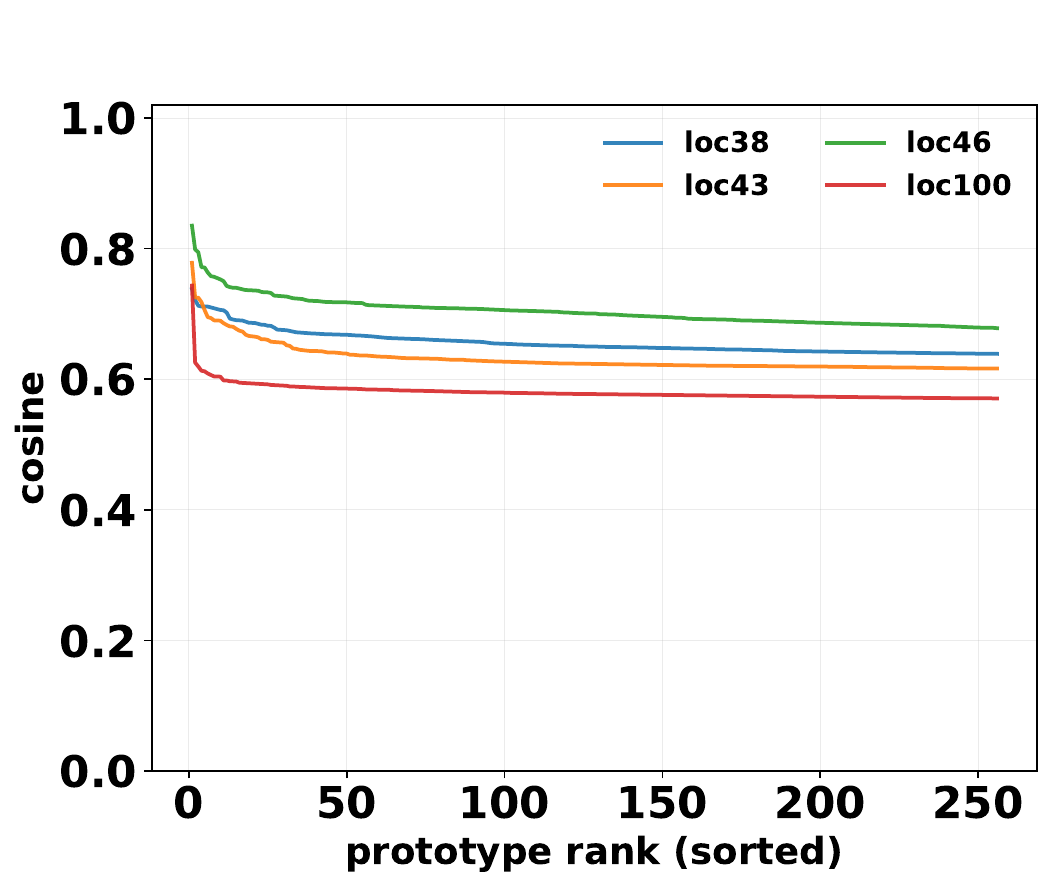} & \decpanel{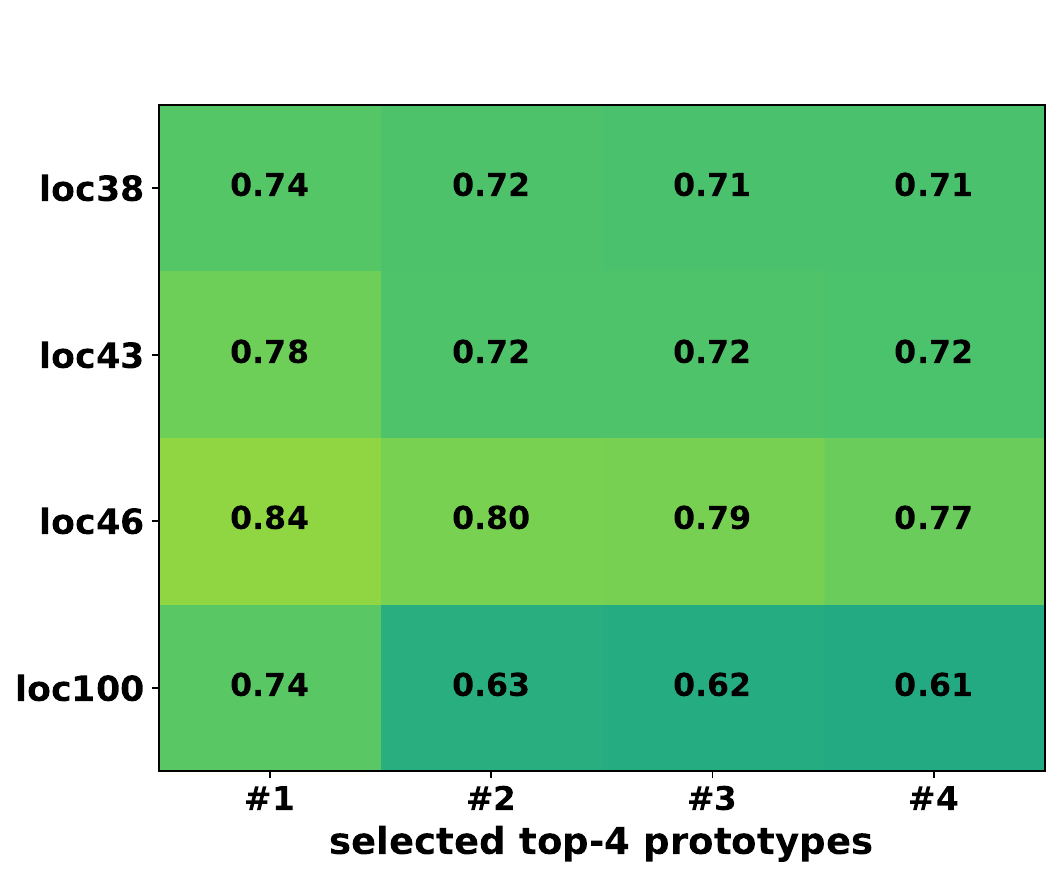} & \decpanel{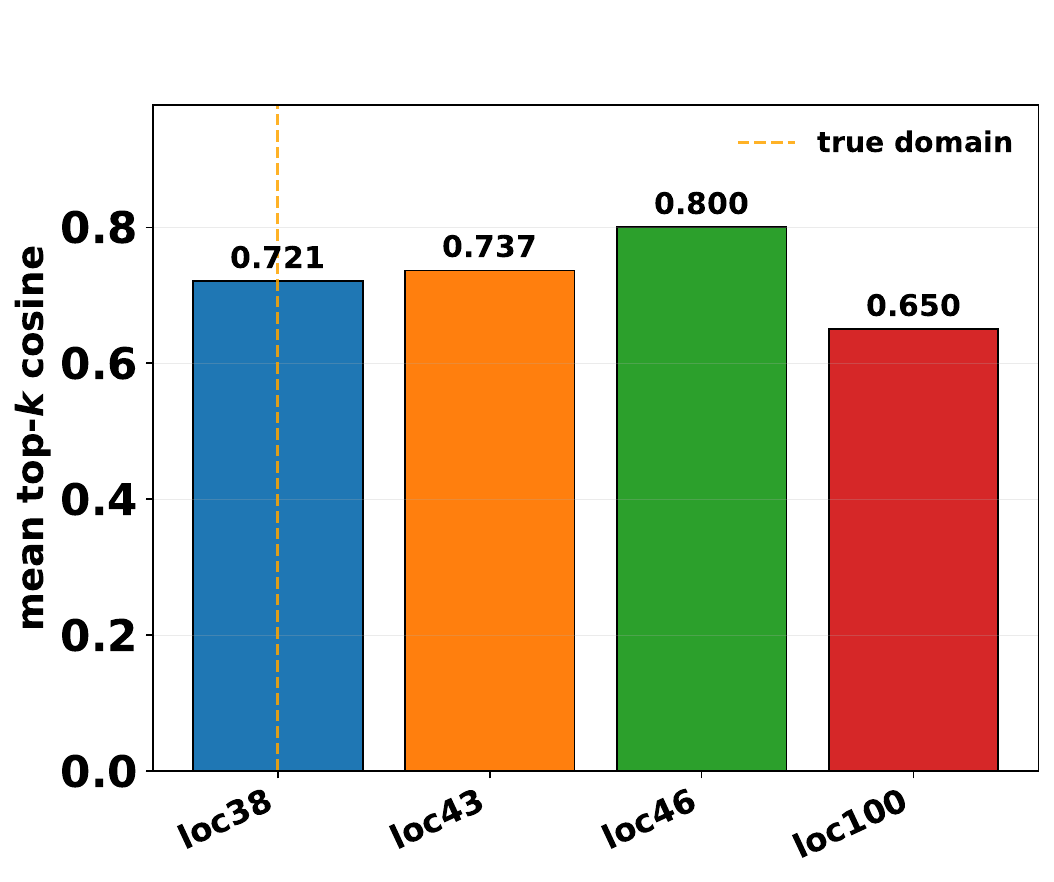} \\
{\tiny\shortstack[r]{CDDB-Hard\\(corr.)}} & \decpanel{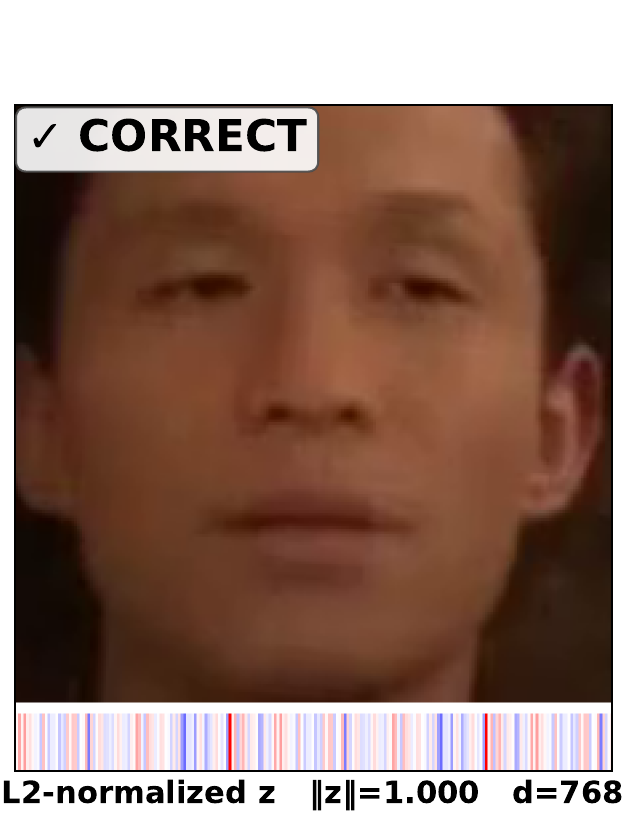} & \decpanel{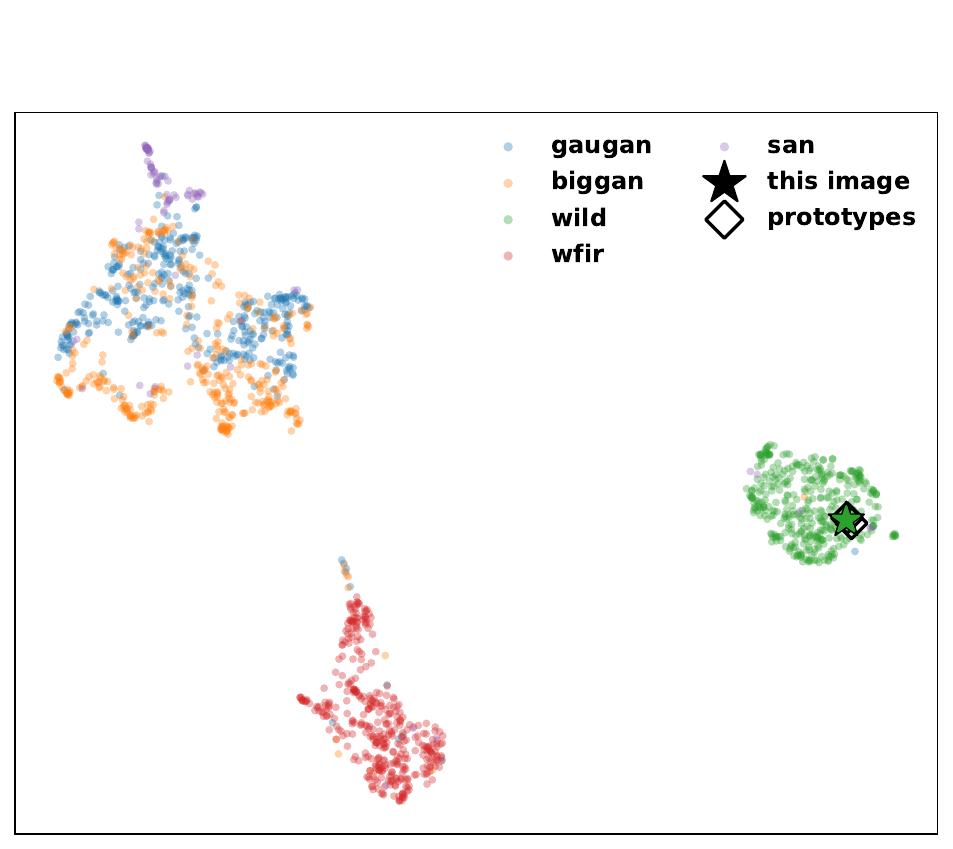} & \decpanel{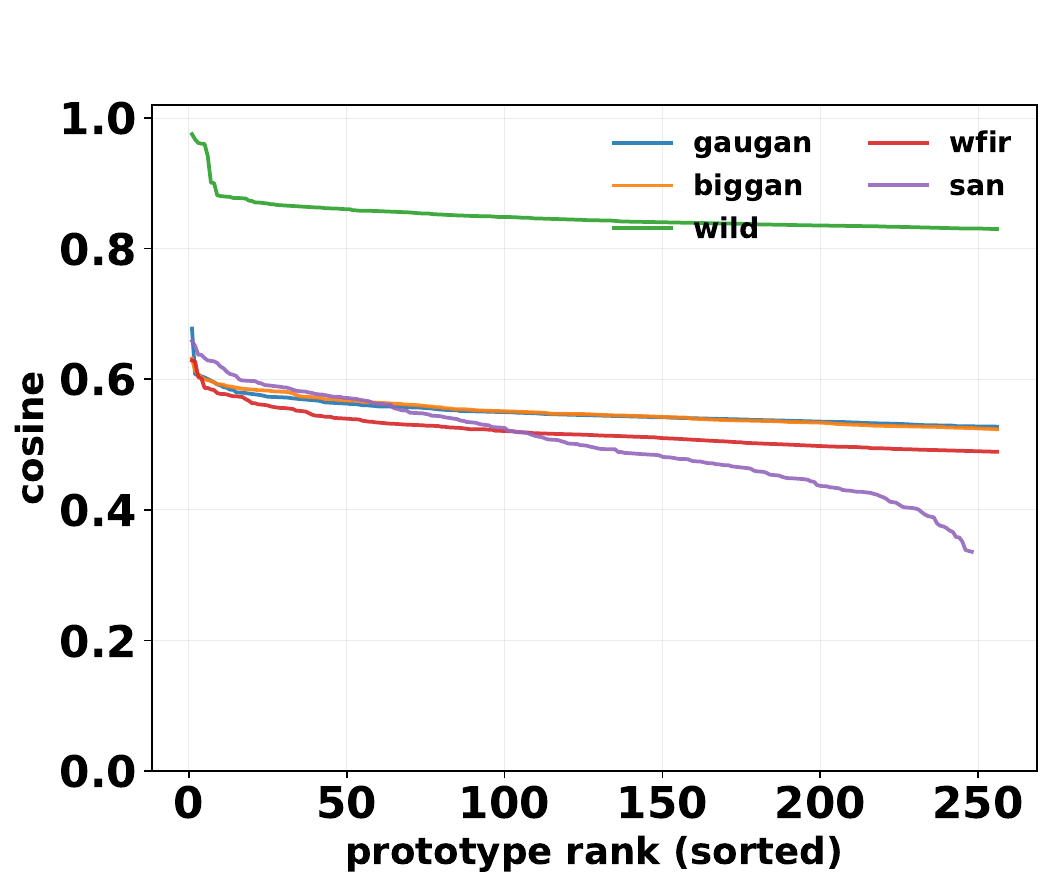} & \decpanel{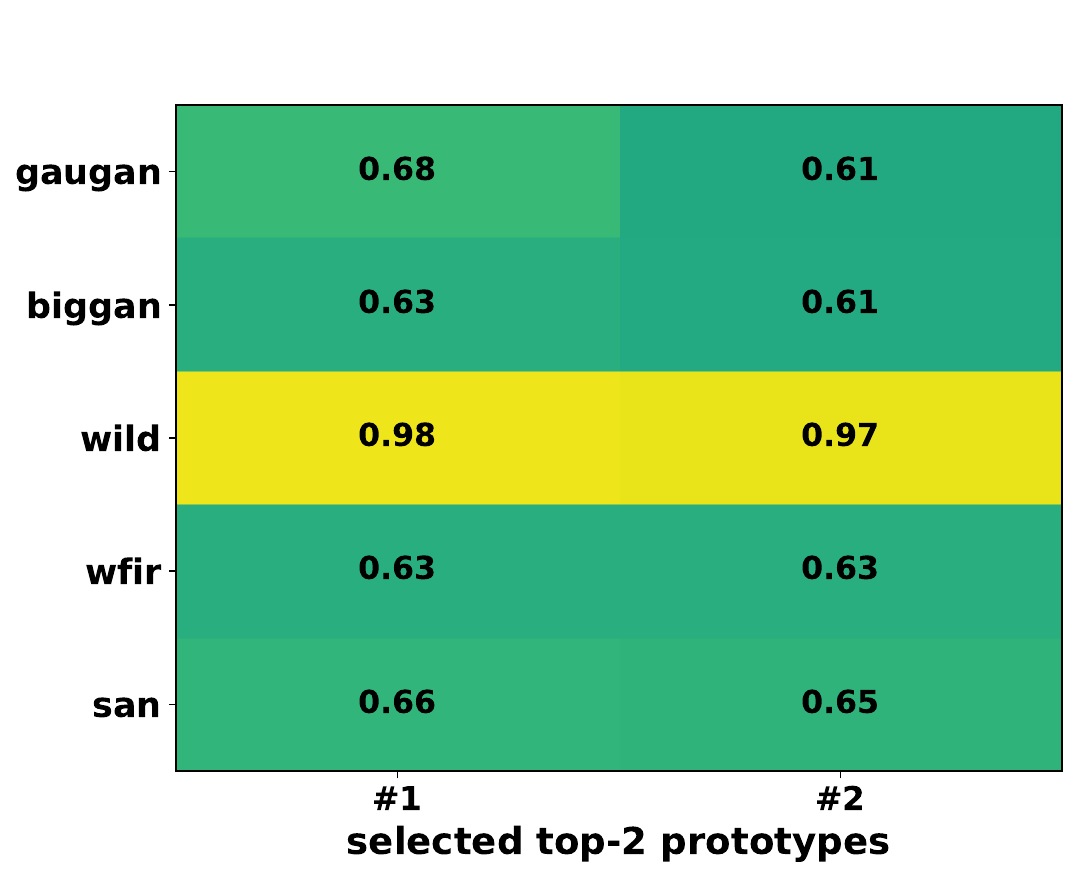} & \decpanel{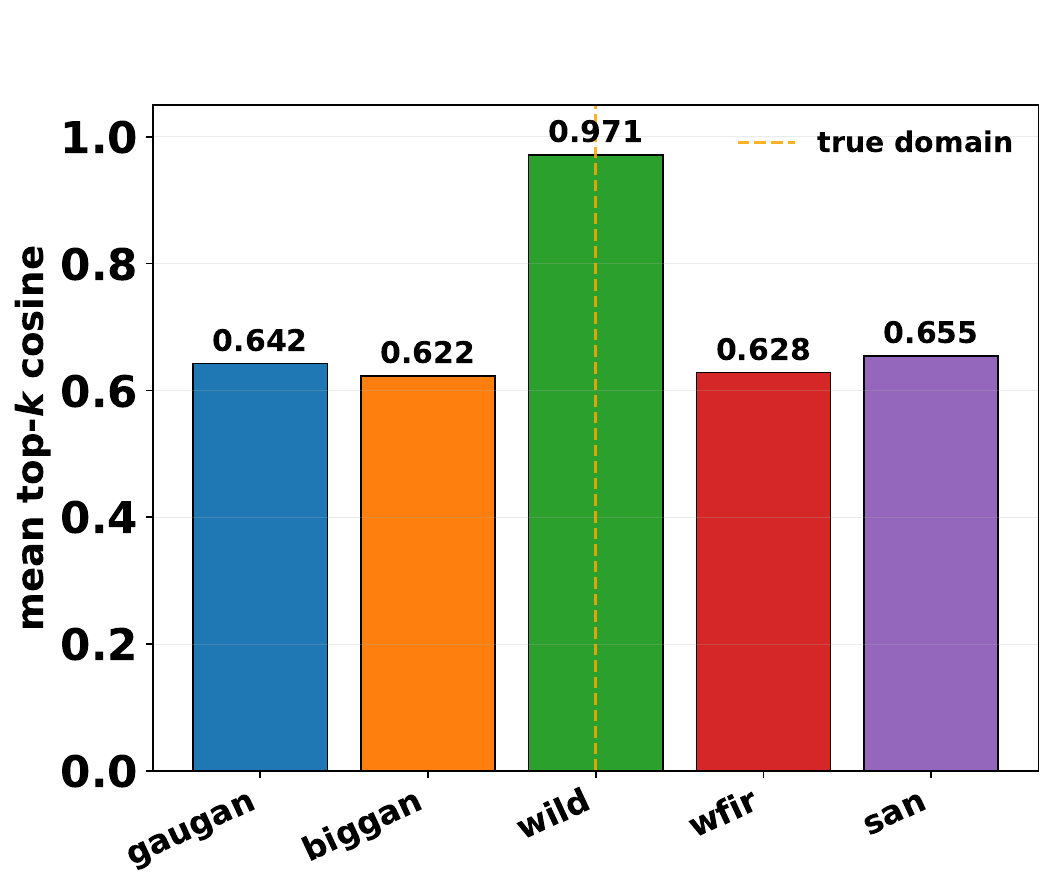} \\
{\tiny\shortstack[r]{CDDB-Hard\\(err.)}} & \decpanel{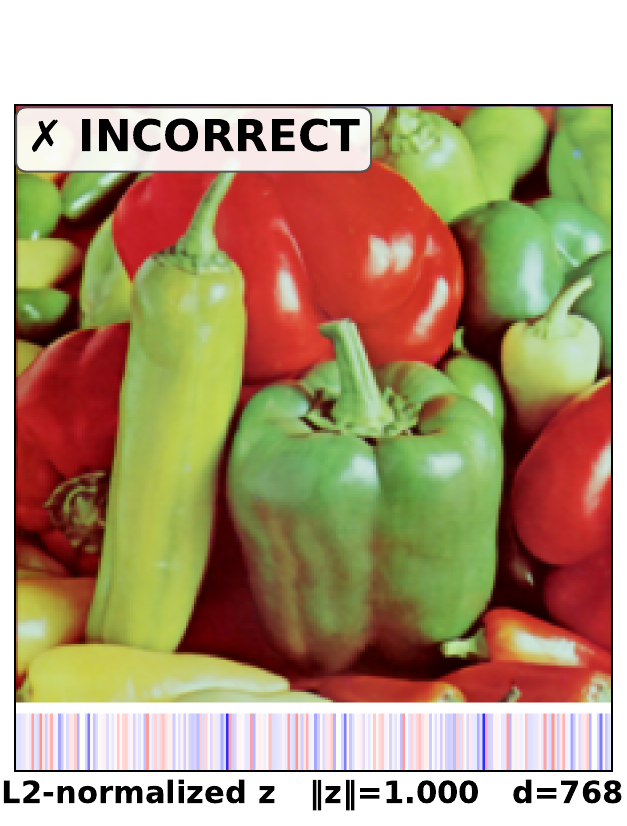} & \decpanel{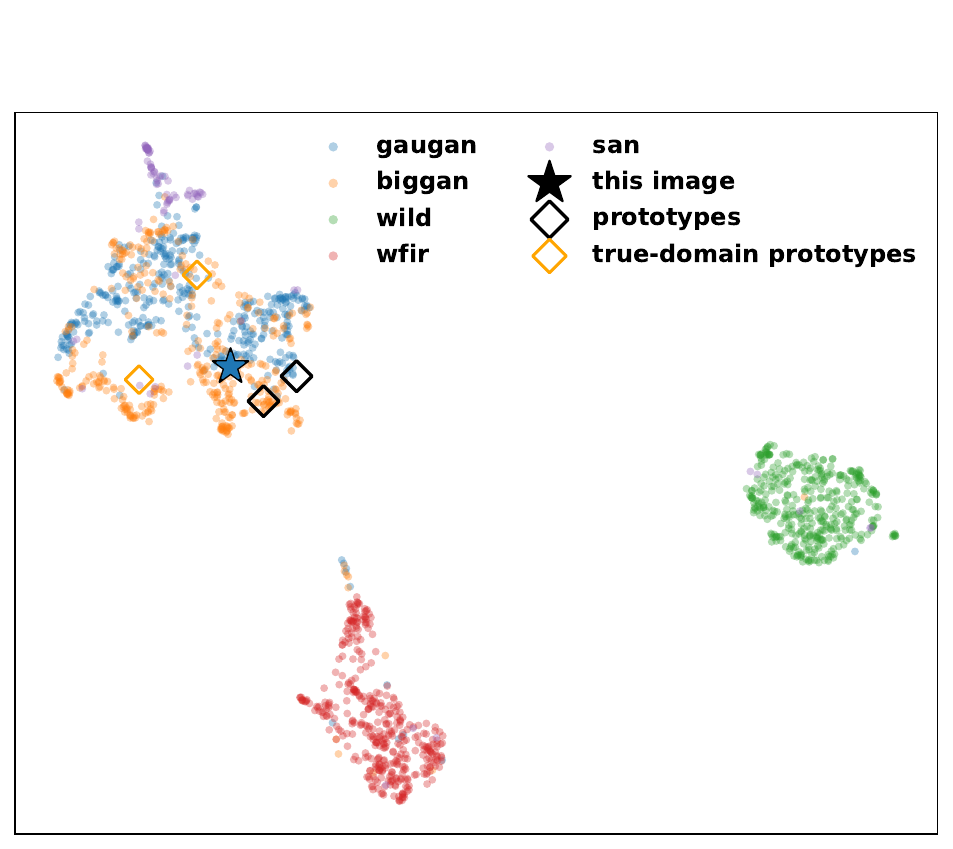} & \decpanel{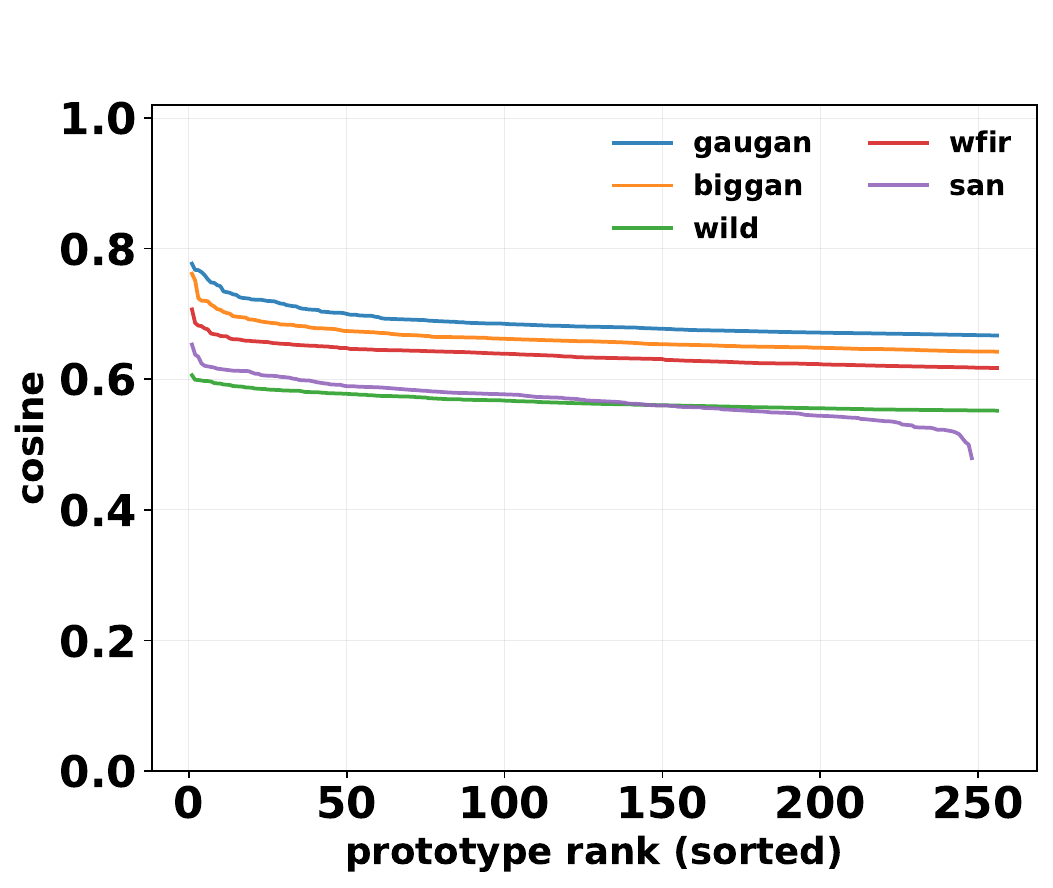} & \decpanel{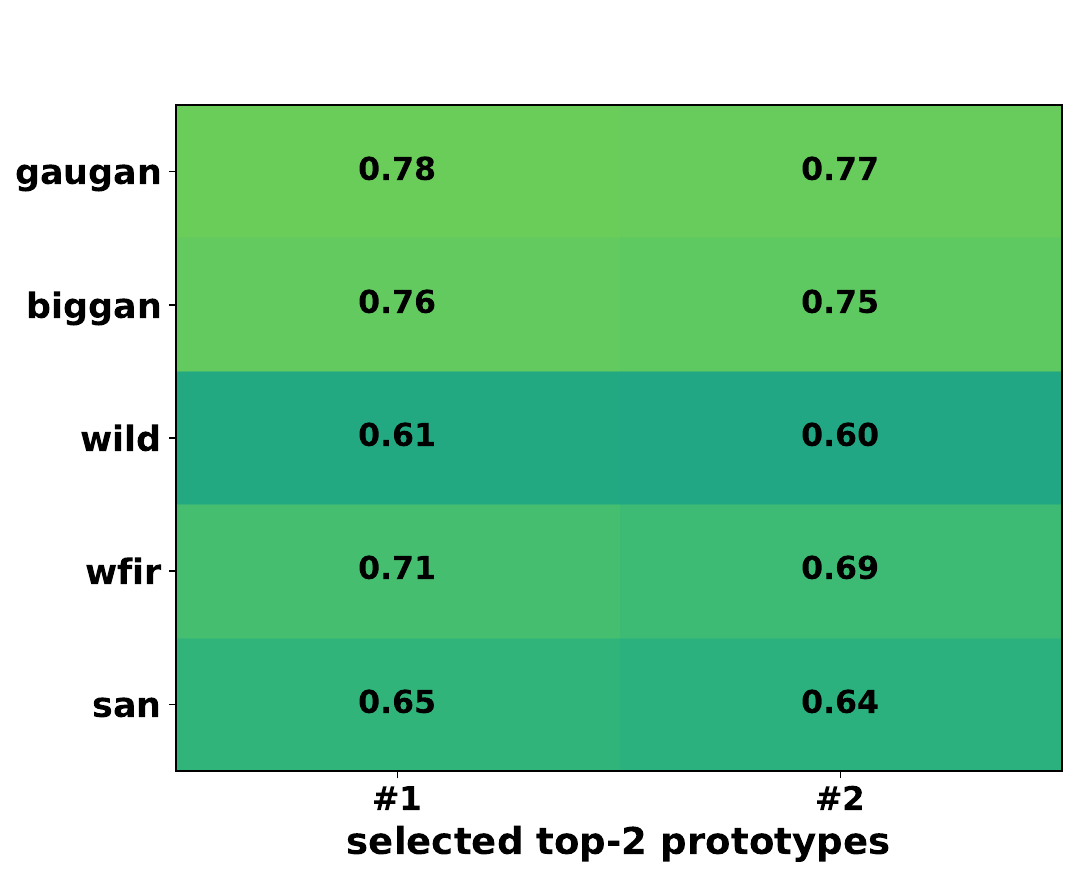} & \decpanel{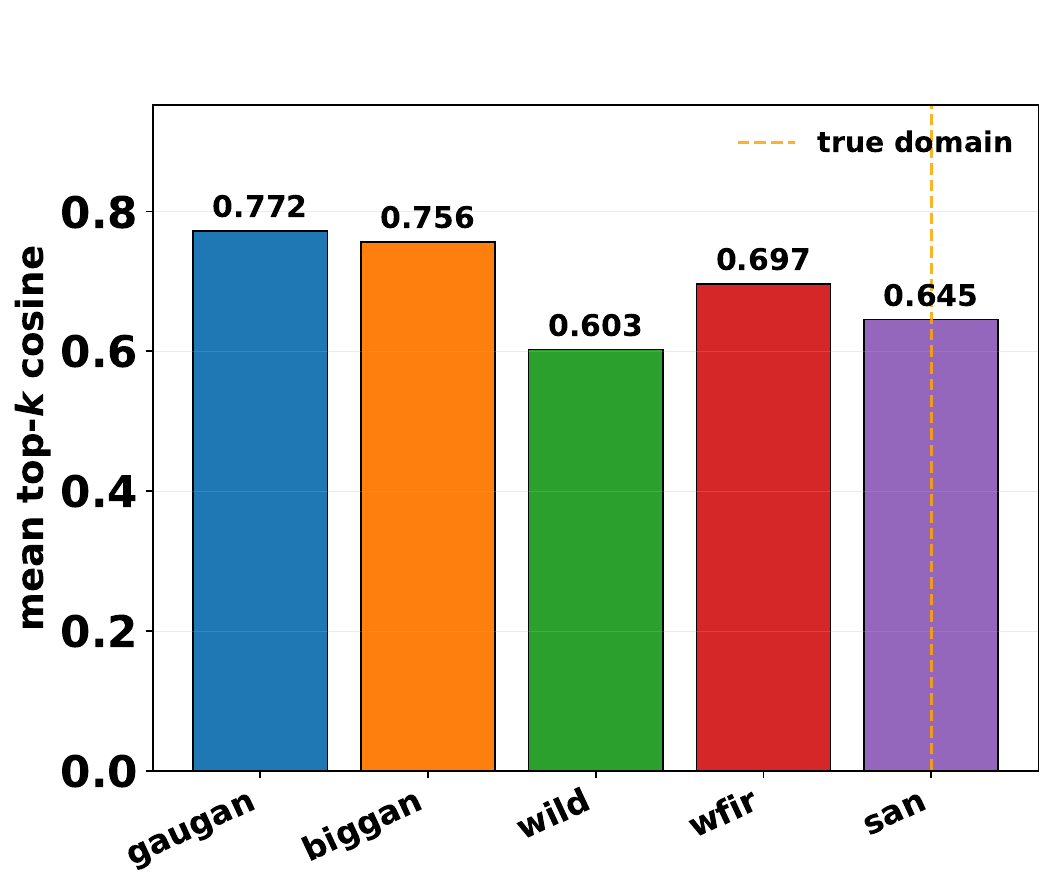} \\
\end{tabular}
\caption{Decision-trace figure continued (Part~3 of~3:
TerraIncognita, CDDB-Hard). Same column layout as
Fig.~\ref{fig:stage1_decision_trace}.}
\label{fig:stage1_decision_trace_p3}
\end{figure*}

\newcommand{\heatpanel}[1]{%
\includegraphics[width=\linewidth,height=3.0cm]{#1}%
}

\begin{figure*}[t]
\centering

\begin{minipage}[t]{0.32\textwidth}
\centering
\heatpanel{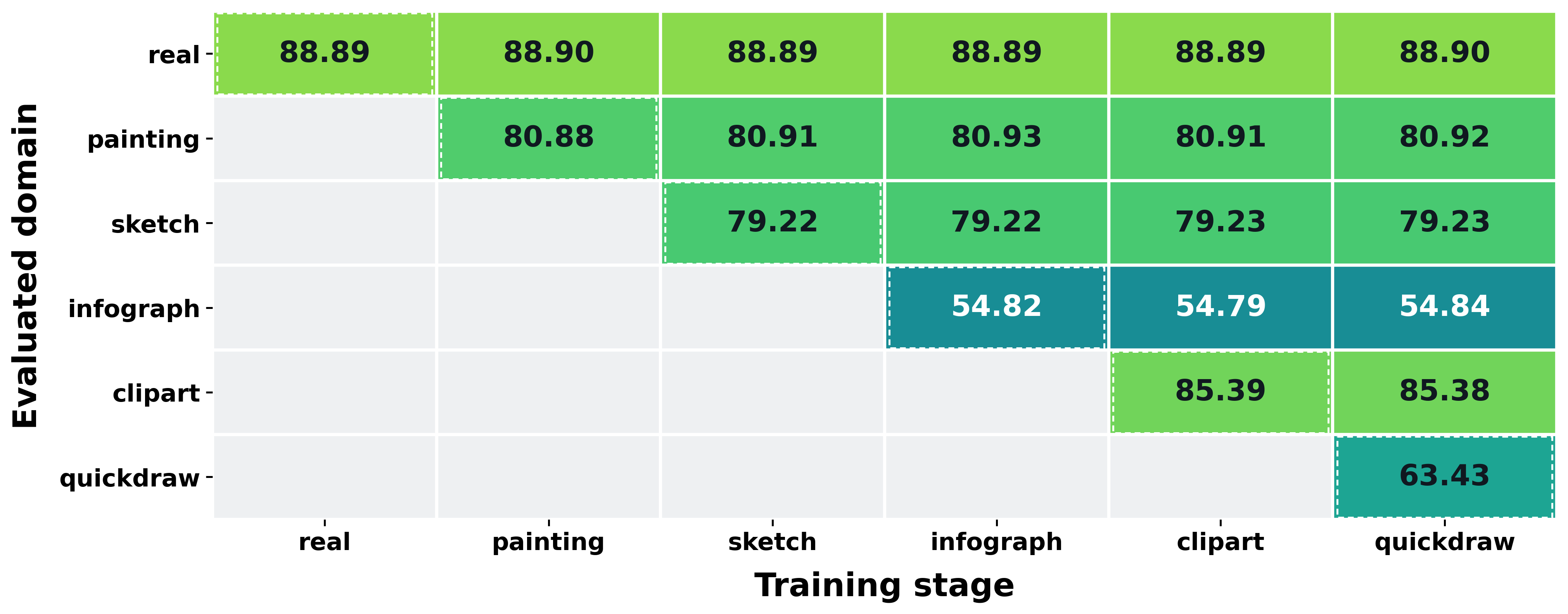}\\
{\footnotesize (a) DomainNet}
\end{minipage}\hfill
\begin{minipage}[t]{0.32\textwidth}
\centering
\heatpanel{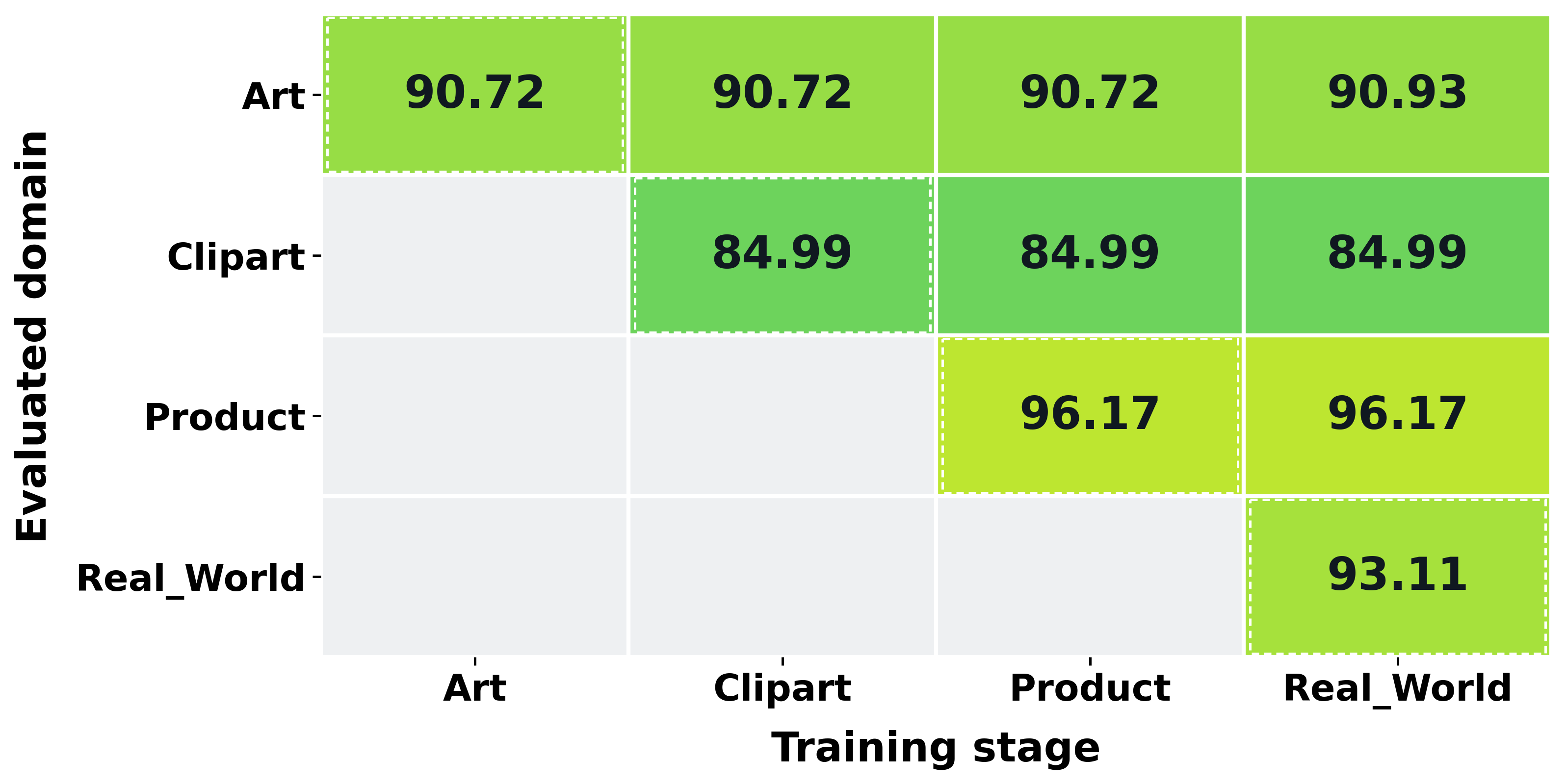}\\
{\footnotesize (b) Office-Home}
\end{minipage}\hfill
\begin{minipage}[t]{0.32\textwidth}
\centering
\heatpanel{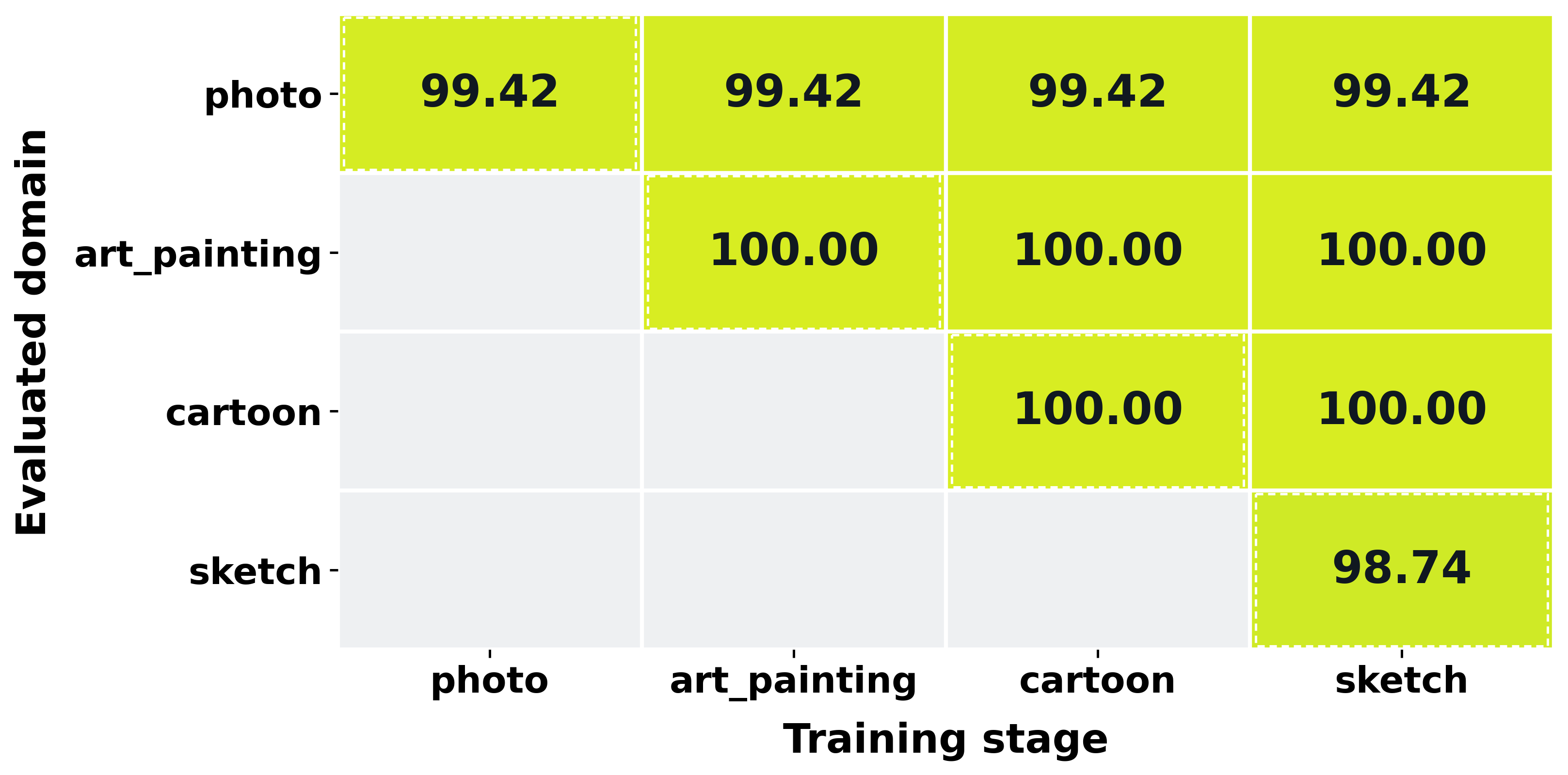}\\
{\footnotesize (c) PACS}
\end{minipage}

\vspace{0.6em}

\begin{minipage}[t]{0.32\textwidth}
\centering
\heatpanel{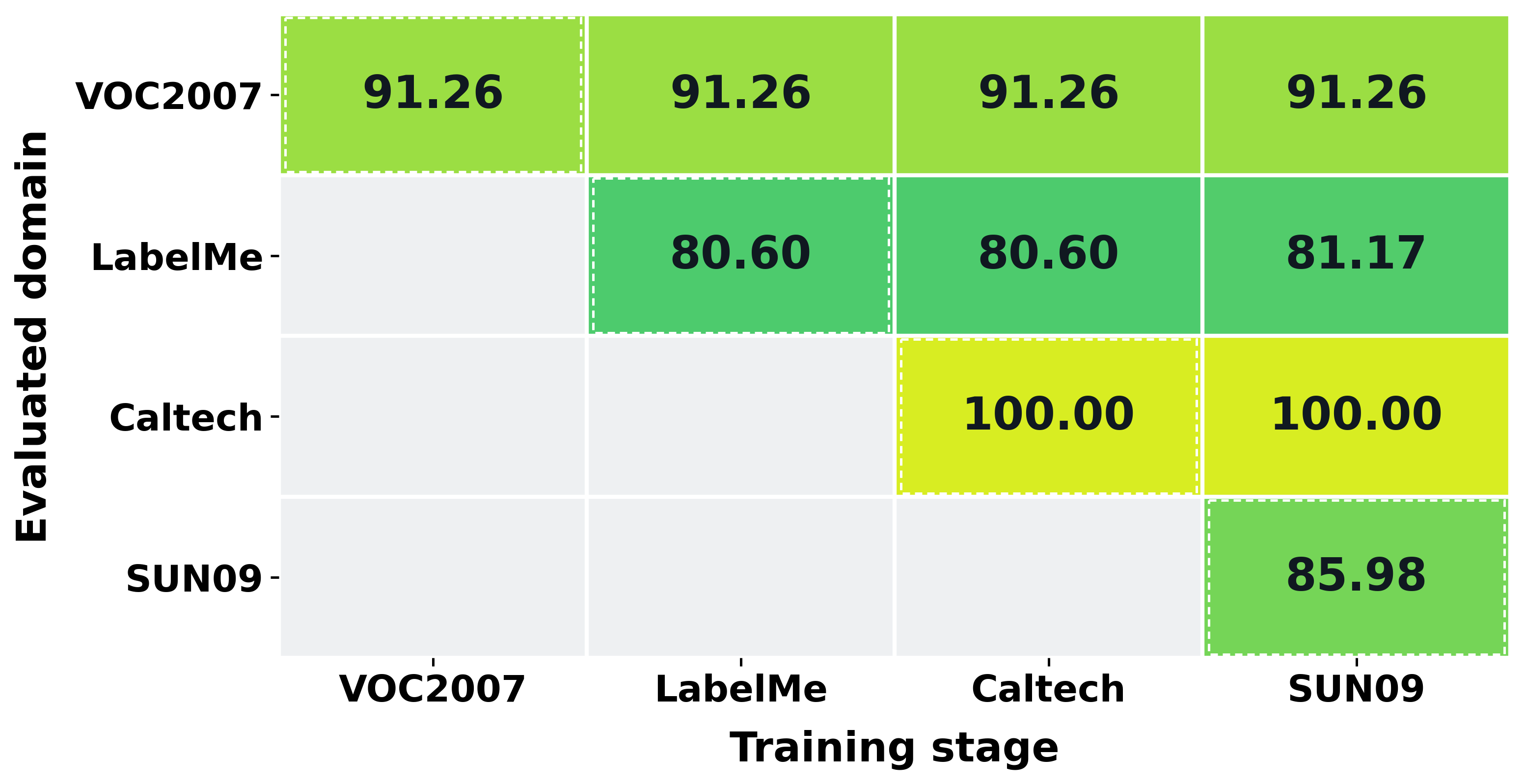}\\
{\footnotesize (d) VLCS}
\end{minipage}\hfill
\begin{minipage}[t]{0.32\textwidth}
\centering
\heatpanel{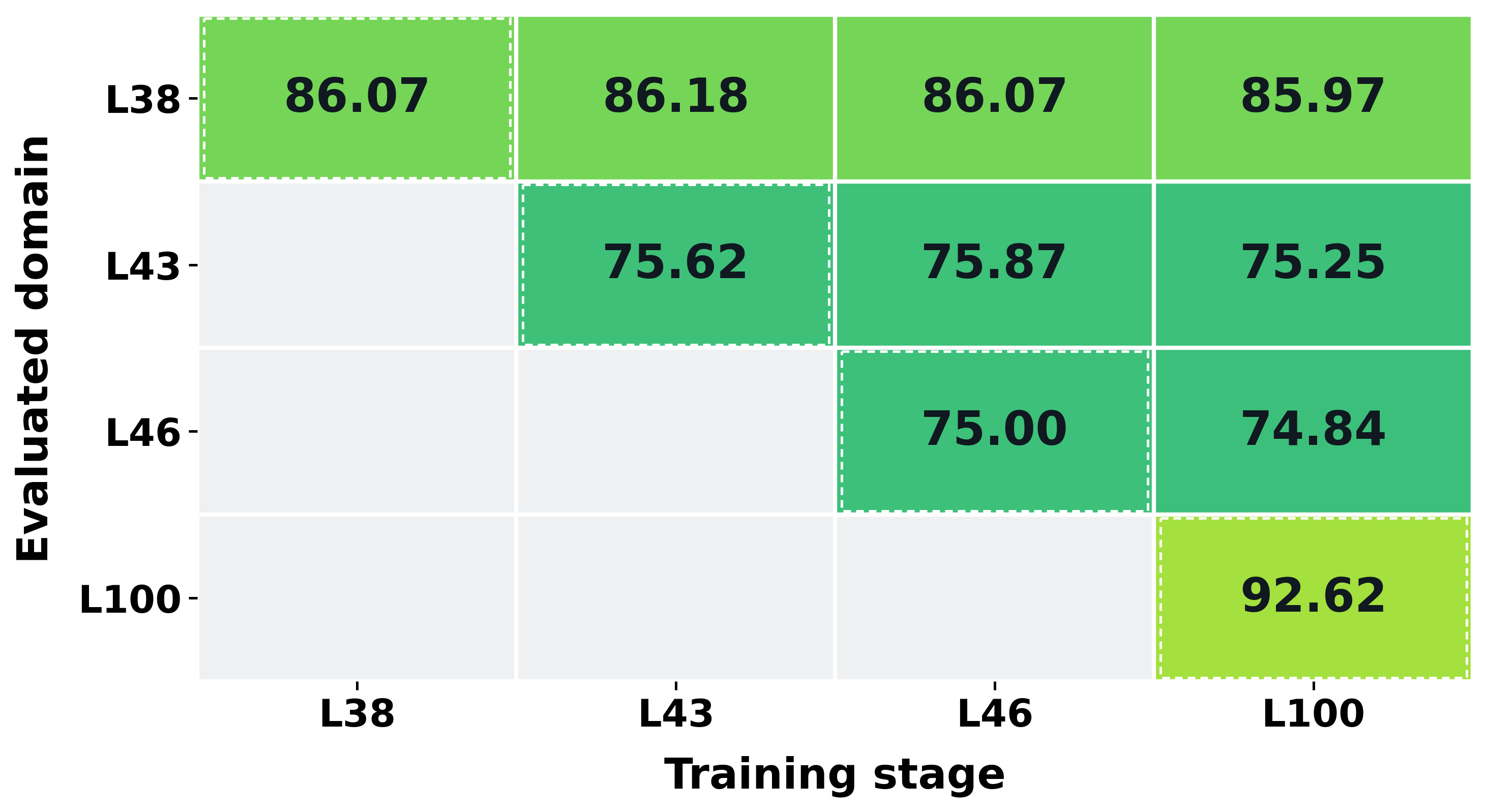}\\
{\footnotesize (e) TerraIncognita}
\end{minipage}\hfill
\begin{minipage}[t]{0.32\textwidth}
\centering
\heatpanel{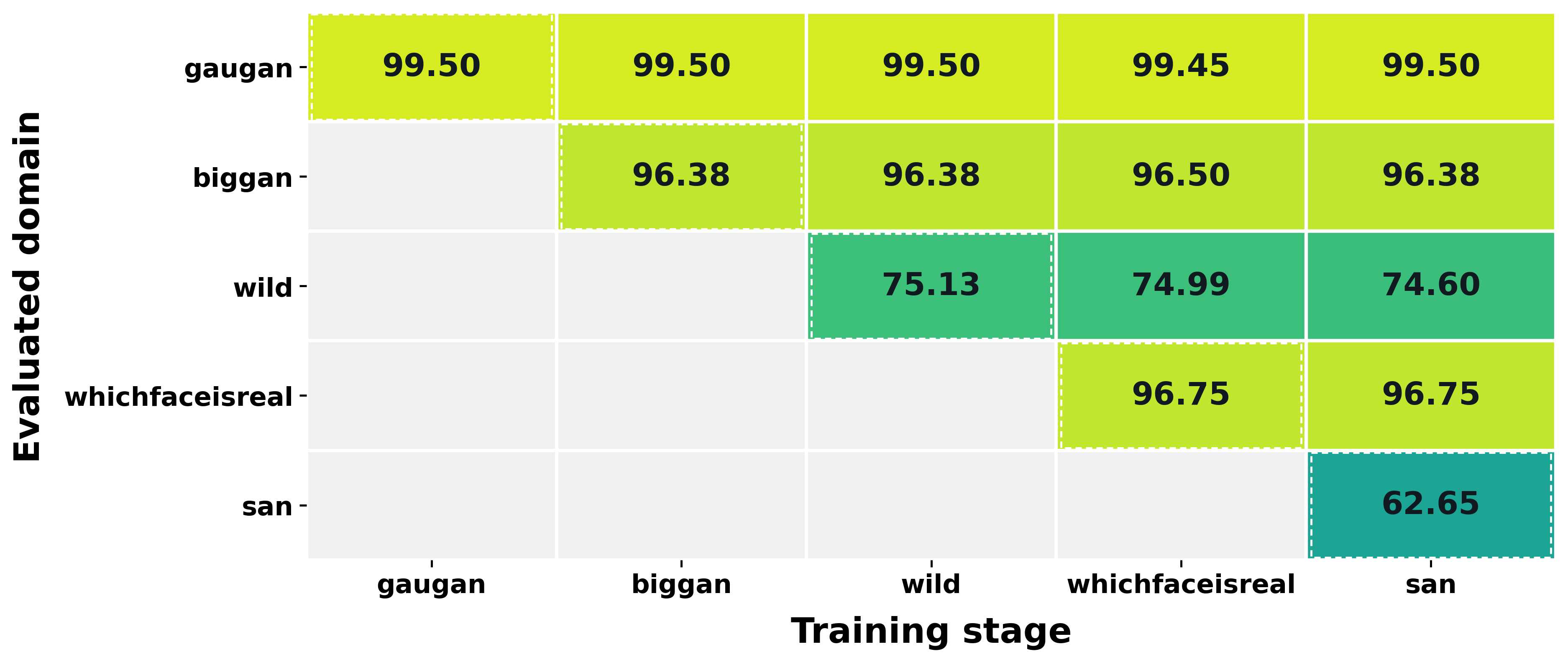}\\
{\footnotesize (f) CDDB-Hard}
\end{minipage}

\caption{Oracle sequential classification accuracies (\%) across six DIL benchmarks. Rows denote evaluated domains; columns denote training stages.}
\label{fig:supp_stagewise_oracle}
\end{figure*}

\clearpage

\begin{figure*}[!t]
\centering

\begin{minipage}[t]{0.32\textwidth}
\centering
\heatpanel{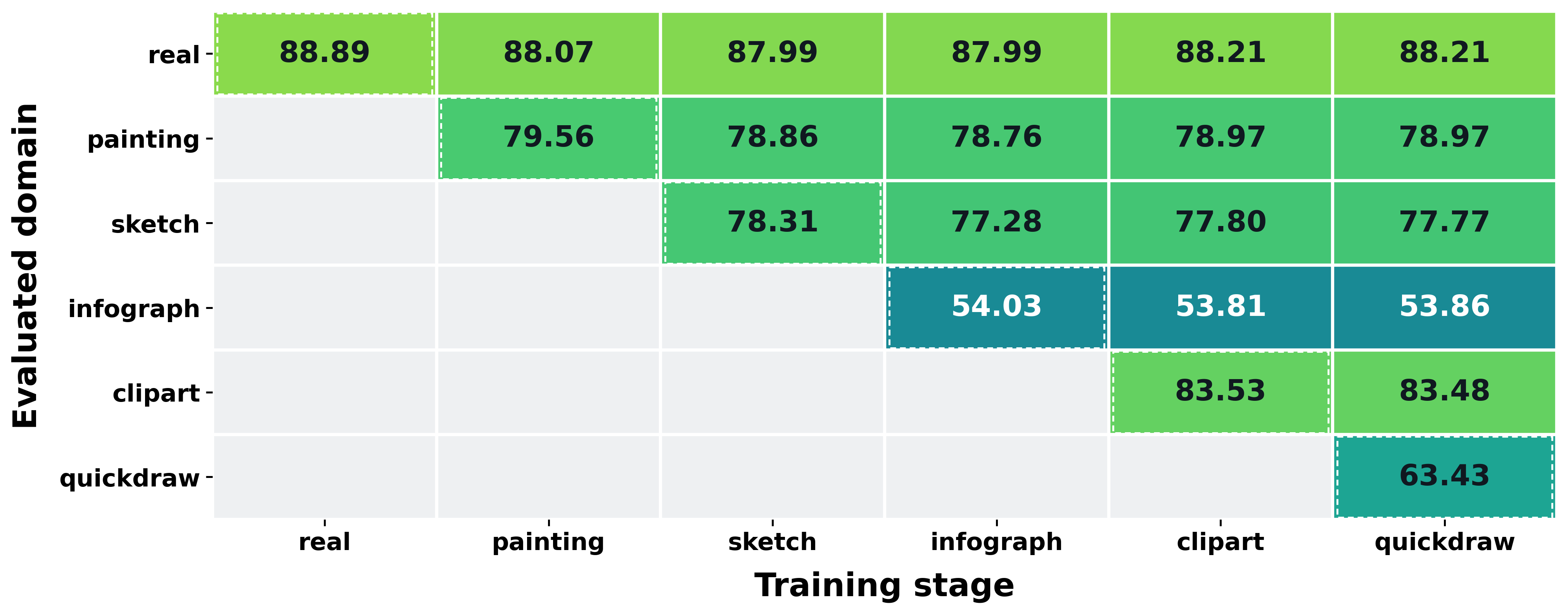}\\
{\footnotesize (a) DomainNet}
\end{minipage}\hfill
\begin{minipage}[t]{0.32\textwidth}
\centering
\heatpanel{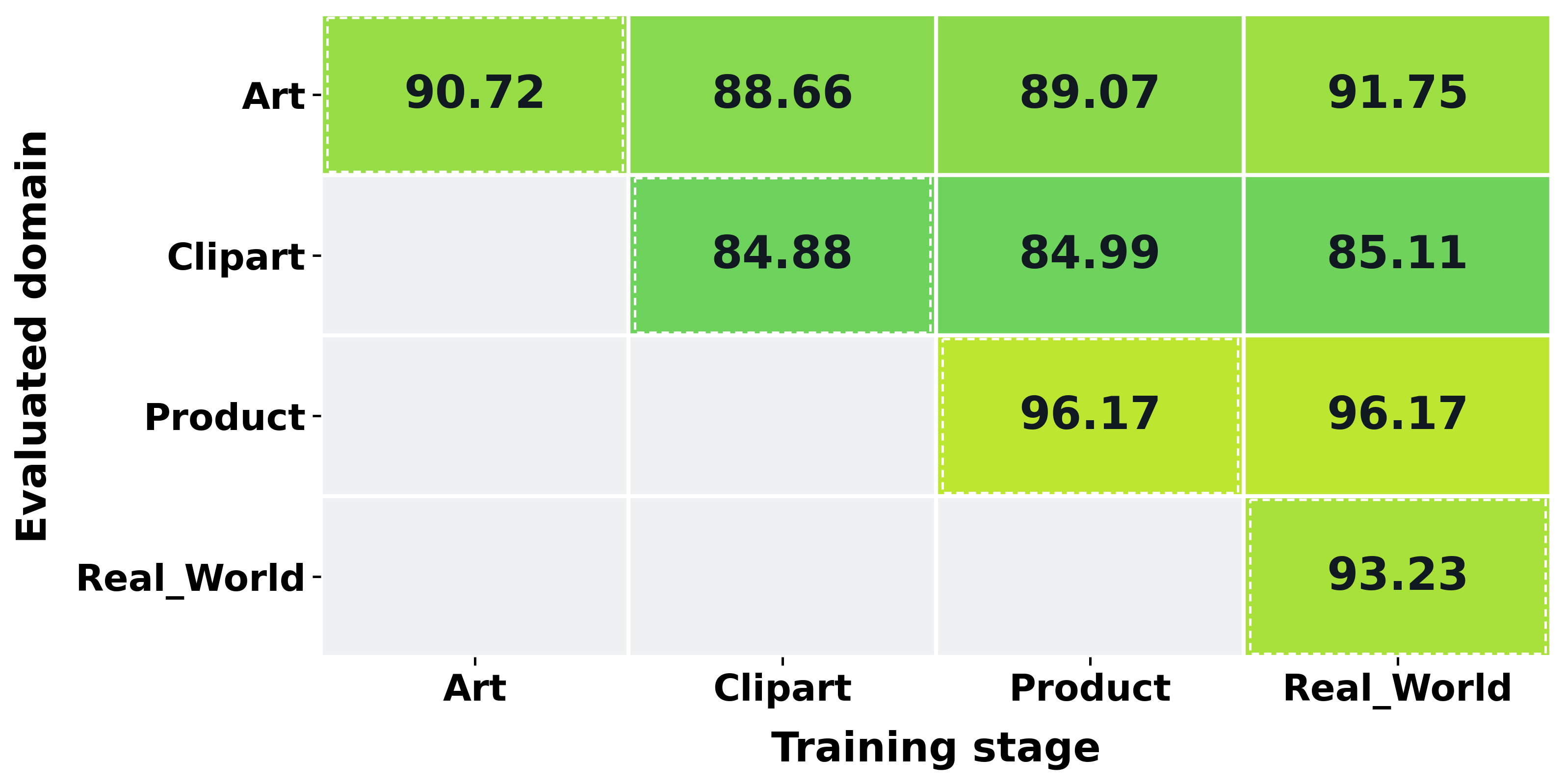}\\
{\footnotesize (b) Office-Home}
\end{minipage}\hfill
\begin{minipage}[t]{0.32\textwidth}
\centering
\heatpanel{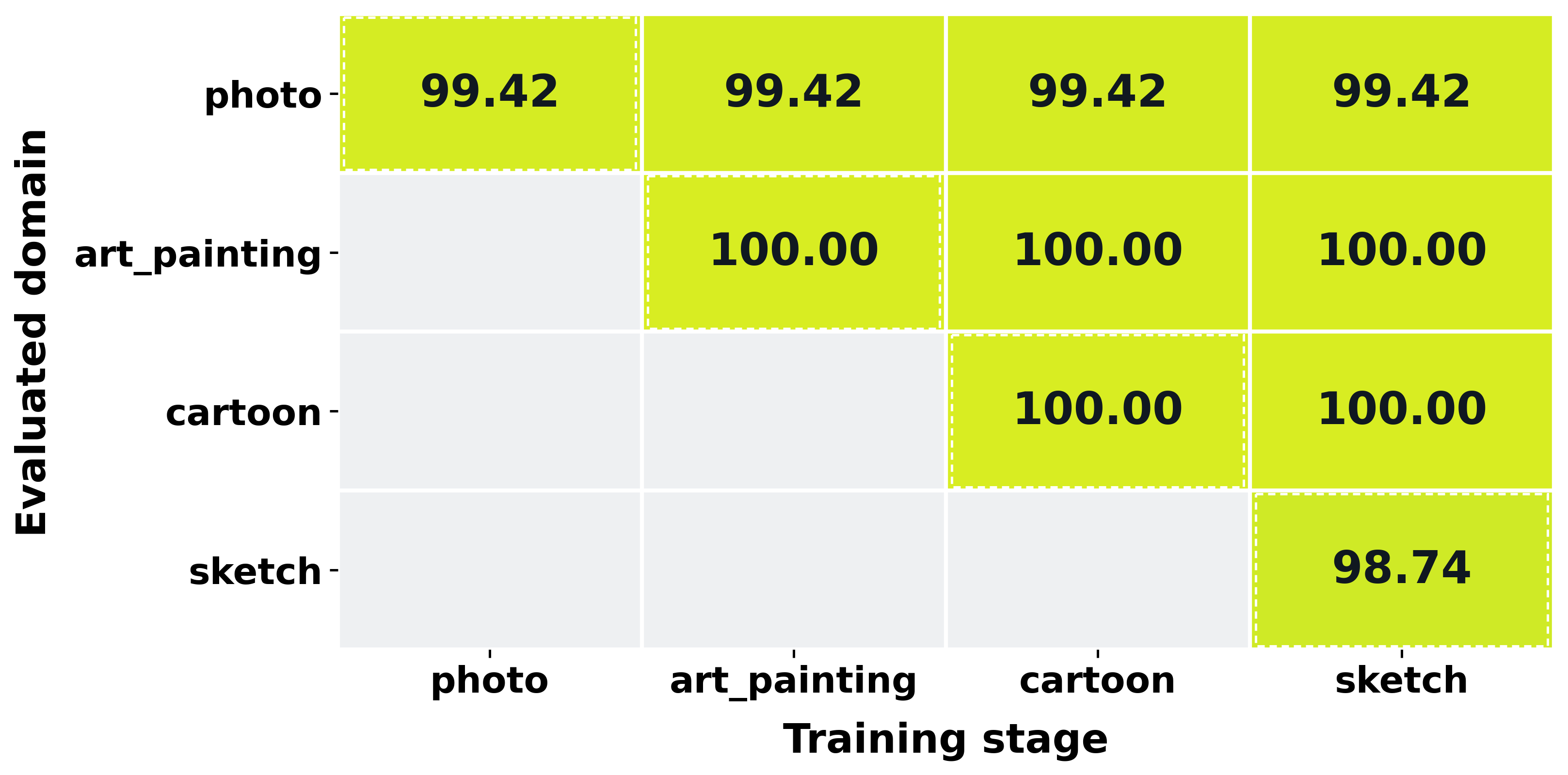}\\
{\footnotesize (c) PACS}
\end{minipage}

\vspace{0.6em}

\begin{minipage}[t]{0.32\textwidth}
\centering
\heatpanel{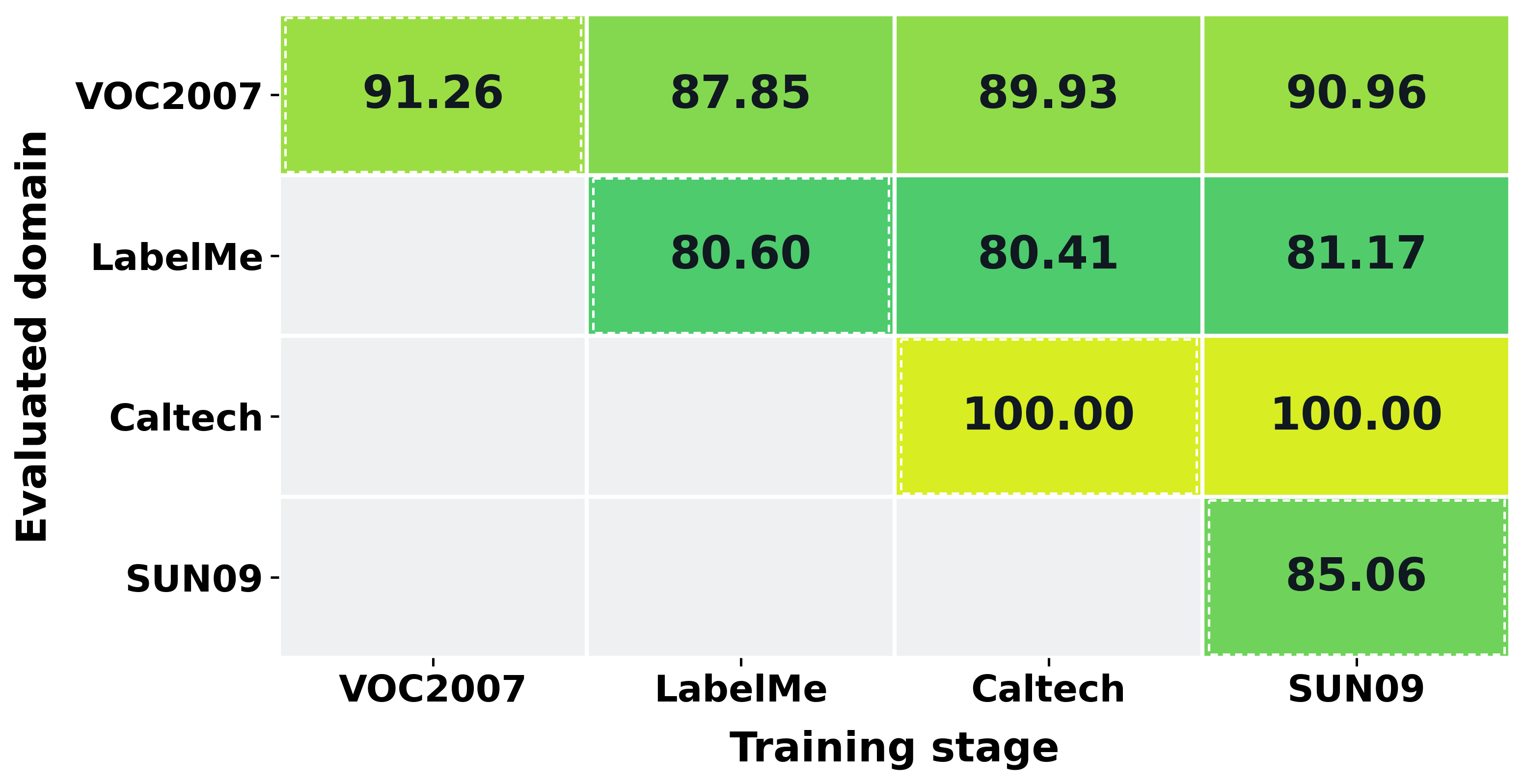}\\
{\footnotesize (d) VLCS}
\end{minipage}\hfill
\begin{minipage}[t]{0.32\textwidth}
\centering
\heatpanel{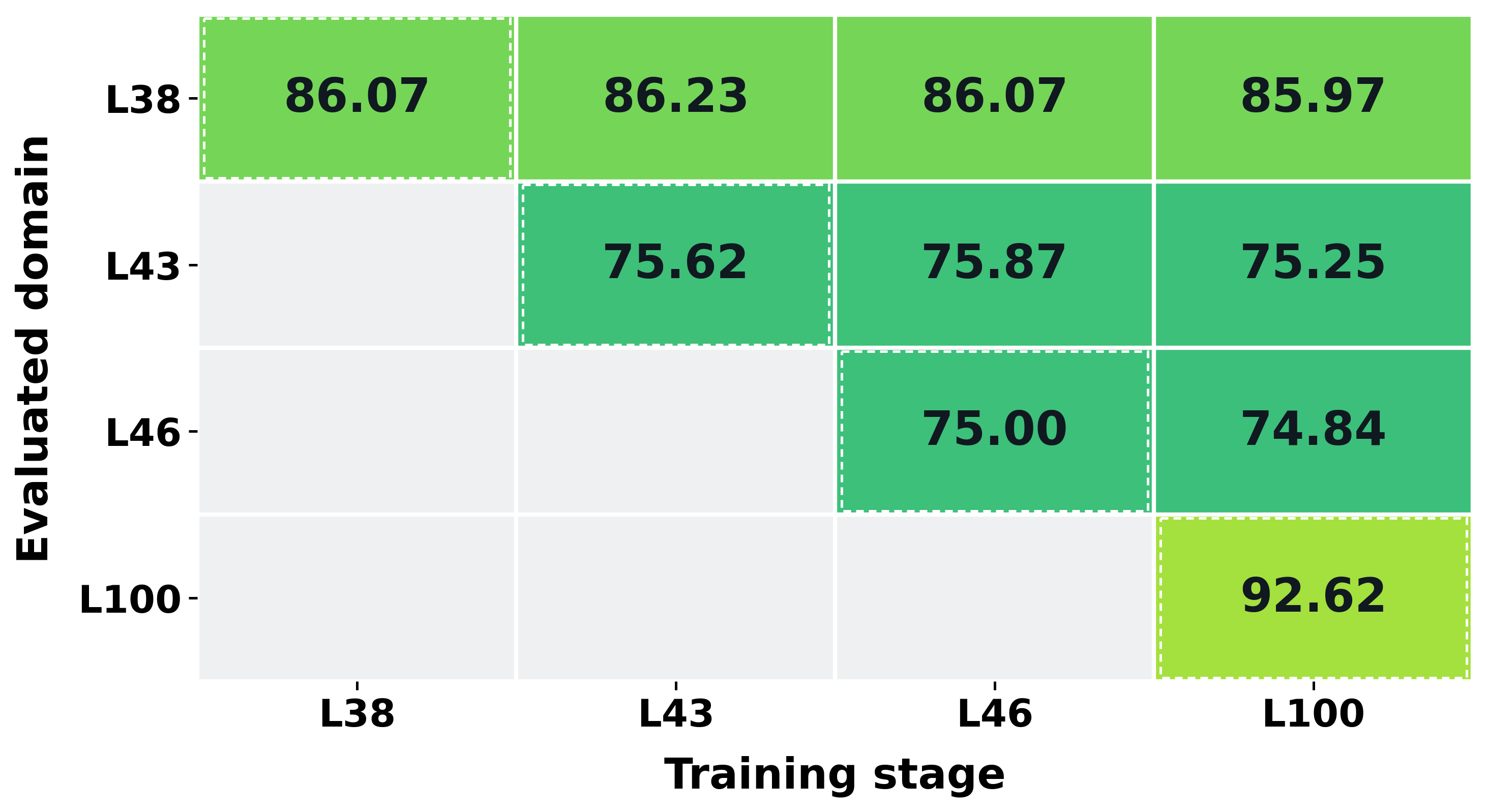}\\
{\footnotesize (e) TerraIncognita}
\end{minipage}\hfill
\begin{minipage}[t]{0.32\textwidth}
\centering
\heatpanel{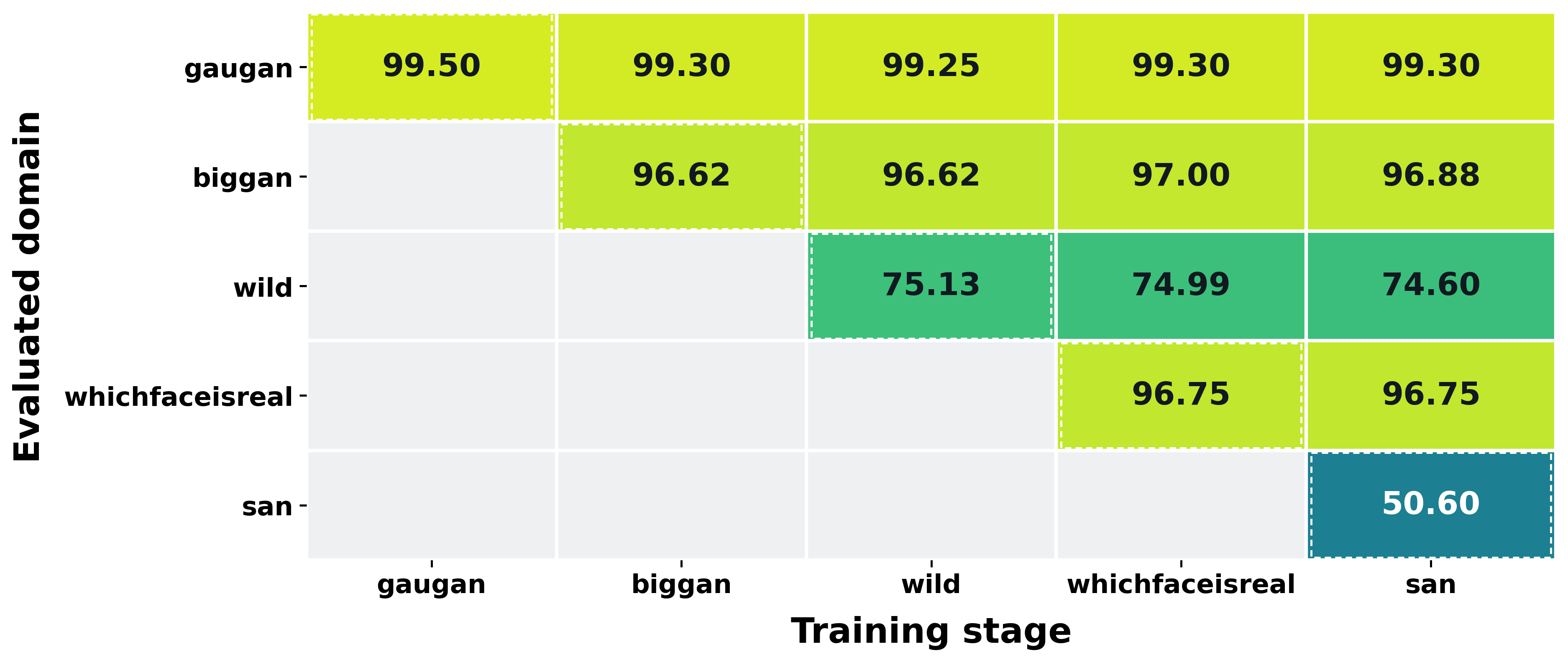}\\
{\footnotesize (f) CDDB-Hard}
\end{minipage}

\caption{Routed sequential classification accuracies (\%) across six DIL benchmarks under stage-restricted kNN-DSC adapter selection. Layout matches Fig.~\ref{fig:supp_stagewise_oracle}.}
\label{fig:supp_stagewise_routed}
\end{figure*}

\section{Extended Continual Evaluation: Routing vs. Oracle}
\label{sec:supp_stage2}

Oracle and routed AT/FT for the proposed method and baselines are reported in Tables~\ref{tab:stage2_atft_combined} and~\ref{tab:end_to_end_atft} of \mainmat{}; MagMax/DUCT/RANPAC report only O-AT/O-FT (no domain router).
This section adds sequential accuracy matrices, LastDom/WorstDom/AIA/DomSel, and a backbone-matched DINOv3 comparison under the same checkpoints.

\subsection{Sequential Accuracy Matrices}
\label{sec:supp_stagewise_matrices}
Figs.~\ref{fig:supp_stagewise_oracle} and~\ref{fig:supp_stagewise_routed} report the full upper-triangular accuracy matrices $R_{d,j}^{\mathrm O}$ and $R_{d,j}^{\mathrm R}$ for all six datasets under the Table~\ref{tab:stage2_hparams} configurations (DomainNet also appears in Continual Evaluation: Oracle vs.\ Routed of \mainmat{}).
Rows are evaluated domains and columns are training stages; each cell is the test accuracy (\%) on domain $d$ after learning through stage $j$.
Oracle matrices are nearly stage-invariant after a domain is learned, consistent with near-zero O-FT.
Routed matrices track the oracle diagonals closely on PACS and TerraIncognita (near-perfect DomSel), while DomainNet, VLCS, Office-Home, and CDDB-Hard show modest early-domain drops when routing errors accumulate, most visibly CDDB-Hard \texttt{san} ($62.65\%$ oracle vs.\ $50.60\%$ routed at the final stage).

\noindent \textbf{Routing-induced accuracy gap.} At stage $j$, let $Q^{(j)}_{id}$ denote the fraction of true-domain-$i$ samples routed to domain $d$. Let $a^{\mathrm R}_{i,d;j}$ and $a^{\mathrm O}_{i,d;j}$ denote classification accuracies using the routed and oracle adapters, respectively, evaluated on the same subset. The routed--oracle accuracy gap is
\begin{equation}
\begin{aligned}
R^{\mathrm R}_{i,j}-R^{\mathrm O}_{i,j}
=\sum_{d\ne i}Q^{(j)}_{id}\bigl(
 a^{\mathrm R}_{i,d;j}-a^{\mathrm O}_{i,d;j}\bigr).
\end{aligned}
\label{eq:supp_routing_gap}
\end{equation}
Only nonempty subsets contribute. This identity isolates the effect of adapter selection at a fixed classifier checkpoint and remains valid when routing errors correlate with sample difficulty. Misrouting does not necessarily reduce classification accuracy.

\subsection{Stability Metrics (LastDom, WorstDom, AIA, DomSel)}
\label{sec:supp_stability}
Table~\ref{tab:stability_six} adds LastDom, WorstDom, AIA, and DomSel (definitions in Sec.~\ref{sec:supp_protocol}).
For methods with a domain selector (ScePA and two-stage baselines), LastDom, WorstDom, and AIA are \emph{oracle} metrics (O-LastDom / O-WorstDom / O-AIA) computed from the oracle accuracy matrix $\mathbf{R}^{\mathrm O}$; DomSel uses stage-wise routed selection.
Single-stream MagMax/DUCT/RANPAC/ESN have no domain selector, so their LastDom/WorstDom/AIA use the native (single) accuracy matrix.
DomSel is omitted for MagMax/DUCT/RANPAC/ESN. Where DomSel is logged, margins of the proposed method over the strongest prior are $+0.067$ on DomainNet (vs.\ SOYO), $+0.049$ on Office-Home (vs.\ SOYO), $+0.007$ on PACS (vs.\ SOYO), $+0.058$ on VLCS (vs.\ S-Prompts), $+0.005$ on TerraIncognita (vs.\ MoE-Adapters), and $+0.038$ on CDDB-Hard (vs.\ S-Prompts/PINA). AIA is highest for the proposed method on DomainNet ($81.01$), Office-Home ($90.13$), PACS ($99.62$), and VLCS ($89.35$), while RANPAC leads TerraIncognita AIA ($89.40$) and SOYO leads CDDB-Hard AIA ($93.36$).
LastDom/WorstDom favor PINA's DomainNet LastDom ($71.40$), RANPAC on TerraIncognita ($93.95/85.20$), and SOYO on CDDB-Hard ($72.29/72.29$), whereas the proposed method retains the best DomainNet WorstDom ($54.84$; oracle Infograph at the final stage) and the best Office-Home/PACS/VLCS LastDom--WorstDom pairs.
DomSel is not interchangeable with Phase-I Acc in Table~\ref{tab:router_comparison_compact} of \mainmat{}: DomSel accumulates over the upper-triangular evaluation schedule with a stage-wise candidate set, whereas Phase-I Acc is a single full-$T$ test pass. 

\subsection{Backbone-Matched DINOv3 Comparison}
\label{sec:supp_backbone_matched}
Table~\ref{tab:supp_backbone_matched_dinov3} re-evaluates the representative high-performing baselines, ESN and RANPAC with a frozen DINOv3 ViT-B/16 encoder matched to ScePA (default orders in Table~\ref{tab:datasets} of \mainmat{}), reporting AT/FT for single-stream ESN and RANPAC.
ScePA numbers match Tables~\ref{tab:stage2_atft_combined} and~\ref{tab:end_to_end_atft} of \mainmat{}. Under this matched backbone, ScePA attains the best end-to-end accuracy on DomainNet ($74.29$ vs.\ $71.79$ RANPAC / $64.27$ ESN), Office-Home ($91.56$ vs.\ $90.47$ RANPAC / $88.64$ ESN), PACS ($99.54$ vs.\ $98.20$ RANPAC / $98.41$ ESN), VLCS ($89.30$ vs.\ $88.45$ RANPAC / $85.02$ ESN), and CDDB-Hard ($83.63$ vs.\ $82.40$ RANPAC / $68.44$ ESN), while RANPAC leads TerraIncognita ($88.42$ vs.\ $82.17$ ScePA / $51.10$ ESN).
Forgetting remains favorable for ScePA on TerraIncognita and CDDB-Hard (FT $+0.04$ / $-0.02$), and ScePA ties RANPAC for best PACS FT ($0.00$); RANPAC edges DomainNet FT ($-0.24$ vs.\ $-0.28$ ScePA / $-0.67$ ESN), and ESN records the best FT on Office-Home and VLCS ($+0.05$ / $-0.16$).
Overall, matching the DINOv3 backbone preserves ScePA's accuracy lead on five of six datasets and does not reverse its advantage on the style-shift benchmarks.

\section{Ablation and Sensitivity Analysis}
\label{sec:supp_ablation}

This section expands the Component Ablations discussion of \mainmat{}.
Subsections cover router design, adaptation hyperparameters, GPM/adapter controls, domain-order robustness, and Phase-II feature readout.

\subsection{Router Design Ablations}
\label{sec:ablation_stage1}

We study how Phase-I routing accuracy depends on three design choices: codebook size $K$, the frozen backbone and how its features are pooled, and the inference aggregation width top-$k$. Unless otherwise noted, features are DINOv3-B CLS+avg-last-4, and top-$k$ is fixed to the dataset-wise values in Table~\ref{tab:stage1_hparams} when sweeping $K$ (equivalently, top-$k{=}2$ on PACS, VLCS, and CDDB-Hard, and top-$k{=}4$ elsewhere).

\justify \textbf{Matched-feature routing ablation: centroid, random, Euclidean, and spherical.}
Table~\ref{tab:router_control_full} extends Table~\ref{tab:router_control} of \mainmat{} to all six benchmarks.
As in \mainmat{}, this is a matched-feature routing ablation rather than a fully matched-memory comparison: centroid and random controls use $K{=}1$ ($\approx$0.02\,MiB on DomainNet), while the three multi-prototype rows share the selected-$K$ budgets in Table~\ref{tab:stage1_hparams} ($144$\,MiB on DomainNet). Random $K{=}1$ DomainNet Acc/F1 are $47.31/36.35$ (infer $1.90$\,s, $0.011$\,ms/image, kNN-DSC $0.0176$\,MiB). The proposed top-$\kappa$ kNN-DSC achieves the highest Acc/F1 on five datasets and ties spherical top-1 on TerraIncognita (99.96\% Acc/F1).

\paragraph{Codebook size.} Table~\ref{tab:sensitivity_dsc_k_pacs_vlcs_cddb_k2} varies $K$ from $128$ to $8192$ under the dataset-wise top-$k$ defaults. On DomainNet, Acc and F1 increase monotonically with $K$ and peak at $K{=}8192$ ($91.01\%$ / $88.28\%$), indicating that a large prototype budget helps cover this six-domain, high-diversity shift. Office-Home, TerraIncognita, and CDDB-Hard likewise attain their best reported Acc at $K{\ge}4096$, with Office-Home tying at $K{=}4096$ and $K{=}8192$ ($86.36\%$ Acc). PACS is nearly saturated across the entire grid (Acc ${\ge}99.11\%$), so codebook size has limited effect once a modest $K$ is available. VLCS is the exception: Acc is highest at $K{=}256$ ($94.59\%$) and degrades for larger codebooks, which motivates the compact VLCS setting in Table~\ref{tab:stage1_hparams}.

\paragraph{Backbone and features.} Table~\ref{tab:ablation_backbone_vlcs_k256} compares convolutional and transformer backbones under the selected $(K, \text{top-}k)$ of Table~\ref{tab:stage1_hparams}, so that differences isolate the feature representation rather than the codebook schedule. DINOv3-B with CLS+avg-last-4 yields the highest or joint-highest Acc on five of the six datasets and is competitive on TerraIncognita, where several strong backbones sit within $0.04$ Acc of the ceiling. Supervised ViT-B/16 and MAE-B trail substantially on DomainNet, Office-Home, and VLCS, while DINOv2-B and larger DINOv3 variants (DINOv3-L / ViT-H) do not consistently improve over DINOv3-B under this protocol. Among DINOv3-B feature variants, CLS alone matches CLS+avg-last-4 on DomainNet ($91.01\%$ Acc / $88.28\%$ F1 at $K{=}8192$, top-$k{=}4$), but is worse on Office-Home ($79.91$ vs.\ $86.36$), VLCS ($86.90$ vs.\ $94.59$), PACS ($97.83$ vs.\ $99.41$), and CDDB-Hard ($93.58$ vs.\ $94.22$). We adopt CLS+avg-last-4 features for all reported Phase-I experiments (Phase-II still uses final-layer CLS only; see Coefficient-Space ChebyKAN Adaptation of \mainmat{}).

\paragraph{Aggregation width.} Table~\ref{tab:sensitivity_topk_pacs_vlcs_k2} sweeps top-$k$ under the selected codebook sizes. Moderate aggregation helps: DomainNet and Office-Home peak at top-$k{=}4$, while PACS, VLCS, and CDDB-Hard peak at top-$k{=}2$. TerraIncognita remains at $99.96\%$ Acc for top-$k{\in}\{1,2,4\}$. Beyond the peak, Acc falls on DomainNet and VLCS as top-$k$ grows, consistent with dilution by lower-ranked prototypes, but the trend is not universal: Office-Home Acc rebounds from $71.50$ at $k{=}2048$ to $74.26$ at $k{=}4096$, PACS from $92.70$ to $94.18$ over the same step, TerraIncognita from $62.85$ at $k{=}4096$ to $77.00$ at $k{=}8192$, and CDDB-Hard from $84.25$ to $86.36$ (Table~\ref{tab:sensitivity_topk_pacs_vlcs_k2}). We adopt the compact top-$k$ values in Table~\ref{tab:stage1_hparams} from the per-dataset peaks.

\begin{table*}[t]
\centering
\footnotesize
\caption{Phase-II stability extras for the proposed method and DIL baselines. LastDom / WorstDom / AIA are \textbf{oracle} (O-LastDom / O-WorstDom / O-AIA) for methods with a domain selector; DomSel is stage-wise routed. MagMax/DUCT/RANPAC/ESN use their native single accuracy matrix (no DomSel). Best value per column in bold (higher is better; ties bolded jointly).}
\label{tab:stability_six}
\setlength{\tabcolsep}{4.0pt}
\resizebox{\textwidth}{!}{%
\begin{tabular}{@{}ll!{\vrule width 0.6pt}c!{\vrule width 0.6pt}c!{\vrule width 0.6pt}c!{\vrule width 0.6pt}c!{\vrule width 0.6pt}c!{\vrule width 0.6pt}c@{}}
\toprule
Method & Metric & DomainNet & Office-Home & PACS & VLCS & TerraIncognita & CDDB-Hard \\
\midrule
\multicolumn{8}{l}{\textit{End-to-end methods (single-stream)}} \\ \hline
\multirow{2}{*}{MagMax}
  & LastDom / WorstDom & 41.90 / 41.90 & \textbf{93.11} / 76.98 & 97.71 / 97.71 & 84.91 / 75.14 & 87.49 / 72.55 & 48.19 / 48.19 \\
  & AIA & 78.52 & 86.84 & 99.40 & 88.29 & 82.26 & 88.11 \\
\midrule
\multirow{2}{*}{DUCT}
  & LastDom / WorstDom & 21.19 / 15.19 & 92.88 / 75.72 & 87.01 / 87.01 & 83.23 / 68.36 & 86.97 / 64.43 & 45.78 / 45.78 \\
  & AIA & 63.94 & 86.01 & 98.04 & 85.31 & 74.17 & 83.69 \\
\midrule
\multirow{2}{*}{RANPAC}
  & LastDom / WorstDom & 44.09 / 40.68 & 92.19 / 73.31 & 82.42 / 82.42 & 83.23 / 78.72 & \textbf{93.95 / 85.20} & 50.60 / 50.60 \\
  & AIA & 71.39 & 84.64 & 96.50 & 86.94 & \textbf{89.40} & 89.40 \\
\midrule
\multirow{2}{*}{ESN}
  & LastDom / WorstDom & 61.44 / 42.18 & 92.19 / 75.03 & 84.59 / 84.59 & 83.54 / 77.97 & 93.33 / 81.59 & 59.04 / 59.04 \\
  & AIA & 74.22 & 84.71 & 97.50 & 87.29 & 86.10 & 90.43 \\
\midrule
\multicolumn{8}{l}{\textit{Two-stage methods}} \\ \hline
\multirow{3}{*}{SOYO}
  & LastDom / WorstDom & 70.39 / 1.47 & 2.30 / 1.37 & 21.02 / 19.23 & 39.18 / 39.18 & 49.74 / 23.86 & \textbf{72.29 / 72.29} \\
  & AIA & 71.79 & 3.20 & 23.29 & 46.95 & 38.51 & \textbf{93.36} \\
  & DomSel & 0.825 & 0.819 & 0.972 & 0.880 & 0.983 & 0.894 \\
\midrule
\multirow{3}{*}{PINA}
  & LastDom / WorstDom & \textbf{71.40} / 1.15 & 2.41 / 1.37 & 21.02 / 19.23 & 39.18 / 39.18 & 49.74 / 9.20 & 65.06 / 65.06 \\
  & AIA & 53.74 & 42.19 & 62.27 & 69.33 & 47.64 & 92.18 \\
  & DomSel & 0.779 & 0.772 & 0.950 & 0.877 & 0.980 & 0.899 \\
\midrule
\multirow{3}{*}{MoE-Adapters}
  & LastDom / WorstDom & 59.46 / 50.90 & 87.83 / 73.31 & 90.70 / 90.70 & 81.86 / 75.14 & 88.31 / 63.48 & 57.83 / 57.83 \\
  & AIA & 75.20 & 79.86 & 96.34 & 84.65 & 76.59 & 77.83 \\
  & DomSel & 0.692 & 0.777 & 0.956 & 0.813 & 0.995 & 0.859 \\
\midrule
\multirow{3}{*}{LDB}
  & LastDom / WorstDom & 50.39 / 36.81 & 87.37 / 72.85 & 88.54 / 88.54 & 80.18 / 76.65 & 86.56 / 70.83 & 50.60 / 50.60 \\
  & AIA & 67.95 & 80.51 & 96.01 & 85.34 & 77.79 & 75.04 \\
  & DomSel & 0.785 & 0.696 & 0.923 & 0.797 & 0.829 & 0.859 \\
\midrule
\multirow{3}{*}{S-Prompts}
  & LastDom / WorstDom & 56.65 / 39.18 & 91.27 / 71.82 & 75.41 / 75.41 & 79.42 / 69.49 & 75.79 / 51.49 & 59.04 / 59.04 \\
  & AIA & 72.44 & 80.90 & 95.92 & 81.89 & 61.13 & 83.62 \\
  & DomSel & 0.776 & 0.763 & 0.956 & 0.881 & 0.973 & 0.899 \\
\midrule
\multirow{3}{*}{HiDe-Prompt}
  & LastDom / WorstDom & 50.00 / 23.57 & 92.42 / 63.80 & 86.75 / 81.20 & 81.40 / 71.19 & 70.77 / 33.21 & 55.42 / 47.75 \\
  & AIA & 61.80 & 76.59 & 94.99 & 82.68 & 54.16 & 65.09 \\
  & DomSel & 0.492 & 0.624 & 0.597 & 0.658 & 0.616 & 0.432 \\
\midrule
\multirow{3}{*}{\textbf{ScePA (Ours)}}
  & LastDom / WorstDom & 63.43 / \textbf{54.84} & \textbf{93.11 / 84.99} & \textbf{98.74 / 98.74} & \textbf{85.98 / 81.17} & 92.62 / 74.84 & 62.65 / 62.65 \\
  & AIA & \textbf{81.01} & \textbf{90.13} & \textbf{99.62} & \textbf{89.35} & 82.03 & 93.13 \\
  & DomSel & \textbf{0.892} & \textbf{0.868} & \textbf{0.979} & \textbf{0.939} & \textbf{1.000} & \textbf{0.937} \\
\bottomrule
\end{tabular}%
}
\end{table*}

\begin{table*}[t]
\centering
\footnotesize
\setlength{\tabcolsep}{2.2pt}
\caption{End-to-end accuracy (AT, \%) and signed backward transfer (FT, pp) with matched frozen DINOv3 backbones. R-AT/R-FT are reported for methods with routing; AT/FT for single-stream RANPAC and ESN. Best results per metric and dataset are \textbf{bold}.}
\label{tab:supp_backbone_matched_dinov3}
\renewcommand{\arraystretch}{1.05}
\begin{tabular*}{\textwidth}{@{}l@{\extracolsep{\fill}}cccccc@{}}
\toprule
Method
 & DomainNet
 & Office-Home
 & PACS
 & VLCS
 & TerraInc.
 & CDDB-Hard \\
\midrule
ESN (DINOv3)
 & 64.27 / $-0.67$
 & 88.64 / $\mathbf{0.05}$
 & 98.41 / $-0.05$
 & 85.02 / $\mathbf{-0.16}$
 & 51.10 / $-0.15$
 & 68.44 / $-0.87$ \\
RANPAC (DINOv3)
 & 71.79 / $\mathbf{-0.24}$
 & 90.47 / $-0.18$
 & 98.20 / $\mathbf{0.00}$
 & 88.45 / $-1.52$
 & \textbf{88.42} / $-0.13$
 & 82.40 / $-0.19$ \\
\textbf{ScePA (Ours)}
 & \textbf{74.29} / $-0.28$
 & \textbf{91.56} / $-0.30$
 & \textbf{99.54} / $\mathbf{0.00}$
 & \textbf{89.30} / $-0.42$
 & 82.17 / $\mathbf{0.04}$
 & \textbf{83.63} / $\mathbf{-0.02}$ \\
\bottomrule
\end{tabular*}
\end{table*}

\begin{table*}[t]
\centering
\footnotesize
\setlength{\tabcolsep}{2.4pt}
\caption{Full matched-feature routing ablation (DINOv3-B CLS+avg-last-4); not matched-memory across all rows.
Acc/F1 (\%); MiB/ms are codebook storage and mean per-image latency.
Centroid / random use $K{=}1$ ($\approx$0.02\,MiB on DomainNet); other rows use the selected $K$ (Table~\ref{tab:stage1_hparams}; $144$\,MiB on DomainNet), with spherical top-1 at $\kappa{=}1$ and proposed / Euclidean at the selected top-$k$.
Best Acc/F1 per dataset in bold.}
\label{tab:router_control_full}
\renewcommand{\arraystretch}{1.05}
\resizebox{\textwidth}{!}{%
\begin{tabular}{@{}lcccccccccccc@{}}
\toprule
\multirow{2}{*}{Router}
  & \multicolumn{2}{c}{DomainNet}
  & \multicolumn{2}{c}{Office-Home}
  & \multicolumn{2}{c}{PACS}
  & \multicolumn{2}{c}{VLCS}
  & \multicolumn{2}{c}{TerraInc.}
  & \multicolumn{2}{c}{CDDB-Hard} \\
 & \multicolumn{2}{c}{\footnotesize $K{=}8192$, $k{=}4$}
 & \multicolumn{2}{c}{\footnotesize $K{=}8192$, $k{=}4$}
 & \multicolumn{2}{c}{\footnotesize $K{=}8192$, $k{=}2$}
 & \multicolumn{2}{c}{\footnotesize $K{=}256$, $k{=}2$}
 & \multicolumn{2}{c}{\footnotesize $K{=}8192$, $k{=}4$}
 & \multicolumn{2}{c}{\footnotesize $K{=}8192$, $k{=}2$} \\
\cmidrule(lr){2-3}\cmidrule(lr){4-5}\cmidrule(lr){6-7}\cmidrule(lr){8-9}\cmidrule(lr){10-11}\cmidrule(lr){12-13}
 & Acc/F1 & MiB/ms
 & Acc/F1 & MiB/ms
 & Acc/F1 & MiB/ms
 & Acc/F1 & MiB/ms
 & Acc/F1 & MiB/ms
 & Acc/F1 & MiB/ms \\
\midrule
Single domain centroid
  & 85.70/81.28 & 0.02/0.010
  & 76.96/75.21 & 0.01/0.066
  & 98.82/98.51 & 0.01/0.529
  & 83.73/83.17 & 0.01/0.179
  & 84.75/81.51 & 0.01/0.069
  & 88.08/76.57 & 0.01/0.103 \\
Random features ($K{=}1$)
  & 47.31/36.35 & 0.02/0.011
  & 68.23/64.71 & 0.01/0.107
  & 89.94/85.46 & 0.01/0.446
  & 40.28/36.51 & 0.01/0.205
  & 35.84/33.74 & 0.01/0.059
  & 59.26/40.60 & 0.01/0.090 \\
Euclidean $k$-means + top-$k$
  & 89.98/87.23 & 144.00/0.075
  & 85.26/84.10 & 36.54/0.306
  & 98.31/98.07 & 26.30/0.271
  & 93.11/93.97 & 3.00/0.025
  & 99.20/99.20 & 58.10/0.467
  & 93.29/85.19 & 47.04/0.399 \\
Spherical $k$-means + top-1
  & 89.37/86.14 & 144.00/0.043
  & 85.11/83.56 & 36.54/0.296
  & 99.31/99.09 & 26.30/0.275
  & 93.71/94.69 & 3.00/0.031
  & \textbf{99.96}/\textbf{99.96} & 58.10/0.461
  & 93.90/86.16 & 47.04/0.398 \\
\textbf{Spherical kNN-DSC (proposed)}
  & \textbf{91.01}/\textbf{88.28} & 144.00/0.044
  & \textbf{86.36}/\textbf{85.15} & 36.54/0.293
  & \textbf{99.41}/\textbf{99.21} & 26.30/0.267
  & \textbf{94.59}/\textbf{95.40} & 3.00/0.023
  & \textbf{99.96}/\textbf{99.96} & 58.10/0.461
  & \textbf{94.22}/\textbf{86.54} & 47.04/0.402 \\
\bottomrule
\end{tabular}%
}
\end{table*}

\begin{table*}[t]
\centering
\footnotesize
\caption{Sensitivity of Phase-I kNN-DSC codebook size $K$
(PACS/VLCS/CDDB-Hard at top-$k{=}2$; other datasets at top-$k{=}4$).
Backbone is DINOv3-B (CLS+avg last4). Best value per column in bold.}
\label{tab:sensitivity_dsc_k_pacs_vlcs_cddb_k2}
\setlength{\tabcolsep}{3.2pt}
\begin{tabular*}{\textwidth}{@{}l@{\extracolsep{\fill}}cccccccccccc@{}}
\toprule
\multicolumn{1}{c}{\multirow{3}{*}{$K$}} &
\multicolumn{2}{c}{DomainNet} &
\multicolumn{2}{c}{Office-Home} &
\multicolumn{2}{c}{PACS} &
\multicolumn{2}{c}{VLCS} &
\multicolumn{2}{c}{TerraIncognita} &
\multicolumn{2}{c}{CDDB-Hard} \\
 & \multicolumn{2}{c}{\footnotesize $k{=}4$} &
   \multicolumn{2}{c}{\footnotesize $k{=}4$} &
   \multicolumn{2}{c}{\footnotesize $k{=}2$} &
   \multicolumn{2}{c}{\footnotesize $k{=}2$} &
   \multicolumn{2}{c}{\footnotesize $k{=}4$} &
   \multicolumn{2}{c}{\footnotesize $k{=}2$} \\
\cmidrule(lr){2-3}\cmidrule(lr){4-5}\cmidrule(lr){6-7}\cmidrule(lr){8-9}\cmidrule(lr){10-11}\cmidrule(lr){12-13}
 & Acc & F1 & Acc & F1 & Acc & F1 & Acc & F1 & Acc & F1 & Acc & F1 \\
\midrule
128  & 87.44 & 84.26 & 83.86 & 82.61 & \textbf{99.41} & \textbf{99.21} & 93.71 & 94.68 & 99.54 & 99.42 & 93.73 & 84.17 \\
256  & 88.07 & 84.99 & 85.14 & 84.11 & 99.31 & 99.07 & \textbf{94.59} & \textbf{95.40} & 99.62 & 99.52 & 93.70 & 83.98 \\
512  & 88.83 & 85.82 & 85.65 & 84.57 & \textbf{99.41} & \textbf{99.21} & 93.89 & 94.83 & 99.82 & 99.78 & 93.98 & 85.33 \\
1024 & 89.46 & 86.55 & 85.85 & 84.52 & 99.11 & 98.81 & 93.61 & 94.62 & 99.92 & 99.91 & 93.88 & 84.43 \\
2048 & 90.08 & 87.24 & 86.20 & 84.40 & 99.31 & 99.07 & 93.66 & 94.54 & \textbf{99.96} & \textbf{99.96} & 93.21 & 83.52 \\
4096 & 90.66 & 87.86 & \textbf{86.36} & \textbf{85.15} & \textbf{99.41} & \textbf{99.21} & 93.15 & 94.01 & \textbf{99.96} & \textbf{99.96} & 93.75 & 85.88 \\
8192 & \textbf{91.01} & \textbf{88.28} & \textbf{86.36} & \textbf{85.15} & \textbf{99.41} & \textbf{99.21} & 93.15 & 94.01 & \textbf{99.96} & \textbf{99.96} & \textbf{94.22} & \textbf{86.54} \\
\bottomrule
\end{tabular*}
\end{table*}

\begin{table*}[t]
\centering
\footnotesize
\caption{Model ablation of the Phase-I kNN-DSC router.
Each backbone uses the selected $(K, \text{top-}k)$ from
Table~\ref{tab:stage1_hparams} (shown in the column headers).
Accuracy and F1 (\%); best value per column in bold.}
\label{tab:ablation_backbone_vlcs_k256}
\setlength{\tabcolsep}{3.2pt}
\renewcommand{\arraystretch}{1.05}
\resizebox{\textwidth}{!}{%
\begin{tabular}{lcccccccccccc}
\toprule
\multicolumn{1}{c}{\multirow{3}{*}{Backbone}} & \multicolumn{2}{c}{DomainNet} & \multicolumn{2}{c}{Office-Home} & \multicolumn{2}{c}{PACS} & \multicolumn{2}{c}{VLCS} & \multicolumn{2}{c}{TerraIncognita} & \multicolumn{2}{c}{CDDB-Hard} \\
 & \multicolumn{2}{c}{\footnotesize $K{=}8192$, $k{=}4$} & \multicolumn{2}{c}{\footnotesize $K{=}8192$, $k{=}4$} & \multicolumn{2}{c}{\footnotesize $K{=}8192$, $k{=}2$} & \multicolumn{2}{c}{\footnotesize $K{=}256$, $k{=}2$} & \multicolumn{2}{c}{\footnotesize $K{=}8192$, $k{=}4$} & \multicolumn{2}{c}{\footnotesize $K{=}8192$, $k{=}2$} \\
\cmidrule(lr){2-3}\cmidrule(lr){4-5}\cmidrule(lr){6-7}\cmidrule(lr){8-9}\cmidrule(lr){10-11}\cmidrule(lr){12-13}
 & Acc & F1 & Acc & F1 & Acc & F1 & Acc & F1 & Acc & F1 & Acc & F1 \\
\midrule
ResNet-50 & 86.37 & 82.57 & 76.54 & 74.01 & 97.24 & 96.41 & 87.32 & 88.68 & 99.94 & 99.92 & 93.32 & 82.88 \\
ConvNeXt-B & 86.66 & 82.70 & 76.86 & 74.15 & 97.14 & 96.41 & 88.81 & 89.71 & 99.78 & 99.74 & 93.79 & 87.50 \\
Swin-B & 88.34 & 84.80 & 77.95 & 75.31 & 97.83 & 97.31 & 89.84 & 90.69 & \textbf{99.98} & \textbf{99.98} & 94.16 & \textbf{88.51} \\
ViT-B/16 & 85.04 & 81.01 & 74.20 & 70.58 & 96.35 & 95.28 & 84.29 & 85.58 & 99.90 & 99.91 & 91.99 & 82.97 \\
MAE-B & 80.77 & 76.30 & 65.95 & 63.06 & 91.72 & 89.12 & 76.08 & 78.11 & 99.84 & 99.82 & 88.27 & 69.11 \\
EVA-02-B & 88.91 & 85.66 & 81.87 & 80.10 & 97.53 & 97.06 & 89.23 & 90.54 & 99.94 & 99.94 & 93.43 & 83.45 \\
iBOT-B & 86.19 & 82.34 & 76.25 & 73.46 & 97.44 & 96.69 & 88.44 & 89.86 & 99.90 & 99.89 & 93.15 & 83.62 \\
DINOv2-B & 86.48 & 82.45 & 84.92 & 82.98 & 99.21 & 98.94 & 90.30 & 91.59 & \textbf{99.98} & \textbf{99.98} & 93.49 & 84.05 \\
DINOv3-S (CLS+avg last4) & 87.87 & 84.24 & 83.70 & 82.20 & 98.72 & 98.31 & 91.52 & 92.70 & \textbf{99.98} & \textbf{99.98} & 93.30 & 84.77 \\
DINOv3-B (mean patch) & 87.97 & 84.39 & 80.20 & 77.98 & 97.93 & 97.40 & 87.46 & 88.83 & \textbf{99.98} & \textbf{99.98} & 93.40 & 83.19 \\
DINOv3-B (CLS) & \textbf{91.01} & \textbf{88.28} & 79.91 & 77.34 & 97.83 & 97.35 & 86.90 & 87.88 & 99.94 & 99.93 & 93.58 & 84.99 \\
DINOv3-B (CLS+mean patch) & 87.71 & 84.18 & 81.39 & 79.03 & 97.93 & 97.45 & 88.02 & 89.11 & \textbf{99.98} & \textbf{99.98} & 93.94 & 85.46 \\
DINOv3-B (mean patch+avg last4) & 89.09 & 85.87 & 81.00 & 78.58 & 98.03 & 97.62 & 84.29 & 85.86 & 99.96 & 99.96 & 93.14 & 84.60 \\
DINOv3-L (CLS+avg last4) & 86.47 & 82.44 & 84.63 & 82.83 & 99.11 & 98.85 & 91.66 & 92.69 & \textbf{99.98} & \textbf{99.98} & 93.15 & 83.02 \\
DINOv3-ViT-H (CLS+avg last4) & 82.76 & 78.11 & 84.05 & 82.80 & 98.52 & 98.02 & 91.38 & 92.44 & 99.90 & 99.89 & 92.16 & 81.06 \\
\textbf{DINOv3-B (CLS+avg last4)} & \textbf{91.01} & \textbf{88.28} & \textbf{86.36} & \textbf{85.15} & \textbf{99.41} & \textbf{99.21} & \textbf{94.59} & \textbf{95.40} & 99.96 & 99.96 & \textbf{94.22} & 86.54 \\
\bottomrule
\end{tabular}%
}
\end{table*}

\begin{table*}[t]
\centering
\footnotesize
\caption{Sensitivity of Phase-I kNN-DSC top-$k$. PACS uses $K{=}8192$
(full top-$k$ sweep). VLCS uses $K{=}256$ with top-$k$ reported up to
$256$ (larger top-$k$ entries are marked with dashes).
Remaining datasets use $K{=}8192$. Backbone is DINOv3-B (CLS+avg last4).
Best value per column in bold. For VLCS, we cannot go beyond top-$k$ = 256 since top-$k$ is limited by $K$.}
\label{tab:sensitivity_topk_pacs_vlcs_k2}
\setlength{\tabcolsep}{3.2pt}
\renewcommand{\arraystretch}{1.05}
\begin{tabular*}{\textwidth}{@{}l@{\extracolsep{\fill}}cccccccccccc@{}}
\toprule
\multicolumn{1}{c}{\multirow{3}{*}{top-$k$}} &
\multicolumn{2}{c}{DomainNet} &
\multicolumn{2}{c}{Office-Home} &
\multicolumn{2}{c}{PACS} &
\multicolumn{2}{c}{VLCS} &
\multicolumn{2}{c}{TerraIncognita} &
\multicolumn{2}{c}{CDDB-Hard} \\
 & \multicolumn{2}{c}{\footnotesize $K{=}8192$} &
   \multicolumn{2}{c}{\footnotesize $K{=}8192$} &
   \multicolumn{2}{c}{\footnotesize $K{=}8192$} &
   \multicolumn{2}{c}{\footnotesize $K{=}256$} &
   \multicolumn{2}{c}{\footnotesize $K{=}8192$} &
   \multicolumn{2}{c}{\footnotesize $K{=}8192$} \\
\cmidrule(lr){2-3}\cmidrule(lr){4-5}\cmidrule(lr){6-7}\cmidrule(lr){8-9}\cmidrule(lr){10-11}\cmidrule(lr){12-13}
 & Acc & F1 & Acc & F1 & Acc & F1 & Acc & F1 & Acc & F1 & Acc & F1 \\
\midrule
1    & 89.37 & 86.14 & 85.11 & 83.56 & 99.31 & 99.09 & 93.71 & 94.69 & \textbf{99.96} & \textbf{99.96} & 93.90 & 86.16 \\
2    & 90.76 & 87.94 & 86.20 & 84.83 & \textbf{99.41} & \textbf{99.21} & \textbf{94.59} & \textbf{95.40} & \textbf{99.96} & \textbf{99.96} & \textbf{94.22} & \textbf{86.54} \\
4    & \textbf{91.01} & \textbf{88.28} & \textbf{86.36} & \textbf{85.15} & 99.21 & 98.94 & 94.31 & 95.11 & \textbf{99.96} & \textbf{99.96} & 94.00 & 85.70 \\
8    & 90.84 & 88.05 & 85.91 & 84.55 & 99.01 & 98.67 & 93.15 & 94.15 & 99.94 & 99.93 & 93.30 & 83.24 \\
16   & 90.41 & 87.53 & 84.85 & 83.37 & 98.92 & 98.54 & 92.35 & 93.43 & 99.86 & 99.83 & 92.54 & 80.38 \\
32   & 89.87 & 86.85 & 83.60 & 81.93 & 98.82 & 98.43 & 90.63 & 91.79 & 99.78 & 99.74 & 91.55 & 79.24 \\
64   & 89.33 & 86.15 & 82.48 & 80.61 & 98.22 & 97.64 & 87.13 & 87.64 & 99.52 & 99.43 & 90.27 & 74.95 \\
128  & 88.81 & 85.45 & 81.13 & 79.02 & 98.13 & 97.52 & 83.26 & 83.15 & 99.52 & 99.43 & 89.02 & 68.26 \\
256  & 88.27 & 84.73 & 79.33 & 76.81 & 97.14 & 96.44 & 79.39 & 79.15 & 99.19 & 99.05 & 88.03 & 66.56 \\
512  & 87.67 & 83.96 & 77.12 & 73.54 & 96.45 & 95.66 & - & - & 98.87 & 98.68 & 87.21 & 65.07 \\
1024 & 86.99 & 83.11 & 75.83 & 71.24 & 95.07 & 94.05 & - & - & 96.49 & 96.20 & 85.82 & 62.42 \\
2048 & 85.96 & 81.87 & 71.50 & 61.79 & 92.70 & 92.04 & - & - & 87.89 & 86.27 & 83.65 & 57.30 \\
4096 & 83.82 & 79.48 & 74.26 & 71.03 & 94.18 & 93.39 & - & - & 62.85 & 57.53 & 84.25 & 61.82 \\
8192 & 78.54 & 73.77 & 74.26 & 71.03 & 94.18 & 93.39 & - & - & 77.00 & 74.14 & 86.36 & 70.03 \\
\bottomrule
\end{tabular*}
\end{table*}

\begin{table*}[t]
\centering
\footnotesize
\caption{Phase-II LoRA rank $r$
($\alpha/r$ as in Table~\ref{tab:stage2_hparams}).
Best per column in bold.}
\label{tab:stage2_hp_lora_rank}
\setlength{\tabcolsep}{2.6pt}
\resizebox{\textwidth}{!}{%
\begin{tabular}{lcccccccccccccccccccccccc}
\toprule
\multirow{2}{*}{$r$} & \multicolumn{4}{c}{DomainNet} & \multicolumn{4}{c}{Office-Home} & \multicolumn{4}{c}{PACS} & \multicolumn{4}{c}{VLCS} & \multicolumn{4}{c}{TerraIncognita} & \multicolumn{4}{c}{CDDB-Hard} \\
\cmidrule(lr){2-5} \cmidrule(lr){6-9} \cmidrule(lr){10-13} \cmidrule(lr){14-17} \cmidrule(lr){18-21} \cmidrule(lr){22-25}
 & O-AT & O-FT & R-AT & R-FT & O-AT & O-FT & R-AT & R-FT & O-AT & O-FT & R-AT & R-FT & O-AT & O-FT & R-AT & R-FT & O-AT & O-FT & R-AT & R-FT & O-AT & O-FT & R-AT & R-FT \\
\midrule
64 & 74.21 & -0.0021 & 73.09 & \textbf{-0.2575} & 91.06 & -0.0426 & 91.25 & \textbf{-0.0598} & 99.19 & -0.0534 & 99.19 & -0.0534 & 88.67 & -0.1159 & 88.02 & \textbf{-0.3344} & 80.86 & 0.0085 & 80.86 & 0.0085 & 85.56 & -0.0547 & 82.66 & -0.0516 \\
128 & 74.94 & -0.0037 & 73.79 & -0.2712 & 91.17 & \textbf{0.0083} & 91.17 & -0.1979 & 99.35 & \textbf{0.0000} & 99.35 & \textbf{0.0000} & 88.64 & -0.0837 & 88.15 & -0.3639 & 81.32 & -0.0638 & 81.32 & -0.0638 & \textbf{86.02} & -0.0315 & 83.16 & -0.0287 \\
256 & \textbf{75.45} & \textbf{0.0030} & \textbf{74.29} & -0.2841 & \textbf{91.30} & 0.0000 & \textbf{91.56} & -0.2966 & \textbf{99.54} & \textbf{0.0000} & \textbf{99.54} & \textbf{0.0000} & \textbf{89.60} & \textbf{0.0000} & \textbf{89.30} & -0.4160 & \textbf{82.17} & \textbf{0.0362} & \textbf{82.17} & \textbf{0.0404} & 85.98 & \textbf{-0.0068} & \textbf{83.63} & \textbf{-0.0212} \\
\bottomrule
\end{tabular}%
}
\end{table*}

\begin{table*}[t]
\centering
\footnotesize
\caption{Phase-II LoRA scale $\alpha/r$
($r$ as in Table~\ref{tab:stage2_hparams}).
Best per column in bold.}
\label{tab:stage2_hp_lora_alpha}
\setlength{\tabcolsep}{2.6pt}
\resizebox{\textwidth}{!}{%
\begin{tabular}{lcccccccccccccccccccccccc}
\toprule
\multirow{2}{*}{$\alpha/r$} & \multicolumn{4}{c}{DomainNet} & \multicolumn{4}{c}{Office-Home} & \multicolumn{4}{c}{PACS} & \multicolumn{4}{c}{VLCS} & \multicolumn{4}{c}{TerraIncognita} & \multicolumn{4}{c}{CDDB-Hard} \\
\cmidrule(lr){2-5} \cmidrule(lr){6-9} \cmidrule(lr){10-13} \cmidrule(lr){14-17} \cmidrule(lr){18-21} \cmidrule(lr){22-25}
 & O-AT & O-FT & R-AT & R-FT & O-AT & O-FT & R-AT & R-FT & O-AT & O-FT & R-AT & R-FT & O-AT & O-FT & R-AT & R-FT & O-AT & O-FT & R-AT & R-FT & O-AT & O-FT & R-AT & R-FT \\
\midrule
1 & 75.24 & -0.0022 & 74.08 & \textbf{-0.2666} & 91.16 & -0.0127 & 91.11 & -0.2189 & 99.17 & -0.0534 & 99.17 & -0.0534 & 89.01 & -0.1502 & 88.71 & -0.4428 & 81.64 & \textbf{0.0372} & 81.64 & 0.0372 & 85.76 & \textbf{-0.0005} & 82.82 & \textbf{-0.0077} \\
2 & 75.41 & 0.0025 & 74.23 & -0.2769 & \textbf{91.42} & -0.0127 & 91.40 & \textbf{-0.1114} & \textbf{99.54} & \textbf{0.0000} & \textbf{99.54} & \textbf{0.0000} & 89.11 & -0.0038 & 88.93 & \textbf{-0.3951} & \textbf{82.17} & 0.0362 & \textbf{82.17} & \textbf{0.0404} & 85.98 & -0.0068 & \textbf{83.63} & -0.0212 \\
4 & 75.45 & \textbf{0.0030} & \textbf{74.29} & -0.2841 & 91.37 & -0.0172 & 91.44 & -0.3309 & 99.23 & \textbf{0.0000} & 99.08 & -0.0487 & \textbf{89.60} & \textbf{0.0000} & \textbf{89.30} & -0.4160 & 81.69 & -0.0595 & 81.69 & -0.0595 & \textbf{86.06} & -0.0081 & 83.44 & -0.0153 \\
8 & \textbf{75.48} & 0.0017 & 74.28 & -0.2965 & 91.30 & \textbf{0.0000} & \textbf{91.56} & -0.2966 & 99.41 & \textbf{0.0000} & 99.27 & -0.0975 & 89.09 & -0.0912 & 88.64 & -0.5196 & 81.37 & -0.0628 & 81.37 & -0.0585 & 85.98 & -0.0068 & \textbf{83.63} & -0.0212 \\
\bottomrule
\end{tabular}%
}
\end{table*}

\begin{table*}[t]
\centering
\footnotesize
\caption{Phase-II LoRA dropout. Best per column in bold.}
\label{tab:stage2_hp_lora_dropout}
\setlength{\tabcolsep}{2.6pt}
\resizebox{\textwidth}{!}{%
\begin{tabular}{lcccccccccccccccccccccccc}
\toprule
\multirow{2}{*}{dropout} & \multicolumn{4}{c}{DomainNet} & \multicolumn{4}{c}{Office-Home} & \multicolumn{4}{c}{PACS} & \multicolumn{4}{c}{VLCS} & \multicolumn{4}{c}{TerraIncognita} & \multicolumn{4}{c}{CDDB-Hard} \\
\cmidrule(lr){2-5} \cmidrule(lr){6-9} \cmidrule(lr){10-13} \cmidrule(lr){14-17} \cmidrule(lr){18-21} \cmidrule(lr){22-25}
 & O-AT & O-FT & R-AT & R-FT & O-AT & O-FT & R-AT & R-FT & O-AT & O-FT & R-AT & R-FT & O-AT & O-FT & R-AT & R-FT & O-AT & O-FT & R-AT & R-FT & O-AT & O-FT & R-AT & R-FT \\
\midrule
0.1 & 74.81 & \textbf{0.0073} & 73.64 & -0.2927 & 91.00 & \textbf{0.0000} & 91.23 & -0.2450 & 99.42 & \textbf{0.0000} & 99.27 & -0.0487 & 89.04 & -0.0182 & 88.72 & -0.5378 & 81.74 & \textbf{0.0608} & 81.74 & \textbf{0.0650} & 85.28 & -0.0308 & 82.96 & -0.0789 \\
0.3 & 75.21 & -0.0047 & 74.04 & -0.3116 & \textbf{91.48} & \textbf{0.0000} & 91.41 & -0.1674 & 99.41 & \textbf{0.0000} & 99.41 & \textbf{0.0000} & 88.89 & \textbf{0.0322} & 88.65 & -0.3515 & \textbf{82.17} & 0.0362 & \textbf{82.17} & 0.0404 & 85.24 & -0.1077 & 82.62 & -0.1540 \\
0.5 & \textbf{75.45} & 0.0030 & \textbf{74.29} & -0.2841 & 91.30 & \textbf{0.0000} & \textbf{91.56} & -0.2966 & \textbf{99.54} & \textbf{0.0000} & \textbf{99.54} & \textbf{0.0000} & \textbf{89.60} & 0.0000 & \textbf{89.30} & -0.4160 & \textbf{82.17} & 0.0362 & \textbf{82.17} & 0.0404 & \textbf{85.98} & \textbf{-0.0068} & \textbf{83.63} & -0.0212 \\
0.7 & 75.03 & -0.0016 & 73.86 & -0.2402 & 91.47 & -0.0216 & 91.39 & -0.1031 & \textbf{99.54} & \textbf{0.0000} & \textbf{99.54} & \textbf{0.0000} & 89.43 & -0.0789 & 89.18 & -0.4331 & 80.47 & -0.0106 & 80.47 & -0.0063 & 85.16 & -0.0434 & 82.76 & \textbf{-0.0168} \\
0.9 & 72.48 & -0.0083 & 71.59 & \textbf{-0.1850} & 90.63 & -0.0725 & 90.83 & \textbf{-0.0681} & 98.99 & \textbf{0.0000} & 98.99 & \textbf{0.0000} & 87.92 & -0.0960 & 87.84 & \textbf{-0.3183} & 77.81 & -0.0053 & 77.81 & -0.0053 & 83.99 & -0.0683 & 81.53 & -0.0652 \\
\bottomrule
\end{tabular}%
}
\end{table*}

\begin{table*}[t]
\centering
\footnotesize
\caption{Phase-II learning rate $\mathrm{lr}$. Best per column in bold.}
\label{tab:stage2_hp_lrate}
\setlength{\tabcolsep}{2.6pt}
\resizebox{\textwidth}{!}{%
\begin{tabular}{lcccccccccccccccccccccccc}
\toprule
\multirow{2}{*}{$\mathrm{lr}$} & \multicolumn{4}{c}{DomainNet} & \multicolumn{4}{c}{Office-Home} & \multicolumn{4}{c}{PACS} & \multicolumn{4}{c}{VLCS} & \multicolumn{4}{c}{TerraIncognita} & \multicolumn{4}{c}{CDDB-Hard} \\
\cmidrule(lr){2-5} \cmidrule(lr){6-9} \cmidrule(lr){10-13} \cmidrule(lr){14-17} \cmidrule(lr){18-21} \cmidrule(lr){22-25}
 & O-AT & O-FT & R-AT & R-FT & O-AT & O-FT & R-AT & R-FT & O-AT & O-FT & R-AT & R-FT & O-AT & O-FT & R-AT & R-FT & O-AT & O-FT & R-AT & R-FT & O-AT & O-FT & R-AT & R-FT \\
\midrule
$3{\times}10^{-5}$ & 75.40 & \textbf{0.0039} & 74.23 & \textbf{-0.2740} & 91.33 & \textbf{0.0299} & 91.42 & \textbf{-0.0687} & 99.23 & \textbf{0.0000} & 99.23 & \textbf{0.0000} & 89.15 & -0.0751 & 88.85 & \textbf{-0.2689} & 81.34 & -0.0671 & 81.34 & -0.0671 & \textbf{86.12} & -0.0883 & 83.05 & -0.0802 \\
$10^{-4}$ & \textbf{75.45} & 0.0030 & \textbf{74.29} & -0.2841 & 91.30 & 0.0000 & \textbf{91.56} & -0.2966 & \textbf{99.54} & \textbf{0.0000} & \textbf{99.54} & \textbf{0.0000} & 89.11 & -0.0038 & 88.93 & -0.3951 & \textbf{82.17} & \textbf{0.0362} & \textbf{82.17} & \textbf{0.0404} & 85.98 & -0.0068 & \textbf{83.63} & -0.0212 \\
$3{\times}10^{-4}$ & 75.40 & \textbf{0.0039} & 74.23 & \textbf{-0.2740} & \textbf{91.61} & -0.0299 & 91.43 & -0.5237 & 99.41 & \textbf{0.0000} & 99.27 & -0.0975 & \textbf{89.60} & \textbf{0.0000} & \textbf{89.30} & -0.4160 & 81.93 & -0.0447 & 81.93 & -0.0404 & 85.88 & \textbf{0.0237} & 82.47 & \textbf{-0.0116} \\
\bottomrule
\end{tabular}%
}
\end{table*}

\clearpage
\clearpage

\subsection{Adaptation Hyperparameter Sensitivity}
\label{sec:ablation_stage2}

We next ablate Phase-II training choices with one-at-a-time sweeps around the configurations in Table~\ref{tab:stage2_hparams}. Each table reports O-AT, O-FT, R-AT, and R-FT, with the best entry per column in bold. Unless the swept axis is a regularization weight, we keep $\lambda_{\mathrm{anchor}}{=}\lambda_{\mathrm{cos}}{=}1$ and use the shared-classifier recipe ($r{=}256$ throughout unless the rank axis is swept).

\justify\textbf{LoRA capacity.} Tables~\ref{tab:stage2_hp_lora_rank}--\ref{tab:stage2_hp_lora_dropout} vary rank $r$, scale $\alpha/r$, and dropout. Table~\ref{tab:stage2_hp_lora_rank} varies only $r$ ($\alpha/r$ from Table~\ref{tab:stage2_hparams}): $r{=}256$ attains the highest R-AT on every dataset; CDDB-Hard is the only case where a smaller rank wins on O-AT ($r{=}128$) while still trailing on R-AT. Table~\ref{tab:stage2_hp_lora_alpha} varies only $\alpha/r$ ($r$ from Table~\ref{tab:stage2_hparams}): the scale with highest R-AT is dataset-dependent and need not maximize O-AT. DomainNet and Office-Home use $\alpha/r{=}4$ and $8$ in Table~\ref{tab:stage2_hparams}, respectively, even though neighboring scales can improve O-AT slightly (Sec.~\ref{sec:impl}). Moderate dropout ($0.3$--$0.7$) is more stable than dropout $0.9$, which collapses accuracy across datasets (Table~\ref{tab:stage2_hp_lora_dropout}).

\justify \textbf{Optimizer.} Tables~\ref{tab:stage2_hp_lrate}--\ref{tab:stage2_hp_weight_decay} vary adapter learning rate, classifier learning rate, and weight decay. Learning-rate choices affect R-AT and O-AT differently on several datasets: $\mathrm{lr}{=}10^{-4}$ yields the highest R-AT on DomainNet, PACS, TerraIncognita, and CDDB-Hard, while VLCS peaks at $\mathrm{lr}{=}3{\times}10^{-4}$ and Office-Home's highest R-AT at $10^{-4}$ coexists with a higher O-AT at $3{\times}10^{-4}$. Classifier learning rates around $3{\times}10^{-4}$--$10^{-3}$ and small or zero weight decay are generally more stable in these sweeps.

\paragraph{GPM energy thresholds and head regularization.} Tables~\ref{tab:stage2_hp_lamb} and~\ref{tab:stage2_hp_lame} vary the energy-threshold endpoints from Coefficient-Space ChebyKAN Adaptation of \mainmat{}.
Threshold endpoints near $(\epsilon_{\mathrm{lo}},\epsilon_{\mathrm{hi}}) {=}(0.90,0.99)$ yield the highest R-AT on most datasets, with Office-Home peaking at a slightly larger $\epsilon_{\mathrm{hi}}{=}0.999$.

\paragraph{Shared-classifier and regularization controls with $\lambda_{\mathrm{anchor}}$ and $\lambda_{\mathrm{cos}}$ (all datasets).}
Table~\ref{tab:ablation_classifier_six} extends Table~\ref{tab:ablation_classifier} of \mainmat{} beyond DomainNet, ablating $(\lambda_{\mathrm{anchor}},\lambda_{\mathrm{cos}})$ for the shared classifier and comparing independent heads.
Independent heads use the same Phase-II LoRA/GPM hyperparameters as the shared $(1,1)$ baseline for a fair comparison, differing only in classifier architecture.
Regularization need not maximize oracle Acc, and its value is best read jointly with forgetting and classifier-head storage.
On DomainNet, removing both terms collapses R-AT from $74.29\%$ to $67.91\%$ and worsens R-FT from $-0.28$ to $-1.31$\,pp; cosine alone remains weak (R-AT $70.92\%$, R-FT $-1.09$).
The proposed $(\lambda_{\mathrm{anchor}},\lambda_{\mathrm{cos}}){=}(1,1)$ attains the best shared R-AT on DomainNet, Office-Home ($91.56$), PACS ($99.54$), VLCS ($89.30$), and CDDB-Hard ($83.63$).
On Office-Home, independent heads slightly exceed shared $(1,1)$ in O-AT ($91.48$ vs.\ $91.30$) but trail in R-AT ($91.24$ vs.\ $91.56$) and R-FT ($-0.40$ vs.\ $-0.30$), while unregularized shared $(0,0)$ is weaker on both R-AT ($90.63$) and R-FT ($-0.33$).
TerraIncognita is the exception where multihead raises R-AT substantially ($88.99$ vs.\ $82.17$) by avoiding shared-head drift, at the cost of $T$ classifier heads.
Thus shared $(1,1)$ is retained as the default for parameter efficiency and strong routed accuracy/forgetting, not because it dominates Acc on every dataset.

\subsection{GPM Initialization and Adapter Controls}
\label{sec:supp_gpm_controls}

\paragraph{Adapter controls.}
Table~\ref{tab:ablation_adapter_six} extends Table~\ref{tab:ablation_adapter} of \mainmat{}.
``No domain adapter'' is sequential ChebyKAN FT without coeff-LoRA (KAN FT): with a single shared head and no domain adapters, Acc/FT are routing-independent (O${=}$R by construction), so a single Acc and FT are reported.
``Random $A$'' is coeff-LoRA with no GPM (default LoRA $A$ kept frozen).
No-adapter KAN FT is weakest among LoRA ablations in Table~\ref{tab:ablation_adapter_six}, especially on DomainNet ($53.10$, FT $-4.13$) and TerraIncognita ($59.65$, FT $-6.31$).
Random $A$ trails throughout (DomainNet $74.28/73.09$ vs.\ $75.45/74.29$; Office-Home $90.74/89.79$ vs.\ $91.30/91.56$; PACS $98.29/97.94$ vs.\ $99.54/99.54$; VLCS $87.05/86.72$ vs.\ $89.60/89.30$; TerraIncognita $81.37$ vs.\ $82.17$; CDDB-Hard $84.32/82.21$ vs.\ $85.98/83.63$).

\paragraph{GPM initialization analysis.}
Projected GPM with frozen $A$ (Table~\ref{tab:ablation_gpm_init_six}) is the proposed setting and attains the best R-AT on DomainNet, Office-Home, PACS, VLCS, and CDDB-Hard, and the best O-AT on those datasets except Office-Home, where trainable-$A$ DualGPM edges O-AT ($91.48$ vs.\ $91.30$) while still trailing on R-AT ($91.52$ vs.\ $91.56$).
Table~\ref{tab:ablation_gpm_init_six} further isolates DualGPM with trainable $A$ on all six datasets (DomainNet $74.53/73.51$; Office-Home $91.48/91.52$; PACS $99.13/98.79$; VLCS $87.54/87.14$; TerraIncognita $81.10/81.10$; CDDB-Hard $85.12/82.15$) and O-LoRA~\cite{wang2023orthogonal} soft $A_i^\top A_t$ on all six datasets (DomainNet $74.33/73.21$; Office-Home $90.91/90.94$; PACS $98.71/98.40$; VLCS $89.31/88.71$; TerraIncognita $81.32/81.32$; CDDB-Hard $84.67/82.53$).
Trainable-$A$ DualGPM and O-LoRA trail frozen-$A$ DualGPM on R-AT across all six datasets, and on O-AT on five of six (Office-Home excluded).

\paragraph{Shared-head comparisons (no LoRA, no domain selector).}
Table~\ref{tab:ablation_sequential_ft_six} isolates the rehearsal-free sequential fine-tuning baseline that motivates domain-incremental adaptation: a frozen DINOv3 encoder with a single shared head updated on each new domain, without coeff-LoRA adapters, DualGPM, anchor/cosine regularization, or domain routing for adapter selection.
We instantiate the head as either a shared MLP (ChebyKAN replaced by $\mathrm{Linear}{\to}\mathrm{act}$) or the shared ChebyKAN used elsewhere (KAN FT; same setting as the ``No domain adapter'' row of Table~\ref{tab:ablation_adapter_six}).
Because there are no domain adapters, Acc/FT are routing-independent (O${=}$R by construction), so a single Acc and FT are reported; the proposed row repeats O-AT/R-AT (O-FT/R-FT) from Table~\ref{tab:ablation_adapter_six}.
Both sequential heads forget severely on DomainNet (MLP $48.87$, FT $-4.53$; KAN FT $53.10$, FT $-4.13$) and TerraIncognita (MLP $65.76$, FT $-5.62$; KAN FT $59.65$, FT $-6.31$), while the proposed coeff-LoRA$+$projected-GPM method recovers $75.45/74.29$ and $82.17/82.17$, respectively.
MLP can edge KAN FT on easier streams (PACS $98.46$ vs.\ $97.25$; VLCS $85.26$ vs.\ $84.08$; CDDB-Hard $79.76$ vs.\ $77.90$), but both trail the proposed Acc on every dataset, confirming that domain-specific coefficient adapters and protected-subspace initialization, not merely the choice of shared head, drive retention.

\subsection{Domain-Order Robustness}
\label{sec:ablation_domain_order}

Tables~\ref{tab:stage2_atft_combined} and~\ref{tab:end_to_end_atft} of \mainmat{} use one fixed learning order per dataset (Table~\ref{tab:datasets} of \mainmat{}).
Table~\ref{tab:supp_domain_order} reports that default order together with two alternatives per dataset for ScePA, ESN, and RANPAC under otherwise unchanged hyperparameters, splits, and evaluation protocol.
We report R-AT/R-FT for ScePA and AT/FT for single-stream ESN and RANPAC. Default-order numbers match Tables~\ref{tab:stage2_atft_combined} and~\ref{tab:end_to_end_atft} of \mainmat{}. ScePA remains stable across orders: DomainNet R-AT stays within $74.23$--$74.29$, VLCS within $88.96$--$89.30$, PACS within $98.97$--$99.54$, and Office-Home within $91.56$--$92.12$, while CDDB-Hard spans $83.33$--$83.87$ with larger forgetting on san$\to$whichfaceisreal$\to$biggan$\to$wild$\to$gaugan (R-FT $-2.77$). TerraIncognita is the main order-sensitive case for ScePA ($89.22$ / $88.29$ on the two alternatives vs.\ $82.17$ default), indicating that the default L38$\to$L43$\to$L46$\to$L100 schedule is comparatively hard. ScePA achieves the highest end-to-end accuracy across 17 of 18 domain orders, with RANPAC leading only on the default TerraIncognita order (89.34\% vs \ 82.17\%). These results indicate that ScePA's performance advantage generally persists across domain orders, although its accuracy remains order-dependent.
These results support the claim in \mainmat{} that ScePA's advantage is not an artifact of a single fixed domain order.

\subsection{Phase II Feature-Readout Ablation}
\label{sec:ablation_stage2_cls_readout}

Phase-I routing averages the last four CLS tokens, whereas Phase-II adaptation by default uses only the final-block CLS feature so that the ChebyKAN head receives the same readout used for its ImageNet-1K pretraining (Sec.~\ref{sec:impl}).
Table~\ref{tab:ablation_stage2_cls_readout} tests the alternative of feeding the same last-four CLS average into Phase II adapters and the shared classifier, keeping LoRA/GPM hyperparameters, the Phase I router, and all other training settings fixed to the paper configurations in Table~\ref{tab:stage2_hparams}.
Final-block CLS attains higher O-AT and R-AT on every benchmark: the largest routed margins are on PACS ($+1.38$), Office-Home ($+1.13$), DomainNet ($+1.03$), and CDDB-Hard ($+1.02$), with smaller but consistent gains on VLCS and TerraIncognita.
Thus matching the pretrained ChebyKAN input remains preferable to unifying Phase II with the routing readout.

\section{Computational and Resource Analysis}
\label{sec:supp_resources}

This section expands Parameter and Memory Efficiency of \mainmat{} (Table~\ref{tab:efficiency_memory}).

\subsection{Parameter, Memory, and Latency Footprint}
\label{sec:resources}

We report the resource footprint of native DIL baselines and our default frozen-$A$ configuration in Table~\ref{tab:resources_six}. For a degree-2 ChebyKAN with $h_{\mathrm{in}}=768$, $h_{\mathrm{out}}=1024$, and rank $r=256$, each stored domain adapter has $2(768\cdot256+256\cdot1024)+2=917{,}506$ parameters, counting LoRA factors for $m=1,2$ and two order multipliers; input-side factors $A_m^{(t)}$ remain stored but are frozen after protected-subspace initialization, so only $524{,}290$ parameters per adapter are optimized ($B_m$ and $\alpha_m$). With six DomainNet adapters and a single 345-class head of $345(1024+1)=353{,}625$ parameters, the default configuration therefore optimizes $3{,}499{,}365$ parameters in total (peak concurrent per domain: $877{,}915$) while storing $94{,}670{,}437$ model parameters. A trainable-$A$ ablation would instead optimize $5{,}858{,}661$ parameters under the same stored budget. Trainable counts for native baselines follow their respective training regimes and are not backbone-matched. Latency and throughput are measured for batch-8 image-to-logits passes on GPU and exclude routing-codebook storage and domain-selection time.

\paragraph{DomainNet efficiency.}
\label{sec:supp_efficiency_table8}
Table~\ref{tab:efficiency_memory} of \mainmat{} reports the default frozen-$A$ DomainNet accounting above.
Shared (GPM) stores $94.67$\,M parameters ($3.50$\,M optimized) with protected bases
$U\in\mathbb{R}^{768\times\{228,6\}}$ totaling $0.69$\,MiB float32 (rebuildable $UU^\top$ projectors add $4.50$\,MiB and are excluded from the GPM column).
Independent heads store $96.44$\,M / $5.27$\,M optimized at R-AT $74.30$ with the same GPM bases as shared ($0.69$\,MiB).
End-to-end GPU latency is $10.29$\,ms/img (shared; same value used for the Ours DomainNet entry in Table~\ref{tab:resources_six}) and $10.35$\,ms/img (independent).
The without-GPM variant is assigned the shared-model inference latency because GPM affects adapter initialization during training but introduces no additional inference operations; this latency is not independently measured.
Codebook storage remains $144$\,MiB ($K{=}8192$, $T{=}6$) or $0.02$\,MiB for a single centroid (Table~\ref{tab:router_control}).
With the spherical single-centroid router ($K{=}1$, top-$k{=}1$), O-AT/R-AT are $75.45/72.13$ (O-FT/R-FT $0.0030$/$-0.6966$; O-AT/O-FT as in the proposed shared run), versus shared $K{=}8192$ R-AT $74.29$.

\begin{table*}[t]
\centering
\footnotesize
\caption{Phase-II classifier learning rate (fc\_lr). Best per column in bold.}
\label{tab:stage2_hp_fc_lrate}
\setlength{\tabcolsep}{2.6pt}
\resizebox{\textwidth}{!}{%
\begin{tabular}{lcccccccccccccccccccccccc}
\toprule
\multirow{2}{*}{$\mathrm{fc\_lr}$} & \multicolumn{4}{c}{DomainNet} & \multicolumn{4}{c}{Office-Home} & \multicolumn{4}{c}{PACS} & \multicolumn{4}{c}{VLCS} & \multicolumn{4}{c}{TerraIncognita} & \multicolumn{4}{c}{CDDB-Hard} \\
\cmidrule(lr){2-5} \cmidrule(lr){6-9} \cmidrule(lr){10-13} \cmidrule(lr){14-17} \cmidrule(lr){18-21} \cmidrule(lr){22-25}
 & O-AT & O-FT & R-AT & R-FT & O-AT & O-FT & R-AT & R-FT & O-AT & O-FT & R-AT & R-FT & O-AT & O-FT & R-AT & R-FT & O-AT & O-FT & R-AT & R-FT & O-AT & O-FT & R-AT & R-FT \\
\midrule
$10^{-4}$ & 75.38 & -0.0081 & 74.20 & -0.2857 & 91.31 & -0.0172 & 91.50 & -0.3309 & 99.11 & -0.0534 & 98.96 & -0.1509 & 88.73 & -0.1084 & 88.43 & -0.6736 & 81.72 & 0.0288 & 81.72 & 0.0331 & 85.55 & -0.0547 & 82.64 & -0.0566 \\
$3{\times}10^{-4}$ & \textbf{75.45} & \textbf{0.0030} & \textbf{74.29} & -0.2841 & \textbf{91.42} & -0.0127 & 91.40 & \textbf{-0.1114} & \textbf{99.54} & \textbf{0.0000} & \textbf{99.54} & \textbf{0.0000} & 89.11 & -0.0038 & 88.93 & \textbf{-0.3951} & \textbf{82.17} & \textbf{0.0362} & \textbf{82.17} & \textbf{0.0404} & 85.98 & \textbf{-0.0068} & \textbf{83.63} & \textbf{-0.0212} \\
$10^{-3}$ & 75.26 & 0.0009 & 74.05 & \textbf{-0.2648} & 91.30 & \textbf{0.0000} & \textbf{91.56} & -0.2966 & 99.35 & \textbf{0.0000} & 99.35 & \textbf{0.0000} & \textbf{89.60} & \textbf{0.0000} & \textbf{89.30} & -0.4160 & 81.96 & 0.0191 & 81.96 & 0.0191 & \textbf{86.30} & -0.0093 & 83.07 & -0.0477 \\
\bottomrule
\end{tabular}%
}
\end{table*}

\begin{table*}[t]
\centering
\footnotesize
\caption{Phase-II weight decay. Best per column in bold.}
\label{tab:stage2_hp_weight_decay}
\setlength{\tabcolsep}{2.6pt}
\resizebox{\textwidth}{!}{%
\begin{tabular}{lcccccccccccccccccccccccc}
\toprule
\multirow{2}{*}{$\mathrm{wd}$} & \multicolumn{4}{c}{DomainNet} & \multicolumn{4}{c}{Office-Home} & \multicolumn{4}{c}{PACS} & \multicolumn{4}{c}{VLCS} & \multicolumn{4}{c}{TerraIncognita} & \multicolumn{4}{c}{CDDB-Hard} \\
\cmidrule(lr){2-5} \cmidrule(lr){6-9} \cmidrule(lr){10-13} \cmidrule(lr){14-17} \cmidrule(lr){18-21} \cmidrule(lr){22-25}
 & O-AT & O-FT & R-AT & R-FT & O-AT & O-FT & R-AT & R-FT & O-AT & O-FT & R-AT & R-FT & O-AT & O-FT & R-AT & R-FT & O-AT & O-FT & R-AT & R-FT & O-AT & O-FT & R-AT & R-FT \\
\midrule
$0$ & \textbf{75.45} & \textbf{0.0030} & \textbf{74.29} & -0.2841 & \textbf{91.42} & -0.0127 & 91.40 & -0.1114 & \textbf{99.54} & \textbf{0.0000} & \textbf{99.54} & \textbf{0.0000} & \textbf{89.60} & 0.0000 & \textbf{89.30} & -0.4160 & \textbf{82.17} & \textbf{0.0362} & \textbf{82.17} & \textbf{0.0404} & 85.98 & \textbf{-0.0068} & \textbf{83.63} & \textbf{-0.0212} \\
$10^{-4}$ & 75.42 & -0.0022 & 74.23 & -0.2817 & 91.30 & \textbf{0.0000} & \textbf{91.56} & -0.2966 & 99.35 & \textbf{0.0000} & 99.35 & \textbf{0.0000} & 88.96 & \textbf{0.0333} & 88.69 & \textbf{-0.3580} & 82.01 & 0.0276 & 82.01 & 0.0319 & 85.95 & -0.0333 & 82.80 & -0.0483 \\
$10^{-3}$ & 75.40 & 0.0019 & 74.23 & \textbf{-0.2779} & \textbf{91.42} & \textbf{0.0000} & 91.40 & \textbf{-0.0986} & 99.35 & \textbf{0.0000} & 99.35 & \textbf{0.0000} & 88.99 & \textbf{0.0333} & 88.69 & \textbf{-0.3580} & 82.01 & 0.0276 & 82.01 & 0.0319 & \textbf{86.06} & -0.0460 & 82.96 & -0.0532 \\
\bottomrule
\end{tabular}%
}
\end{table*}

\begin{table*}[t]
\centering
\footnotesize
\caption{Phase-II lower energy-threshold endpoint $\epsilon_{\mathrm{lo}}$. Best per column in bold.}
\label{tab:stage2_hp_lamb}
\setlength{\tabcolsep}{2.6pt}
\resizebox{\textwidth}{!}{%
\begin{tabular}{lcccccccccccccccccccccccc}
\toprule
\multirow{2}{*}{$\epsilon_{\mathrm{lo}}$} & \multicolumn{4}{c}{DomainNet} & \multicolumn{4}{c}{Office-Home} & \multicolumn{4}{c}{PACS} & \multicolumn{4}{c}{VLCS} & \multicolumn{4}{c}{TerraIncognita} & \multicolumn{4}{c}{CDDB-Hard} \\
\cmidrule(lr){2-5} \cmidrule(lr){6-9} \cmidrule(lr){10-13} \cmidrule(lr){14-17} \cmidrule(lr){18-21} \cmidrule(lr){22-25}
 & O-AT & O-FT & R-AT & R-FT & O-AT & O-FT & R-AT & R-FT & O-AT & O-FT & R-AT & R-FT & O-AT & O-FT & R-AT & R-FT & O-AT & O-FT & R-AT & R-FT & O-AT & O-FT & R-AT & R-FT \\
\midrule
0.85 & 75.39 & -0.0019 & 74.21 & -0.2781 & \textbf{91.50} & 0.0000 & 91.43 & -0.1502 & 99.35 & \textbf{0.0000} & 99.35 & \textbf{0.0000} & 88.76 & -0.0048 & 88.50 & -0.3553 & 81.69 & -0.0181 & 81.69 & -0.0138 & 85.88 & -0.0287 & 82.53 & -0.0281 \\
0.90 & \textbf{75.45} & 0.0030 & \textbf{74.29} & -0.2841 & 91.30 & 0.0000 & \textbf{91.56} & -0.2966 & \textbf{99.54} & \textbf{0.0000} & \textbf{99.54} & \textbf{0.0000} & \textbf{89.60} & 0.0000 & \textbf{89.30} & -0.4160 & \textbf{82.17} & \textbf{0.0362} & \textbf{82.17} & \textbf{0.0404} & \textbf{85.98} & \textbf{-0.0068} & \textbf{83.63} & \textbf{-0.0212} \\
0.95 & 75.39 & \textbf{0.0089} & 74.20 & \textbf{-0.2704} & 91.36 & \textbf{0.0127} & 91.21 & \textbf{-0.1158} & 99.35 & \textbf{0.0000} & 99.35 & \textbf{0.0000} & 88.86 & \textbf{0.0665} & 88.65 & \textbf{-0.3086} & 81.99 & 0.0276 & 81.99 & 0.0319 & 85.92 & -0.0549 & 83.03 & -0.0543 \\
\bottomrule
\end{tabular}%
}
\end{table*}

\begin{table*}[t]
\centering
\footnotesize
\caption{Phase-II upper energy-threshold endpoint $\epsilon_{\mathrm{hi}}$. Best per column in bold.}
\label{tab:stage2_hp_lame}
\setlength{\tabcolsep}{2.6pt}
\resizebox{\textwidth}{!}{%
\begin{tabular}{lcccccccccccccccccccccccc}
\toprule
\multirow{2}{*}{$\epsilon_{\mathrm{hi}}$} & \multicolumn{4}{c}{DomainNet} & \multicolumn{4}{c}{Office-Home} & \multicolumn{4}{c}{PACS} & \multicolumn{4}{c}{VLCS} & \multicolumn{4}{c}{TerraIncognita} & \multicolumn{4}{c}{CDDB-Hard} \\
\cmidrule(lr){2-5} \cmidrule(lr){6-9} \cmidrule(lr){10-13} \cmidrule(lr){14-17} \cmidrule(lr){18-21} \cmidrule(lr){22-25}
 & O-AT & O-FT & R-AT & R-FT & O-AT & O-FT & R-AT & R-FT & O-AT & O-FT & R-AT & R-FT & O-AT & O-FT & R-AT & R-FT & O-AT & O-FT & R-AT & R-FT & O-AT & O-FT & R-AT & R-FT \\
\midrule
0.95 & 75.41 & 0.0010 & 74.22 & -0.2790 & 91.39 & -0.0255 & 91.45 & \textbf{-0.1069} & 99.35 & \textbf{0.0000} & 99.35 & \textbf{0.0000} & 88.92 & \textbf{0.0333} & 88.62 & \textbf{-0.3580} & 81.99 & 0.0276 & 81.99 & 0.0319 & 86.37 & -0.0290 & 82.49 & -0.0362 \\
0.99 & \textbf{75.45} & \textbf{0.0030} & \textbf{74.29} & -0.2841 & \textbf{91.42} & -0.0127 & 91.40 & -0.1114 & \textbf{99.54} & \textbf{0.0000} & \textbf{99.54} & \textbf{0.0000} & \textbf{89.60} & 0.0000 & \textbf{89.30} & -0.4160 & \textbf{82.17} & \textbf{0.0362} & \textbf{82.17} & \textbf{0.0404} & 85.98 & \textbf{-0.0068} & \textbf{83.63} & \textbf{-0.0212} \\
0.999 & 75.40 & 0.0014 & 74.23 & \textbf{-0.2779} & 91.30 & \textbf{0.0000} & \textbf{91.56} & -0.2966 & 99.35 & \textbf{0.0000} & 99.35 & \textbf{0.0000} & 88.99 & \textbf{0.0333} & 88.73 & \textbf{-0.3580} & 81.99 & 0.0276 & 81.99 & 0.0319 & \textbf{86.43} & -0.0554 & 82.79 & -0.0626 \\
\bottomrule
\end{tabular}%
}
\end{table*}

\begin{table*}[t]
\centering
\footnotesize
\setlength{\tabcolsep}{2.2pt}
\caption{Shared-classifier and regularization ablation. Cells report O-AT/R-AT (\%) and (O-FT/R-FT) in pp. Shared rows vary $(\lambda_{\mathrm{anchor}},\lambda_{\mathrm{cos}})$. Independent heads use the same Phase-II LoRA/GPM hyperparameters as shared $(1,1)$ for fair comparison, differing only in classifier architecture. Rows correspond to Table~\ref{tab:ablation_classifier} of \mainmat{}. Best O-AT/R-AT values per dataset are highlighted in \textbf{bold}.}
\label{tab:ablation_classifier_six}
\renewcommand{\arraystretch}{1.05}
\resizebox{\textwidth}{!}{%
\begin{tabular}{@{}lcccccc@{}}
\toprule
Classifier / $(\lambda_{\mathrm{anchor}},\lambda_{\mathrm{cos}})$
 & DomainNet
 & Office-Home
 & PACS
 & VLCS
 & TerraInc.
 & CDDB-Hard \\
\midrule
Shared, none $(0,0)$
 & 68.32/67.91 ($-1.11$/$-1.31$)
 & 90.57/90.63 ($-0.05$/$-0.33$)
 & 99.35/99.35 ($0.00$/$0.00$)
 & 89.06/88.69 ($0.04$/$-0.31$)
 & 80.87/80.87 ($-0.28$/$-0.27$)
 & 85.54/82.47 ($-0.09$/$-0.09$) \\
Shared, anchor $(1,0)$
 & 75.40/74.23 ($0.00$/$-0.28$)
 & 91.38/91.39 ($-0.01$/$-0.22$)
 & 99.35/99.35 ($0.00$/$0.00$)
 & 88.99/88.66 ($0.05$/$-0.34$)
 & 81.55/81.55 ($-0.03$/$-0.03$)
 & 85.96/82.78 ($-0.03$/$-0.06$) \\
Shared, cosine $(0,1)$
 & 71.51/70.92 ($-0.86$/$-1.09$)
 & 91.42/91.33 ($0.04$/$-0.25$)
 & 99.41/99.41 ($0.00$/$0.00$)
 & 88.80/88.39 ($0.06$/$-0.29$)
 & 81.37/81.37 ($-0.10$/$-0.09$)
 & \textbf{86.44}/82.80 ($-0.05$/$-0.08$) \\
\textbf{Shared, both $(1,1)$}
 & 75.45/74.29 ($0.00$/$-0.28$)
 & 91.30/\textbf{91.56} ($0.00$/$-0.30$)
 & \textbf{99.54}/\textbf{99.54} ($0.00$/$0.00$)
 & \textbf{89.60}/\textbf{89.30} ($0.00$/$-0.42$)
 & 82.17/82.17 ($0.04$/$0.04$)
 & 85.98/\textbf{83.63} ($-0.01$/$-0.02$) \\
Independent heads
 & \textbf{75.60}/\textbf{74.30} ($0.00$/$-0.32$)
 & \textbf{91.48}/91.24 ($0.00$/$-0.40$)
 & 99.36/99.15 ($0.00$/$0.00$)
 & 89.36/89.02 ($0.00$/$-0.40$)
 & \textbf{88.99}/\textbf{88.99} ($0.00$/$0.00$)
 & 85.90/83.50 ($-0.03$/$-0.03$) \\
\bottomrule
\end{tabular}%
}
\end{table*}

\begin{table*}[t]
\centering
\footnotesize
\setlength{\tabcolsep}{2.4pt}
\caption{Adapter / GPM ablation.
LoRA rows: O-AT/R-AT (\%; O-FT/R-FT in parentheses, pp).
No-adapter (KAN FT) row: single Acc (FT), since O${=}$R by construction (no domain routing).
Random $A$ = coeff-LoRA with no GPM; projected GPM = DualGPM null-space init with frozen $A$ (proposed Acc; see Table~\ref{tab:ablation_gpm_init_six}).
Trainable-$A$ DualGPM and O-LoRA controls are in Table~\ref{tab:ablation_gpm_init_six};
DomainNet / Office-Home random-$A$ Acc and FT match Table~\ref{tab:ablation_adapter} of \mainmat{}.}
\label{tab:ablation_adapter_six}
\renewcommand{\arraystretch}{1.05}
\resizebox{\textwidth}{!}{%
\begin{tabular}{@{}lcccccc@{}}
\toprule
Adaptation
 & DomainNet
 & Office-Home
 & PACS
 & VLCS
 & TerraInc.
 & CDDB-Hard \\
\midrule
No domain adapter
 & 53.10 ($-4.13$)
 & 89.67 ($-0.73$)
 & 97.25 ($-0.20$)
 & 84.08 ($-0.79$)
 & 59.65 ($-6.31$)
 & 77.90 ($-3.50$) \\
Coeff.\ LoRA, random $A$
 & 74.28/73.09 ($-0.00$/$-0.29$)
 & 90.74/89.79 ($-0.02$/$-0.31$)
 & 98.29/97.94 ($-0.05$/$-0.15$)
 & 87.05/86.72 ($-0.54$/$-0.64$)
 & 81.37/81.37 ($-0.04$/$-0.54$)
 & 84.32/82.21 ($-0.00$/$-0.03$) \\
\textbf{Coeff.\ LoRA, projected GPM}
 & \textbf{75.45}/\textbf{74.29} ($0.00$/$-0.28$)
 & \textbf{91.30}/\textbf{91.56} ($0.00$/$-0.30$)
 & \textbf{99.54}/\textbf{99.54} ($0.00$/$0.00$)
 & \textbf{89.60}/\textbf{89.30} ($0.00$/$-0.42$)
 & \textbf{82.17}/\textbf{82.17} ($0.04$/$0.04$)
 & \textbf{85.98}/\textbf{83.63} ($-0.01$/$-0.02$) \\
\bottomrule
\end{tabular}%
}
\end{table*}

\begin{table*}[t]
\centering
\footnotesize
\setlength{\tabcolsep}{7pt}
\caption{GPM / orthogonality initialization detail (O-AT/R-AT, \%).
Random-$A$ freezes $A_m^{(t)}$ without GPM.
Projected GPM / frozen $A$ is the proposed default and matches the six-dataset Acc row of Table~\ref{tab:ablation_adapter_six}.
Projected GPM / trainable $A$ is reported for all six datasets.
O-LoRA~\cite{wang2023orthogonal} soft $A_i^\top A_t$ is reported for all six datasets.}
\label{tab:ablation_gpm_init_six}
\resizebox{\textwidth}{!}{%
\begin{tabular}{@{}lcccccc@{}}
\toprule
Initialization / $A$ training & DomainNet & Office-Home & PACS & VLCS & TerraIncognita & CDDB-Hard \\
\midrule
Projected GPM / trainable $A$ & 74.53/73.51 & 91.48/91.52 & 99.13/98.79 & 87.54/87.14 & 81.10/81.10 & 85.12/82.15 \\
Random / frozen $A$ & 74.28/73.09 & 90.74/89.79 & 98.29/97.94 & 87.05/86.72 & 81.37/81.37 & 84.32/82.21 \\
O-LoRA ($A_i^\top A_t$) & 74.33/73.21 & 90.91/90.94 & 98.71/98.40 & 89.31/88.71 & 81.32/81.32 & 84.67/82.53 \\
Projected GPM / frozen $A$ & 75.45/74.29 & 91.30/91.56 & 99.54/99.54 & 89.60/89.30 & 82.17/82.17 & 85.98/83.63 \\
\bottomrule
\end{tabular}%
}
\end{table*}

\begin{table*}[t]
\centering
\footnotesize
\setlength{\tabcolsep}{2.4pt}
\caption{Sequential shared-head FT without domain adapters vs.\ the proposed method.
MLP / ChebyKAN FT: single Acc (FT in parentheses, pp), since O${=}$R by construction (no LoRA adapters or domain selector).
Proposed: O-AT/R-AT (\%; O-FT/R-FT in parentheses), matching Table~\ref{tab:ablation_adapter_six} (coeff-LoRA$+$projected GPM, frozen $A$).
Frozen DINOv3 backbone in all rows; Buffer${=}0$.}
\label{tab:ablation_sequential_ft_six}
\renewcommand{\arraystretch}{1.05}
\resizebox{\textwidth}{!}{%
\begin{tabular}{@{}lcccccc@{}}
\toprule
Method
 & DomainNet
 & Office-Home
 & PACS
 & VLCS
 & TerraInc.
 & CDDB-Hard \\
\midrule
Sequential MLP FT
 & 48.87 ($-4.53$)
 & 88.57 ($-0.84$)
 & 98.46 ($-0.41$)
 & 85.26 ($-0.62$)
 & 65.76 ($-5.62$)
 & 79.76 ($-1.97$) \\
Sequential ChebyKAN FT
 & 53.10 ($-4.13$)
 & 89.67 ($-0.73$)
 & 97.25 ($-0.20$)
 & 84.08 ($-0.79$)
 & 59.65 ($-6.31$)
 & 77.90 ($-3.50$) \\
\textbf{Proposed (coeff.\ LoRA$+$GPM)}
 & \textbf{75.45}/\textbf{74.29} ($0.00$/$-0.28$)
 & \textbf{91.30}/\textbf{91.56} ($0.00$/$-0.30$)
 & \textbf{99.54}/\textbf{99.54} ($0.00$/$0.00$)
 & \textbf{89.60}/\textbf{89.30} ($0.00$/$-0.42$)
 & \textbf{82.17}/\textbf{82.17} ($0.04$/$0.04$)
 & \textbf{85.98}/\textbf{83.63} ($-0.01$/$-0.02$) \\
\bottomrule
\end{tabular}%
}
\end{table*}

\begin{table*}[t]
\centering
\footnotesize
\setlength{\tabcolsep}{9pt}
\caption{Domain-order robustness.
Each dataset lists the default order from Table~\ref{tab:datasets} of \mainmat{} and two alternatives.
Cells report R-AT/R-FT for ScePA and AT/FT for ESN and RANPAC.
Best values per metric within each order row are \textbf{bold}.}
\label{tab:supp_domain_order}
\renewcommand{\arraystretch}{1.05}
\resizebox{\textwidth}{!}{%
\begin{tabular}{@{}lc!{\vrule width 0.6pt}c!{\vrule width 0.6pt}c!{\vrule width 0.6pt}c@{}}
\toprule
Dataset & Sequence
 & ScePA
 & ESN
 & RANPAC \\
\midrule
\multirow{3}{*}{DomainNet}
 & real$\to$painting$\to$sketch$\to$infograph$\to$clipart$\to$quickdraw
 & \textbf{74.29} / $-0.28$
 & 59.51 / $-1.50$
 & 61.94 / $\mathbf{-0.15}$ \\
 & clipart$\to$infograph$\to$painting$\to$quickdraw$\to$real$\to$sketch
 & \textbf{74.23} / $-0.80$
 & 59.73 / $\mathbf{-0.63}$
 & 63.19 / $-0.91$ \\
 & clipart$\to$sketch$\to$real$\to$infograph$\to$quickdraw$\to$painting
 & \textbf{74.25} / $\mathbf{-0.43}$
 & 60.44 / $-0.63$
 & 63.19 / $-0.90$ \\
\midrule
\multirow{3}{*}{Office-Home}
 & Art$\to$Clipart$\to$Product$\to$Real\_World
 & \textbf{91.56} / $-0.30$
 & 85.98 / $-0.10$
 & 85.94 / $\mathbf{0.10}$ \\
 & Clipart$\to$Product$\to$Real\_World$\to$Art
 & \textbf{91.84} / $\mathbf{-0.03}$
 & 86.19 / $-0.06$
 & 87.74 / $-0.09$ \\
 & Real\_World$\to$Product$\to$Clipart$\to$Art
 & \textbf{92.12} / $\mathbf{-0.04}$
 & 86.06 / $-0.29$
 & 86.39 / $-0.20$ \\
\midrule
\multirow{3}{*}{PACS}
 & photo$\to$art\_painting$\to$cartoon$\to$sketch
 & \textbf{99.54} / $\mathbf{0.00}$
 & 90.66 / $-0.38$
 & 91.99 / $-0.03$ \\
 & art\_painting$\to$cartoon$\to$photo$\to$sketch
 & \textbf{98.97} / $\mathbf{-0.09}$
 & 91.57 / $-0.49$
 & 93.78 / $-0.31$ \\
 & sketch$\to$cartoon$\to$art\_painting$\to$photo
 & \textbf{99.14} / $-0.15$
 & 93.96 / $-0.23$
 & 94.81 / $\mathbf{0.01}$ \\
\midrule
\multirow{3}{*}{VLCS}
 & VOC2007$\to$LabelMe$\to$Caltech101$\to$SUN09
 & \textbf{89.30} / $-0.42$
 & 84.40 / $\mathbf{-0.14}$
 & 87.93 / $-1.19$ \\
 & Caltech101$\to$LabelMe$\to$SUN09$\to$VOC2007
 & \textbf{88.96} / $-0.24$
 & 84.22 / $-1.10$
 & 86.97 / $\mathbf{-0.21}$ \\
 & SUN09$\to$Caltech101$\to$LabelMe$\to$VOC2007
 & \textbf{88.96} / $\mathbf{-0.14}$
 & 83.87 / $-0.15$
 & 87.58 / $-0.34$ \\
\midrule
\multirow{3}{*}{TerraInc.}
 & L38$\to$L43$\to$L46$\to$L100
 & 82.17 / $\mathbf{0.04}$
 & 69.84 / $-1.19$
 & \textbf{89.34} / $-0.47$ \\
 & L100$\to$L38$\to$L43$\to$L46
 & \textbf{89.22} / $\mathbf{0.01}$
 & 57.98 / $-3.91$
 & 86.84 / $-0.40$ \\
 & L100$\to$L46$\to$L43$\to$L38
 & \textbf{88.29} / $\mathbf{-0.03}$
 & 59.48 / $-1.18$
 & 86.84 / $-0.34$ \\
\midrule
\multirow{3}{*}{CDDB-Hard}
 & gaugan$\to$biggan$\to$wild$\to$whichfaceisreal$\to$san
 & \textbf{83.63} / $\mathbf{-0.02}$
 & 68.23 / $-1.87$
 & 77.92 / $-0.47$ \\
 & san$\to$whichfaceisreal$\to$biggan$\to$wild$\to$gaugan
 & \textbf{83.87} / $-2.77$
 & 60.59 / $\mathbf{-1.55}$
 & 69.95 / $-3.31$ \\
 & wild$\to$whichfaceisreal$\to$san$\to$gaugan$\to$biggan
 & \textbf{83.33} / $-0.99$
 & 64.71 / $-3.37$
 & 72.28 / $\mathbf{-0.97}$ \\
\bottomrule
\end{tabular}%
}
\end{table*}

\begin{table*}[t]
\centering
\footnotesize
\setlength{\tabcolsep}{3.2pt}
\caption{Phase-II DINOv3 feature-readout ablation under identical Phase II hyperparameters (Table~\ref{tab:stage2_hparams}).
Routing always uses last-four CLS averaging; adaptation uses either the final-block CLS (Ours) or the mean of the last four CLS tokens.
Cells report O-AT/R-AT (\%). Best per column in bold.}
\label{tab:ablation_stage2_cls_readout}
\renewcommand{\arraystretch}{1.05}
\begin{tabular*}{\textwidth}{@{}l@{\extracolsep{\fill}}cccccc@{}}
\toprule
Phase-II readout
 & DomainNet
 & Office-Home
 & PACS
 & VLCS
 & TerraInc.
 & CDDB-Hard \\
\midrule
Last-4 CLS avg
 & 74.61/73.26
 & 89.83/90.43
 & 98.37/98.16
 & 88.96/88.47
 & 81.89/81.89
 & 85.83/82.61 \\
\textbf{Final CLS (Ours)}
 & \textbf{75.45}/\textbf{74.29}
 & \textbf{91.30}/\textbf{91.56}
 & \textbf{99.54}/\textbf{99.54}
 & \textbf{89.60}/\textbf{89.30}
 & \textbf{82.17}/\textbf{82.17}
 & \textbf{85.98}/\textbf{83.63} \\
\bottomrule
\end{tabular*}
\end{table*}

\begin{table*}[t]
\centering
\footnotesize
\caption{Phase-II resource footprint of ScePA and native DIL baselines across six benchmarks. Trainable/Total denotes trainable and total stored parameters; Params/domain denotes parameters added per domain; Lat. (ms)/Thr. denotes per-image latency (ms) and throughput (images/s). Baselines follow their native implementations and are not backbone-matched; DomainNet baseline counts use Phase II checkpoints. Inference measurements exclude domain-routing overhead.}

\label{tab:resources_six}
\setlength{\tabcolsep}{1.5pt}
\resizebox{\textwidth}{!}{%
\begin{tabular}{llcccccc}
\toprule
Method & Metric & DomainNet & Office-Home & PACS & VLCS & TerraIncognita & CDDB-Hard \\
\midrule
\multirow{3}{*}{SOYO}
  & Trainable / Total & 3,463,830 / 94,790,014 & 1,447,940 / 92,774,124 & 1,269,532 / 92,595,716 & 1,263,380 / 92,589,564 & 1,278,760 / 92,604,944 & 1,567,690 / 92,893,874 \\
  & Params per domain & 577,305 & 361,985 & 317,383 & 315,845 & 319,690 & 313,538 \\
  & Lat.\ (ms) / Thr. & 1.37 / 728.08 & 11.43 / 87.49 & 13.27 / 75.34 & 13.20 / 75.74 & 12.38 / 80.76 & 13.64 / 73.34 \\
\midrule
\multirow{3}{*}{PINA}
  & Trainable / Total & 2,137,305 / 93,463,489 & 1,297,985 / 92,624,169 & 1,253,383 / 92,579,567 & 1,251,845 / 92,578,029 & 1,255,690 / 92,581,874 & 1,561,538 / 92,887,722 \\
  & Params per domain & 356,217 & 324,496 & 313,345 & 312,961 & 313,922 & 312,307 \\
  & Lat.\ (ms) / Thr. & 1.36 / 736.75 & 12.31 / 81.22 & 11.95 / 83.67 & 12.43 / 80.47 & 12.04 / 83.04 & 12.43 / 80.44 \\
\midrule
\multirow{3}{*}{MoE-Adapters}
  & Trainable / Total & 1,464,726 / 87,657,366 & 602,628 / 87,170,284 & 424,220 / 86,991,876 & 418,068 / 86,985,724 & 433,448 / 87,001,104 & 511,050 / 87,078,706 \\
  & Params per domain & 244,121 & 150,657 & 106,055 & 104,517 & 108,362 & 102,210 \\
  & Lat.\ (ms) / Thr. & 1.46 / 683.63 & 12.88 / 77.65 & 12.06 / 82.89 & 11.95 / 83.70 & 11.31 / 88.44 & 14.05 / 71.17 \\
\midrule
\multirow{3}{*}{LDB}
  & Trainable / Total & 1,813,158 / 87,611,814 & 347,492 / 86,146,148 & 169,084 / 85,967,740 & 162,932 / 85,961,588 & 178,312 / 85,976,968 & 192,130 / 85,990,786 \\
  & Params per domain & 302,193 & 86,873 & 42,271 & 40,733 & 44,578 & 38,426 \\
  & Lat.\ (ms) / Thr. & 1.30 / 770.35 & 13.06 / 76.54 & 12.75 / 78.43 & 13.58 / 73.61 & 12.87 / 77.67 & 11.03 / 90.68 \\
\midrule
\multirow{3}{*}{S-Prompts}
  & Trainable / Total & 1,637,910 / 92,964,094 & 230,660 / 91,556,844 & 52,252 / 91,378,436 & 46,100 / 91,372,284 & 61,480 / 91,387,664 & 46,090 / 91,372,274 \\
  & Params per domain & 272,985 & 57,665 & 13,063 & 11,525 & 15,370 & 9,218 \\
  & Lat.\ (ms) / Thr. & 3.01 / 331.86 & 13.39 / 74.68 & 12.65 / 79.03 & 14.91 / 67.08 & 11.91 / 83.94 & 13.09 / 76.40 \\
\midrule
\multirow{3}{*}{HiDe-Prompt}
  & Trainable / Total & 58,491,414 / 87,620,886 & 57,022,724 / 86,152,196 & 56,844,316 / 85,973,788 & 56,838,164 / 85,967,636 & 56,853,544 / 85,983,016 & 56,868,874 / 85,998,346 \\
  & Params per domain & 9,748,569 & 14,255,681 & 14,211,079 & 14,209,541 & 14,213,386 & 11,373,774 \\
  & Lat.\ (ms) / Thr. & 12.09 / 82.71 & 14.34 / 69.74 & 10.91 / 91.65 & 15.83 / 63.16 & 11.98 / 83.50 & 14.65 / 68.28 \\
\midrule
\multirow{3}{*}{\textbf{Ours}}
  & Trainable / Total & 3,499,365 / 94,670,437 & 2,163,785 / 92,548,425 & 2,104,335 / 92,488,975 & 2,102,285 / 92,486,925 & 2,107,410 / 92,492,050 & 2,623,500 / 93,401,356 \\
  & Params per domain & 917,506 & 917,506 & 917,506 & 917,506 & 917,506 & 917,506 \\
  & Lat.\ (ms) / Thr. & 10.29 / 97.18 & 14.63 / 68.34 & 13.79 / 72.53 & 13.05 / 76.64 & 11.68 / 85.61 & 14.56 / 68.67 \\
\bottomrule
\end{tabular}%
}
\end{table*}

\clearpage

\renewcommand{\refname}{Additional References}

\makeatletter
\@ifundefined{ifScePASuppStandalone}{%
%
}{%
  \ifScePASuppStandalone
%
  \else
  \fi
}
\makeatother

\end{document}